\pdfoutput=1
\documentclass[11pt]{article}
\PassOptionsToPackage{table}{xcolor}

\usepackage[preprint]{acl}

\usepackage{times}
\usepackage{latexsym}

\usepackage[T1]{fontenc}
\usepackage[utf8]{inputenc}

\usepackage{microtype}
\usepackage{inconsolata}
\usepackage{fvextra}
\usepackage{graphicx}
\usepackage{booktabs}
\usepackage{multirow}
\usepackage{enumitem}
\usepackage{xcolor}
\usepackage{amsmath}
\usepackage{amssymb}
\usepackage{relsize}
\usepackage[most]{tcolorbox}
\usepackage[nameinlink,capitalize,noabbrev]{cleveref}
\usepackage{placeins}
\usepackage{titletoc}
\usepackage{adjustbox}
\usepackage{eso-pic}
\usepackage{etoolbox}
\extrafloats{200}
\definecolor{darkGreen}{RGB}{0,110,0}
\definecolor{darkRed}{RGB}{170,0,0}

\definecolor{preprintText}{gray}{0.55}
\definecolor{preprintRule}{gray}{0.8}
\newcommand{\preprintheader}{%
\AddToShipoutPictureBG*{\AtPageUpperLeft{%
\put(\LenToUnit{2.5cm},\LenToUnit{-1.45cm}){\includegraphics[height=0.85cm]{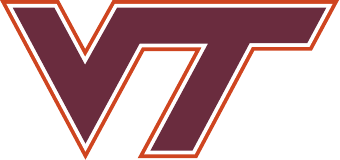}}%
\put(\LenToUnit{2.5cm},\LenToUnit{-1.45cm}){\makebox[\textwidth][r]{\includegraphics[height=0.85cm]{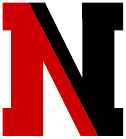}}}%
\put(\LenToUnit{0.5\paperwidth},\LenToUnit{-1.11cm}){\makebox[0pt]{\fontsize{10}{12.5}\selectfont\color{preprintText}\begin{tabular}{@{}c@{}}Preprint\\December 17, 2026\end{tabular}}}%
\put(\LenToUnit{2.5cm},\LenToUnit{-1.9cm}){\color{preprintRule}\rule{\textwidth}{0.5pt}}%
}}}
\makeatletter
\AtBeginDocument{\patchcmd{\@maketitle}{\vskip 0.125in minus 0.125in}{\vskip 0.125in minus 0.125in\vskip 14pt}{}{\PackageWarningNoLine{preprintheader}{Title spacing patch failed}}}
\makeatother

\newcounter{finding}
\definecolor{findingRule}{HTML}{1F3864}
\definecolor{findingBack}{HTML}{EDF1F9}
\newcommand{\finding}[2]{%
\refstepcounter{finding}%
\begin{tcolorbox}[
    enhanced, breakable, sharp corners,
    colback=findingBack, colframe=findingBack,
    boxrule=0pt, colbacktitle=findingBack,
    borderline west={2.2pt}{0pt}{findingRule},
    boxsep=0pt, left=7pt, right=6pt, top=5pt, bottom=5pt,
    before skip=7pt, after skip=7pt
]
{\small\textcolor{findingRule}{\textsc{Finding \thefinding}}\enspace\textit{#1} #2\par}
\end{tcolorbox}%
}

\newcommand{\na}{--}
\newcommand{\stage}[1]{\,{\normalfont\textsc{\smaller[1]#1}}}
\newcommand{\tlsft}{Qwen3-VL-8B\stage{SFT}}
\newcommand{\oursft}{Qwen3-VL-8B\stage{retrained SFT + GRPO}}
\newcommand{\variant}[1]{\,{\normalfont\smaller[1]#1}}
\newcommand{\tlrepro}{Qwen3-VL-8B\stage{SFT + GRPO}}
\newcommand{\chartl}{Charades$^{\mathrm{TL}}$}
\newcommand{\anettl}{ActivityNet$^{\mathrm{TL}}$}
\newcommand{\qvhtl}{QVHighlights$^{\mathrm{TL}}$}
\newcommand{\dpos}[1]{\,{\scriptsize\textcolor{darkGreen}{(+#1)}}}
\newcommand{\dneg}[1]{\,{\scriptsize\textcolor{darkRed}{($-$#1)}}}
\newcommand{\dzero}[1]{\,{\scriptsize\textcolor{gray}{(#1)}}}
\newcommand{\cpos}[1]{{\scriptsize\textcolor{darkGreen}{$+$#1}}}
\newcommand{\cneg}[1]{{\scriptsize\textcolor{darkRed}{$-$#1}}}
\newcommand{\czero}[1]{{\scriptsize\textcolor{gray}{#1}}}

\title{TimeCheck: What Really Improves Video Temporal Grounding in Multimodal LLMs?}

\author{
Ali Asgarov\textsuperscript{1} \quad Adhitya Srinivasan\textsuperscript{1} \quad Hani Alomari\textsuperscript{1} \quad Zijia Lu\textsuperscript{2} \quad Chris Thomas\textsuperscript{1} \\[6pt]
\mdseries \textsuperscript{1}Virginia Tech \quad \textsuperscript{2}Northeastern University \\[5pt]
\mdseries\small \texttt{\{aliasgarov, adhityas, hani, christhomas\}@vt.edu} \quad \texttt{lu.zij@northeastern.edu}
}

\begin{document}
\preprintheader
\maketitle

\begin{abstract}
Video temporal grounding (VTG) asks a model to find the video moment that a text query describes. Recent methods based on multimodal large language models (MLLMs) report improvements, but often together with new training data, inputs, or base models, so it is unclear what produces a gain. We present \textbf{TimeCheck}, a systematic study that fixes one base model (Qwen3-VL-8B), its training data, and its input, and varies one training-time or test-time method at a time on three re-annotated benchmarks. In our runs, the mix of training questions helps more than any training objective we tested. Models systematically underestimate the duration of long events, even before our fine-tuning. Giving each event-length range an equal share of training questions improves mIoU by more than 10 points for events longer than 40 seconds on two benchmarks, at little cost on short events, and a smaller gain holds on the original labels. The reinforcement-learning objectives we tested give no reliable gain at our training budget. Denser input and test-time methods that read the video more closely also help, but mostly on re-annotated labels, while picking among sampled answers does not reliably beat the default answer.\end{abstract}

\section{Introduction}

Video temporal grounding (VTG) asks a model to return the interval of a video that a natural-language query describes. Multimodal large language models (MLLMs) now handle this task by reading sampled frames together with the query and returning the start and end times, most often written as text. They can describe what a video shows, yet placing an event precisely in time remains difficult.

\begin{figure*}[!t]
\centering
\includegraphics[width=\textwidth]{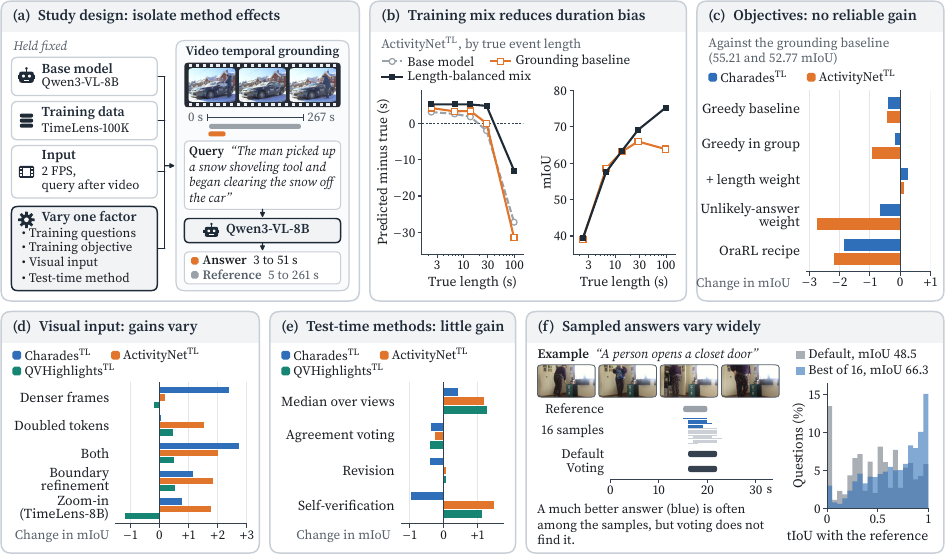}
\caption{\textbf{Overview of TimeCheck.} (a)~One base model, training data, and input are fixed while one method changes. (b)~Predicted minus true event length, and mIoU by event length, on ActivityNet. (c)~Change in mIoU per training objective against the grounding baseline. (d,\,e)~Change in mIoU against each method's own control. Zoom-in uses TimeLens-8B. (f)~One example question, and tIoU of the default answer and the best of 16 samples (Qwen3-VL-4B, Charades) (\cref{sec:app-study-overview}).}
\label{fig:main}
\end{figure*}

Many methods aim to close this gap. Some act during training, through new fine-tuning data, reward designs, or reinforcement-learning objectives. Others act at inference time, through decoding rules, verifiers, or zooming into part of the video, and leave the model unchanged. A new method, however, often arrives with new training data, a different frame rate, or a stronger base model, and its reported gain mixes all of these. In published grounding models, full recipes add a median of 7.1 mIoU over their backbones, while the single changes in their ablation tables move mIoU by a median of about one point (\cref{sec:app-published}). Without a fixed setting, it is unclear whether a gain comes from the method, the data, or the input.

\paragraph{Research question.}
This work therefore asks a simple question: \emph{when the base model, the training data, and the input are held fixed, which training-time and test-time methods still improve grounding?} We do not propose a new grounding method. Instead, we keep one pretrained base model, one training set, and one input setting, vary one method at a time, and evaluate on the full re-annotated test sets of Charades-STA \citep{Gao_2017_ICCV}, ActivityNet Captions \citep{Krishna_2017_ICCV}, and QVHighlights \citep{NEURIPS2021_62e09734} (\cref{fig:main}).

We build on the data and the Qwen3-VL recipe of TimeLens \citep{Zhang_2026_CVPR}, supervised fine-tuning (SFT) followed by GRPO \citep{shao2024deepseekmathpushinglimitsmathematical}, which we use as our baseline. TimeLens leaves open the questions we study: the share of long events among the training questions, the reinforcement-learning objective, the visual input, and test-time methods. We test each of them against its own control and on both label sets. We also find a duration bias that the TimeLens recipe leaves in place, and a change to the training questions that reduces it.

In our runs, the event-length mix of training questions helps more than any training objective we tested. Models predict long events too short (\cref{fig:main}b). This duration bias is already present in released base models, in several sizes of Qwen3-VL \citep{bai2025qwen3vltechnicalreport} and in models from other developers, and remains after SFT and GRPO (\cref{sec:lenbal}). Long events are rare in grounding data, and giving each duration range an equal share of the training questions, with everything else fixed, raises mIoU on events over forty seconds by over ten points on ActivityNet and QVHighlights, at a small cost on short events. This long-event gain grows with the training share of long events on ActivityNet, holds at a smaller size on the original labels, and appears in TimeLens-7B and InternVL3.5-4B \citep{wang2025internvl35advancingopensourcemultimodal} at a larger cost on short events. Changing the reinforcement-learning objective, in contrast, gives no reliable gain at 100 training steps and one run per objective (\cref{sec:credit}). The visual input and test-time methods give gains that depend on the benchmark and on its labels. Charades gains most from denser frames, ActivityNet from more visual tokens (\cref{sec:input}). At test time, most gains come from reading the video again or more densely, while rules that pick among sampled answers do not reliably beat the default answer (\cref{sec:inference}). Most of the input and test-time gains vanish on the original labels.

\paragraph{Our contributions.}
(1) A controlled comparison of training questions, training objectives, visual input, and test-time methods for VTG with MLLMs, under one base model (Qwen3-VL-8B), one training set, and one default input, on full test sets, with checks on the original labels. (2) A duration bias, in which released models already shorten long events before our fine-tuning, and a change to the event-length mix of training questions that reduces it and improves long events by over ten mIoU. (3) Evidence that the objectives we tested help little, that denser input helps mostly on re-annotated labels, and that selection among sampled answers helps little.

Code, data, and models will be publicly released.

\section{Related Work}

\paragraph{Temporal grounding models.}
Early grounding models score candidate moments or regress boundaries from video and query features \citep{Gao_2017_ICCV}. Studies of their benchmarks \citep{Otani_2020,Yuan_2021} found strong priors on moment length and position, which let models score well with little use of the video. Some MLLM-based models train on temporal instructions and write the times as text, as in TimeChat \citep{Ren_2024_CVPR}, VTimeLLM \citep{Huang_2024_CVPR}, and TimeLens \citep{Zhang_2026_CVPR}. Others add dedicated time representations, such as the special time tokens of Momentor \citep{pmlr-v235-qian24a} and Grounded-VideoLLM \citep{wang-etal-2025-grounded}, the separate timestamp heads of TRACE \citep{ICLR2025_df027cf1}, or the trainable timestamp decoder of VideoMind \citep{liu2026videomind}. General MLLMs such as Qwen2.5-VL \citep{bai2025qwen25vltechnicalreport} and Qwen3-VL \citep{bai2025qwen3vltechnicalreport} tie each frame's features to its timestamp at a chosen frame rate. Because these models change data, frame rate, and evaluation setting together, it is hard to tell which part of each recipe produces its gain. We compare such parts under one fixed setting, measure a duration bias related to the earlier length priors, and test a span head in place of the text decoder (\cref{sec:spanfirst}).

\paragraph{Test-time methods and video agents.}
At test time, search-based methods for language models select among sampled outputs by their agreement \citep{wang2023selfconsistency} or by a verifier \citep{cobbe2021trainingverifierssolvemath}. Grounding methods adopt the same ideas, either verifying candidate moments (VideoMind) or using query--video attention to find relevant regions before answering again \citep{du2026mllmsknowspeakingrevealing}. Agentic methods such as VideoZoomer \citep{ICLR2026_221b2665}, Video-o3 \citep{pmlr-v306-zeng26y}, LongVT \citep{Yang_2026_CVPR}, and VideoSeek \citep{Lin_2026_CVPR} go further and let the model zoom into chosen clips across turns. These papers report full benchmarks, each with its own model, data, and input. We instead test such methods on fixed models, first on a few hundred queries, where a gain of about one point is within noise, and then on full test sets. The multi-turn models we train score below single-turn controls, which may reflect our implementations (\cref{sec:app-multiturn}).

\paragraph{Reinforcement learning.}
GRPO-style post-training \citep{shao2024deepseekmathpushinglimitsmathematical} rewards grounding models for temporal overlap and answer format, as in Time-R1 \citep{NEURIPS2025_7801b29c}, VideoChat-R1 \citep{li2025videochatr1enhancingspatiotemporalperception}, and TimeLens. Later work changes the reward, the normalization of advantages as in GDPO \citep{pmlr-v306-liu26aa}, the selection of training data, or the weighting of sequences, or adds the annotation to each group as an extra answer, as in TempSamp-R1 \citep{NEURIPS2025_39da069a} and OraRL \citep{li2026annotationsrolloutsefficientscalable}. We keep the TimeLens training pool and SFT stage fixed and compare such objectives with changes to the event-length mix of training questions. LongVT also balances training questions, but by the duration of the source video rather than of the annotated event.

\section{Experimental Setup}
\label{sec:setup}

\paragraph{Tasks, benchmarks, and metrics.}
For a video \(v\) and a query \(q\), the model predicts an interval \(\hat{y}=[\hat{s},\hat{e}]\). We score it by how much it overlaps the annotation \(y=[s,e]\), measured as temporal intersection over union, \(\mathrm{tIoU}(\hat{y},y)=\lvert\hat{y}\cap y\rvert/\lvert\hat{y}\cup y\rvert\). We test on Charades-STA \citep{Gao_2017_ICCV}, ActivityNet Captions \citep{Krishna_2017_ICCV}, and QVHighlights \citep{NEURIPS2021_62e09734} as re-annotated in TimeLens-Bench \citep{Zhang_2026_CVPR} (\chartl{}, \anettl{}, and \qvhtl{}). We report mean tIoU (mIoU) and Recall@1 at tIoU 0.3, 0.5, and 0.7 on a 0--100 scale.

\paragraph{Models and training.}
We use Qwen3-VL-8B-Instruct \citep{bai2025qwen3vltechnicalreport} as the base model unless otherwise stated. The grounding model is post-trained in two stages, SFT on TimeLens-100K and then GRPO \citep{shao2024deepseekmathpushinglimitsmathematical} with the temporal-overlap reward \(R(\hat y,y)=\mathrm{tIoU}(\hat y,y)\). The SFT stage uses the weights that TimeLens released for this recipe, and we run the GRPO stage ourselves for a fixed number of steps on a fixed set of training questions. Every training method therefore shares the base model, the SFT stage, and the training data, and differs from this grounding baseline in one part of the GRPO stage, with exceptions noted (\cref{sec:app-settings,sec:app-checkpoints}).

\paragraph{Input and decoding.}
By default, the model reads the video at 2 frames per second (FPS) with the query after the video and writes the start and end times as text. Greedy decoding keeps the most likely token at each step and gives the model's default answer. The model can also sample several answers to the same question at temperature~1, and a selection method then keeps one of them without seeing the annotation.

\paragraph{Evaluation scope.}
We evaluate every training method on the full test sets with the default answer. Evaluating every test-time method on all test sets would be costly, so we screen them on a subset of Charades test queries and rerun every screened family on the full Charades test set. Queries about the same video are not independent, so we report 95\% confidence intervals from a bootstrap over whole videos. We prioritize settings validated outside the test sets and explicitly identify those selected using test results. We report the TimeLens-Bench labels first because they fix wrong or ambiguous annotations in the original test splits and current grounding models report on them. The two label sets agree at only 40.9 mean tIoU on Charades and 50.0 on ActivityNet, however, so a gain could reflect a better fit to one annotation style. We therefore also score the main comparisons on the original labels of the questions both share, and report whether each finding holds on both (\cref{sec:app-data}).

\section{What Reduces the Duration Bias?}
\label{sec:lenbal}

\begin{figure*}[!t]
\centering
\includegraphics[width=\textwidth]{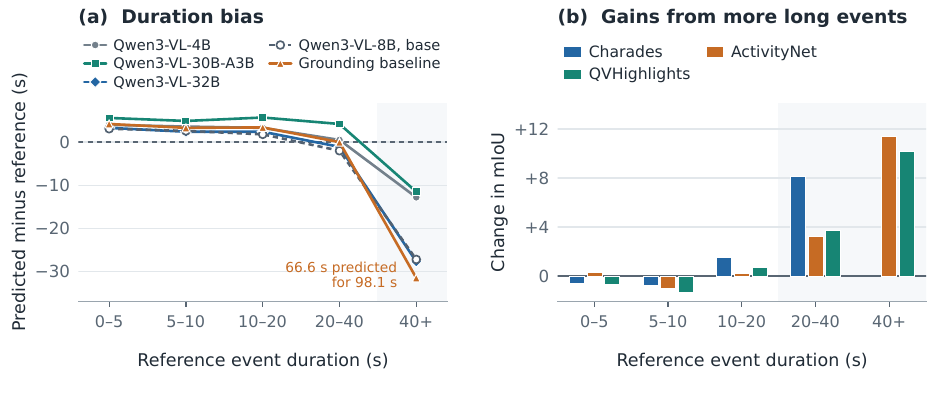}
\caption{\textbf{Models predict long events too short, and more long training events help.} (a) Mean predicted minus mean reference duration on ActivityNet, by reference event length, for three released Qwen3-VL models that we did not fine-tune (4B, 30B-A3B, and 32B) and for Qwen3-VL-8B before (base) and after SFT and GRPO (grounding baseline). The dashed line marks equal duration. (b) mIoU change of the grounding baseline when each duration group receives an equal share of training questions. Shading marks the two longest groups. Charades has only one event beyond 40\,s. Values from \cref{tab:predlen,tab:strata}.}
\label{fig:length}
\end{figure*}

For ActivityNet events over forty seconds, the grounding baseline predicts 66.6 seconds on average, against a reference mean of 98.1 (\cref{fig:length}a, \cref{fig:qual-length}). Base Qwen3-VL-8B, the model we fine-tune, already falls short at 70.9 seconds, and so do other Qwen3-VL sizes and four of five models from other developers, including MiMo-VL-7B-RL \citep{coreteam2025mimovltechnicalreport}, whose language model is not from Qwen (\cref{sec:app-support}). The bias therefore predates our fine-tuning, which does not remove it. One possible reason is that long events are rare in grounding data, which Qwen3-VL already saw in pre-training \citep{bai2025qwen3vltechnicalreport}. Our training pool combines five public datasets, and only 6.4\% of its events last twenty seconds or more.

If this scarcity contributes to the bias, showing long events more often should reduce it. We bin candidate questions by annotated event duration and draw a length-balanced set of 2{,}500 reinforcement-learning questions, in which each of four duration bins receives an equal share. Within a bin, questions are drawn as in the default recipe, which follows TimeLens and prefers hard questions, those where the model's own answer overlaps the annotation least. All other settings stay fixed.

\begin{table*}[!t]
\centering
\footnotesize
\renewcommand{\arraystretch}{1.15}
\setlength{\tabcolsep}{3pt}
\begin{adjustbox}{max width=\textwidth}
\begin{tabular}{@{}lrrrr@{\hspace{2.5pt}}l@{\hspace{9pt}}rrrrrr@{\hspace{2.5pt}}l@{\hspace{9pt}}rrrr@{\hspace{2.5pt}}l@{}}
\toprule
& \multicolumn{5}{c}{\textbf{\chartl}} & \multicolumn{7}{c}{\textbf{\anettl}} & \multicolumn{5}{c}{\textbf{\qvhtl}} \\
\cmidrule(lr){2-6}\cmidrule(lr){7-13}\cmidrule(lr){14-18}
\textbf{Method} & 0--5 & 5--10 & 10--20 & All & $\Delta$ & 0--5 & 5--10 & 10--20 & 20--40 & 40$+$ & All & $\Delta$ & 10--20 & 20--40 & 40$+$ & All & $\Delta$ \\
\midrule
\tlrepro{} & 45.6 & 66.7 & 75.6 & 55.21 & & 39.1 & 58.6 & 63.2 & 66.0 & 63.9 & 52.77 & & 74.3 & 77.0 & 62.4 & 65.32 & \\
\addlinespace[3pt]
\multicolumn{18}{@{}l}{\emph{Changing how the reward is shared}} \\
\quad+ greedy in group & 46.2 & 66.8 & 74.6 & 55.47 & \cpos{0.26} & 39.9 & 59.0 & 62.9 & 65.6 & 62.8 & 52.89 & \cpos{0.12} & 74.2 & 77.3 & 60.5 & 65.17 & \cneg{0.15} \\
\quad+ greedy baseline & 45.2 & 66.1 & 75.5 & 54.82 & \cneg{0.39} & 38.8 & 58.1 & 63.5 & 65.5 & 62.7 & 52.32 & \cneg{0.45} & 72.9 & 77.0 & 62.0 & 64.47 & \cneg{0.85} \\
\addlinespace[3pt]
\multicolumn{18}{@{}l}{\emph{Changing which questions are trained on}} \\
\quad+ by event length & 45.0 & 65.9 & 77.1 & 55.20 & \czero{0.00} & 39.4 & 57.6 & 63.4 & 69.2 & 75.3 & 54.86 & \cpos{2.09} & 75.0 & 80.7 & 72.6 & 68.16 & \cpos{2.84} \\
\quad\quad+ contrastive$^\dagger$ & 45.6 & 65.5 & 75.8 & 55.10 & \cneg{0.10} & 38.7 & 57.7 & 62.6 & 67.1 & 69.1 & 53.26 & \cneg{1.60} & 74.4 & 78.3 & 66.4 & 66.01 & \cneg{2.15} \\
\quad+ by sample gain & 49.1 & 64.0 & 68.4 & 55.55 & \cpos{0.34} & 43.7 & 60.0 & 61.5 & 60.7 & 55.4 & 52.83 & \cpos{0.06} & 72.1 & 74.8 & 56.7 & 64.34 & \cneg{0.98} \\
\quad+ by correction type & 44.9 & 66.8 & 76.5 & 55.13 & \cneg{0.08} & 37.2 & 56.5 & 62.5 & 68.7 & 72.8 & 53.17 & \cpos{0.40} & 74.8 & 81.2 & 70.2 & 66.82 & \cpos{1.50} \\
\quad+ by predicted length & 48.4 & 60.0 & 65.3 & 53.65 & \cneg{1.56} & 44.4 & 58.8 & 59.5 & 57.9 & 51.1 & 51.63 & \cneg{1.14} & 68.5 & 68.7 & 51.8 & 61.82 & \cneg{3.50} \\
\bottomrule
\end{tabular}
\end{adjustbox}
\caption{\textbf{Training objectives versus question sampling.} Full-test mIoU by ground-truth event duration in seconds, with $\Delta$ against the first row. By default, each run applies 100 GRPO steps to \tlsft{} at 2 FPS with eight samples per question. The first row is this default recipe, and each later row changes one named part. The first block shows two of the objectives in \cref{tab:credit-full}. The greedy-in-group row also weights the advantage by event duration. The contrastive row$^\dagger$ distils the model into itself, contrasting its predictions with the best and worst answers in the prompt. It was trained on the length-balanced mix, so it sits under the by-event-length row and its $\Delta$ is against that row, which it does not beat. Charades groups above 20\,s and QVHighlights groups below 10\,s are in \cref{tab:strata}, since only some runs were evaluated there.}
\label{tab:training}
\end{table*}

As shown in \cref{tab:training}, the length-balanced mix improves ActivityNet from 52.77 to 54.86 mIoU and QVHighlights from 65.32 to 68.16 ([1.56, 2.63] and [1.99, 3.72]), while Charades barely moves (55.20 against 55.21). The gains are largest on events over forty seconds, where ActivityNet rises from 63.9 to 75.3 and QVHighlights from 62.4 to 72.6 ([9.31, 13.57] and [7.66, 12.82]). Long events gain more as their training share grows. Events of twenty seconds or more make up 11\% of the default mix and 25\% of the length-balanced one, and a third mix with 42\% raises ActivityNet events over forty seconds from 75.3 to 79.0, while overall ActivityNet mIoU stays within noise. This trend, from one run per mix, supports scarcity as one cause. Events under ten seconds change by only $-0.12$ and $-0.87$ ([$-0.62$, 0.40] and [$-1.86$, 0.08]). The gain holds on the original labels, at 1.67 and 3.61, with long-event gains of 5.94 and 7.49. A general shift toward longer answers does not explain the gain, as baseline answers stretched to the length-balanced model's lengths lose 2.30 ActivityNet mIoU. The improvement persists in within-video comparisons and for equally hard test questions. Equally easy training questions at the original lengths give a similar overall gain, 1.89 and 2.03 against 2.09 and 2.84, but lift ActivityNet events over forty seconds only from 63.9 to 66.4, against 75.3. Easier questions can thus account for the overall gain, but the long-event gain comes from the mix itself. Long-event gains transfer to InternVL3.5-4B and to TimeLens-7B, which is built on Qwen2.5-VL, but their shortest events lose 2.1 to 4.2 mIoU. Charades falls by 1.85 and 0.88, and the overall InternVL3.5-4B gain is within noise (\cref{sec:app-strata,sec:app-data,sec:app-internvl}).

\finding{The duration bias is present before our fine-tuning and shrinks with more long training events.}{The gain is largest on the longest events and transfers to two other models, at a larger cost on short events.}

\section{Do Alternative Training Objectives Help?}
\label{sec:credit}

We now hold the training questions fixed and change only the reinforcement-learning objective, that is, how GRPO turns the temporal-overlap reward into updates. At test time we return the greedy answer, but GRPO updates only sampled answers, so we test objectives that bring the greedy answer into training. One uses the greedy answer's reward as the baseline for the sampled answers, another adds the greedy answer to the group of sampled answers, and a third also weights the greedy answer's update by the annotated event duration.

Each run trains for 100 steps of 8 questions with one seed. As shown in \cref{tab:training}, no objective change reliably helps at this budget, and most lower accuracy (\cref{tab:credit-full}). The greedy-in-group objective with the length weight adds 0.26 mIoU on Charades (55.47) and 0.12 on ActivityNet (52.89), and both 95\% intervals, [$-0.10$, 0.61] and [$-0.24$, 0.48], include zero. The published OraRL recipe scores 1.87 lower on Charades and 2.18 on ActivityNet. We run it with 8 questions per step (not 64), seven sampled answers per group (not eight), and our 2{,}500 grounding questions (not its multi-task prompts). With three times the steps, the baseline objective loses about two points on every benchmark while OraRL scores higher, so OraRL then leads by 0.94 and 2.50. Neither 300-step run reliably beats the grounding baseline. Each objective is a single run. A same-seed repeat of the length-balanced run differs from it by 0.22 to 0.36, so smaller differences cannot be told apart. The result holds only at our training budget without per-variant tuning and does not show that objectives cannot matter, as Video-OPD \citep{pmlr-v306-li26im} improves over its GRPO baseline for Qwen3-VL-8B on these benchmarks by on-policy distillation from a stronger teacher. Changing the objective also gives no gain on the original labels, nor for InternVL3.5-4B (\cref{sec:app-training,sec:app-data,sec:app-internvl}).

\finding{At our training budget, changing the reinforcement-learning objective does not reliably help.}{Against the grounding baseline, the best objective's gain is not significant, and most lower accuracy.}

\section{How Should Qwen3-VL Spend Its Visual Tokens?}
\label{sec:input}

\begin{table}[!t]
\centering
\footnotesize
\renewcommand{\arraystretch}{1.1}
\setlength{\tabcolsep}{3pt}
\begin{tabular}{@{}lrrr@{}}
\toprule
\textbf{Prompt order} & FPS & tokens & mIoU \\
\midrule
\multicolumn{4}{@{}l}{\tlsft{}} \\
\quad video-query & 2 & 14{,}336 & 53.69 \\
\addlinespace[2pt]
\multicolumn{4}{@{}l}{\tlrepro{}, grounding baseline} \\
\quad video-query & 2 & 14{,}336 & 55.21 \\
\quad video-query & 4 & 14{,}336 & 57.61 \\
\quad video-query & 4 & 28{,}672 & 57.94 \\
\addlinespace[2pt]
\multicolumn{4}{@{}l}{\oursft{}} \\
\quad query-video & 2 & 14{,}336 & 55.38 \\
\quad query-video & 4 & 14{,}336 & 58.02 \\
\quad query-video-query & 2 & 14{,}336 & 55.29 \\
\quad query-video-query & 2 & 28{,}672 & 55.56 \\
\quad query-video-query & 4 & 28{,}672 & 58.64 \\
\bottomrule
\end{tabular}
\caption{\textbf{Prompt order, frame rate, and token budget.} Greedy mIoU on all 3{,}363 \chartl{} test queries. Video-query puts the query after the video, query-video before it, and query-video-query on both sides. Each model was trained with its listed order. The first group is the released SFT model, the second adds GRPO, and the third retrains both stages in the listed order. Our fine-tuning always reads 2 FPS, so frame rate changes evaluation only. Frame rates are comparable only at a fixed model, prompt order, and budget. Recall@1 and the full sweep are in \cref{tab:input}.}
\label{tab:inputmain}
\end{table}

Next, we fix the training data and vary what the model reads. Within a fixed token budget, more frames leave fewer tokens, and thus less spatial detail, for each frame. This trade-off has been studied for video understanding \citep{Zohar_2025_CVPR} and, for grounding, by training with input granularities that adapt to the video length \citep{NEURIPS2025_5d2e24df}. We test it for one grounding model with the training data fixed, varying the frame rate, the number of visual tokens, and where the query sits (\cref{tab:inputmain}). Under causal attention, video tokens see the query only if it comes first, and the query--video--query (QVQ) layout puts it on both sides.

As shown in \cref{tab:inputmain}, denser frames help every tested layout of Qwen3-VL-8B, even though our fine-tuning read only 2 FPS. At a fixed prompt and 14{,}336-token budget, moving from 2 to 4 FPS lifts the grounding baseline from 55.21 to 57.61 Charades mIoU ([1.73, 3.08]). Doubling its budget at 4 FPS adds only 0.33 ([$-0.13$, 0.80]). This gain may partly restore the base model's own setting, since Qwen3-VL varied the frame rate in pre-training and its report evaluates Charades-STA at 4 FPS \citep{bai2025qwen3vltechnicalreport}. On the longer ActivityNet videos the order reverses, as a doubled budget at 2 FPS adds 1.53 and 4 FPS at the default budget only 0.21. The Charades gain also depends on the re-annotation, as 4 FPS loses 2.05 on shared questions under the original Charades-STA labels. On Charades, 4 FPS changes TimeLens-7B by $-0.83$ mIoU and InternVL3.5-38B by $-4.25$ (\cref{sec:app-input,sec:app-data}). We thus see the gain only for Qwen3-VL on the TimeLens-Bench labels. Moving the query from its training position costs 2.77 to 5.17 mIoU (\cref{tab:input}).

\section{Can Test-Time Methods Beat the Default Answer?}
\label{sec:inference}

Sampling gives many different intervals for the same query, and the best is often far better than the default answer. In language models, this coverage grows with the number of samples, and without a checker the hard part is picking the right one \citep{brown2024largelanguagemonkeysscaling}, so the best sample's score has been read as the limit of what a base model can solve \citep{NEURIPS2025_537d5aa7}. For grounding this does not follow. For Qwen3-VL-4B on short videos, the best of sixteen samples gains more when every frame is black, so a large gap need not mean the model saw the event (\cref{sec:app-oracle}). We therefore treat the gap as a diagnostic, and a test-time method beats the default only if it finds a better interval without seeing the annotation. We test three groups of such methods without retraining the model. Selection methods keep one sampled answer, such as the one that agrees most with the others, the most likely one, or the one a verifier scores highest. The verifier is the model itself or a larger model, asked whether the event happens in the proposed interval, and we keep the answer with the highest yes-to-no score. A learned scorer also selects but is fit to labeled answers. Revision methods show the model its answer to correct, or let it answer again on a shorter clip. Input methods change the prompt or how frames and positions are encoded.

\begin{table}[t]
\centering
\small
\setlength{\tabcolsep}{3pt}
\begin{tabular}{@{}llrrr@{}}
\toprule
\textbf{Method} & \textbf{Model} & Cha. & ANet & QVH \\
\midrule
\multicolumn{5}{@{}l}{\emph{A second look at part of the video}} \\
Zoom-in re-grounding & TL-8B & $+$0.79 & $+$1.77 & $-$1.17 \\
Zoom-in re-grounding & Qwen & $+$1.17 & $+$1.19 & $-$0.08 \\
Boundary refinement & Baseline & $+$1.14 & $+$1.83 & $+$0.55 \\
\multicolumn{5}{@{}l}{\emph{One pass with more input}} \\
Twice the tokens, 2 FPS & Baseline & $+$0.04 & $+$1.53 & $+$0.47 \\
4 FPS, same tokens & Baseline & $+$2.40 & $+$0.21 & $-$0.18 \\
\multicolumn{5}{@{}l}{\emph{Selection, revision, and input changes}} \\
Agreement voting & Baseline & $-$0.38 & $-$0.26 & $-$0.40 \\
Self-verification & Baseline & $-$0.97 & $+$1.47 & $+$1.14 \\
Revision & Baseline & $-$0.39 & $+$0.07 & $+$0.06 \\
Median over views & Baseline & $+$0.42 & $+$1.20 & $+$1.28 \\
Burned-in timestamps & Baseline & 0.00 & $+$0.47 & $+$0.22 \\
RoPE phase smoothing & Baseline & $-$0.35 & \na & \na \\
Hidden-state probe$^\dagger$ & Baseline & $+$1.13 & $+$2.32 & \na \\
\bottomrule
\end{tabular}
\caption{\textbf{Test-time methods on the full test sets.} Change in mIoU against each model's own greedy answer at 2 FPS. Cha., ANet, and QVH are Charades, ActivityNet, and QVHighlights. TL-8B is released TimeLens-8B, Qwen is base Qwen3-VL-8B, and Baseline is our grounding baseline, Qwen3-VL-8B after SFT and GRPO. The zoom-in crop size was chosen outside the test sets. $^\dagger$A diagnostic, fit with labels of other test videos. Dashes mark settings not run (\cref{sec:app-inference,sec:app-full-families}).}
\label{tab:fulltest}
\end{table}

The helpful methods read the video more closely (\cref{tab:fulltest}). In zoom-in re-grounding, the model answers again on a shorter clip around its first answer. With the crop size chosen outside the test sets, it adds 1.77 mIoU for TimeLens-8B and 1.19 for base Qwen3-VL-8B on ActivityNet ([1.24, 2.28] and [0.69, 1.71]), but not on QVHighlights. A wider crop chosen on test questions gains 1.96 on ActivityNet for both. Boundary refinement helps by answering again on short clips around each boundary at up to 8~FPS ([0.59, 1.68] and [1.42, 2.25] on Charades and ActivityNet, within noise on QVHighlights). Both read more input, and one pass with more frames or tokens gains about as much (\cref{sec:input}). On the original labels, however, zoom-in loses 1.90 and 3.98 on Charades, and on ActivityNet only boundary refinement and the base model's wider crop keep gains, 0.71 and 1.39. A tight clip adds 4.4 and 2.1 for a long-video model on VUE-TR-V2 \citep{viditeam2026vidi25largemultimodalmodels} and VUE-TR \citep{viditeam2025vidilargemultimodalmodels}, where its first look is sparse, but not where it is dense. Query-guided frames help on hour-long videos (\cref{sec:app-tl2long}).

Selection, revision, and input changes give at most small gains on Charades (\cref{tab:fulltest}). There the median answer over five passes, the default one and four changed views (frames sampled a quarter second later, twice the visual tokens, mirrored frames, and reversed time), adds only 0.42 ([0.14, 0.70]). On ActivityNet and QVHighlights, two methods help, this median and self-verification. The median adds 1.20 and 1.28 ([0.85, 1.56] and [0.66, 1.90]). Part of this is more input, not a better choice. Against the single pass with twice the visual tokens, the median changes mIoU by $-0.36$ on ActivityNet and $+0.82$ on QVHighlights. Self-verification adds 1.47 and 1.14 ([0.85, 2.11] and [0.17, 2.10]), mostly on events over forty seconds, of which Charades has one. On these events the verifier keeps longer answers than the default, 76.1 against 66.6 seconds on ActivityNet, so it corrects part of the duration bias (\cref{sec:lenbal}). On QVHighlights, where closer reading gives no significant gain, these two give the largest gains. Revision, beam search, reasoning, and burned-in timestamps change mIoU by less than 0.7 on every benchmark. On Charades, rewritten queries, a larger judge, ensembles, minimum Bayes risk, and an attention-based re-grounding method \citep{du2026mllmsknowspeakingrevealing} give no significant gain, nor does a judge that reads the model's own reasoning, tested on two models. Selection may help other models. On test subsets that we did not rerun in full, minimum Bayes risk adds 2.48 to 4.13 for MiMo-VL-7B-RL and selection by dependence on frame order about 1.9 for base Qwen3-VL-4B. A learned scorer, a diagnostic fit with labels of other test videos, gives mixed results. A hidden-state probe helps our grounding baseline on Charades and ActivityNet, but similar scorers give no gain for TimeLens-8B and TimeLens2-8B \citep{zhu2026timelens2generalistvideotemporal}, and the probe fit on training questions changes mIoU by $-0.36$ and $-2.45$ (\cref{sec:app-inference,sec:app-full-families,sec:app-reason-select}).

\finding{Among the methods we tested, gains without a learned scorer come mostly from reading the video more closely.}{Shorter clips and more frames or tokens help on the re-annotated labels, voting and revising do not, and self-verification and the median over views help mainly where events are longer.}

\begin{table*}[t]
\centering
\fontsize{8}{9.0}\selectfont
\renewcommand{\arraystretch}{1}
\renewcommand{\stage}[1]{\,{\normalfont\textsc{#1}}}
\renewcommand{\variant}[1]{\,{\normalfont #1}}
\setlength{\tabcolsep}{3pt}
\begin{adjustbox}{max width=\textwidth}
\begin{tabular}{@{}llrrrrrrrrrr@{}}
\toprule
& & & \multicolumn{3}{c}{\textbf{\chartl}} & \multicolumn{3}{c}{\textbf{\anettl}} & \multicolumn{3}{c}{\textbf{\qvhtl}} \\
\cmidrule(lr){4-6}\cmidrule(lr){7-9}\cmidrule(lr){10-12}
\textbf{Model} & Size & FPS & mIoU & @0.5 & @0.7 & mIoU & @0.5 & @0.7 & mIoU & @0.5 & @0.7  \\
\midrule
\multicolumn{12}{@{}l}{\emph{Proprietary models}} \\
\quad GPT-5~\citep{singh2026openaigpt5card} &  & 1 & 40.5 & 42.0 & 22.0 & 42.9 & 44.9 & 30.4 & 56.8 & 60.4 & 46.4 \\
\quad Gemini-2.5-Pro~\citep{comanici2025gemini25pushingfrontier} &  & 1 & 52.8 & 61.1 & 34.0 & 58.1 & 64.2 & 47.1 & \underline{70.4} & 75.9 & 61.1 \\
\addlinespace[1pt]
\multicolumn{12}{@{}l}{\emph{General open models}} \\
\quad Qwen3-VL-8B~\citep{bai2025qwen3vltechnicalreport} & 8B & 2 & 48.3 & 53.4 & 27.5 & 46.8 & 51.2 & 34.4 & 59.4 & 64.6 & 49.3 \\
\quad Qwen3.5-9B~\citep{qwen3.5} & 9B & \na & 50.6 & 57.3 & 30.2 & 52.2 & 59.6 & 38.7 & 65.8 & 72.7 & 56.7 \\
\quad LLaVA-OneVision-2-8B~\citep{an2026llavaonevision2nextgenerationperceptualintelligence} & 8B & 4 & 52.6 & 59.6 & 34.0 & 52.4 & 57.9 & 40.9 & 65.7 & 70.0 & 57.0 \\
\quad InternVideo3-8B~\citep{yan2026internvideo3agentifyfoundationmodels} & 8B & 4 & 53.2 & 61.7 & 32.8 & 46.3 & 51.4 & 33.4 & 59.2 & 62.6 & 48.9 \\
\quad VideoChat3-4B~\citep{li2026videochat3fullyopenvideo} & 4B & 4 & 56.1 & 64.9 & 35.9 & 54.6 & 60.5 & 42.2 & 67.0 & 72.5 & 56.8 \\
\addlinespace[1pt]
\multicolumn{12}{@{}l}{\emph{Grounding models, base model Qwen3-VL-8B}} \\
\quad TimeLens-8B~\citep{Zhang_2026_CVPR} & 8B & 2 & 55.2 & 63.0 & 35.2 & 53.2 & 58.4 & 40.6 & 65.5 & 71.6 & 55.5 \\
\quad F2G-8B~\citep{pmlr-v306-zheng26l} & 8B & \na & 54.9 & 63.1 & 36.3 & 54.1 & 59.4 & 42.3 & 64.1 & 70.4 & 54.5 \\
\quad TimeLens2-8B~\citep{zhu2026timelens2generalistvideotemporal} & 8B & 4 & \underline{58.6} & 68.0 & \underline{38.9} & 58.6 & \underline{65.6} & 46.6 & 70.2 & \underline{76.1} & \underline{61.2} \\
\quad CAVE-8B~\citep{jia2026cavecompetenceawarevisualboundary} & 8B & \na & 55.4 & 63.8 & 35.6 & 53.8 & 59.1 & 42.1 & 66.5 & 71.6 & 56.8 \\
\addlinespace[1pt]
\multicolumn{12}{@{}l}{\emph{Grounding models, other base models}} \\
\quad TimeLens2-4B~\citep{zhu2026timelens2generalistvideotemporal},\variant{from Qwen3-VL-4B} & 4B & 4 & 57.7 & 66.6 & 37.5 & \underline{59.0} & 65.5 & \underline{47.2} & 69.3 & 75.2 & 60.0 \\
\quad Video-ORA-4B~\citep{li2026annotationsrolloutsefficientscalable},\variant{from Qwen3.5-4B} & 4B & \na & 56.8 & 64.9 & 37.9 & 57.3 & 60.1 & 43.8 & 67.5 & 72.6 & 58.6 \\
\quad Video-ORA-9B~\citep{li2026annotationsrolloutsefficientscalable},\variant{from Qwen3.5-9B} & 9B & \na & \textbf{61.8} & \textbf{71.6} & \textbf{42.4} & \textbf{63.6} & \textbf{69.5} & \textbf{53.3} & \textbf{72.5} & \textbf{77.6} & \textbf{64.0} \\
\midrule
\multicolumn{12}{@{}l}{\emph{Base training}} \\
\quad Qwen3-VL-8B\stage{SFT} & 8B & 2 & 53.7 & 62.3 & 33.4 & 49.2 & 54.2 & 36.5 & 57.1 & 59.1 & 45.3 \\
\quad Qwen3-VL-8B\stage{SFT + GRPO},\variant{grounding baseline} & 8B & 2 & 55.2 & 62.4 & 35.6 & 52.8 & 57.6 & 40.6 & 65.3 & 70.5 & 55.3 \\
\addlinespace[1pt]
\multicolumn{12}{@{}l}{\emph{Changes inside the GRPO stage}} \\
\quad Qwen3-VL-8B\stage{SFT + GRPO},\variant{greedy in group} & 8B & 2 & 55.5 & 62.7 & 35.7 & 52.9 & 57.6 & 40.9 & 65.2 & 70.0 & 55.2 \\
\quad Qwen3-VL-8B\stage{SFT + GRPO},\variant{length-balanced sampling} & 8B & 2 & 55.2 & 61.9 & 36.1 & 54.9 & 59.6 & 43.3 & 68.2 & 73.9 & 58.5 \\
\addlinespace[1pt]
\multicolumn{12}{@{}l}{\emph{Both stages retrained, query on both sides of the video}} \\
\quad Qwen3-VL-8B\stage{SFT + GRPO},\variant{query-video-query} & 8B & 2 & 55.6 & 64.4 & 34.7 & 52.0 & 56.9 & 39.3 & 63.9 & 70.2 & 52.8 \\
\quad Qwen3-VL-8B\stage{SFT + GRPO},\variant{query-video-query}$^{\ddagger}$ & 8B & 4 & \underline{58.6} & \underline{68.8} & 38.0 & 53.4 & 59.4 & 39.6 & 63.0 & 68.9 & 51.5 \\
\addlinespace[1pt]
\multicolumn{12}{@{}l}{\emph{Combined configuration, length-balanced sampling at 4 FPS with a doubled token budget}} \\
\quad Qwen3-VL-8B\stage{SFT + GRPO},\variant{length-balanced sampling}$^{\ddagger}$ & 8B & 4 & 58.2 & 66.5 & 38.8 & 56.9 & 62.4 & 44.9 & 69.0 & 73.5 & 60.0 \\
\bottomrule
\end{tabular}
\end{adjustbox}
\caption{\textbf{Published models and our models on TimeLens-Bench.} Each @ column is Recall@1 at that tIoU threshold. The first four blocks select published results at each source's own frame rate, so they give context, not a controlled comparison, and \cref{tab:reference-full} lists 45 models. Other rows are our evaluation. The second row under base training is our grounding baseline, the released SFT model followed by GRPO, and the next rows change one part of the GRPO stage. The query-video-query rows also retrain the supervised stage with the query on both sides. They and the last row, our combined configuration, use 28{,}672 tokens. $^{\ddagger}$The 4 FPS input was first chosen on test results (\cref{sec:compare}). Matched controls are in \cref{tab:inputmain,tab:training}. Best results are \textbf{bold}, second-best \underline{underlined}, and dashes mark unreported values.}
\label{tab:reference}
\end{table*}

\section{Where Do Our Models Stand Among Published Models?}
\label{sec:compare}

\Cref{tab:reference} places our models among published models on TimeLens-Bench, which differ in size, data, and evaluation settings. The grounding baseline is close to the released TimeLens-8B, at 55.2, 52.8, and 65.3 against 55.2, 53.2, and 65.5 mIoU, and stays 6.6, 10.8, and 7.2 below the best published model, Video-ORA-9B, built on Qwen3.5-9B. Two of three length-balanced gains, 2.09 and 2.84, exceed the median single change in published ablation tables, 1.1 mIoU, and the median reward or objective change, 0.55.

The combined configuration, the length-balanced model at 4 FPS with 28{,}672 tokens, gives 58.15, 56.92, and 69.00 mIoU. Its input was first chosen on test results, and questions outside the test sets agree. At this input, the grounding baseline reaches 57.94, 54.77, and 65.82, so the mix still adds 2.16 and 3.18 on ActivityNet and QVHighlights ([1.58, 2.73] and [2.31, 4.07]). The input and mix gains add up, with interactions within 0.33 mIoU whose intervals include zero. On the original labels, the configuration changes mIoU by $-2.39$, $+1.10$, and $+1.87$ against the 2 FPS baseline, while the mix still adds 1.98 and 4.04 at this input (\cref{sec:app-input,sec:app-data}).

QVQ training with 4 FPS evaluation, chosen on test results, gives our highest Charades mIoU, 58.64, which is 3.2 below the best published score. This model, however, scores 0.81 and 1.41 below the grounding baseline on ActivityNet and QVHighlights at 2 FPS, and 1.39 and 2.78 below it at 4 FPS with the same budget (\cref{tab:reference}).

\section{Conclusion}

We presented TimeCheck, a study of what improves video temporal grounding when the base model, the training data, and the input stay fixed. In our runs, the mix of training questions helps more than any training objective we tested. Released base models already shorten long events, and a GRPO stage with an equal share of questions per event-length range corrects part of this bias and improves long events under both label sets, while no objective we tested helps reliably at our budget. Gains from denser input and from test-time methods are mostly tied to the re-annotated labels. Denser frames help most on Charades and more visual tokens on ActivityNet. At test time, a better answer is often among the sampled answers, but the rules we tested for picking one do not reliably find it, and a second look at part of the video helps mainly where the first look is sparse. On hour-long videos, where most answers miss the event, choosing the frames by the query helps the base model. A single overall score hides the duration bias, which shows only when accuracy is split by event length, and the share of long events among the training questions changes how large it is. The labels matter as well, since several gains from denser input and test-time methods appear only with the re-annotated labels.

\section*{Limitations}

We acknowledge six limitations.

\emph{(i)}~\textbf{Scope and limits of the explanation.} We do not introduce a new grounding architecture or training framework, and our account of the duration bias is an attribution, not a proof. Our controls address several other explanations of the long-event gain (\cref{sec:app-strata,sec:app-support}), but they cannot exclude a role for the temporal representation, because another time encoding might shift the bias without new data. Separating these causes needs the same data mix trained under two time encodings, which we have not run.

\emph{(ii)}~\textbf{Generalization across models.} Most controlled training experiments use one 8B model family, so some findings may not hold for other architectures. We repeat only part of the study on other models, namely the duration bias, the length-balanced mix, the objectives, and the frame rate, and not every finding carries over to them (\cref{sec:app-support,sec:app-internvl,sec:app-input}).

\emph{(iii)}~\textbf{Variation between training runs.} Every comparison carries an interval over test videos, a repeat of one configuration with the same seed gives the size of the change between two runs, and we treat gaps of that size between separately trained models as no difference. We do not report variation across random seeds, so our intervals do not cover it.

\emph{(iv)}~\textbf{Test-set reuse.} We screen test-time methods on subsets of the benchmark test splits, and some screens used another model or excluded video-loading failures. This reuse can only favor methods that passed, so we rerun every screened family on the full Charades test set (\cref{sec:app-full-families}). The frame rate and budget of our combined configuration were first chosen on test results and only then checked on questions outside the test sets (\cref{sec:app-inference,sec:app-input}). Boundary refinement uses one fixed clip setting. The hidden-state probe is fit with labels of other videos in the same test set, so we treat it as a diagnostic.

\emph{(v)}~\textbf{Combined configurations.} QVQ training was not combined with the length-balanced mix, so whether the two add up remains open (\cref{sec:compare,sec:app-input}).

\emph{(vi)}~\textbf{Decoder comparison.} A span head on frozen features changes both the architecture and the optimization, so it does not isolate whether autoregressive decoding limits accuracy, and our pointer head was trained only at our budget (\cref{sec:app-spanhead}). Settling the decoder's role needs a stronger span-prediction baseline or more training. Reference-based corrections and best-of-$K$ selection are likewise diagnostics, limited by finite candidate pools and annotation ambiguity.

\section*{Ethical Considerations}

This study uses only public research datasets and released models. We collect no new data and recruit no annotators or participants. The videos show people in everyday activities, and our figures reproduce a few frames from the test sets to present results. A model that finds moments in video could be used to monitor people without their consent. We propose no new grounding method and add no such capability, and the duration bias we report is a reason to check model outputs before relying on them. Licenses and compute are listed in \cref{sec:app-data,sec:app-settings}. We used AI assistants to help write and edit this manuscript. We also used them to help write and check code.

\bibliography{references}

\appendix
\startcontents[appendix]
\noindent\begin{minipage}{\columnwidth}
\section*{Appendix Contents}
\hypersetup{linkcolor=black}
\contentsmargin{1.6em}
\titlecontents{section}[1.7em]{\small\addvspace{1.5pt}}{\contentslabel{1.7em}}{}{\titlerule*[0.55pc]{.}\contentspage}
\printcontents[appendix]{}{1}{\setcounter{tocdepth}{1}}
\end{minipage}

\section{Study Overview}
\label{sec:app-study-overview}

\begin{figure*}[!t]
\centering
\includegraphics[width=\textwidth]{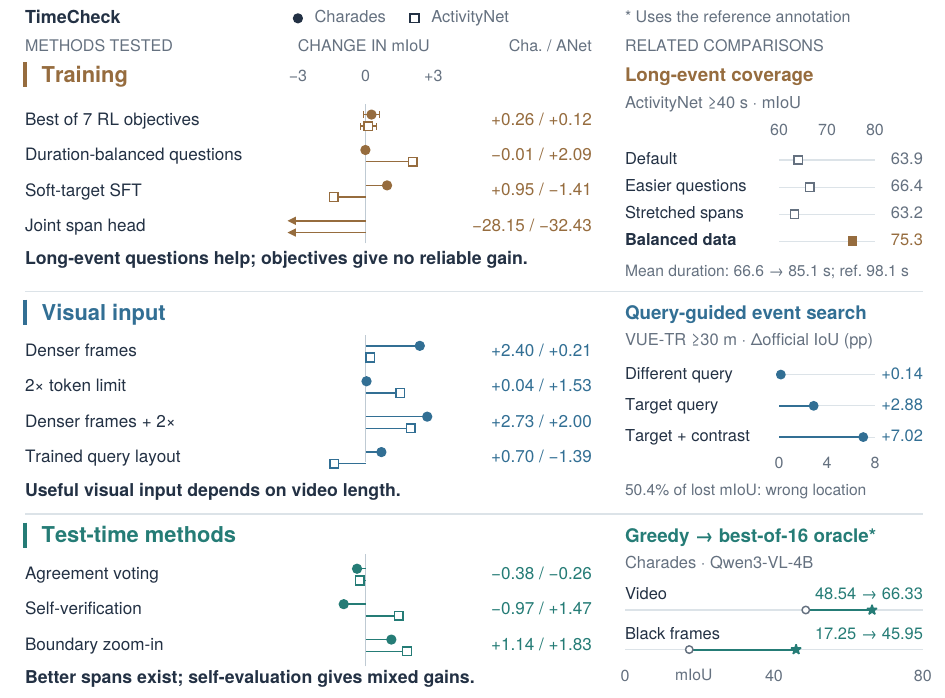}
\caption{\textbf{Measured temporal-grounding comparisons.} Each row pairs representative interventions with related findings. Left: full-test changes on Charades (circles) and ActivityNet (squares), against each experiment's own control. The objectives share a 100-step budget. Caps give marginal 95\% test-video intervals; arrows mark losses below $-3$. Right: long-event controls, query-guided search, and greedy-to-best-of-16 comparisons. Stars require reference selection, a diagnostic rather than a test-time method. Guidance uses base Qwen3-VL-8B; the oracle uses Qwen3-VL-4B. The location-loss share uses TimeLens2-8B on VUE-TR-V2 videos $\geq$30 minutes; durations are group means.}
\label{fig:study-evidence}
\end{figure*}

\Cref{fig:study-evidence} groups representative evidence into training, visual input, and test-time methods. Each row pairs intervention effects on Charades and ActivityNet with related evidence that explains its finding. \Cref{tab:study-overview} links these comparisons and the wider study to twelve finding families and their full results. Each experiment keeps its own model, control, evaluation set, and metric.

\paragraph{What does \cref{fig:main} show?} Every value in \cref{fig:main} is a measured result. Panel (a) shows an ActivityNet test question whose reference runs from 5 to 261 seconds and which the grounding baseline answers with 3 to 51 seconds. Panel (b) uses the five groups of reference event length on ActivityNet (\cref{sec:app-strata,sec:app-support}). Panel (c) gives the change in mIoU of five other objectives against the grounding baseline on the full Charades and ActivityNet test sets (\cref{tab:credit-full,sec:app-training}). It leaves out QVHighlights, on which most of these runs were not evaluated. Panels (d) and (e) give changes in mIoU against each method's own control on the three benchmarks. The test-time methods are compared with the grounding baseline's greedy answer (\cref{tab:fulltest}), and the input changes with the grounding baseline at 2~FPS and the default budget (\cref{sec:app-input}). Zoom-in is compared with the greedy answer of TimeLens-8B \citep{Zhang_2026_CVPR}. The example in panel (f) is one Charades question with the grounding baseline's greedy answer, its 16 sampled answers, and the answer chosen by agreement voting, which here keeps the greedy answer. The histogram in panel (f) shows, for Qwen3-VL-4B \citep{bai2025qwen3vltechnicalreport} on all 3{,}363 Charades questions, the tIoU of the greedy answer and of the best of 16 samples picked with the reference (\cref{sec:app-oracle}).

\paragraph{Organization of the study.}
Eleven paired comparisons share one linear scale for change in mIoU: four training, four visual-input, and three test-time conditions. Filled circles denote Charades and open squares ActivityNet; the printed values follow that order. Colors distinguish the three study directions. The marks measure each intervention's effect against its own per-benchmark control, with the vertical position naming the method. Left-facing arrows identify the joint span head's effects below the displayed $-3$ limit; its actual changes, $-28.15/-32.43$, remain printed. Missing benchmark results are not assigned zero. Changes from separate comparisons should not be summed. The denser-frame, doubled-limit comparison is itself a combination, whose interaction and combination with duration-balanced questions are tested in \cref{sec:compare}.

The training row shows the best of seven objective-only configurations at the common 100-step budget, duration-balanced questions, soft-target SFT, and the jointly trained span head (\cref{tab:credit-full,sec:app-strata,sec:app-sft,sec:app-spanhead}). The best objective's capped bars are separate 95\% marginal confidence intervals from resampling test videos. They include zero and do not measure training-seed variation. The seven objective configurations are single runs, not repeats of one run. The adjacent chart compares four controls on ActivityNet events lasting at least 40 seconds, and the duration note reports group means rather than intervals from one example.

The wider training study retains the timestamp-target configuration with changes of $-4.51/-6.48$, the GRPO \citep{shao2024deepseekmathpushinglimitsmathematical} stage, the OraRL \citep{li2026annotationsrolloutsefficientscalable} recipe at 100 steps, and plain and OraRL runs at 300 steps, three times the budget (\cref{sec:app-training}). The GRPO-stage comparison takes the released SFT model as its control (\cref{tab:checkpoints}), while objective configurations and longer runs take the grounding baseline. OraRL changes the recipe as well as the objective. Further comparisons use a question mix matched to QVHighlights \citep{NEURIPS2021_62e09734}, repeat length balancing on InternVL3.5-4B \citep{wang2025internvl35advancingopensourcemultimodal} at the supervised stage and on TimeLens-7B, and continue GRPO on released TimeLens-7B with the original mix (\cref{sec:app-internvl,sec:app-strata}). These results remain in the detailed study rather than receiving additional marks in the representative figure.

The visual-input row shows denser frames, a doubled token limit, and both together against the grounding baseline at 2~FPS and the default limit (\cref{sec:app-input}). Its query-layout comparison uses a model trained with the query on both sides of the video and a separately trained video-query model, at matched 4~FPS and twice the default limit (\cref{tab:reference}). It differs from moving the query within one model at test time. The test-time row shows agreement voting, self-verification, and boundary refinement on the grounding baseline. The wider comparisons retain zoom-in re-grounding on TimeLens-8B and base Qwen3-VL-8B, hidden-state probes fitted on either other test videos or training questions, the median over views, revision, beam search, reasoning, and burned-in timestamps (\cref{tab:fulltest,sec:app-inference,sec:app-full-families}).

The related evidence keeps its native units. The visual-input row reports three VUE-TR \citep{viditeam2025vidilargemultimodalmodels} guidance effects in official-IoU points, rather than placing them on the Charades/ActivityNet mIoU scale. Its wrong-location note reports a share of lost mIoU from a separate TimeLens2-8B \citep{zhu2026timelens2generalistvideotemporal} comparison on VUE-TR-V2 \citep{viditeam2026vidi25largemultimodalmodels}. The test-time row shows absolute greedy and best-of-16 Charades scores for Qwen3-VL-4B with real and black frames. Stars mark reference selection, which uses the evaluated query's annotation and is a diagnostic rather than an inference method. Endpoint corrections and scorer fits remain in the wider study. Scorers fitted with labels from other test videos are distinguished from those fitted on training questions. QVHighlights changes, query-position mismatches, and the other reference diagnostics are documented below and in their full result sections.

\paragraph{Diagnostics and test-time methods.}
Reference corrections change width, centre, start, or end using the reference annotation. Gains of 2.04, 11.88, 14.54, and 20.12 mIoU are relative to an earlier grounding model's 53.35 control on all 3{,}363 Charades queries. Separate grounding-baseline start and end corrections add 13.24 and 18.76 on Charades and 10.28 and 17.54 on ActivityNet, respectively (\cref{sec:app-boundary}). These endpoint diagnostics are not shown in the current figure.

The best-of-$K$ oracle uses Qwen3-VL-4B on all Charades and ActivityNet queries, with $K=1,4,8,16$. The reference selects the highest-overlap prediction. Best of 16 with video gains 17.79 mIoU on Charades (48.54 to 66.33) and 18.50 on ActivityNet (48.85 to 67.35, \cref{sec:app-oracle}). With black frames, Charades rises from 17.25 with greedy decoding to 45.95 with best of 16, a gain of 28.70, and ActivityNet rises from 15.07 to 40.33, a gain of 25.27. Both gains are larger than with video. \Cref{fig:study-evidence} shows the two Charades pairs as absolute scores, each with its own greedy control. The larger black-frame gap does not mean that black frames give better answers. A single sampled prediction can perform below greedy decoding. The black-frame observation on these benchmarks also differs from the hour-long controls, where the video matters (\cref{sec:app-oracle}).

Both reference corrections and oracle selection are diagnostics, rather than inference methods. Agreement voting, self-verification, self-revision, and learned scoring instead compare returned predictions against each model's greedy control. The reported scorer for the grounding baseline is fitted on labels of other test videos; the separate training-question fit gives a change of $-0.36$ mIoU. Neither scorer is shown in \cref{fig:study-evidence}.

\paragraph{Input and training comparisons.}
The input comparisons vary frame density and token limit for each benchmark. Both start at 2 FPS with the default budget. 4 FPS keeps that budget, the doubled limit keeps 2 FPS, and the combined comparison uses 4 FPS with the doubled budget. The limit does not imply that every input uses twice as many tokens. Boundary zoom-in adds dense boundary clips and uses the same first-pass control. The stronger single-pass comparisons use 4 FPS on Charades and a doubled limit on ActivityNet, against the corresponding input controls. Computational costs are not equated. Query-position tests introduce two mismatches on all Charades queries: placing the query first in the released video-query SFT model, and removing the leading query from a separately trained query-video-query model. Both stages of the latter model use that layout. Scores change from 53.69 to 48.52 and from 55.29 to 52.52, respectively. Each pair keeps its own model fixed; it does not compare training layouts. These mismatches are separate from the figure's comparison of two trained layouts at matched input.

The objective study contains the seven objective-only configurations of \cref{tab:credit-full} that share the common budget and control, together with the OraRL recipe at 100 steps. Its best changes, shown in the figure, are $+0.26$ on Charades and $+0.12$ on ActivityNet; their video-bootstrap intervals include zero. Duration-balanced training is compared with the default mix within reference-duration groups for ActivityNet and QVHighlights. The groups contain events lasting less than 5, 5--10, 10--20, 20--40, and at least 40 seconds; their exact within-group changes are separate effects, rather than an unweighted estimate of the overall gain. The overall changes are $+2.09$ and $+2.84$, respectively. The figure shows the paired Charades and ActivityNet changes, while the QVHighlights result remains in the detailed comparisons.

The adjacent ActivityNet chart concerns events lasting at least 40 seconds: the baseline scores 63.9, easier-question training 66.4, stretching the baseline predictions 63.2, and duration-balanced training 75.3. These controls distinguish the long-event benefit from question difficulty and generic length extension (\cref{sec:app-strata}). Transfer to other model families improves long-event overlap but produces larger short-event costs. Soft-target SFT, trained multi-turn self-verification, and the jointly trained pointer head use separate controls, with changes of $+0.95$, $-4.10$, and $-28.15$. Soft-target SFT and the pointer head are represented in the figure; trained multi-turn verification remains in the detailed results. The reported $+0.32$ difference after GRPO remains inconclusive because the ordinary-SFT-plus-GRPO comparator is not tabulated (\cref{sec:app-sft}). The multi-turn comparison uses 3{,}362 queries. No uncertainty is inferred for these pairs, and conclusions concern the tested implementations.

\paragraph{Long-video guidance and temporal errors.}
The figure's VUE-TR guidance comparisons use base Qwen3-VL-8B on 533 queries from 63 videos lasting at least thirty minutes, with 448 input frames. The compared conditions use frame selection guided by another query from the same video, the target query, or the target query with subtraction of black-video token scores during decoding. Each uses the same evenly spaced input control and matched frame count, resolution, and budget. The gains are 100 times the mean paired per-query difference in official VUE-TR IoU: $+0.14$ ([$-1.57$, 1.87]), $+2.88$ ([1.18, 4.66]), and $+7.02$ ([4.97, 9.29]). Guidance plus contrast reports a combined gain against the evenly spaced control, rather than an additional gain beyond guidance alone.

On 642 VUE-TR-V2 queries, the same three conditions change official IoU by $-0.44$, $+5.87$, and $+8.06$. These replication results and subtraction without guided frames on base Qwen3-VL-8B and TimeLens-8B remain in the appendix (\cref{sec:app-tl2long}). All changes keep each benchmark's own metric and are not differences between rounded aggregate scores. Query-guided frames also help TimeLens-8B, the separately evaluated grounding model, on VUE-TR, with a gain of $+9.05$ ([5.87, 12.70]), against $+0.20$ for frames guided by another query. Subtraction alone gives no reliable gain for that model (\cref{sec:app-tl2long}).

Event-duration bias is mean predicted duration minus mean reference duration, in seconds, for ActivityNet Qwen3-VL-8B. We compare the base model, default grounding training, and duration-balanced training within the same five reference-duration groups used for the duration-balanced comparisons (\cref{sec:app-support,sec:app-strata}). Positive differences indicate overlong predictions; negative differences indicate shortened predictions. For the grounding baseline on events lasting at least 40 seconds, the mean predicted and reference durations are 66.6 and 98.1 seconds. Duration-balanced training raises mean predicted duration to 85.1 seconds, as the figure reports. These values are group means, rather than intervals from one video. The bias is a signed difference of group means, rather than a mean absolute error or an isolated effect of grounding training.

Wrong-location error is reported as a share of \emph{lost mIoU}, not query frequency. Its shares are 23.8\% and 50.4\% in the VUE-TR-V2 groups below and at least thirty minutes, and 69.3\% in the separate hour-long ExtremeWhenBench \citep{seo2026naturallanguagetemporalgroundinghourlong} sample. All three use TimeLens2-8B. The figure's 50.4\% note therefore differs in model and evaluation set from the VUE-TR guidance chart beside it. These shares measure loss attributed to wrong locations, with the remaining loss including all other error types.

\begin{table*}[!t]
\centering
\footnotesize
\renewcommand{\arraystretch}{1.08}
\setlength{\tabcolsep}{4pt}
\begin{tabular}{@{}>{\raggedright\arraybackslash}p{0.17\textwidth}>{\raggedright\arraybackslash}p{0.28\textwidth}>{\raggedright\arraybackslash}p{0.51\textwidth}@{}}
\toprule
\textbf{Finding family} & \textbf{Representative comparison} & \textbf{Related findings and full results} \\
\midrule
\textbf{Event-duration bias} & Predicted and reference duration across event lengths. & Short events are overlong and long events stop early. Event position, video-end truncation, and query wording also affect answers; simple corrections from predicted timestamps give no held-out gain (\cref{sec:app-support,sec:app-bias}). \\
\addlinespace[4pt]
\textbf{Reference corrections} & Reference-based changes to width, centre, start, and end. & Correcting the end gives the largest gain. End masking also has a larger effect than start masking; boundary-supply tests use distinct protocols. These diagnostics need annotations (\cref{sec:app-boundary,tab:boundary,tab:boundary-given}). \\
\addlinespace[4pt]
\textbf{Wrong-location errors} & Wrong-location share of lost mIoU across video lengths. & Boundary errors dominate short videos; wrong-location errors grow on long videos. Event-type differences largely follow duration, while longer transitions remain harder at matched duration (\cref{sec:app-errors,sec:app-events}). \\
\addlinespace[4pt]
\textbf{Best-of-$K$ oracle} & Greedy and reference-selected samples with real or black frames. & Best-of-$K$ gains can appear without visual evidence. Across models, better samples receive little likelihood mass; one-second corrections and variation between annotators explain part of the gap (\cref{sec:app-oracle,fig:samples,fig:radial}). \\
\addlinespace[4pt]
\textbf{Test-time methods} & Returned answers against each model's greedy control. & Agreement, likelihood, and reasoning rarely identify the best sample. Screening gains can shrink on the full test set; learned probes and correctors have model-specific limits (\cref{sec:app-inference,tab:fullfamilies,sec:app-reason-select}). \\
\addlinespace[4pt]
\textbf{Long-video guidance} & Query-guided frames, another-query guidance, and black-video subtraction. & Query-guided frames help both a base and a grounding model find the event on long videos. Subtraction also helps the base model, while its grounding-model result is inconclusive (\cref{sec:app-tl2long,fig:hourlong}). \\
\addlinespace[4pt]
\textbf{Frame rate and token limit} & Frame density and token budget against their matched settings. & Denser frames help tested Qwen3-VL models on short videos; longer videos can need more tokens per frame. Frame caps change the input actually read, and frame-rate gains do not hold across every model (\cref{sec:app-input}). \\
\addlinespace[4pt]
\textbf{Boundary zoom-in} & A closer view against the first answer and a denser single pass. & Zoom-in gains depend on event length and how sparsely the first pass reads the video. Transfer to long-video benchmarks is uneven; a clip that excludes the event cannot recover its boundaries (\cref{sec:app-inference,sec:app-tl2long,tab:zoom-models}). \\
\addlinespace[4pt]
\textbf{Query-position mismatch} & Two within-model mismatches in trained query position. & Both models lose overlap when the query moves from its trained position. These pairs keep the model fixed; frozen-model prompt changes are separate development comparisons (\cref{sec:app-input,tab:input,sec:app-prompt-conditioning}). \\
\addlinespace[4pt]
\textbf{RL objectives} & Alternative reward objectives against plain GRPO. & Greedy-answer updates, distillation, boundary-specific updates, and other objective changes give no reliable overall gain at the tested budget. Recall and frame-order rewards support the same limits (\cref{sec:app-training,tab:credit-recall,tab:order-reward}). \\
\addlinespace[4pt]
\textbf{Duration-balanced questions} & Duration-balanced questions against the original question mix. & Gains concentrate on long events and selective end extension; generic stretching fails. Within-video and difficulty checks retain the pattern. Qwen2.5 and InternVL repeat the long-event benefit, with greater short-event costs (\cref{sec:app-strata,fig:lengthcheck,sec:app-internvl}). \\
\addlinespace[4pt]
\textbf{Training and output} & Supervised targets, multi-turn protocols, and direct span heads against their own controls. & Soft-target gains do not clearly survive GRPO. Tested architecture changes and multi-turn protocols lower performance; rewarding improvement across turns encourages worse first answers. Frozen-feature heads memorize but generalize poorly; the jointly trained pointer head also falls below text output (\cref{sec:app-sft,sec:app-multiturn,sec:app-spanhead,sec:app-prompt-templates}). \\
\bottomrule
\end{tabular}
\caption{\textbf{Experiments supporting the study overview.} This table links the representative comparisons in \cref{fig:study-evidence}, and the wider study, to twelve finding families and their full results. The cited sections report their complete comparisons, evaluation scope, and limitations. Comparisons use different models and settings, so their effect sizes should be read within each experiment.}
\label{tab:study-overview}
\end{table*}

\paragraph{Exploratory comparisons.}
Internal retrieval and attention-based localization on original annotations, and early adaptation runs with unrecoverable evaluation settings, support no main-text claim (\cref{sec:app-closed,sec:app-sft}). Prompt changes, weight extrapolation, attention steering, and hidden-representation contrasts are development-sample checks with no consistent gain (\cref{sec:app-prompt-conditioning,sec:app-weight-extrapolation,sec:app-attention-steering,sec:app-hidden-contrast}).

\paragraph{Published comparisons.}
The table of published models and the published gain summaries provide context from reported scores (\cref{sec:compare,sec:app-published}). They span different training recipes and evaluation settings, so they do not establish matched effects of any single intervention. Dataset, model, and statistical details are in \cref{sec:app-data,sec:app-checkpoints,sec:app-settings}.

\section{What Does a Sampled Best-of-$K$ Score Measure?}
\label{sec:app-oracle}

Sampling several answers per query and keeping the one closest to the reference is often used to ask how good a model's answers could be. For \(K\) intervals \(\{\hat y_i\}_{i=1}^K\) drawn at temperature 1, this best-of-$K$ score keeps the largest overlap:
\[
\mathrm{tIoU}@K=\max_{1\le i\le K}\mathrm{tIoU}(\hat y_i,y).
\]
Because the reference does the picking, the score describes the pool of answers. It cannot tell whether the model could find the best answer on its own, or whether the samples respond to the video at all.

\begin{table}[t]
\centering
\footnotesize
\setlength{\tabcolsep}{3pt}
\begin{tabular}{@{}lrrrrr@{}}
\toprule
& & \multicolumn{4}{c}{Best of $K$ samples} \\
\cmidrule(lr){3-6}
\textbf{Model} & Greedy & 1 & 4 & 8 & 16 \\
\midrule
\multicolumn{6}{@{}l}{\emph{Real videos}} \\
Qwen3-VL-4B & 48.5 & 43.7 & 56.5 & 61.3 & 66.3 \\
Qwen3-VL-30B-A3B & 48.5 & 41.8 & 55.6 & 60.9 & \na \\
Qwen3-VL-32B & 49.8 & 45.0 & 58.1 & 62.6 & 67.0 \\
\tlrepro{} & 55.2 & 52.3 & 64.5 & 69.2 & 73.2 \\
\midrule
\multicolumn{6}{@{}l}{\emph{Every frame replaced by black}} \\
Qwen3-VL-4B & 17.2 & 14.8 & 29.0 & 37.3 & 45.9 \\
\bottomrule
\end{tabular}
\caption{\textbf{Best-of-$K$ with and without the video.} mIoU on all 3{,}363 \chartl{} test queries at 2 FPS. Best-of-$K$ keeps the sample closest to the reference, so it uses ground truth and is not a test-time method, and $K=1$ is one sample. The lower block turns every frame black, keeping frame count and timestamps. Best-of-$K$ adds more over greedy without the video than with it.}
\label{tab:oracle-lesson}
\end{table}

We sample up to 16 answers for all 3{,}363 Charades test queries at 2 FPS from three base Qwen3-VL \citep{bai2025qwen3vltechnicalreport} models (4B, 30B-A3B and 32B) and the grounding baseline (\cref{tab:oracle-lesson}). Column \(K=1\) is a single sample, and each later column keeps the best of the first \(K\) answers in the same ordered pool.

The gap to greedy decoding is large. The grounding baseline reaches 69.16 mIoU at \(K=8\) on the full Charades test set, against 55.21 with greedy decoding, and the other models gain 12 to 14 mIoU at eight samples (\cref{tab:oracle-lesson}). Such a gap could be read as better answers the model already holds, yet it grows with \(K\) simply because the reference picks from a wider pool.

\begin{figure}[t]
\centering
\includegraphics[width=\columnwidth]{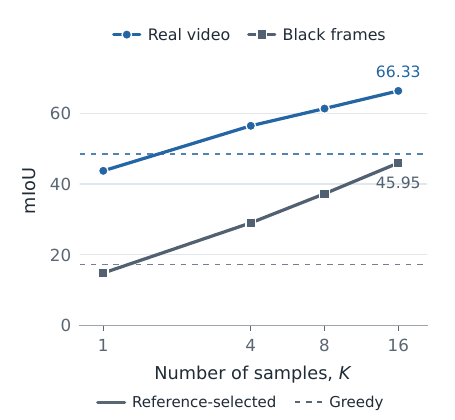}
\caption{\textbf{Best-of-$K$ with and without visual evidence.} Qwen3-VL-4B on all 3{,}363 \chartl{} test queries. Solid curves keep the highest-overlap sample, and dashed lines are greedy decoding. Black frames cut greedy mIoU sharply, but reference picking still adds much. This diagnostic is not a test-time method, nor does it isolate perception's share of the real-video gap.}
\label{fig:bestofk}
\end{figure}

Two explanations fit this gap. The model may read the video and place some samples on the event, or the samples may simply spread over the short video until one lands near the reference. We separate the two by turning every Charades test frame black, keeping frame count and timestamps so the video length is still known. Qwen3-VL-4B again draws 16 samples per query. Greedy decoding falls to 17.25 mIoU, yet best-of-8 reaches 37.25 and best-of-16 45.95, only 2.59 below greedy decoding with real videos (\cref{fig:bestofk}). The gain over greedy is even larger with black frames, 20.00 against 12.80 mIoU at eight samples and 28.70 against 17.79 at sixteen. A large best-of-$K$ gain alone therefore does not show that the model reads the video, since it can occur without any visual evidence of the event.

The same pattern holds on ActivityNet, whose videos are more than four times as long. We collect the real-video and black-frame pools again for Qwen3-VL-4B on all 4{,}500 ActivityNet queries. With real videos, greedy decoding scores 48.85 mIoU and the best of 16 samples 67.35, a gain of 18.50. With black frames, greedy decoding falls to 15.07, yet the best of 16 reaches 40.33, a gain of 25.27. The gain is again larger with black frames, by 6.77 mIoU (95\% video-level interval [5.71, 7.82]). Black frames recover less on these longer videos, however. The best of 16 black-frame samples stays 8.51 below greedy decoding with real videos ([7.16, 9.85]), against 2.59 on Charades. Long events are the exception. For events over forty seconds, the best of 16 black-frame samples reaches 76.51, above the 68.44 of greedy decoding with real videos. These events each fill 73\% of their video on average, so one long sample among the 16 can overlap them wherever it lands.

A single sample also scores below greedy decoding for every model in \cref{tab:oracle-lesson}, 52.27 against 55.21 for the grounding baseline and 43.73 against 48.54 for Qwen3-VL-4B. Reference picking can therefore raise the score even when each sample overlaps less on average. We use best-of-$K$ only to describe pools, and judge test-time methods by the intervals they return without the reference.

\paragraph{Other models and output formats.} The gap between greedy decoding and best-of-$K$ is not specific to our models or to answers written in seconds. For released TimeLens-8B \citep{Zhang_2026_CVPR} on all 3{,}363 Charades questions, best of eight samples reaches 71.96 mIoU against 55.31 for greedy decoding. At least one of the eight samples repeats the greedy answer for 85\% of questions. Yet in our own pool for the same model, which holds the greedy answer and eight samples, the greedy answer is the best of the nine for only 34\%, so a selector would have to replace it on most questions. The model's own likelihood is a natural signal for such a selector, but it ranks the nine answers only weakly. Within a question, it correlates with tIoU at a mean Spearman coefficient of 0.27, and mean tIoU falls from 55.6 for the most likely answer to 41.3 for the least likely. A selector that uses the likelihood, however, keeps only the most likely answer, so what matters is where the best answer ranks, not the average trend. The best answer sits at a mean likelihood rank of 5.04 of 9 and receives 11.2\% of the total likelihood of the nine answers, both at the chance level of a randomly chosen answer. Keeping the most likely answer therefore gives 55.46, close to greedy decoding. Summed over all questions, the likelihood places answers where events in the dataset tend to lie, yet within a question it does not single out the right one.

\begin{figure*}[t]
\centering
\includegraphics[width=\textwidth]{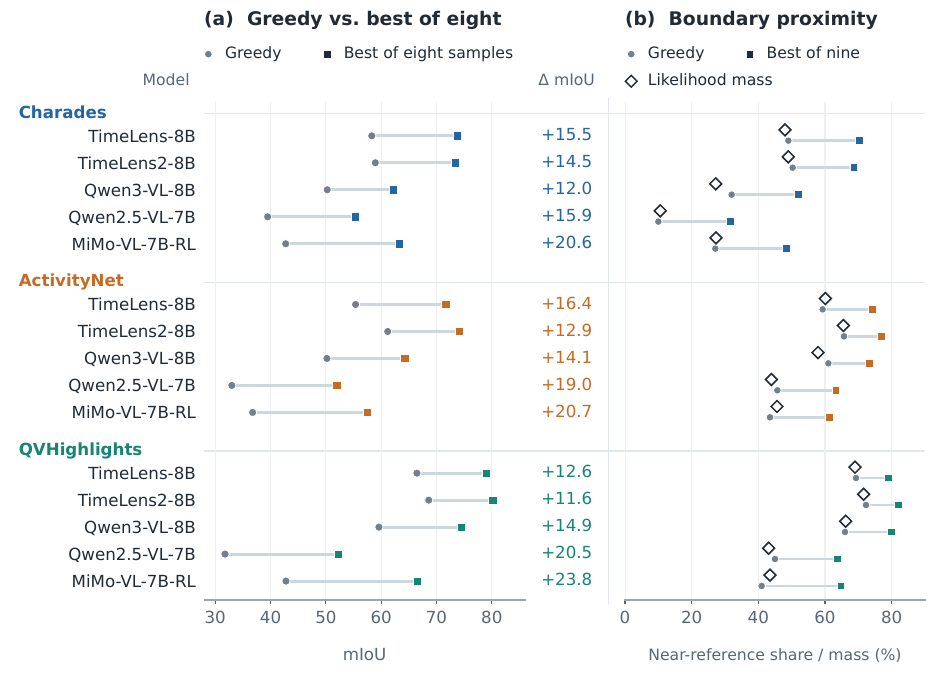}
\caption{\textbf{Sampled answers across five models and three test sets.} We select 300 questions per model and test set; MiMo-VL-7B-RL on ActivityNet has 298 valid pools. Each pool contains the greedy answer and eight samples. (a) Gray circles show greedy mIoU and colored squares the best of eight samples, selected by reference overlap, with the gain in the aligned column. (b) An answer is near the reference when both boundaries lie within 5\% of the video length of their annotated positions. Circles and squares show the share of questions passing this test for the greedy answer and the highest-overlap answer among all nine, respectively. Open diamonds show the normalized likelihood mass on near-reference answers, averaged across questions. Diamonds are offset vertically for visibility; horizontal coordinates retain the reported percentages. Both best-of-pool comparisons use the reference and are diagnostics. Likelihood mass remains close to the greedy answer, below the best of nine.}
\label{fig:samples}
\end{figure*}

\paragraph{Five models on three test sets.} To check the gap on more models, we draw 300 questions from each of the three test sets and collect the greedy answer and eight samples from five models, namely released TimeLens-8B and TimeLens2-8B \citep{zhu2026timelens2generalistvideotemporal}, base Qwen3-VL-8B and Qwen2.5-VL-7B \citep{bai2025qwen25vltechnicalreport}, and MiMo-VL-7B-RL \citep{coreteam2025mimovltechnicalreport}, which is trained with reinforcement learning. Best of eight samples beats greedy decoding in all 15 cases, one for each model and test set, by 11.6 to 23.8 mIoU (\cref{fig:samples}a). The gap is widest for Qwen2.5-VL-7B and MiMo-VL-7B-RL, the two models with the lowest greedy scores, at 15.9 to 23.8, and narrowest for TimeLens2-8B, at 11.6 to 14.5. The range across models is therefore narrower for best of eight than for greedy decoding, 52.0 to 80.2 against 31.8 to 68.6. The three models trained for grounding or with reinforcement learning also sample less varied answers, as their nine answers contain 5.05 to 6.92 distinct intervals on average, against 8.21 to 8.93 for the two base models. In every case, the likelihood ranks the nine answers only weakly, as its mean within-question Spearman coefficient with tIoU lies between 0.07 and 0.32.

\begin{figure*}[t]
\centering
\includegraphics[width=\textwidth]{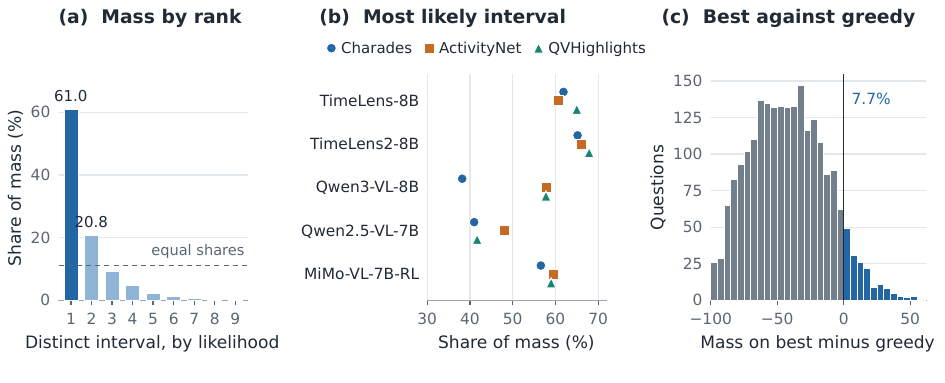}
\caption{\textbf{How the likelihood is shared among sampled answers.} Each question has nine answers, the greedy answer and eight samples. Their likelihoods are normalized to sum to one, which gives each answer a share of the likelihood mass, and repeated answers are merged into distinct intervals whose shares are added. (a) Mean share of this mass held by each distinct interval, ranked by likelihood, for TimeLens-8B on all Charades questions. The dashed line marks equal shares for nine answers. (b) Mean share held by the most likely interval for the five models and three test sets of \cref{fig:samples}. (c) Mass on the best interval minus mass on the greedy interval, in percentage points, for the 2{,}213 Charades questions where the greedy answer of TimeLens-8B is not the best of the nine, the answer that overlaps the annotation most. Blue bars mark the 7.7\% of them for which the best interval is the more likely of the two.}
\label{fig:mass}
\end{figure*}

\paragraph{How the likelihood is shared among the answers.} Before asking where the likelihood points, we look at how it is spread. We normalize the likelihoods of a question's nine answers to sum to one, so that each answer holds a share of the likelihood mass, and merge repeated answers into distinct intervals, adding their shares. In our own pool for TimeLens-8B on all Charades questions, the most likely interval holds 61.0\% of the mass on average and the second 20.8\%, so these two together hold 81.7\% (\cref{fig:mass}a). Equal shares would give each of the nine answers 11.1\%. The mass is concentrated for every model (\cref{fig:mass}b). In the 15 cases above, the most likely interval holds 60.7\% to 67.9\% of the mass for TimeLens-8B and TimeLens2-8B, 56.6\% to 59.6\% for MiMo-VL-7B-RL, and 41.0\% to 48.2\% for Qwen2.5-VL-7B. For base Qwen3-VL-8B it holds 38.2\% on Charades but 57.9\% and 57.8\% on ActivityNet and QVHighlights \citep{NEURIPS2021_62e09734}, so training for grounding is not the only source of the concentration. Each model thus prefers one interval over the others, and we next ask whether this preference points at an answer better than the greedy one.

\paragraph{Where the likelihood places its mass.} A selector that reads the likelihood can gain only if the likelihood favors better-placed answers than the greedy one. We ask how much of the likelihood mass falls on answers near the annotation, that is, answers whose start and end both lie within 5\% of the video length from the annotated start and end. If the likelihood favored better-placed answers, this share should exceed the share of questions on which the greedy answer itself passes the test. For TimeLens-8B on all Charades questions, 47.3\% of the mass falls on such answers. The greedy answer passes the same test for 47.6\% of questions, and the best of the nine for 68.5\%. The likelihood mass as a whole thus lies no closer to the annotation than the greedy answer alone. On the 2{,}226 questions where the greedy answer is not the best one, the greedy interval holds a median 53.3\% of the mass and the best interval 8.6\%, and the best interval is the more likely of the two for only 9.0\% of them. These numbers come from a pool sampled separately from our own. Our own pool for the same model gives the same picture. There, 46.2\% of the mass falls on answers that pass the test, while the greedy answer passes it for 47.8\% of questions and the best of the nine for 68.3\%. On its 2{,}213 questions where the greedy answer is not the best one, the best interval holds a median of 42.6 points less mass than the greedy interval and is the more likely of the two for 7.7\% of them (\cref{fig:mass}c). The same pattern holds in all 15 cases above (\cref{fig:samples}b). The share of mass near the annotation stays within 4.8 points of the share of questions on which the greedy answer passes the test and is 0.6 points lower on average, while the best of the nine leads the greedy answer on this test by 9.7 to 23.8 points.

\begin{figure*}[t]
\centering
\includegraphics[width=\textwidth]{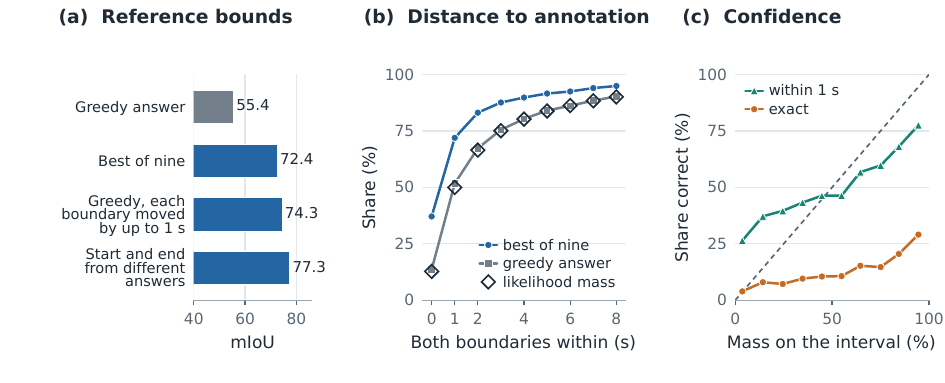}
\caption{\textbf{How far the answers of TimeLens-8B lie from the annotation on Charades.} All 3{,}363 questions, each with the greedy answer and eight samples. (a) mIoU of the greedy answer and of three bounds, namely the best of the nine answers, the greedy answer with each boundary moved by up to one second, and a start and an end taken from different answers. Each bound lets the annotation make the choice, so it gives the most that such a choice could reach and is not a test-time method. (b) Share of questions on which both boundaries of the greedy answer or of the best of the nine lie within a given number of seconds of the annotated boundaries (horizontal axis), and the share of likelihood mass on such answers. The likelihood mass is the share each answer holds after the nine likelihoods of a question are normalized to sum to one, with repeated answers merged into distinct intervals. (c) Share of intervals that match the annotation exactly or within one second, grouped by the likelihood mass the model puts on them. The dashed line marks a calibrated model, for which the share of matching intervals equals the mass put on them.}
\label{fig:radial}
\end{figure*}

\paragraph{Most of the gap on Charades is a one-second correction.} The best of the nine answers could beat the greedy answer by finding another event or by placing the same event more exactly. Annotations and answers are both written in whole seconds, so the smallest possible correction moves a boundary by one second. We therefore measure how much this smallest correction is worth. The best of the nine is a bound, a score computed with the annotation that no selector over the nine answers can exceed. We compare it with a one-second bound, which keeps the greedy answer and moves each boundary by at most one second, with the annotation choosing the move. If the one-second bound comes close to the best of the nine, a one-second correction is worth as much as choosing among the samples. For TimeLens-8B on all Charades questions in our own pool, greedy decoding scores 55.39 mIoU, the best of the nine 72.44, and the one-second bound 74.31, which covers the whole gap between greedy decoding and the best of the nine (\cref{fig:radial}a). Both boundaries of the greedy answer already lie within one second of the annotation for 51.8\% of questions, although both match exactly for only 13.6\% (\cref{fig:radial}b). On Charades, a one-second correction is thus worth as much as choosing among the samples, which suggests that the better samples mostly fix a boundary and seldom find another event. This does not hold everywhere. The one-second bound covers 111\% of the gap for this model and test set, but in five of the 15 cases above it covers 80\% for TimeLens2-8B on ActivityNet, 72\% and 49\% for Qwen2.5-VL-7B on Charades and ActivityNet, 52\% for Qwen3-VL-8B on QVHighlights, and only 25\% for MiMo-VL-7B-RL on QVHighlights, where most of the gap comes from answers at the wrong place. For TimeLens-8B on Charades, a third bound takes the start from one answer and the end from another, again chosen with the annotation. It reaches 77.31, above the best of the nine, so the best start and the best end often sit in different answers, which a selector that keeps whole answers cannot combine. The likelihood mass shows the same pattern of one boundary right and the other wrong. In our own pool for this model, 12.8\% of the mass lies on the exact annotated interval, 25.9\% on intervals with only the start right, and 17.2\% on intervals with only the end right. The mass as a whole also lies no closer to the annotation than the greedy answer. At every distance in seconds, the share of the mass on answers with both boundaries within that distance stays within 2 points of the share of questions whose greedy answer is within it, and it is lower at all but one distance.

\paragraph{The likelihood is overconfident, and correcting it does not help.} The likelihood is also poorly calibrated. The mass on an interval can be read as the model's confidence that the interval is right, and a calibrated model would be right as often as this confidence says. In our own pool, when TimeLens-8B puts more than 90\% of the mass on one interval, that interval matches the annotation exactly in 29.1\% of cases and lies within one second of it in 77.6\% (\cref{fig:radial}c). The model's expected calibration error, the average gap between the mass on an interval and the share of such intervals that match the annotation exactly, is 12.3 points. Correcting the confidence does not improve the answer. Rescaling the mass with a temperature makes it flatter or sharper but keeps the order of the answers, so it cannot change the most likely one. We therefore also smooth the mass over neighboring seconds, so that each interval shares its mass with intervals whose boundaries lie nearby. This can move mass to an interval the model never wrote. We choose the temperature and the smoothing width with five folds over videos, so that each question is scored with settings chosen on other videos. In the pool sampled separately from our own, the most likely interval after this correction changes mIoU by 0.03 against greedy decoding ([$-0.32$, 0.37]). The error thus lies in where the mass sits, not in how sharply it is peaked. A fixed shift and rescaling of the greedy answer does not help either. We fit a correction on other videos that shifts each boundary and rescales the width, and let it differ with predicted length, video length, or the spread of the answers. All 29 variants tested leave mIoU unchanged. Narrowing every greedy answer by 5\% costs 1.64 mIoU and widening it by 5\% costs 1.01, so the greedy answer is a sharp optimum. The greedy answer contains the whole annotated interval for 54.3\% of questions, and a slightly long answer is a reasonable hedge under tIoU. Only a learned corrector that decides for each question whether to move a boundary gains (\cref{sec:app-full-families}).

\paragraph{Part of the gap lies in the reference.} A single annotation is itself uncertain, so part of the gap between greedy decoding and the best of the nine may reflect the annotator rather than the model. Two checks point this way. First, the TimeLens-Bench re-annotation changed the Charades task. Compared with the original Charades-STA \citep{Gao_2017_ICCV} test labels, its intervals are shorter on average, 5.52 against 7.97 seconds, and 17.5\% of them last one second or less, against none before. On the 872 questions that match exactly between the two test sets, the two label sets agree at a mean tIoU of only 40.9. The 590 questions with events under two seconds, where TimeLens-8B scores 27.86 mIoU, exist only under the re-annotation, and for such events a one-second error halves the tIoU or sets it to zero. Second, the Charades-STA re-annotation of \citet{Otani_2020} gives five annotators for each of 1{,}000 queries. When TimeLens-8B picks the best of its nine answers with one annotator's interval and is scored against the other four, it keeps only 30.5\% of its gain ([25.6, 35.1]), and at most 39.1\% under six ways of aligning the annotators' labeling conventions. A large part of its gap is therefore specific to one annotator, while for MiMo-VL-7B-RL about 74\% of the gap carries over to other annotators.

\paragraph{Times as fractions of the video.} To test a second output format, we use Vidi1.5-9B \citep{viditeam2025vidilargemultimodalmodels}, which writes times as fractions of the video and reads 1~FPS video with audio. Its default prompt collapses answers to spans of about 0.6 seconds in a pilot of about 25 questions, so we use its alternative prompt, which gives the video length and asks for a percentage. Under its own settings with this prompt, it reaches 33.22 with greedy decoding and 56.11 with best of eight on the same questions. This prompt choice may explain part of the difference from its published 22.0 in \cref{tab:reference-full}. Its gap is larger than that of TimeLens-8B, 22.89 against 16.65, but starts from a lower greedy score. Measured as a share of the distance from greedy mIoU to a perfect 100, the two gaps are similar, 34\% against 37\%, so writing times as fractions does not narrow the gap. The larger raw gap comes with far more varied samples, as Vidi's nine answers contain 8.53 distinct intervals on average against 5.26 for TimeLens-8B. The two runs differ in model, input, and sampling settings, so this compares output formats only loosely. We also asked for frame numbers as a third format, but in a small pilot TimeLens-8B and Qwen3-VL-8B still answer in seconds.

\paragraph{Hour-long videos behave differently.}
The Charades result may depend on video length. Charades videos last about 30 seconds, so almost any interval overlaps the reference somewhat, and a wider pool is rewarded for that alone. On an hour-long video, a random interval rarely touches a short event, so spread alone should earn little. We therefore repeat the control on hour-long videos. ExtremeWhenBench \citep{seo2026naturallanguagetemporalgroundinghourlong} asks grounding questions about videos from VideoMME \citep{Fu_2025_CVPR}, LVBench \citep{Wang_2025_ICCV} and MLVU \citep{Zhou_2025_CVPR}. We sample 300 of its questions across the three sources, with videos of 59 minutes and target events of 10 seconds at the median. TimeLens-8B, whose training recipe our models follow, places about half of its answers within the first two minutes of these videos and nearly all within the first ten, so we use released TimeLens2-8B. We fix the model, questions and sampling budget and vary only the visual input. Each question gets 16 sampled answers with the video unchanged, Gaussian-blurred, or with every frame black.

\begin{figure*}[t]
\centering
\includegraphics[width=\textwidth]{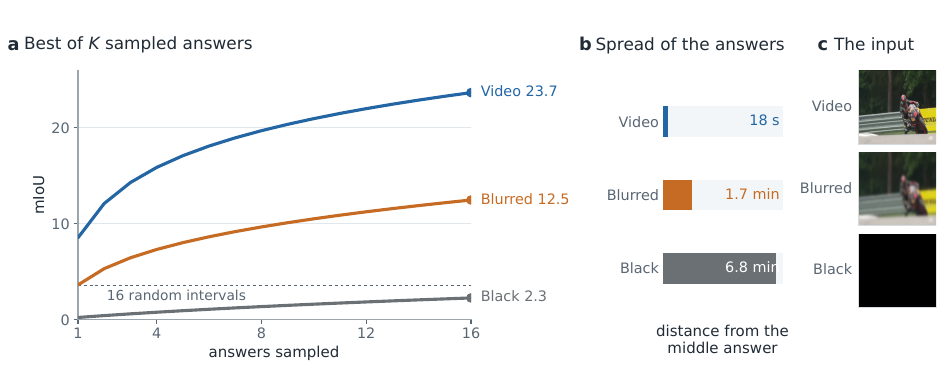}
\caption{\textbf{Sampled pools on hour-long videos.} 300 ExtremeWhenBench questions answered by released TimeLens2-8B, with videos of 59 minutes and target events of 10 seconds at the median. (a) Expected mIoU of the best of $K$ samples as picked by the reference annotation, a diagnostic and not a test-time method. The dashed line is 16 intervals placed at random in each video at the model's own lengths. Greedy decoding reaches 12.03, 4.92 and 0.17 mIoU under the three inputs. With black frames the pool stays at random placement for every $K$, unlike the Charades pools in \cref{fig:bestofk}, which keep most of the gain. (b) How tightly the 16 answers cluster, shown as the distance from the middle answer within which half of them lie, in minutes at the median video length and as a median over questions. With the video they agree within 18 seconds of an hour, and with black frames they scatter over almost seven minutes. (c) One frame under the three inputs, blurred with the same Gaussian kernel the model saw at its input resolution.}
\label{fig:longvideo}
\end{figure*}

Here the frames matter. Greedy decoding reaches 12.03, 4.92 and 0.17 mIoU under the three inputs, and best-of-16 reaches 23.69, 12.48 and 2.25 (\cref{fig:longvideo,tab:longvideo}). Placing 16 intervals at random in each video gives a chance level, 3.55 mIoU at the model's own lengths and 3.22 at the reference lengths. The black pool is no better than random, whereas on Charades it kept most of the gain. The pools also spread differently, visiting a median of 6 distinct positions out of 16 with the video, 10 blurred and 14 black. With the video, half the answers lie within 0.5\% of the video length of the middle one, against 2.9\% blurred and 11.5\% black, so the answers agree only when the model can see. The ordering holds in every source and both event-length groups. These results indicate that on these videos the model uses the frames to narrow an hour to a few places, and the reference then picks among them. We read the Charades result as a statement about short videos, not about sampled pools in general.

\paragraph{A second hour-long benchmark.}
To check that this holds beyond one benchmark and one model, we repeat the control on VUE-TR \citep{viditeam2025vidilargemultimodalmodels}. We use only its long (30 to 60 minutes) and ultra-long (over 60 minutes) categories, 491 queries on the 58 videos we could obtain. Qwen3-VL-8B-Instruct, without grounding fine-tuning, runs at 2 FPS with 14{,}336 visual tokens and at most 448 frames, which leaves about one frame every eight seconds over an hour. Scores use the benchmark's own overlap measure. Each query gets a greedy answer and eight samples, with the video and with black frames that keep frame count and timestamps. Greedy decoding reaches 8.1 with the video and 0.9 with black frames, and best-of-8 reaches 19.1 against 4.3 (\cref{tab:vuetr}), so again most of the sampled gain needs the frames. Greedy decoding falls from 9.7 on 30 to 60 minute videos to 4.3 beyond 60 minutes, while best-of-8 falls less, from 20.3 to 16.3. Split by the benchmark's modality labels, vision-only events reach 26.7 at best-of-8 against 4.9 with black frames. Audio-only events gain nothing from the video, 3.4 against 6.2 with black frames, as expected since the model receives no audio. More frames help up to about an hour. Reading every frame at 1~FPS within 96k visual tokens, instead of at most 448 frames, lifts greedy decoding on 30 to 60 minute videos from 9.7 to 15.1 and best-of-8 from 20.3 to 26.7, on the 481 queries both runs completed, while best-of-8 with black frames stays near 4.6. Beyond 60 minutes, greedy decoding is unchanged at 4.6 and best-of-8 falls from 17.5 to 14.0, since each pair of frames then keeps only 32 to 48 tokens.

Beyond this control, greedy decoding is on par with the published GPT-4o \citep{openai2024gpt4ocard} score on 30 to 60 minute videos, 9.7 against 9.2, but falls behind beyond 60 minutes, 4.3 against 9.5. Sampled answers also start earlier than the references, at 17\% of the video on average against 37\%. On a partial run of 102 queries, released TimeLens-8B starts at 3\% against 34\%. Subtracting black-video logits at each decoding step, which favors tokens that depend on the frames, raises that run from 2.9 to 4.3 but leaves the early start in place.

\begin{table}[t]
\centering
\footnotesize
\setlength{\tabcolsep}{3pt}
\begin{tabular}{@{}lrrrrrr@{}}
\toprule
& & \multicolumn{4}{c}{Best of $K$ samples} & \\
\cmidrule(lr){3-6}
\textbf{Input} & Greedy & 1 & 4 & 8 & 16 & Places \\
\midrule
Video & 12.03 & 8.54 & 15.87 & 19.71 & 23.69 & 6 \\
Blurred & 4.92 & 3.61 & 7.31 & 9.66 & 12.48 & 10 \\
Black & 0.17 & 0.21 & 0.76 & 1.35 & 2.25 & 14 \\
\bottomrule
\end{tabular}
\caption{\textbf{Sampled pools on hour-long videos.} Rows are the video unchanged, blurred, and with every frame black. Expected mIoU on 300 ExtremeWhenBench questions answered by released TimeLens2-8B, with videos of 59 minutes at the median. Best-of-$K$ uses the reference, so it is a diagnostic, not a test-time method, and $K=1$ is one sample. Places is the median count of distinct rounded interval centres among the 16 answers. Sixteen intervals placed at random per video reach 3.55 mIoU at the model's lengths and 3.22 at the reference lengths, the level where the black row stays. \Cref{tab:oracle-lesson} is the same diagnostic on 30-second Charades videos, where the black block keeps most of the gain.}
\label{tab:longvideo}
\end{table}

\begin{table}[t]
\centering
\footnotesize
\setlength{\tabcolsep}{2.5pt}
\begin{adjustbox}{max width=\linewidth}
\begin{tabular}{@{}llrrrrrr@{}}
\toprule
& & & \multicolumn{4}{c}{Best of $K$ samples} & \\
\cmidrule(lr){4-7}
\textbf{Videos} & \textbf{Input} & Greedy & 1 & 2 & 4 & 8 & R@0.5 \\
\midrule
All (491) & Video & 8.1 & 7.2 & 11.2 & 14.6 & 19.1 & 18.3 \\
 & Black & 0.9 & 0.9 & 1.8 & 2.9 & 4.3 & 2.2 \\
30--60 min (348) & Video & 9.7 & 8.3 & 12.1 & 15.5 & 20.3 & 18.7 \\
 & Black & 1.0 & 1.0 & 2.0 & 3.5 & 5.1 & 2.6 \\
Over 60 min (143) & Video & 4.3 & 4.7 & 8.9 & 12.3 & 16.3 & 17.5 \\
 & Black & 0.6 & 0.7 & 1.4 & 1.6 & 2.2 & 1.4 \\
\bottomrule
\end{tabular}
\end{adjustbox}
\caption{\textbf{Sampled answers on hour-long VUE-TR videos.} Qwen3-VL-8B-Instruct on the long and ultra-long categories, 491 queries on 58 videos, at 2 FPS with 14{,}336 visual tokens. Scores use the benchmark's IoU, and R@0.5 is best-of-8 recall. Best of $K$ keeps the sample closest to the reference among the first $K$, so it is not a test-time method. Black blanks every frame but keeps frame count and timestamps.}
\label{tab:vuetr}
\end{table}

\finding{Best-of-K mostly measures answer spread on short videos.}{On short videos it gains even with black frames, while on hour-long videos black frames erase the gain.}

\section{Why Are Long Events Harder?}
\label{sec:app-support}

A grounding model should predict intervals of the right length across a wide range of event durations. The test sets mix events of about two seconds with events of over a minute, so a length error that depends on the true duration hurts some groups far more than others. We compare predicted and reference durations on the full Charades and ActivityNet test sets, with greedy decoding at 2 FPS. For reference \(y_i=[s_i,e_i]\) and prediction \(\hat{y}_i=[\hat{s}_i,\hat{e}_i]\), we define \(L_i=e_i-s_i\) and \(\hat{L}_i=\hat{e}_i-\hat{s}_i\). We group queries by \(L_i\), with groups fixed across models, and report each group's mean \(L_i\) and \(\hat{L}_i\) (\cref{tab:predlen}). Besides the grounding baseline, we evaluate Qwen3-VL-4B, Qwen3-VL-8B, Qwen3-VL-30B-A3B, and Qwen3-VL-32B without grounding fine-tuning. This comparison describes predicted lengths without isolating model size or training.

\Cref{tab:predlen} shows a two-sided duration bias. Every model predicts the shortest events too long and the longest too short, while the middle groups are closer to the reference. On Charades, events averaging 2.2\,s get predictions averaging 4.5 to 5.7\,s, and on ActivityNet 2.3\,s events get 5.4 to 7.9\,s. For ActivityNet events longer than 40\,s, the reference mean is 98.1\,s, against 70.4 to 86.6\,s for the base models and 66.6\,s for the grounding baseline. The longest Charades group shows a similar gap, 25.3\,s annotated against 18.1 to 21.9\,s predicted.

A too-short prediction loses overlap even when it lies fully inside the event, because tIoU then equals \(\hat{L}_i/L_i\). For example, a 66.6\,s prediction inside a 98.1\,s event scores 0.68. This shows the cost of missing part of an event, though a ratio of group means is not a group's mean tIoU. Durations alone cannot name the faulty boundary, since an early end and a late start both shorten the interval, so \cref{sec:app-boundary} tests each endpoint.

\paragraph{Grouping by predicted length.} Sorting errors by the true length can create a two-sided pattern on its own, because any uncertain predictor looks pulled toward typical lengths when its answers are grouped by the truth, an effect known as regression to the mean. We therefore also group the grounding baseline's answers by predicted length and compare them with the true lengths of their events. The short-event part of the bias largely disappears, as answers under five seconds, 3.1 seconds on average, cover events of 2.8 to 3.8 seconds on the three test sets. The long-event part remains on the two test sets with longer videos. On Charades, answers of 5 to 40 seconds are 1.2 to 1.3 times longer than their events, but on ActivityNet answers of 5 to 40 seconds cover events 1.2 to 1.6 times as long, and on QVHighlights 1.3 to 1.8 times, so these answers stay too short even when grouped by predicted length. Only ActivityNet answers over forty seconds are slightly too long, 86.6 seconds for events of 80.1. The slope of log true length on log predicted length is 0.98 on ActivityNet and 1.00 on QVHighlights, so true length grows in proportion to the answer. The reverse slope, of log predicted length on log true length, is 0.62 and 0.63, so answers grow more slowly than true length. The bias that the duration mix targets is thus the shortening of long events on longer videos, while the overshoot on short events mostly reflects regression to the mean.

Because base models share the bias, reinforcement learning alone cannot explain it. A simple fix would stretch every prediction, but that would also lengthen short events that are already too long. We therefore target a likely cause, the rarity of long events among training questions, and change their duration mix instead (\cref{sec:lenbal}).

\paragraph{Other model families.} All models above are Qwen models, so the bias could belong to that family alone. To test this, we evaluate InternVL3.5-4B \citep{wang2025internvl35advancingopensourcemultimodal} and Molmo2-4B \citep{Clark_2026_CVPR} on the full Charades and ActivityNet test sets with the same prompt and answer parser. InternVL3.5-4B gets at most 64 frames at 2 FPS, each preceded by a text timestamp, and Molmo2-4B uses its own video processor at up to 2 FPS. For InternVL3.5-4B, 97\% or more of the answers parse, and it scores 37.95 and 30.80 mIoU with the same two-sided bias. On ActivityNet, it predicts 5.3\,s for 2.3\,s events and 67.7\,s for events over 40\,s averaging 97.9\,s, close to the grounding baseline's 66.6\,s against 98.1\,s. On Charades, its predictions fall from 1.39 times the reference length for events under 5\,s to 0.86 times for 20 to 40\,s events. Molmo2-4B also predicts short Charades events too long, 6.2\,s against 2.3\,s, but matches the reference for 20 to 40\,s events, 24.9\,s against 25.3\,s. On ActivityNet, however, two thirds of its answers use its native pointing format, which lists timestamps with image coordinates instead of an interval. Their lengths depend on how the points are read, so we set them aside. These scores differ from the published InternVL3.5-4B row in \cref{tab:reference-full}, which uses another evaluation setup. The bias thus extends to InternVL3.5-4B, whose vision encoder and training differ from Qwen3-VL although its language model starts from Qwen3-4B, while Molmo2-4B gives evidence only on short videos.

\paragraph{Four further released models.} To test the bias in models from more developers and at a larger size, we add MiMo-VL-7B-RL, VideoChat-Flash-7B \citep{ICLR2026_b14d7175}, LLaVA-OneVision-1.5-8B \citep{an2025llavaonevision15fullyopenframework}, and InternVL3.5-38B, again with one greedy answer per query on the full Charades and ActivityNet test sets. MiMo-VL-7B-RL and VideoChat-Flash-7B read the video at 2~FPS up to 448 and 256 frames, while LLaVA-OneVision-1.5-8B and InternVL3.5-38B read at most 64 frames as images, each preceded by its timestamp. MiMo-VL-7B-RL reasons before it answers, so we read the last interval it writes. At least 95\% of the answers of each model parse. MiMo-VL-7B-RL and VideoChat-Flash-7B show the same two-sided bias, and on long events more strongly than our grounding baseline. For ActivityNet events over 40\,s, they predict 62.6\,s and 49.2\,s against about 98\,s, and for events under 5\,s, 5.8\,s and 5.3\,s against 2.3\,s. On Charades, they predict 16.1\,s and 18.1\,s for 20 to 40\,s events averaging 25.3\,s. LLaVA-OneVision-1.5-8B predicts every group too long except the longest, where it comes close to the reference, 94.6\,s against 98.0\,s. It is also the weakest grounder, at 15.44 and 20.38 mIoU on Charades and ActivityNet, against 38.38 and 33.95 for MiMo-VL-7B-RL and 40.53 and 26.56 for VideoChat-Flash-7B. InternVL3.5-38B, about ten times the size of InternVL3.5-4B, predicts long events even shorter, 57.6\,s for ActivityNet events over 40\,s averaging 97.9\,s, and 19.2\,s for 20 to 40\,s Charades events. It matches the shortest Charades events, 2.2\,s against 2.2\,s, but still predicts 4.0\,s for 2.3\,s ActivityNet events, and it scores 41.28 and 36.20 mIoU. A larger model thus does not remove the bias. Among the five models from other developers with ActivityNet answers, all predict the shortest events too long and four predict the longest too short. Most of these models build their language model on Qwen, as InternVL3.5-4B does. MiMo-VL-7B-RL instead uses a language model trained by its own developer and shows the same two-sided bias, so the bias does not require a Qwen language model.

\begin{table}[t]
\centering
\footnotesize
\renewcommand{\arraystretch}{1.05}
\setlength{\tabcolsep}{4pt}
\begin{adjustbox}{max width=\linewidth}
\begin{tabular}{@{}lrrrrrr@{}}
\toprule
\shortstack{\textbf{GT length}\\\textbf{(s)}} & \shortstack{Ground\\truth} & \shortstack{Qwen3-VL\\4B} & \shortstack{Qwen3-VL\\30B-A3B} & \shortstack{Qwen3-VL\\32B} & \shortstack{Qwen3-VL\\8B} & \shortstack{Qwen3-VL-8B\\\stage{SFT + GRPO}} \\
\midrule
\multicolumn{7}{@{}l}{\emph{Charades$^{\mathrm{TL}}$, 3{,}363 queries}} \\
0--5 & 2.2 & 4.6 & 5.7 & 5.2 & 4.9 & 4.5 \\
5--10 & 6.5 & 7.7 & 8.6 & 8.1 & 7.9 & 7.0 \\
10--20 & 13.4 & 12.7 & 13.2 & 13.3 & 12.1 & 12.2 \\
20--40 & 25.3 & 20.9 & 18.1 & 21.9 & 19.1 & 20.8 \\
\midrule
\multicolumn{7}{@{}l}{\emph{ActivityNet$^{\mathrm{TL}}$, 4{,}500 queries}} \\
0--5 & 2.3 & 6.3 & 7.9 & 5.6 & 5.4 & 6.5 \\
5--10 & 6.6 & 10.2 & 11.5 & 9.0 & 9.2 & 9.9 \\
10--20 & 13.5 & 16.8 & 19.2 & 15.9 & 15.3 & 16.9 \\
20--40 & 28.2 & 28.7 & 32.4 & 27.1 & 26.2 & 28.2 \\
40$+$ & 98.1 & 85.3 & 86.6 & 70.4 & 70.9 & 66.6 \\
\bottomrule
\end{tabular}
\end{adjustbox}
\caption{\textbf{Mean predicted duration by true event length.} Greedy predictions at 2 FPS on the full \chartl{} (3{,}363 queries) and \anettl{} (4{,}500 queries) test sets, in seconds. The four Qwen3-VL columns lack grounding fine-tuning, and the last column is \tlrepro{}, our grounding baseline, trained from Qwen3-VL-8B. Every model predicts the shortest events too long and the longest ActivityNet events too short. Means show duration bias, not endpoint errors.}
\label{tab:predlen}
\end{table}

\finding{Models predict long events too short.}{The bias appears in base and grounding models alike. Grouped by the model's own answers, the shortening of long events on longer videos remains, while the lengthening of short events largely disappears.}

\begin{figure*}[!t]
\centering
\includegraphics[width=\textwidth]{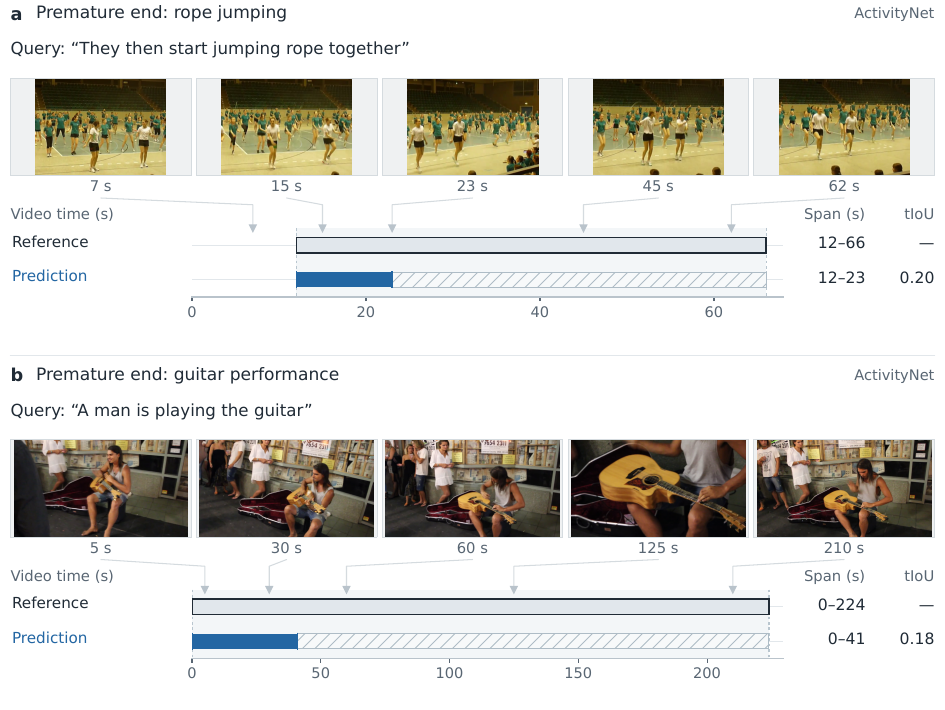}
\caption{\textbf{Long events cut off early.} Selected \anettl{} test predictions of the 8B grounding model at 2 FPS. Predictions cover 11 of 54 seconds of rope jumping and 41 of 224 seconds of guitar playing. Later frames show the activity continuing past the predicted end. These examples illustrate the bias but not its frequency. Times are in seconds and tIoU on the 0--1 scale. Hatching marks reference coverage outside the prediction.}
\label{fig:qual-length}
\end{figure*}

\section{Which Kinds of Events Are Hardest to Ground?}
\label{sec:app-events}

The analyses above sort queries by how long the event lasts. Queries also differ in what kind of event they describe. Some name a change of state, such as a person closing a door, which happens at one moment. Others name an activity that goes on, such as eating, or a state that holds, such as sitting. A change of state leaves the model only a brief visual cue for each boundary, so it may be harder to place in time. In this section, we ask whether the kind of event affects grounding accuracy beyond its length.

\paragraph{Event types.}
A language model, Kimi K3\footnote{\url{https://huggingface.co/moonshotai/Kimi-K3}}, read each of the 3{,}363 Charades test queries, extracted its main predicate, and assigned one of four types (\cref{tab:event-types}). A transition is a change from one state to another, such as opening or picking up. A cycle is an activity that repeats or continues, such as eating or drinking. A single state holds over time, such as holding or sitting. A combined query joins predicates of different types, such as holding a cup while operating a laptop. The labels were not checked by hand. We then score the saved predictions of four models on the full test set: base Qwen3-VL-8B, the released SFT model, our grounding baseline, and released TimeLens-8B.

\begin{table}[t]
\centering
\footnotesize
\setlength{\tabcolsep}{3pt}
\begin{adjustbox}{max width=\linewidth}
\begin{tabular}{@{}llrr@{}}
\toprule
\textbf{Type} & \textbf{Most frequent predicates} & \textbf{Queries} & \textbf{Median} \\
\midrule
Transition & opens, puts, picks up, closes, takes & 2{,}010 & 2\,s \\
Cycle & eating, drinking, sneezing, pours & 629 & 6\,s \\
Single state & holding, sitting, standing, smiling & 338 & 7\,s \\
Combined & picks up; takes a sip, walks into; holding & 386 & 5\,s \\
\bottomrule
\end{tabular}
\end{adjustbox}
\caption{\textbf{Event types of the \chartl{} test queries.} A language model (Kimi K3) labeled each query's main predicate. Queries is each type's count among the 3{,}363 test queries, and Median is the median reference length.}
\label{tab:event-types}
\end{table}

\begin{figure*}[t]
\centering
\includegraphics[width=\textwidth]{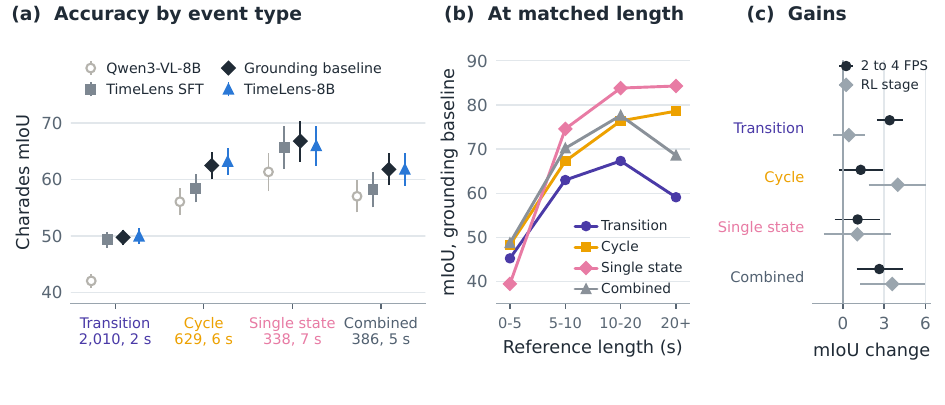}
\caption{\textbf{Grounding accuracy by event type on \chartl{}.} (a) mIoU of four models by event type, with 95\% video-level intervals. Labels give each type's query count and median reference length. (b) mIoU of the grounding baseline by event type within groups of reference length. (c) Change in mIoU from evaluating the grounding baseline at 4 rather than 2 FPS with 28{,}672 tokens, and from the reinforcement-learning stage, which compares the grounding baseline with the released SFT model. Bars are 95\% video-level intervals.}
\label{fig:events}
\end{figure*}

\paragraph{Transitions score lowest.}
Transitions are the most common type, 2{,}010 of the 3{,}363 queries, and every model grounds them worst (\cref{fig:events}a). The grounding baseline reaches 49.74 mIoU on transitions (95\% interval [48.3, 51.1]), against 62.46 on cycles, 66.77 on single states, and 61.78 on combined queries. Base Qwen3-VL-8B shows the same order, 42.04 on transitions against 61.33 on single states, and TimeLens-8B matches the grounding baseline on every type. Among combined queries, those with a transition part also score lower, 60.01 against 65.29 for the rest.

\paragraph{Most of the gap comes from event length.}
Transitions are also the shortest events. Their median reference length is 2 seconds, and 76\% of them last under 5 seconds, against 33\% of single states. Short events are hard for every type (\cref{sec:app-support}), so length alone could explain the gap. To separate the two, we compare types within the same length group (\cref{fig:events}b). Under 5 seconds, transitions reach 45.27 mIoU, close to cycles (48.33) and combined queries (48.76), and above single states (39.50). From 5 seconds on, transitions fall behind, with 63.00 against 67.28 to 74.58 at 5 to 10 seconds and 67.32 against 76.38 to 83.82 at 10 to 20 seconds. Weighting each type's length groups by the length mix of the whole test set gives 52.47 for transitions, 57.21 for cycles, 54.56 for single states, and 57.86 for combined queries. The raw gap of 17.03 points between transitions and single states thus shrinks to 2.09 at matched length. Event type adds a smaller effect of its own, mainly for transitions that last 5 seconds or more.

\begin{figure}[t]
\centering
\includegraphics[width=\columnwidth]{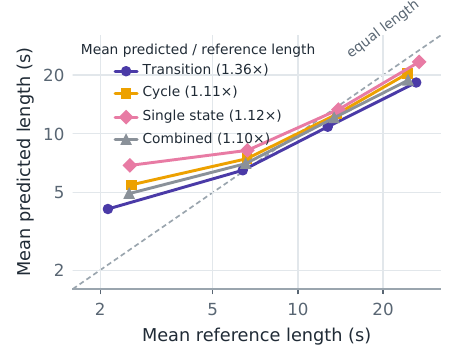}
\caption{\textbf{Predicted against reference length by event type.} Grounding baseline on all 3{,}363 \chartl{} test queries at 2 FPS. Each point averages one group of reference length, and the legend gives each type's mean predicted length divided by its mean reference length. The dashed line marks equal length.}
\label{fig:event-lengths}
\end{figure}

\paragraph{Short events are predicted too long.}
The duration bias of \cref{sec:app-support} helps explain why short events of any type score low (\cref{fig:event-lengths}). For events under 5 seconds, the grounding baseline predicts 4.1 seconds for transitions averaging 2.1 seconds, and 6.9 seconds for single states averaging 2.5 seconds. Short single states are thus predicted almost three times too long, which is why they score lowest in that group. Over all lengths, predicted transitions are 1.36 times the reference length, against 1.10 to 1.12 for the other types. Predicted and reference lengths also agree less for transitions, with a correlation of 0.59 against 0.70 to 0.73.

\paragraph{Which changes help which types?}
We first evaluate the grounding baseline at 4 rather than 2 FPS with 28{,}672 tokens (\cref{fig:events}c). This adds 3.40 mIoU on transitions ([2.47, 4.37]), against 1.29 on cycles, 1.07 on single states, and 2.65 on combined queries. Denser frames might seem to help brief changes of state in particular. Within events under 5 seconds, however, all four types gain alike, from 4.23 to 5.12, so the larger gain for transitions follows from their shorter length. The reinforcement-learning stage shows the reverse pattern. It adds 3.99 on cycles ([1.87, 6.01]) and 3.59 on combined queries, but only 0.44 on transitions ([$-0.72$, 1.60]). Within events under 5 seconds, it lowers every type, by 2.53 to 5.18, so its gains come from longer events, which transitions rarely are. Compared at 4 FPS, the length-balanced mix changes no type reliably on Charades, where few events are long.

\paragraph{Scope.}
These results cover one benchmark with short videos, and the labels come from one language model without human checks. They show that on Charades, event length explains most of the differences between event types, and that transitions of 5 seconds or more remain harder to ground than other events of the same length.

\finding{Event length explains most of the gap between event types.}{Transitions score lowest mainly because they are short, and stay harder only when they last longer.}

\section{Which Boundary Carries the Error?}
\label{sec:app-boundary}

\begin{figure}[t]
\centering
\includegraphics[width=\columnwidth]{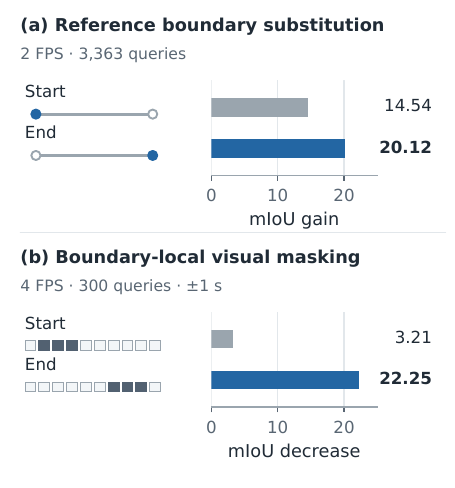}
\caption{\textbf{Boundary correction and visual masking.} (a) Charades mIoU gain from replacing one predicted endpoint with its reference value (earlier 8B model, 2 FPS, 3{,}363 queries, 53.35 mIoU unedited). (b) mIoU loss from masking one second around the reference start or end (4 FPS, one shared 300-query subset). Small diagrams mark the edited endpoint or masked region. These are separate diagnostics, since replacement supplies the annotation and masking removes visual evidence. Larger losses mean more reliance on that region.}
\label{fig:boundary}
\end{figure}

\begin{figure*}[!t]
\centering
\includegraphics[width=\textwidth]{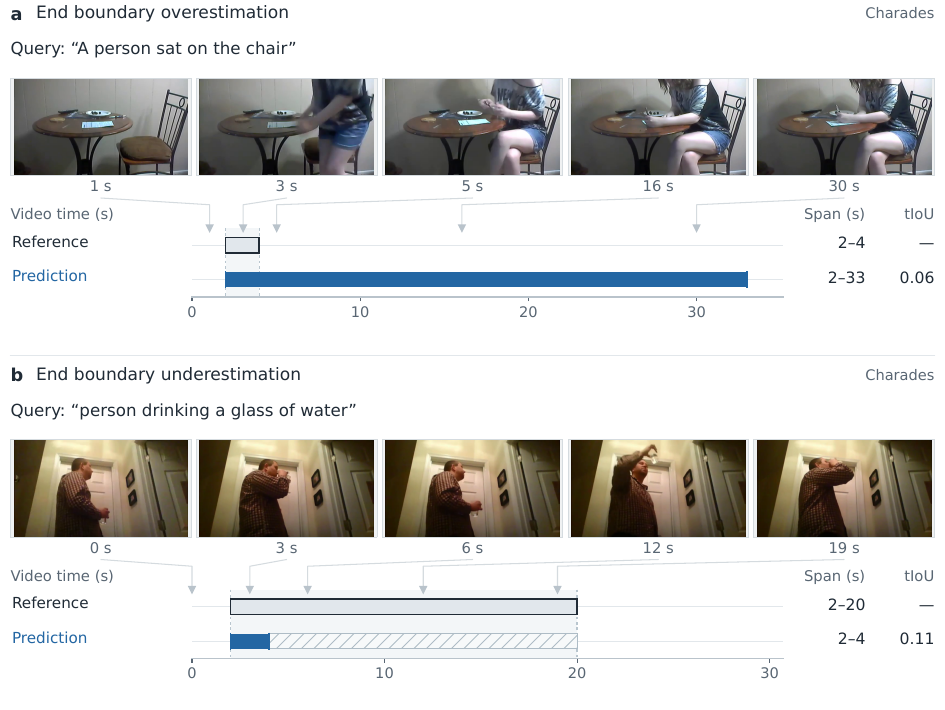}
\caption{\textbf{Matching the start does not determine the end.} Two selected \chartl{} test predictions from the query--video model at 2 FPS whose starts match the reference. The sitting-down prediction ends 29 seconds late and the drinking prediction 16 seconds early. Timestamped frames separate the brief sit-down from the seated state that follows and show drinking after the predicted end. Bars show saved spans with no reference-based correction. Hatching marks reference time outside the prediction.}
\label{fig:qual-end}
\end{figure*}

Predicted spans are too short on long events, and most boundary error sits at the end. Knowing which boundary is wrong tells us where a fix should act, so we test this claim with three experiments. First, we replace one part of a predicted span with its reference value. Second, the model gets one reference endpoint and writes the other. Third, we mask video regions to measure how much the prediction relies on them. All three use the reference annotation, so each is a diagnostic rather than a method. \Cref{fig:qual-end} shows two queries whose predicted starts match the reference but whose ends are far off.

We first edit the same 3{,}363 Charades predictions of an earlier Qwen3-VL-8B model after GRPO \citep{shao2024deepseekmathpushinglimitsmathematical} (53.35 mIoU unedited). Replacing one endpoint, without rerunning the model, gives
\[
\hat{y}^{\,s\leftarrow y}=[\,s,\ \hat{e}\,],
\qquad
\hat{y}^{\,e\leftarrow y}=[\,\hat{s},\ e\,].
\]
The true end raises mIoU to 73.47 and the true start only to 67.89 (\cref{fig:boundary,tab:boundary}). The end is again worth more than the start for the grounding baseline on all three benchmarks. The true end adds 18.76, 17.54, and 15.87 mIoU on Charades, ActivityNet, and QVHighlights, against 13.24, 10.28, and 9.32 for the true start, and the interval of each paired difference lies above zero. This measures what the annotation is worth at each endpoint, not what a learned corrector could achieve.

An interval can also be wrong in length or in location. We separate the two with the predicted centre \(c=(\hat{s}+\hat{e})/2\) and width \(w=\hat{e}-\hat{s}\), and their reference values \(c^{\star}=(s+e)/2\) and \(w^{\star}=e-s\). The true width, \([c-w^{\star}/2,c+w^{\star}/2]\), adds 2.04 mIoU points, and the true centre, \([c^{\star}-w/2,c^{\star}+w/2]\), adds 11.88. Fixing position thus helps more on this model and dataset. These gains are not additive, since each correction changes both intersection and union and is capped by the unchanged part.

A large centre gain could come from a few answers placed far from the event, which no small correction would fix. To see what small fixes recover, we cap the centre shift and keep the width:
\[
\begin{gathered}
\hat{y}^{\,\mathrm{shift}}_{\beta}=\bigl[c'-\tfrac{w}{2},\ c'+\tfrac{w}{2}\bigr],\\[2pt]
c'=c+\operatorname{clip}(c^{\star}-c,-\beta,\beta).
\end{gathered}
\]
Here \(\beta\) is in seconds, and the reference sets the shift's direction and size. A 1.0\,s budget recovers 6.32 of the 11.88 points of unlimited correction. At 1.5\,s, three sampling intervals at 2 FPS, mIoU reaches 60.30. Small shifts give much of the gain, though full centre correction trails end replacement.

\begin{table}[t]
\centering
\footnotesize
\renewcommand{\arraystretch}{1.05}
\setlength{\tabcolsep}{4pt}
\begin{adjustbox}{max width=\linewidth}
\begin{tabular}{@{}lr@{}}
\toprule
\multicolumn{2}{@{}l}{\emph{One component of the predicted span replaced by the truth}} \\
\textbf{Correction} & mIoU \\
\midrule
No correction & 53.35 \\
True width, predicted centre & 55.39 \\
True centre, predicted width & 65.23 \\
True start, predicted end & 67.89 \\
True end, predicted start & 73.47 \\
\midrule
\multicolumn{2}{@{}l}{\emph{Predicted centre moved toward the truth by at most a budget}} \\
\textbf{Budget on the centre shift} & mIoU \\
\midrule
0.5\,s & 56.06 \\
1.0\,s & 59.67 \\
1.5\,s & 60.30 \\
2.0\,s & 61.10 \\
3.0\,s & 61.84 \\
5.0\,s & 62.55 \\
Unlimited & 65.23 \\
\bottomrule
\end{tabular}
\end{adjustbox}
\caption{\textbf{Ground-truth boundary corrections on Charades.} Both blocks edit 3{,}363 greedy predictions on the full \chartl{} test set at 2 FPS, from an earlier Qwen3-VL-8B model after GRPO (53.35 mIoU unedited). The upper block replaces one span component with ground truth. The lower block moves the centre toward the truth by at most the stated budget, keeping the predicted width. All edits use ground truth and are diagnostics. Correcting the end helps more than correcting the start.}
\label{tab:boundary}
\end{table}

Next, we ask whether a supplied boundary also helps the model find the other one. With \tlrepro{}, we sample ActivityNet queries by event duration, 200 per group below 40\,s and 400 from the longest group. Of these 1{,}200 queries, 1{,}199 give valid outputs in every condition. Videos, queries, model, and the 2 FPS input stay fixed. The unaided 60.4 mIoU in \cref{tab:boundary-given} is the baseline for this sample. It differs from a full test-set score because long events are oversampled.

The model writes the start first, so the two boundaries must be supplied in different ways. The start can be written into the answer itself: we overwrite its value in the answer prefix and regenerate the rest. As a control, resuming from the original prefix restores the original end on 97.8\% of queries. The end comes last, so we instead add a sentence stating it to the question and regenerate the answer. The matched control states the model's own end instead. The model repeats the true end on only 58.7\% of queries, against 85.7\% for its own end. Stating an endpoint in the question thus does not ensure the answer keeps it.

We score each answer as the span between the supplied reference endpoint and the new one, \([s,\hat{e}_{\mathrm{given}\ s}]\) or \([\hat{s}_{\mathrm{given}\ e},e]\), even if the answer drops the supplied end. Spans that would reverse are clipped to a 0.1\,s minimum width. The 76.6 and 81.0 mIoU in \cref{tab:boundary-given} thus mix the supplied endpoint's direct gain with changes in the new one. To isolate the new endpoint, each control span gets the same reference endpoint, so only the generated endpoint differs. With the true start fixed, the new end raises mIoU from 69.7 to 76.6. With the true end fixed, stating it instead of the model's own raises mIoU from 78.5 to 81.0. The two procedures differ, so these are not like-for-like tests.

Beyond 40\,s, supplying a boundary helps little. The predicted end is 29.0\,s early unaided and still 27.1\,s early given the true start. With that start fixed in scoring, mIoU rises only from 69.7 to 71.7. The true end gives 90.9, mostly by correcting the end directly. Inserting it into the original prediction already gives 91.7, and the matched prompt control 91.1. For 5--10\,s events, by contrast, the true start raises this overlap from 69.3 to 82.7. Long events remain difficult, as the model stops early even with the annotated start.

\begin{table}[t]
\centering
\footnotesize
\renewcommand{\arraystretch}{1.05}
\setlength{\tabcolsep}{4pt}
\begin{adjustbox}{max width=\linewidth}
\begin{tabular}{@{}lrrrr@{}}
\toprule
\textbf{GT length (s)} & $n$ & Model writes both & True start given & True end given \\
\midrule
0--5 & 200 & 43.3 & 67.4 & 65.8 \\
5--10 & 200 & 56.5 & 82.7 & 73.5 \\
10--20 & 200 & 68.3 & 85.1 & 82.2 \\
20--40 & 199 & 66.6 & 81.2 & 82.9 \\
40$+$ & 400 & 64.0 & 71.7 & 90.9 \\
All & 1199 & 60.4 & 76.6 & 81.0 \\
\bottomrule
\end{tabular}
\end{adjustbox}
\caption{\textbf{Generating one boundary when the other is supplied.} \tlrepro{} on a 1{,}199-query \anettl{} subset at 2 FPS. ``Model writes both'' is unaided, and the other columns supply one ground-truth boundary, held fixed in both spans when computing overlap.}
\label{tab:boundary-given}
\end{table}

If the model reads a boundary from nearby frames, hiding those frames should change its answer, and hiding frames far from the event should not. We test this directly by masking video regions and decoding again without retraining. For time \(b\) and radius \(\delta\), we use
\[
v'(t)=\begin{cases}\varnothing, & \lvert t-b\rvert\le\delta,\\ v(t), & \text{otherwise.}\end{cases}
\]
where \(\varnothing\) replaces the masked content. We report 100 times the mean of \(\mathrm{tIoU}(\hat{y},y)-\mathrm{tIoU}(\hat{y}',y)\), with \(\hat{y}'\) decoded after masking. A matched background mask controls for changes away from the event. A larger loss means greater reliance on that region, not a better original endpoint.

We mask the forward video at 4 FPS on 300 queries with \(\delta=1.0\)\,s, and the predicted-start condition has 299 queries. In \cref{tab:evidence}, masking the reference end brings a 22.25-point drop in mIoU, against 5.99 for the predicted start and 3.21 for the reference start. Masking the event interior costs 20.69 points, while masking background changes the score by only 0.27. These results indicate that removing frames matters little away from the event, and that useful evidence reaches beyond the boundary region.

To test whether the end matters for its content or for coming later, we reverse videos, using a separately trained QVQ model at 4 FPS on 150 videos and 322 queries. Reversing a video of duration \(D\) maps the reference to \([D-e,D-s]\), swapping visual onset and offset. Relative to matched background masking, end masking costs 22.95 mIoU forward and 9.99 reversed. This compares the end across orders, not the start and end of reversed videos. Only aggregate results are available, so the comparison is qualitative. Reversal also changes how actions look and sharply lowers unmasked mIoU, so it cannot isolate boundary order or answer position.

\begin{table}[t]
\centering
\footnotesize
\renewcommand{\arraystretch}{1.05}
\setlength{\tabcolsep}{4pt}
\begin{adjustbox}{max width=\linewidth}
\begin{tabular}{@{}lrrrrr@{}}
\toprule
\textbf{Region masked} & Background & True start & Predicted start & Interior & End \\
\midrule
Forward video & 0.27 & 3.21 & 5.99 & 20.69 & 22.25 \\
\bottomrule
\end{tabular}
\end{adjustbox}
\caption{\textbf{Effect of masking video regions on Charades.} \tlrepro{} at 4 FPS without retraining, one-second mask radius. Each entry is the mIoU drop from the unmasked run on 300 \chartl{} queries (299 for the predicted start).}
\label{tab:evidence}
\end{table}

Local masking alone cannot rule out that the answer rests on the query and video length. A stronger control replaces the whole video. For each ActivityNet query, we swap in an unrelated video within 5\% of the original length, keeping the question and reference span. The time range stays about the same while the visual content changes. Both conditions use greedy decoding with the same \tlrepro{} model at 2 FPS on 2{,}202 queries (\cref{tab:evidence-swap}).

Swapping the video lowers overall mIoU from 55.8 to 10.9, so most of the score depends on the frames, consistent with grounding mainly testing perception. Per duration group, we divide swapped-video mIoU by original mIoU rather than averaging per-query ratios. The share kept rises from 12\% for 0--5\,s events to 32\% beyond 40\,s. In this subset, the longest events fill 84\% of their video on average, so chance overlap is easier. The score that remains could come from a language prior or from a preference for certain span lengths, and this test cannot tell the two apart.

\begin{table}[t]
\centering
\footnotesize
\renewcommand{\arraystretch}{1.05}
\setlength{\tabcolsep}{4pt}
\begin{adjustbox}{max width=\linewidth}
\begin{tabular}{@{}lrrrrr@{}}
\toprule
\textbf{GT length (s)} & 0--5 & 5--10 & 10--20 & 20--40 & 40$+$ \\
\midrule
Share of score kept & 12\% & 17\% & 19\% & 26\% & 32\% \\
\bottomrule
\end{tabular}
\end{adjustbox}
\caption{\textbf{Grounding after replacing the video.} \tlrepro{} at 2 FPS on 2{,}202 \anettl{} queries. Only the video changes, to an unrelated one of matching length. Entries give the share of original mIoU kept per event-length group. Overall mIoU falls from 55.8 to 10.9, and longer events keep more of their score.}
\label{tab:evidence-swap}
\end{table}

\finding{Most error sits at the end of the event.}{Correcting or masking the end changes accuracy far more than the start.}

\paragraph{Is the end harder because of the writing order or the labels?} The model writes the start before the end, so the end might be harder only because it comes second. We test this with a run that writes the end first and derives the start from it. Its end still errs more than its start on Charades, by 2.66 against 2.14 seconds on average and by 5.45 against 2.86 seconds for events of ten seconds or more. The released SFT model, which writes the start first, shows a similar gap, 2.72 against 2.06 and 5.17 against 2.29 seconds, so the writing order does not explain the harder end. Human labels show the same asymmetry. On questions whose wording matches between the TimeLens-Bench labels and the original labels (\cref{sec:app-data}), the two label sets differ more at the end than at the start, by 3.96 against 2.54 seconds on Charades, 21.53 against 9.40 on ActivityNet, and 11.12 against 7.54 on QVHighlights. The end of an event is thus harder to place for annotators too, which may explain part of the model's end error.

\section{Which Errors Do Default Answers Make?}
\label{sec:app-errors}

A single mIoU does not show what kind of mistake an answer makes, yet different mistakes need different fixes. A closer look at a boundary can only help an answer that already lies at the event, while an answer in the wrong part of the video first needs a better search. We therefore sort every default answer into one of seven types (\cref{tab:errors}). An answer is correct if its tIoU is at least 0.7, and counts as no answer if it holds no valid interval. An answer with no overlap is a near miss if its gap to the event is at most five seconds or one event length, whichever is larger, and lies in a different part of the video otherwise. We say these two types lie at the wrong place. An answer that overlaps the event but scores below 0.7 is too short if it lies inside the reference, too long if it contains the reference, each with a one-second tolerance, and shifted otherwise.

\begin{table*}[t]
\centering
\footnotesize
\setlength{\tabcolsep}{4.5pt}
\begin{adjustbox}{max width=\textwidth}
\begin{tabular}{@{}llrrrrrrrr@{}}
\toprule
& & & & \multicolumn{2}{c}{\textbf{Wrong place}} & \multicolumn{3}{c}{\textbf{Right place, wrong length}} & \\
\cmidrule(lr){5-6}\cmidrule(lr){7-9}
\textbf{Test set} & \textbf{Model} & mIoU & No answer & Different part & Near miss & Too short & Too long & Shifted & Correct \\
\midrule
\chartl{} & Qwen3-VL-8B & 48.3 & 0 & 4 & 6 & 6 & 49 & 8 & 27 \\
& Grounding baseline & 55.2 & 0 & 3 & 5 & 10 & 39 & 7 & 36 \\
& TimeLens-8B & 55.4 & 0 & 3 & 6 & 11 & 36 & 7 & 35 \\
& TimeLens2-8B & 56.3 & 0 & 3 & 5 & 9 & 39 & 7 & 36 \\
& InternVL3.5-4B & 37.9 & 3 & 6 & 19 & 24 & 20 & 7 & 20 \\
& MiMo-VL-7B-RL & 38.4 & 1 & 9 & 13 & 11 & 31 & 15 & 19 \\
& VideoChat-Flash-7B & 40.5 & 0 & 4 & 11 & 6 & 50 & 11 & 19 \\
& LLaVA-OneVision-1.5-8B & 15.4 & 3 & 24 & 21 & 18 & 27 & 3 & 5 \\
& InternVL3.5-38B & 41.3 & 0 & 5 & 14 & 39 & 12 & 8 & 22 \\
\midrule
\anettl{} & Qwen3-VL-8B & 47.0 & 0 & 17 & 5 & 11 & 26 & 7 & 35 \\
& Grounding baseline & 52.8 & 0 & 14 & 5 & 10 & 25 & 5 & 41 \\
& TimeLens-8B & 52.9 & 0 & 13 & 5 & 12 & 24 & 5 & 41 \\
& InternVL3.5-4B & 30.8 & 1 & 21 & 15 & 21 & 13 & 12 & 17 \\
& MiMo-VL-7B-RL & 34.0 & 5 & 22 & 10 & 13 & 17 & 12 & 22 \\
& VideoChat-Flash-7B & 26.6 & 0 & 19 & 16 & 20 & 18 & 15 & 11 \\
& LLaVA-OneVision-1.5-8B & 20.4 & 2 & 36 & 11 & 14 & 17 & 7 & 12 \\
& InternVL3.5-38B & 36.2 & 0 & 16 & 11 & 24 & 14 & 14 & 21 \\
\midrule
\qvhtl{} & Qwen3-VL-8B & 59.6 & 0 & 10 & 4 & 14 & 18 & 5 & 49 \\
& Grounding baseline & 65.3 & 0 & 6 & 3 & 15 & 17 & 4 & 55 \\
& TimeLens-8B & 65.5 & 0 & 6 & 2 & 16 & 16 & 4 & 56 \\
\midrule
VUE-TR-V2, all videos & TimeLens2-8B & 48.1 & 0 & 14 & 5 & 16 & 23 & 6 & 36 \\
VUE-TR-V2, $\geq$30\,min & TimeLens2-8B & 39.4 & 0 & 24 & 7 & 14 & 19 & 8 & 28 \\
\midrule
ExtremeWhenBench & TimeLens2-8B & 12.0 & 0 & 57 & 4 & 1 & 24 & 11 & 2 \\
& TimeLens-8B & 0.6 & 0 & 97 & 1 & 0 & 0 & 1 & 0 \\
\bottomrule
\end{tabular}
\end{adjustbox}
\caption{\textbf{Error types of the default answer.} Percent of queries of each type, with rows summing to 100 up to rounding. TimeLens-Bench rows use the full test sets. VUE-TR-V2 uses the 300 vision-only queries of \cref{sec:app-tl2long} with the model authors' settings and multi-span score, where the type compares the outermost predicted and reference times. ExtremeWhenBench uses the 300-question sample at 448 frames. Qwen3-VL-8B is the pretrained base model and the grounding baseline is \tlrepro{}.}
\label{tab:errors}
\end{table*}

On the three TimeLens-Bench test sets, most wrong answers find the event but miss its length. For the grounding baseline, answers that are too short, too long, or shifted make up 56\% of Charades queries, 40\% of ActivityNet, and 36\% of QVHighlights, against 8\%, 19\%, and 9\% at the wrong place. The type follows event length, as the duration bias predicts. For Charades events under five seconds, 57\% of answers are too long, while for ActivityNet events over forty seconds, 33\% are too short and 2\% too long. Answers at the wrong place gather on short events in longer videos, as 22\% of ActivityNet answers for events under five seconds lie in a different part of the video. Models from other developers put more answers at the wrong place, 27 to 47\% of ActivityNet queries for the five models in \cref{sec:app-support}.

Answers at the wrong place become the main error as videos grow longer. Such an answer has no overlap, while a boundary error keeps some, so we measure each type's share of the lost mIoU, the sum of \(1-\mathrm{tIoU}\) over its queries divided by the sum over all queries. For TimeLens2-8B on VUE-TR-V2 \citep{viditeam2026vidi25largemultimodalmodels}, answers at the wrong place make up 11.0\% of queries on videos under 30 minutes and cause 23.8\% of the lost mIoU. On videos of 30 minutes or more, they make up 30.5\% of queries and cause 50.4\% of the loss. On the hour-long ExtremeWhenBench sample, they make up 61.0\% and cause 69.3\%, and TimeLens-8B, trained on short videos, answers in a different part for 97\% of questions. On short videos, the default answer thus mostly needs better boundaries, while on hour-long videos it first needs a better search of the video.

\finding{Short videos mostly need better boundaries, hour-long videos a better search.}{On short videos, most wrong answers lie at the event with the wrong length, while on hour-long videos most of the lost accuracy comes from answers at the wrong place.}

\section{Which Biases Do the Answers Show?}
\label{sec:app-bias}

A bias can be corrected at test time only if the prediction itself, without the annotation, shows which answers it affects. In this section, we study how predicted spans vary with event duration, position, nearness to video edges, and query wording. We use the released TimeLens-8B on all three full test sets, where greedy decoding scores 55.39 mIoU on Charades, 65.46 on QVHighlights, and 52.91 on ActivityNet. We also compare answers across questions on one video and test simple corrections on held-out videos.

We test correction rules on ten random splits by video. Each split fits a rule on half the videos to maximize mIoU, applies it to the other half, then swaps halves. Questions about one video stay together, so its annotations never tune the rule scored on it. Rules scale span length about the centre, shift both endpoints by a fraction of video length, move each endpoint separately, or snap endpoints to a nearby video edge. Every parameter grid includes the unchanged prediction. We compare groups by reference duration or position with groups by predicted duration or centre. Groups by reference show how large a bias is, but forming them needs the annotation, so their gain is only a diagnostic. Rules usable at test time group by predicted timestamps, video length, and, where stated, query features.

Length multipliers span 0.4 to 3.0 over 41 log-spaced values, plus the identity multiplier. Global shifts span $-0.15$ to $0.15$ times video length on a 61-point grid. Separate endpoint offsets span $-0.5$ to $0.5$ times predicted duration, with 21 values per endpoint. Corrected timestamps are clipped to the video. Duration rules sort queries by predicted duration over video length and divide them into quartiles, and position rules do the same with the predicted centre. We average each query's held-out gain across splits, then over queries.

Predictions often stop early for events that run to the video end. We flag these by a reference end within one second of the video end. On QVHighlights, 16.4\% of references meet this condition but only 8.2\% of predictions, and predictions for these events end 37\,s early on average. With the reference flagging affected queries, extending the end adds 4.46 held-out mIoU on QVHighlights, 1.56 on Charades, and 1.75 on ActivityNet. Snapping to the video end gains effectively nothing. A fix found with the reference does not mean the answer alone can recover it.

The reference-based end-extension rule moves the predicted end toward the video end by a fraction fitted from 21 values between zero and one. The prediction-based snapping rule searches 21 thresholds from 0 to 0.1\,s. It thus only tests endpoints at the video edge. Its near-zero gain does not show that wider searches or a learned detector of cut-off events would also fail.

For length bias, we group queries by \(L_i/D_i\), with \(D_i\) the video duration, and take the geometric mean of \((\hat{L}_i+0.5)/(L_i+0.5)\). The 0.5\,s offset keeps very short spans from dominating. Below a tenth of the video, the ratios are 1.78, 1.37, and 1.55 on Charades, QVHighlights, and ActivityNet. Beyond half the video, they fall to 0.75, 0.41, and 0.52. These means need the reference, because the groups use the true length. Predicted duration might pick which answers to lengthen, but fitting length scales by it gives effectively no held-out gain. Regressing reference on predicted length gives slopes of 0.84 on Charades and 0.99 on QVHighlights, yet single answers still show large errors.

We measure position error as \((\hat{c}_i-c_i)/D_i\), where negative means early. On ActivityNet, events centred in the video's last third have a mean position error of \(-12.4\%\) of video duration. Their mIoU is 47.4, against 54 to 56 in the other thirds. Grouping by the reference centre reveals this bias, but a shift fitted per predicted-centre group gives no held-out gain, so the prediction alone does not show which answers to move.

\begin{figure*}[!t]
\centering
\includegraphics[width=\textwidth]{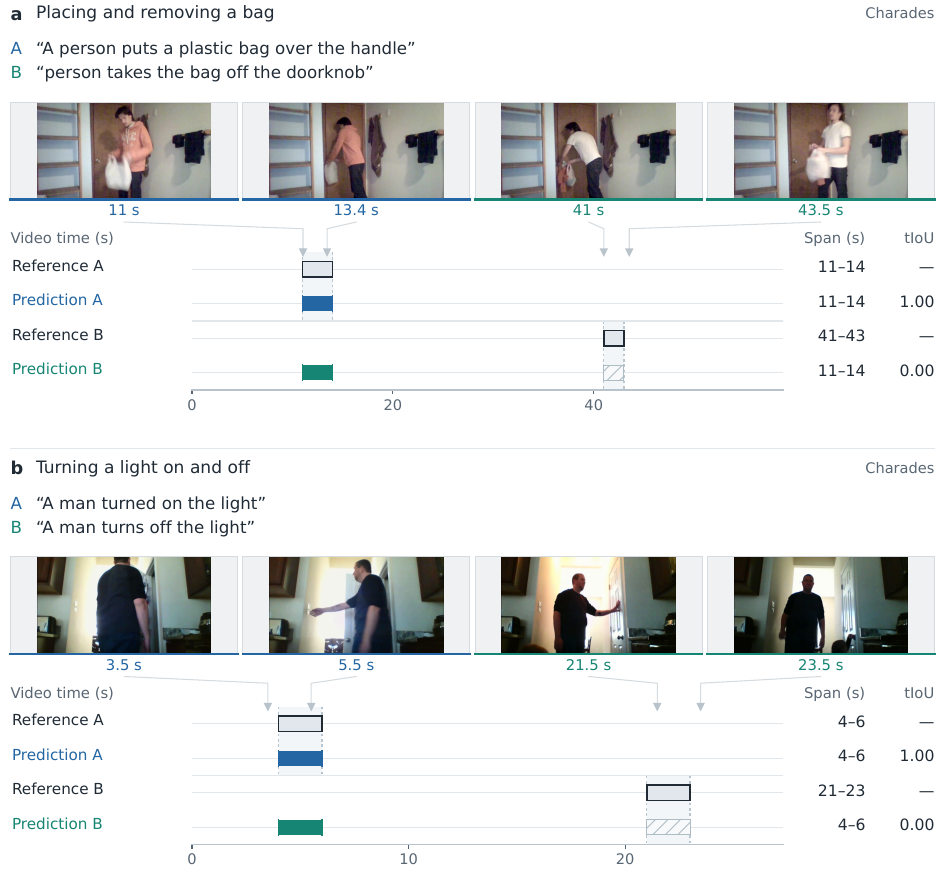}
\caption{\textbf{Distinct events receive identical predictions.} Selected \chartl{} test examples from the 8B grounding model. Each pair asks about two actions in one video: a bag put on a handle and removed, or a light turned on and off. The reference spans are disjoint, yet greedy decoding returns the earlier span for both. Each answer is generated separately, so these show overlap across questions, not copying. Hatching marks reference time outside the prediction. Blue and teal mark the two queries.}
\label{fig:qual-queries}
\end{figure*}

Do different questions about one video get overlapping answers? A miss has tIoU below 0.3, and two answers overlap if their mutual tIoU is at least 0.5. In Charades videos with several questions, 44.5\% of misses overlap another question's answer, against 21.6\% of answers scoring at least 0.3. On ActivityNet, we take pairs whose predicted spans overlap by at least 0.5 but whose references overlap by less than 0.5. These queries score 34.6 mIoU, against 55.3 for the rest. The model often places different queries in overlapping regions, though this does not show that answers are copied between calls. \Cref{fig:qual-queries} shows two examples with disjoint reference events.

For query wording, we regress log predicted duration on word count, log reference duration, and log video duration, adding 0.5\,s to both event durations. On Charades, five extra words go with about 9\% longer predictions at fixed reference and video length. Resampling videos gives a 95\% interval of 1.054 to 1.125, and the link holds within videos too. It is much weaker on QVHighlights and ActivityNet. Charades mIoU does not fall for longer queries, but those groups hold different events. The link fits a wording effect, but only paraphrases of the same event would allow a controlled intervention.

Finally, since frequency alone does not say which error costs most, we ask which errors make up most of the gap to perfect overlap. For a query with tIoU \(I_i\), category \(C\) contributes
\[
\mathrm{loss}(C)=\frac{100}{N}\sum_{i\in C}(1-I_i).
\]
This reflects both frequency and mean overlap. Queries with \(I_i\geq0.3\) form one group. Those below 0.3 split into no overlap, predictions containing the reference, predictions inside it, and partial overlap. The first group thus holds leftover error on overlapping predictions, with no fixed endpoint tolerance.

Charades loses about 44.6 points to imperfect overlap. Answers at or above 0.3 account for 24.0 and answers with no overlap for 9.5. Answers containing the reference add 5.3, partial overlaps 5.1, and answers inside it about 0.8. QVHighlights has 16.5 and 8.8 points for the first two. Both endpoints lie within one second of the reference for 51.8\% of Charades and 50.9\% of QVHighlights predictions, a separate measure from the overlap categories.

\finding{Known biases cannot be fixed from the answer alone.}{Rules that use only the answer give no held-out gain, although the biases are clear once the reference flags the questions.}

\paragraph{Controlled tests of three biases.}
The analyses above only look at existing answers, so a bias could come from the events rather than the model. For example, late events may differ in type and length from early ones. We therefore change one part of the input at a time, the frames, the event position, or the query wording, and keep everything else fixed. We use 1{,}746 questions (1{,}000 Charades and 500 QVHighlights test questions drawn at random, and the 246 vision-only VUE-TR questions on videos of ten minutes or more). Five released models, Qwen3-VL-8B, TimeLens-8B, TimeLens2-8B, Qwen2.5-VL-7B, and MiMo-VL-7B-RL, answer with the TimeLens-Bench prompt at 2~FPS and 14{,}336 visual tokens.

\paragraph{Answers without the video.}
With every frame black, but the frame count and timestamps kept, the models cannot see the event, which tests whether they can guess it from the question alone. Their mIoU falls to between 2 and 20 and never beats the best fixed answer, the same fraction of the video for every question, which scores 18.7 on Charades (the first 55\% of the video), 20.2 on QVHighlights, and 21.9 on long VUE-TR videos (both the whole video). Blind answers instead follow shared habits. Except for Qwen2.5-VL-7B on Charades, 89 to 100\% of them start in the first tenth of the video, and 37 to 81\% of their boundaries fall on multiples of ten seconds, against 10\% by chance. TimeLens2-8B and MiMo-VL-7B-RL often answer the whole video, which is the best fixed answer on QVHighlights. The fixed-answer floor matters for long videos, where its 21.9 mIoU is above the 19.8 of Qwen3-VL-8B watching them.

\paragraph{Event position.}
To separate position from content, we move the same event within the video. On Charades and QVHighlights, we join each test video with two unrelated test videos trimmed to its length, in three orders, so that the event sits at the start, middle, or end of a video of about 90 or 450 seconds. On long VUE-TR videos, we rotate the video so that the event is centred at 10, 50, or 90\% of its length, skipping events that cover over 80\% of the video (184 questions). Every model finds the same event less well when it comes later. With the event at the end instead of the start, Charades mIoU falls by 3.1 to 10.2 across the five models, all with 95\% intervals excluding zero, and QVHighlights by 2.5 to 25.6. On long videos, TimeLens-8B falls from 28.0 to 15.2, and its answers land in the correct third of the video for 91\% of questions with the event at the start but only 32\% with it at the end. TimeLens2-8B, trained on long videos, stays nearly unchanged, 42.0 against 40.9 ($-1.0$, [$-3.7$, 1.6]). The same pull toward the video start shows in ordinary answers, as Qwen3-VL-8B starts 68\% of its answers on VUE-TR videos of 30 minutes or more in the first tenth, where 30\% of events start. In joined videos the earlier content may also distract the model, but rotated long videos avoid this and show the same drop.

\paragraph{Query wording.}
The regression above links longer Charades queries to longer answers, but longer queries may also describe longer events. Paraphrases of the same event give the controlled test. We write four versions of each query. A long version says the same in about twice the words, written by Qwen3-VL-8B from a few examples, and a short version keeps at most four of the query's words. Two further versions add a fixed phrase without meaning before or after the query, such as ``(this happens at some point in the video)''. Twice the words lengthens answers by 4 to 8\% on Charades for four of the five models, with 95\% intervals excluding zero, and by about 80\% for Qwen2.5-VL-7B on QVHighlights, so the length effect is real but mostly small. Short queries cost about 10 mIoU on QVHighlights for Qwen3-VL-8B, TimeLens-8B, and TimeLens2-8B, which reflects lost information more than length. The larger effect is sensitivity to wording. The added phrase changes the answer for 40 to 93\% of questions in the three general models and for 12 to 37\% in TimeLens-8B and TimeLens2-8B, with little change in mean accuracy. Yet choosing among these answers does not help. Keeping the answer that the four same-meaning wordings agree on most changes mIoU by $-0.5$ to $+1.2$, although the best of the four, picked with the reference, is usually 3 to 6 points higher.

\finding{Moving the event or rewording the query changes the answer.}{Models find the same event less well when it comes later in the video and change many answers when a phrase without meaning is added, and without the video they fall back on fixed habits.}

\subsection{Error composition}
\label{sec:app-error-composition}

A low-overlap prediction can fail in two ways, landing in the wrong part of the video or in the right part with mistimed edges. The preceding analysis groups predictions by interval shape alone. Here, we separate the two by splitting overlap into two ranges, then finding predictions that match another query's reference in the same video. We use the same TimeLens-8B \citep{Zhang_2026_CVPR} model and full test sets as the preceding bias analysis.

Each prediction takes the first category it fits. We first identify intervals with tIoU of at least 0.5, then those between 0.3 and 0.5. Among the remaining predictions, an \emph{other-event match} reaches tIoU 0.5 with another query's reference in the same video, where the two references overlap by less than 0.5. We then split the rest into predictions that contain the reference, lie inside it, overlap it partly, or are disjoint. All evaluated predictions have positive duration. This order makes the categories exclusive: an interval assigned to another event never counts again as a geometric error.

\begin{table*}[t]
\centering
\small
\setlength{\tabcolsep}{7pt}
\begin{tabular}{lrrrrrr}
\toprule
& \multicolumn{2}{c}{Charades} & \multicolumn{2}{c}{ActivityNet} & \multicolumn{2}{c}{QVHighlights} \\
\cmidrule(lr){2-3}\cmidrule(lr){4-5}\cmidrule(lr){6-7}
Category & Share & Shortfall & Share & Shortfall & Share & Shortfall \\
\midrule
$I_i\geq0.5$ & 63.0 & 15.35 & 57.8 & 10.98 & 71.6 & 11.19 \\
$0.3\leq I_i<0.5$ & 13.7 & 8.67 & 10.6 & 6.66 & 8.6 & 5.32 \\
Other-event match & 4.8 & 4.42 & 4.1 & 3.92 & 0.0 & 0.00 \\
Prediction contains reference & 5.3 & 4.25 & 4.9 & 4.03 & 3.2 & 2.68 \\
Prediction within reference & 0.9 & 0.70 & 3.5 & 2.95 & 5.3 & 4.48 \\
Partial overlap & 5.4 & 4.37 & 3.7 & 3.07 & 2.5 & 2.12 \\
No overlap & 6.8 & 6.84 & 15.5 & 15.47 & 8.8 & 8.76 \\
\midrule
Total & 100.0 & 44.61 & 100.0 & 47.09 & 100.0 & 34.54 \\
\bottomrule
\end{tabular}
\caption{\textbf{Frequency and overlap shortfall by error category.} Greedy predictions on the full Charades (3{,}363 queries), ActivityNet (4{,}500), and QVHighlights (1{,}541) test sets. Share is the percent of queries, and shortfall is each category's part of $100-\mathrm{mIoU}$, in points. Categories follow the priority in the text. Black-video agreement is measured separately and does not affect this split. Sums may differ slightly because of rounding.}
\label{tab:error-composition}
\end{table*}

Three patterns emerge in \Cref{tab:error-composition}. (1) Predictions with tIoU of at least 0.3 still account for 24.03 points on Charades, 17.64 on ActivityNet, and 16.51 on QVHighlights \citep{NEURIPS2021_62e09734}. Because tIoU is a ratio of lengths, this does not imply small endpoint errors in seconds. (2) Disjoint predictions add a further 15.47 points on ActivityNet, more than either overlap range alone. (3) Other-event matches, where the prediction picks another annotated event in the same video, account for 4.42 points on Charades and 3.92 on ActivityNet.

The shortfall counts observed errors. Each query falls in one category, so the contributions sum to $100-\mathrm{mIoU}$. They do not estimate what a fix could gain, since fixing needs evidence that separates the reference from plausible alternatives. The same holds for the reference-conditioned corrections above.

\paragraph{Error frequency across event durations.}
A pooled share can hide errors that cluster at some lengths. We therefore split geometric errors by reference duration (\cref{tab:error-duration}). Disjoint predictions concentrate among short events, at 24.8\% of ActivityNet events under five seconds against 1.7\% of events lasting at least forty seconds. Containment errors show opposite patterns at the two extremes. Predictions often extend past short references, while predictions entirely inside long references become more common. In the longest group, the latter reaches 17.8\% on ActivityNet and 21.2\% on QVHighlights. These counts support the duration analysis of mean predicted lengths and show how often severe coverage errors occur. The rates use the category priority of \cref{tab:error-composition}, so they exclude intervals already assigned to an overlap range or another event.

\begin{table*}[t]
\centering
\small
\setlength{\tabcolsep}{9pt}
\begin{tabular}{llrrrr}
\toprule
Benchmark & Duration (s) & Queries & No overlap & Contains reference & Within reference \\
\midrule
Charades & $[0,5)$ & 2{,}064 & 10.1 & 8.4 & 0.0 \\
 & $[5,10)$ & 756 & 2.6 & 0.8 & 0.3 \\
 & $[10,20)$ & 400 & 0.5 & 0.0 & 4.5 \\
 & $[20,40)$ & 142 & 0.0 & 0.0 & 7.0 \\
 & $[40,\infty)$ & 1 & 0.0 & 0.0 & 0.0 \\
\midrule
ActivityNet & $[0,5)$ & 1{,}861 & 24.8 & 9.4 & 0.0 \\
 & $[5,10)$ & 861 & 14.2 & 2.6 & 0.1 \\
 & $[10,20)$ & 600 & 11.2 & 2.5 & 1.2 \\
 & $[20,40)$ & 463 & 7.3 & 1.5 & 5.0 \\
 & $[40,\infty)$ & 715 & 1.7 & 0.1 & 17.8 \\
\midrule
QVHighlights & $[0,5)$ & 360 & 15.6 & 12.2 & 0.0 \\
 & $[5,10)$ & 207 & 11.6 & 1.0 & 0.0 \\
 & $[10,20)$ & 326 & 8.9 & 0.6 & 1.2 \\
 & $[20,40)$ & 303 & 4.6 & 0.7 & 1.7 \\
 & $[40,\infty)$ & 345 & 3.5 & 0.0 & 21.2 \\
\bottomrule
\end{tabular}
\caption{\textbf{Geometric error frequencies by event duration.} Percentages are shares of each duration group's queries, using the full test predictions of \cref{tab:error-composition}. The three columns are selected categories from that split and need not sum to 100. Charades has only one query in the last duration group, so that row supports no general conclusion about long events.}
\label{tab:error-duration}
\end{table*}

\paragraph{Agreement with black video.}
A black-video control tests whether a prediction depends on the video at all. On the full Charades test set, 197 predictions (5.86\%) stay within one second of the black-video prediction at both endpoints. Of these, 34 have tIoU below 0.3. Assigning other-event matches first leaves 28 queries (0.83\% of the test set) whose low-overlap prediction agrees with this control. Disagreement with it shows sensitivity to the frames, not proof that the model used the right visual evidence.

\section{How Much Do Frame Rate and Query Positioning Matter?}
\label{sec:app-input}

\begin{figure*}[t]
\centering
\includegraphics[width=\textwidth]{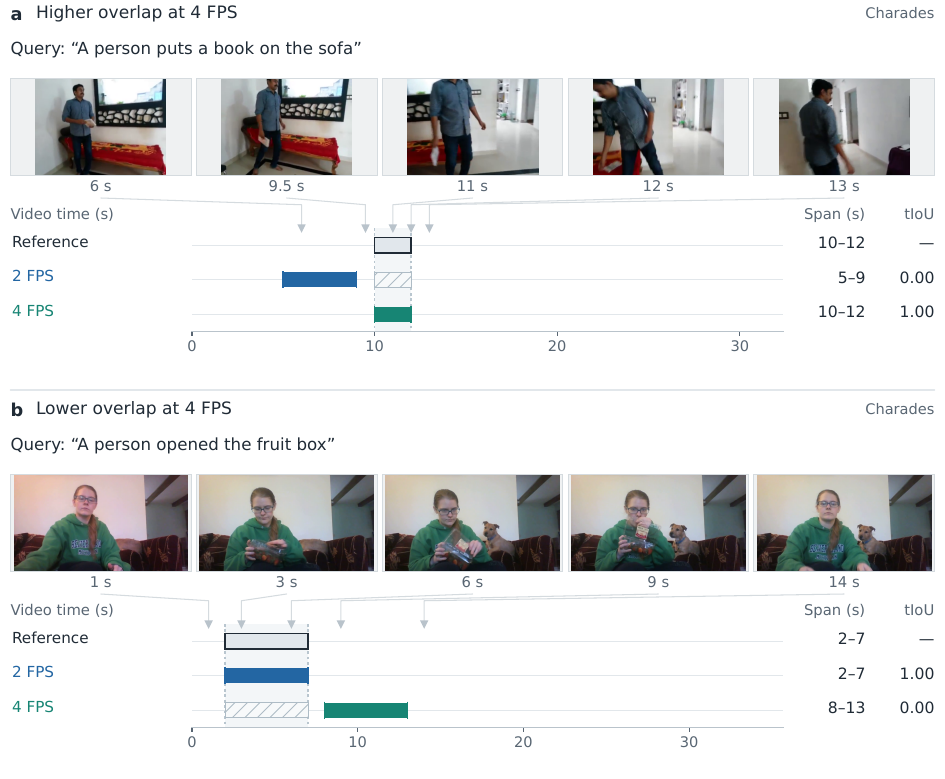}
\caption{\textbf{Denser frames can help or hurt one prediction.} Two selected \chartl{} test queries from the query--video model at 2 and 4 FPS with a fixed token budget. In (a), 4 FPS finds the annotated book-placement interval. In (b), it moves an initially correct fruit-box prediction later. Across all 3{,}363 queries, overlap rises for 976, falls for 656, and is unchanged for 1{,}731, while mIoU rises from 55.38 to 58.02. Thumbnails show selected frames with timestamps, not the full input grid. Bars show linear time, with tIoU on a 0--1 scale. Hatching marks reference coverage outside the prediction.}
\label{fig:qual-fps}
\end{figure*}

\begin{table*}[t]
\centering
\footnotesize
\renewcommand{\arraystretch}{0.95}
\setlength{\tabcolsep}{5.5pt}
\begin{adjustbox}{max width=\textwidth}
\begin{tabular}{@{}ll l r r @{\hspace{10pt}} r r r r@{}}
\toprule
& \multicolumn{2}{c}{\textbf{Prompt order}} & \multicolumn{2}{c}{\textbf{Video budget}} & \multicolumn{4}{c}{\textbf{\chartl}} \\
\cmidrule(lr){2-3}\cmidrule(lr){4-5}\cmidrule(lr){6-9}
\textbf{Model} & train & test & FPS & tokens & mIoU & R1@0.3 & R1@0.5 & R1@0.7 \\
\midrule
Qwen3-VL-32B & \na & video, query & 2  & 14{,}336 & 50.17 & 72.61 & 54.42 & 29.11 \\
\tlsft{} & video, query & video, query & 2  & 14{,}336 & 53.69 & 75.62 & 62.30 & 33.36 \\
\tlsft{} & video, query & query, video & 2  & 14{,}336 & 48.52 & 67.74 & 54.77 & 29.11 \\
\tlrepro{} & video, query & video, query & 2  & 14{,}336 & 55.21 & 76.45 & 62.38 & 35.59 \\
\oursft{} & query, video & query, video & 2  & 14{,}336 & 55.38 & 77.73 & 63.81 & 35.06 \\
\oursft{} & query, video, query & video, query & 2  & 14{,}336 & 52.52 & 75.20 & 60.63 & 31.01 \\
\oursft{} & query, video, query & query, video, query & 2  & 14{,}336 & 55.29 & 78.17 & 64.14 & 34.52 \\
\oursft{} & query, video, query & query, video, query & 2  & 28{,}672 & 55.56 & 78.74 & 64.38 & 34.73 \\
\midrule
\tlrepro{} & video, query & video, query & 4  & 14{,}336 & 57.61 & 78.98 & 66.04 & 37.97 \\
\tlrepro{} & video, query & video, query & 4  & 28{,}672 & 57.94 & 79.16 & 66.87 & \textbf{38.27} \\
\oursft{} & query, video & query, video & 4  & 14{,}336 & 58.02 & 79.81 & 67.86 & 37.88 \\
\oursft{} & query, video, query & query, video, query & 4  & 28{,}672 & \textbf{58.64} & \textbf{81.39} & \textbf{68.78} & 38.03 \\
\bottomrule
\end{tabular}
\end{adjustbox}
\caption{\textbf{Frame rate, token budget, and prompt order.} Greedy mIoU and Recall@1 on all 3{,}363 \chartl{} test queries. Qwen3-VL-32B is the base model and \tlsft{} the released SFT model. \tlrepro{} applies its GRPO stage, and \oursft{} trains both stages with the listed prompt order. Our fine-tuning always reads 2 FPS. Rows sharing a model, prompt, and budget isolate the frame rate. A quadrupled token budget gave 55.59 at 2 FPS and 58.57 at 4 FPS. These two runs do not share one model and prompt, so they give context, not a controlled comparison. Our highest Charades score is 58.64.}
\label{tab:input}
\end{table*}

On Charades, denser frames help more than extra tokens, and the test-time query position should match training. \Cref{tab:input} extends \cref{tab:inputmain} with the model, prompt orders in training and testing, frame rate, and video-token budget. We use greedy decoding on the same 3{,}363 Charades test queries, and our grounding fine-tuning never exceeds 2 FPS. The token budget caps only the visual input. At a fixed rate, a larger budget gives more tokens per frame, while a higher rate samples more frames within the budget.

We first vary the test frame rate, holding the model, prompt order, and token budget fixed. For \tlrepro{} with video--query order and 14{,}336 tokens, moving from 2 to 4 FPS raises mIoU from 55.21 to 57.61 and Recall@1 at 0.7 from 35.59 to 37.97. The separately trained query--video model rises from 55.38 to 58.02, though neither model was trained at 4 FPS. Doubling the token budget helps less, adding 0.33 mIoU for \tlrepro{} at 4 FPS and 0.27 for QVQ at 2 FPS. Denser sampling thus improves mIoU under these budgets, but we cannot tell which visual features cause the gain.

\paragraph{Higher frame rates and larger budgets.}
We extend the sweep for \tlrepro{} with video--query order on all 3{,}363 Charades queries. At 2 FPS, doubling or quadrupling the budget to 28{,}672 or 57{,}344 tokens leaves mIoU at 55.25 and 55.24, against 55.21. At 14{,}336 tokens, 6 and 8 FPS reach 57.01 and 56.75, below the 57.61 of 4 FPS, as each frame gets fewer tokens. At 28{,}672 tokens, 4, 6, and 8 FPS reach 57.94, 58.15, and 57.62. Doubling the budget thus helps little at 2 or 4 FPS but adds 1.14 at 6 FPS and 0.87 at 8 FPS, where each frame otherwise gets few tokens. Denser sampling helps up to about 4 to 6 FPS, after which the loss of detail per frame offsets it.

\paragraph{Frame rate on TimeLens-7B and other models.}
Denser frames do not help TimeLens-7B, built on Qwen2.5-VL. At 14{,}336 tokens, moving from 2 to 4 FPS changes the released model by $-0.83$, $-0.33$, and $+0.40$ mIoU on Charades, ActivityNet, and QVHighlights, and our two GRPO runs from it by $-0.47$ to $-1.29$. We also test other released models on Charades at both rates, but three of them give no usable comparison. At 4~FPS, MiMo-VL-7B-RL breaks down, falling from 38.38 to 6.39 mIoU with a median predicted end of 2 seconds against 12 at 2~FPS. VideoChat-Flash-7B returns the same answer at both rates for 96\% of questions, 40.47 against 40.53 mIoU, so its frame sampling may not follow the requested rate. LLaVA-OneVision-1.5-8B reads at most 64 frames, so on most Charades videos both rates give nearly the same frames, and its mIoU moves only from 15.44 to 15.28. InternVL3.5-38B gives a usable comparison. Its frame cap, 64 at 2~FPS and 128 at 4~FPS, is reached by the same 32\% of Charades videos at both rates, so it reads 57 and 113 frames on average. Its answer changes for 96\% of questions. Because each frame is a separate timestamped image with a fixed number of tokens, 4~FPS doubles the visual input rather than splitting a fixed budget over more frames. With this larger input, the model falls from 41.28 to 37.03 mIoU ($-4.25$, [$-5.05$, $-3.45$]), losing on every event length below 20 seconds. The frame-rate gain is therefore established only for the Qwen3-VL models we test.

\paragraph{Frames actually read.} The model reads at most a fixed number of frames, and this frame cap grows with the token budget, from 448 frames at 14{,}336 tokens to 896 at 28{,}672. A long video can reach the cap, so the requested, or nominal, frame rate is not always the one the model reads. On Charades, whose median video lasts 31 seconds, no setting reaches the cap. On ActivityNet and QVHighlights, 4~FPS with 14{,}336 tokens reaches it for 60\% and 100\% of videos, which lowers the mean rate to 3.19 and 2.99~FPS with about 37 and 32 visual tokens per frame. With 28{,}672 tokens, 4~FPS is read in full for 92\% of ActivityNet and all QVHighlights videos, so our combined configuration reads close to its nominal rate. The comparison of frame rate and token budget in \cref{sec:input} uses Charades, where every setting reads its nominal rate.

\paragraph{Frame rate and token budget on longer videos.}
On the longer ActivityNet videos, the order found on Charades reverses, and a larger budget helps more than denser frames. We repeat the comparison for \tlrepro{} on all ActivityNet and QVHighlights queries, whose median videos last 141 and 150 seconds. At 2~FPS on ActivityNet, doubling the budget to 28{,}672 tokens raises mIoU from 52.77 to 54.30 ($+1.53$, [1.01, 2.06]), while moving to 4~FPS at 14{,}336 tokens, where most videos reach the frame cap, gives 52.98 ($+0.21$, [$-0.40$, 0.84]). At 28{,}672 tokens, where few videos reach the cap, 4~FPS adds 0.47 over 2~FPS ([$-0.21$, 1.13]). At 4~FPS, a budget of 57{,}344 tokens reaches 55.62, which is 0.85 above the score at 28{,}672 tokens ([0.32, 1.40]). QVHighlights barely moves. It scores 65.32 at the default setting, 65.79 with the doubled budget, 65.14 at 4~FPS, 65.82 with both, and 65.93 at 4~FPS with 57{,}344 tokens, and every paired interval includes zero. One possible reason for the reversal is that a longer video spreads the budget over more frames. The median ActivityNet video leaves about 51 tokens per frame at the default setting, so extra tokens restore detail in each frame, while extra frames reduce it further. How the model should spend its tokens thus depends on the videos. Denser frames help on the half-minute Charades videos, and a larger budget helps on the longer ActivityNet videos.

\paragraph{Choosing the frame rate without test questions.}
Our combined configuration uses 4~FPS and 28{,}672 tokens, a setting first chosen on test results. We therefore repeat the choice on the development sample of 1{,}000 TimeLens-100K questions whose videos do not appear in the test sets (\cref{sec:app-data}), over 2, 4, 6, and 8~FPS and budgets of 14{,}336 and 28{,}672 tokens. Both the grounding baseline and the model trained on more long events score highest at 4~FPS with 28{,}672 tokens, 60.60 and 59.99 mIoU, against 58.71 and 58.13 at the default 2~FPS with 14{,}336 tokens. Rates from 4 to 8~FPS stay within 0.6 of each other at either budget. Held-out questions thus select the same setting as \cref{sec:compare}.

Each model learns to read the query where it appeared in training. We hold the model, frame rate, and budget fixed, so each drop below comes only from a train-test mismatch in query position. Putting the query first lowers \tlsft{} from 53.69 to 48.52 mIoU, and dropping the leading query lowers the QVQ-trained model from 55.29 to 52.52.

At 2 FPS and the same budget, query--video training of both stages gives 55.38 mIoU and QVQ gives 55.29, so repeating the query shows no clear advantage here. Our best score, 58.64, uses QVQ at 4 FPS with 28{,}672 tokens. It is 0.70 above video--query at the same rate and budget, but the models were trained separately. Its gain over the default baseline mixes changes in frame rate, budget, query position, and training, so query repetition alone cannot explain it.

\begin{figure}[t]
\centering
\includegraphics[width=\columnwidth]{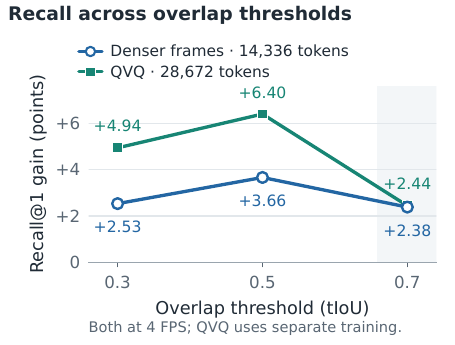}
\caption{\textbf{Recall gains at different overlap thresholds.} Changes over the default grounding baseline on all Charades test queries. The 4 FPS baseline keeps its model and 14{,}336-token budget. The QVQ setting adds separate training and 28{,}672 tokens to 4 FPS. Its extra gains come mainly at the lower thresholds, with little change at 0.7 (shaded region). Values are from \cref{tab:input}.}
\label{fig:recall}
\end{figure}

We split these gains by overlap threshold (\cref{fig:recall}). At a fixed budget, 4 FPS lifts the default baseline's Recall@1 by 2.53, 3.66, and 2.38 points at thresholds 0.3, 0.5, and 0.7. The best QVQ setting adds a further 2.41 and 2.74 points at the lower thresholds but only 0.06 at 0.7. It also changes the model and doubles the budget, so we attribute these extra gains to the combined setting. A gain at low thresholds means more answers land on the event, while a gain at 0.7 needs precise boundaries, so this setting helps find the event more than sharpen its boundaries.

\finding{On Charades, in our main model family, denser frames help more than extra tokens.}{Prompt order at test time should also match the order used in training.}

\section{How Much Do Test-Time Methods Help?}
\label{sec:app-inference}

\subsection{Screening protocol and candidate pools}

We study test-time methods that try to improve the timestamps of a fixed grounding model. They start from one observation. Greedy decoding picks the most probable token at each step, but this does not mean the full answer has the highest probability or the highest expected overlap. We group the methods by what they change: the rule for picking among existing candidates, an extra pass that verifies, refines, or re-grounds an answer, or the visual input and prompt. All three keep the generator frozen. Learned rerankers and hidden-state probes also leave the grounding model unchanged, but need labeled training candidates to fit a separate scorer.

Exploratory comparisons use 300 \chartl{} queries drawn by shuffling the test annotations with seed~0. Since we reuse them to pick methods, they are a development subset of the test split. The screening model scores 57.19 mIoU here and differs from the model behind the 55.21 full-test baseline. For a fair comparison, each method is paired with greedy decoding from its own model on the same queries. The full test set of 3{,}363 queries includes this subset.

Unless a method changes the input, the query follows the video at 2~FPS and 14{,}336 visual tokens. We draw 16 answers at temperature~1 and keep the greedy answer separately. Some comparisons use 64 samples or other sampling settings. Reference intervals are used only for evaluation and as reranker training targets, never in candidate generation or test-time scoring. The family maxima in \cref{tab:decode-families} are the best screened choice in each family, not ten methods chosen independently of these queries.

In the Qwen-based full-test candidate pools, greedy and sampled answers see the same preprocessed video and query. Sampling uses the full token distribution, with no top-$k$ or nucleus cutoff. We parse the first valid interval from plain answers and the last one when reasoning precedes the answer. A valid interval ends strictly after it starts, and an answer without one gets zero overlap. We keep candidate text, parsed boundaries, and sequence log-probabilities, so all scoring rules see the same answers.

\subsection{Agreement and likelihood scores}

Agreement scores rest on a simple idea: an interval that most samples agree with may be more reliable than the greedy one. They can help only if samples from one model disagree in ways that track overlap. Let $\mathcal{S}=\{s_1,\ldots,s_K\}$ be the multiset of sampled intervals, with repeats, and $g$ the greedy interval. For a candidate $c$, agreement is
\[
 A(c;\mathcal{S})=\frac{1}{K}\sum_{j=1}^{K}\operatorname{tIoU}(c,s_j).
\]
Minimum Bayes risk (MBR) decoding maximizes this score, minimizing the average loss $1-\operatorname{tIoU}$. Candidates are the samples, the samples plus $g$, and intervals pairing sampled starts and ends. Adding $g$ to the voting multiset gives it one vote. We also pick the largest overlapping cluster, vote for repeated intervals, or take the median of each endpoint, all without new frames.

For likelihood-based selection, we teacher-force each candidate's timestamp string after the video and query. For string $o(c)$, the sequence score is
\[
 \ell(c)=\sum_{t=1}^{|o(c)|}\log p_\theta(o_t(c)\mid v,q,o_{<t}(c)).
\]
We test selection by $\ell(c)$, four-beam search, and scoring valid intervals on a one-second grid. Grid likelihoods give normalized weights
\[
 w_T(c)=\frac{\exp(\ell(c)/T)}{\sum_{u\in\mathcal{G}}\exp(\ell(u)/T)},
\]
where $\mathcal{G}$ holds the scored intervals. Tempered MBR maximizes $\sum_{c\in\mathcal{G}}w_T(c)\operatorname{tIoU}(u,c)$ over candidates $u$, with a weighting temperature separate from sampling. The best screened setting, $T=2$, reaches 58.07. We also test endpoint means, medians, and modes from this grid.

\begin{figure*}[!t]
\centering
\includegraphics[width=\textwidth]{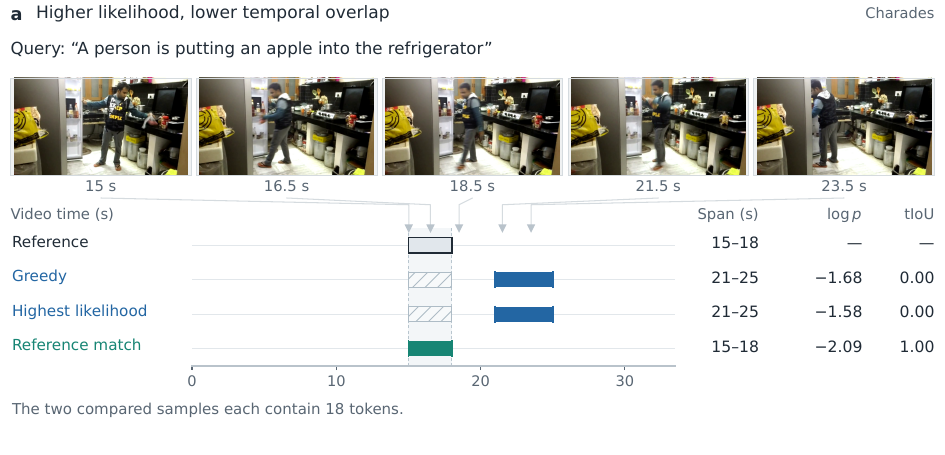}
\caption{\textbf{Likelihood can prefer a misplaced interval.} A selected \chartl{} test query from a sixteen-sample pool of the 8B grounding model. One sample matches the reference exactly, but the highest likelihood goes to an interval with zero overlap. Both strings have eighteen tokens, with log likelihoods $-1.58$ (preferred) and $-2.09$ (match). We identify the match with the annotation, only for this diagnostic illustration. Greedy decoding also returns the misplaced interval. Hatching marks reference coverage outside the prediction.}
\label{fig:qual-likelihood}
\end{figure*}

Likelihood scoring continues from the cached Qwen3-VL prompt with explicit cache positions. Picking the most likely candidate reaches 57.01 mIoU, and beam search reaches 56.82. We also contrast final-layer with intermediate-layer probabilities, or the grounding model with its base model. Neither helps substantially on the 300-query subset. \Cref{fig:qual-likelihood} shows a sampled interval whose higher likelihood does not bring higher overlap. Sequence likelihood alone therefore does not pick higher-overlap candidates on this subset.

\subsection{Verification, refinement, and additional predictors}

Can the model verify or refine a proposed interval? Whole-video verification ranks candidates by the probability of a yes answer, given the interval, video, and query. We compare two verification prompts, their mix, and verification-weighted MBR. Another variant checks the start and end separately. Pairwise verification compares the six highest-MBR candidates in both orders and pools the votes, while listwise verification shows them all at once. Finally, self-refinement shows the greedy answer and asks for a revised one, reaching 57.23 mIoU against 57.19 for the original answer.

We then ask whether zooming into the predicted event refines its boundaries. We widen each of the six most agreed-upon intervals by two seconds per side and show that clip at 2~FPS. The model verifies the clip or predicts new boundaries inside it. We compare picking a zoom answer directly with MBR over zoom answers alone or together with the original ones. The combined pool reaches 56.70 mIoU, below greedy decoding on this subset, although a similar rule helps on the full test set (\cref{sec:app-full-families}).

\paragraph{Zoom-in re-grounding around the first answer.}
A simpler form of this idea helps on ActivityNet. The main text leads with the crop size chosen outside the test sets, and we describe the wider crop first here, since our further analyses use it. We decode greedily, cut the video to the predicted interval widened by four times its length on each side with a six-second minimum, and decode again inside that clip. Both passes use 2 FPS, the same token budget, and original-clock timestamps. The second answer is used as is, with no guard or selection. Each comparison below uses the same run's greedy pass as baseline. With a fixed budget, a shorter clip gets fewer frames and more tokens per frame. The median ActivityNet clip covers 48 seconds of a 141-second video, so frames fall from 280 to 96. The median Charades clip covers 25 seconds of a 31-second video, so frames fall only from 60 to 50.

On the full test sets, re-grounding gives released TimeLens-8B 55.07 against 55.39 for its greedy pass on Charades, 54.87 against 52.91 on ActivityNet, and 65.50 against 65.46 on QVHighlights. Base Qwen3-VL-8B scores 48.81 against 48.32, 48.94 against 46.97, and 61.11 against 59.56. Two of its 4{,}500 ActivityNet questions gave no second answer and are left out. For clips truly shorter than the video, the ActivityNet gains rise to 2.55 and 2.47 and the base model's QVHighlights gain to 2.19. The grounding model's QVHighlights gain stays at 0.05. On the full test set, the paired ActivityNet gain is 1.96 for both models, with 95\% video-level intervals of [1.48, 2.44] and [1.49, 2.42]. We first chose the wider crop on a development sample of 1{,}000 test questions. Removing those questions leaves the ActivityNet gain at 1.90 and 1.98 for the two models, and the gain pooled over the three test sets at 0.77 and 1.30, against 0.83 and 1.37 with them. We also repeated the choice on a separate development split, 1{,}000 TimeLens-100K questions whose videos do not appear in the test sets, over crop sizes from 0 to 4 times the answer length per side. This split picks 1.0, which on the full test sets changes mIoU by 0.79, 1.77, and $-1.17$ for the grounding model on Charades, ActivityNet, and QVHighlights, and by 1.17, 1.19, and $-0.08$ for the base model. The ActivityNet gain thus holds when no test question sets the crop size, while the QVHighlights change can be negative.

If the clip already covers the whole video, the second pass should change nothing. For the grounding model, the change is 0.00 on Charades and ActivityNet and 0.02 on QVHighlights. The base model still gains 0.29 on Charades there, so part of its small Charades gain reflects new frame sampling rather than a closer view. The two models improve on different questions. On ActivityNet, the grounding model gains 3.84 mIoU on events under five seconds but loses 0.71 on events of 20 to 40 seconds. The base model gains at every length. Running the procedure again on the refined answer leaves ActivityNet at 48.88 and 54.75, so the gain does not stack.

\paragraph{Refining each boundary on a short clip.}
Zoom-in re-grounding does little on Charades because its clip there covers most of the video. A closer view is still possible at the two boundaries, where most of the error sits (\cref{sec:app-boundary}). We keep the greedy answer of the grounding baseline and cut one short clip around its start and another around its end. Each clip reaches half the answer's length to either side of the boundary, at least 2 and at most 30 seconds, and is read at up to 8~FPS with at most 256 frames and the original timestamps. The model answers the grounding question again on each clip, and we keep only the new start from the first clip and only the new end from the second. On all 3{,}363 Charades queries, refining both boundaries raises mIoU from 55.21 to 56.35 ($+1.14$, [0.59, 1.68]). Most of this gain comes from the end, which alone adds 0.86 ([0.44, 1.29]), while the start alone adds 0.18, within noise. On all 4{,}500 ActivityNet queries, refining both boundaries raises mIoU from 52.77 to 54.60 ($+1.83$, [1.42, 2.25]), and here the start and the end help about equally, adding 0.97 and 0.79 alone. On both test sets, the gain lies mainly on short events. For events under five seconds, Charades rises from 45.6 to 46.8 and ActivityNet from 39.1 to 42.5, while ActivityNet events over forty seconds barely change, from 63.9 to 64.3. On all 1{,}541 QVHighlights queries, the same rule gives 65.87 against 65.32 ($+0.55$, [$-0.09$, 1.17]). Events under five seconds again gain, from 49.7 to 52.6, but events of twenty to forty seconds lose 1.49. A short clip at a boundary thus sharpens answers for short events but does not repair the too-short answers of long events. Taking the median start and end of the refined answer, the greedy answer, and the answers on two changed copies of the video (views, described below) gives 55.75 on Charades ($+0.53$, [0.35, 0.72]), less than the refined answer alone.

\paragraph{A second look against one denser pass.}
Boundary refinement takes a second look at the video, but it also reads more frames, so its gain may come from the extra input alone. The greedy pass over the full video reads 60 frames per Charades question and 278 on ActivityNet, and the two boundary clips add 98 and 198 more. We therefore compare the refined answer with a repeated pass and with single passes of the grounding baseline that read more than the greedy pass. On Charades, the refined answer (56.35) beats one pass with twice the tokens (55.25) by 1.10 mIoU ([0.51, 1.69]), one pass on frames sampled a quarter second later (55.31) by 1.04 ([0.36, 1.73]), and the median of the greedy pass and these two (55.47) by 0.89 ([0.32, 1.45]). One pass at 4~FPS within the default budget, however, reaches 57.61, which is 1.26 above the refined answer ([0.56, 1.95]) while reading 120 frames, against 158 for the greedy pass and the boundary clips together. On ActivityNet, one pass with twice the tokens reaches 54.30, and the refined answer at 54.60 is only 0.30 higher ([$-0.34$, 0.91]). One pass at 4~FPS with four times the tokens reaches 55.62, which is 1.02 above the refined answer ([0.30, 1.72]). Boundary refinement thus gains more than repeating the greedy pass on Charades. On each test set, however, one pass with more frames or tokens gains as much or more, at 4~FPS on Charades and with a doubled budget on ActivityNet. The gain suggests that the extra input matters near the predicted boundaries, not that a second look is needed. If the gain comes from the extra input, a first pass that already reads more frames and tokens should leave less for refinement to add. To test this, we apply boundary refinement to the combined configuration of \cref{sec:compare}, the model trained on the length-balanced mix and evaluated at 4~FPS with 28{,}672 tokens. On Charades, refining both boundaries no longer raises mIoU, which changes from 58.15 to 57.68 ($-0.47$, [$-1.03$, 0.07]), against a gain of 1.14 for the grounding baseline at the default setting. On ActivityNet, it raises mIoU from 56.92 to 57.70 ($+0.78$, [0.40, 1.15]), less than half of the gain of 1.83 for the grounding baseline at the default setting. On QVHighlights, it changes mIoU from 69.00 to 68.73 ($-0.27$, [$-0.84$, 0.32]). The gain thus vanishes on Charades, shrinks on ActivityNet, and does not appear on QVHighlights.

Zoom-in re-grounding also takes a second look, and the same comparisons show that it behaves like boundary refinement. On ActivityNet, its crop chosen outside the test sets gains 1.77 for TimeLens-8B and 1.19 for Qwen3-VL-8B, while one pass with twice the tokens gains 1.64 and 0.89, so the crop leads by only 0.13 and 0.30 ([$-0.52$, 0.76] and [$-0.40$, 0.98]). A second full pass on frames sampled a quarter second later gains 0.40 and $-0.29$, so the crop beats it by 1.37 and 1.49 ([0.71, 2.02] and [0.80, 2.15]). For the grounding baseline on ActivityNet, the same shifted second pass gains 0.58, so boundary refinement beats it by 1.25 ([0.61, 1.86]). On ActivityNet, a second look thus beats a second full pass on shifted frames in all three models, but not one pass with more tokens.

The model was never trained to rank its answers, so weak built-in signals need not rule out ranking. We therefore train separate scorers to predict candidate overlap. A gradient-boosted reranker uses frequency, likelihood, rank, duration, position, and agreement features from about 142{,}000 training candidates. Hidden-state probes use 3{,}000 training queries, each with 12 sampled answers and one greedy answer. We teacher-force each answer through the frozen model and pool activations at layers 9, 18, 27, and 36 and five answer positions. We fit group-centred ridge regression, tuned by cross-validation on training groups, and a pairwise-ranking multilayer perceptron. The selected probe reaches 57.49 on the 300-query screen. For the grounding baseline, a probe fit on other test videos gains on the full test set, while one fit on training questions does not (\cref{sec:app-full-families}).

Other models may err on different questions, so we test ensembles of three separately trained GRPO models or other released models. We apply MBR to their greedy answers or pooled samples, or score the original candidates by agreement with another model's samples plus frequency in the original pool. With released TimeLens-8B predictions, the latter rule reaches 58.76, the best in this family. The released model alone reaches 58.48, so that stronger model gives most of the gain over greedy decoding at 57.19. Neither gain holds on the full test set (\cref{sec:app-full-families}). As an external judge, Qwen3-VL-32B-Instruct, verifying or comparing the top six candidates, gives 55.62 with yes-answer scoring.

We also score candidates by frame--query embedding similarity, clip relevance from a separate reranker model, and attention to the candidate interval. To fuse the 17 candidate scores, we compare a standardized sum with a ridge regressor fit by five-fold cross-validation on the screening queries. MBR also pools predictions from different input views, prompts, and models. A pool of about 20 greedy answers and 264 samples per query reaches 58.60 (\cref{tab:decode-families}), and a larger pool drops to 58.39. These comparisons reuse the screening queries, so they cannot test a learned fusion rule independently. On the full test set, the pool stays below 4~FPS greedy decoding alone (\cref{sec:app-full-families}).

The tested candidate scores correlate only moderately with reference overlap. Of 17 signals, agreement with released TimeLens-8B samples gives the highest within-query Spearman correlation, about 0.41. Combining the hidden-state probe, MBR, and answer attention raises it to 0.435. We therefore keep greedy decoding.

\paragraph{Verification and revision on the full test set.}
The screen could not confirm small effects, so we rerun verification and self-refinement on all 3{,}363 Charades queries with the grounding baseline, whose default answer scores 55.21 mIoU. Every rule stays below it. The candidates are the default answer and 16 samples. For each one, the model reads the whole video and the question \emph{Does the event ``\{query\}'' happen from \{start\} to \{end\} seconds in the video? Answer yes or no.}, and we keep the candidate whose yes is most likely against its no. This rule, which the main text calls self-verification, gives 54.24 ($-0.97$, 95\% video-level interval [$-1.61$, $-0.34$]). Averaging its score with that of a second wording, \emph{Is it true that the event ``\{query\}'' happens in \{start\} - \{end\} seconds of the video? Answer yes or no.}, gives 54.31 ($-0.91$, [$-1.58$, $-0.23$]). Checking the start and the end separately over the six most agreed-upon candidates gives 53.62 ($-1.59$, [$-2.25$, $-0.91$]). Pairwise comparisons among these six give 50.96 ($-4.25$), and picking one of them from a lettered list gives 51.66 ($-3.55$), both with intervals far below zero. Showing the model its own answer and asking it to correct the times gives 54.82 ($-0.39$, [$-0.61$, $-0.19$]).

On the other two benchmarks, keeping the candidate with the most confident yes helps. It raises ActivityNet from 52.77 to 54.23 ($+1.47$, [0.85, 2.11]) on all 4{,}500 queries and QVHighlights from 65.32 to 66.46 ($+1.14$, [0.17, 2.10]) on all 1{,}541. The gain depends on event length. Events over forty seconds gain 6.12 and 6.34 mIoU and ActivityNet events under five seconds gain 1.95, while events of ten to twenty seconds lose 1.46 and 2.45. Charades has only one event over forty seconds, so this gain cannot appear there. On these long events the verifier keeps longer answers than greedy decoding, 76.1 against 66.6 seconds on ActivityNet and 67.6 against 60.0 on QVHighlights. The annotated events last 98.1 and 95.8 seconds. On events under five seconds it keeps shorter ones. Verification thus corrects part of the duration bias (\cref{sec:app-support}) rather than finding better answers at every length. The length-balanced mix raises these long events from 63.9 to 75.3 and from 62.4 to 72.6 (\cref{sec:app-strata}), so verification gives more than half of that gain. Showing the model its own answer changes only 169 and 40 answers on these two benchmarks, and mIoU by $+0.07$ and $+0.06$.

Other ways to read the same model's answer help little on Charades. The model also answers on four changed copies, or views, of the video, with frames sampled a quarter second later, twice the visual tokens, mirrored frames, or reversed time with the answer mapped back. The first three stay within 0.4 mIoU of greedy decoding. Taking the median start and the median end over greedy decoding and the four views gives 55.63 ($+0.42$, [0.14, 0.70]). The reversed view alone falls to 35.80, so a mean over views loses 9.27. On ActivityNet and QVHighlights the same median gives 53.96 ($+1.20$, [0.85, 1.56]) and 66.60 ($+1.28$, [0.66, 1.90]). Unlike verification, the gain appears in every event-length group, from 0.7 to 2.0 mIoU. It does not rest on one view, since a median over greedy decoding and any two of the views gains 0.53 to 1.23 on ActivityNet and 0.52 to 1.48 on QVHighlights. With an even number of answers the median averages the two middle ones and gains less, at most 0.37 on ActivityNet and 0.71 on QVHighlights for greedy decoding and three views. The median reads the video five times, so we set it against one pass that reads more. Against the view with twice the visual tokens alone, the median changes mIoU by $-0.36$ ([$-0.79$, 0.09]) on ActivityNet and by $+0.82$ ([0.25, 1.42]) on QVHighlights, so it matches one larger pass on the first and beats it on the second. On Charades, reading the start and end from the likelihoods of all intervals on a one-second grid does not help, as the most likely interval gives 55.15 and the expected start and end give 52.17 ($-3.04$). Taking the median of written answers thus helps slightly on Charades and by about one point on the other two benchmarks, while reading times from the likelihoods hurts.

\subsection{Screened families on the full test set}
\label{sec:app-full-families}

The screen above compares each family on 300 queries, where a difference of about one point is within noise, and uses the screening model, a separately trained GRPO run. On the same 300 questions, greedy decoding of the grounding baseline scores 57.86 against 57.48 for the screening model in our rerun (57.19 in the original screen), while the baseline scores 54.95 on the other 3{,}063 questions. The subset is thus easier than the full test set, and the change of model matters little. We therefore rerun every family on all 3{,}363 Charades queries with the grounding baseline, whose greedy decoding scores 55.21 mIoU (\cref{tab:fullfamilies}). Rules that pick among candidates use the same pool of 16 samples, and zoom and judge rules use its six most agreed-upon answers. The grounding baseline has no training candidates for the probe, so we score each fifth of the test videos with a probe fit on the other four fifths, choosing the layer and the ridge penalty inside those four fifths.

\begin{table}[t]
\centering
\footnotesize
\setlength{\tabcolsep}{3pt}
\begin{adjustbox}{max width=\columnwidth}
\begin{tabular}{@{}lrr@{}}
\toprule
\textbf{Rule} & mIoU & Change [95\% CI] \\
\midrule
Greedy decoding & 55.21 & \\
\addlinespace[2pt]
\multicolumn{3}{@{}l}{\emph{Decoding}} \\
Four-beam search & 55.15 & $-$0.06 [$-$0.38, 0.24] \\
Reasoning before answering & 54.78 & $-$0.43 [$-$0.78, $-$0.08] \\
\addlinespace[2pt]
\multicolumn{3}{@{}l}{\emph{Rewritten queries}} \\
First of three paraphrases & 54.41 & $-$0.80 [$-$1.32, $-$0.28] \\
Agreement over query and paraphrases & 55.04 & $-$0.17 [$-$0.50, 0.15] \\
Median over query and paraphrases & 54.57 & $-$0.64 [$-$0.98, $-$0.29] \\
Detailed rewrite of the query & 32.77 & $-$22.44 [$-$23.49, $-$21.36] \\
Sub-events, first start to last end & 48.72 & $-$6.49 [$-$7.19, $-$5.81] \\
\addlinespace[2pt]
\multicolumn{3}{@{}l}{\emph{Zoom into clips around the six top answers}} \\
Clip yes/no keeps its candidate & 50.99 & $-$4.22 [$-$4.91, $-$3.52] \\
Clip yes/no keeps its clip answer & 55.79 & 0.58 [$-$0.06, 1.21] \\
Answer again in the greedy clip & 55.97 & 0.76 [0.17, 1.33] \\
Agreement over candidates and clip answers & 56.22 & 1.01 [0.49, 1.51] \\
\addlinespace[2pt]
\multicolumn{3}{@{}l}{\emph{External judge, Qwen3-VL-32B-Instruct}} \\
Yes/no, one wording & 54.43 & $-$0.78 [$-$1.39, $-$0.17] \\
Yes/no, two wordings & 54.48 & $-$0.73 [$-$1.37, $-$0.11] \\
Pairwise comparisons & 53.02 & $-$2.19 [$-$2.93, $-$1.46] \\
\addlinespace[2pt]
\multicolumn{3}{@{}l}{\emph{Learned scorer}} \\
Hidden-state probe, fit on other test videos & 56.34 & 1.13 [0.52, 1.74] \\
Simple answer features, same fit & 54.77 & $-$0.44 [$-$0.93, 0.03] \\
\addlinespace[2pt]
\multicolumn{3}{@{}l}{\emph{Ensembles}} \\
TimeLens-8B greedy alone & 55.39 & 0.18 [$-$0.29, 0.64] \\
Three GRPO runs, greedy answers & 55.34 & 0.12 [$-$0.47, 0.71] \\
Three GRPO runs, answers and samples & 55.45 & 0.24 [$-$0.24, 0.71] \\
Own answers scored by TimeLens-8B samples & 55.25 & 0.04 [$-$0.31, 0.37] \\
\addlinespace[2pt]
\multicolumn{3}{@{}l}{\emph{Adding 4 FPS answers}} \\
Greedy decoding at 4 FPS alone & 57.61 & 2.40 [1.73, 3.08] \\
Agreement over 2 and 4 FPS answers & 56.80 & 1.59 [1.11, 2.05] \\
Agreement over all runs, views, and prompts & 56.18 & 0.97 [0.60, 1.33] \\
\bottomrule
\end{tabular}
\end{adjustbox}
\caption{\textbf{Screened test-time families on the full test set.} \tlrepro{} on all 3{,}363 \chartl{} queries at 2 FPS unless a rule adds 4 FPS answers. Changes are against greedy decoding, with 95\% video-level bootstrap intervals. Agreement keeps the answer with the highest mean overlap with the others, and learned scorers are fit with labels of other test videos. The last row pools the greedy answers of every run, view, and rewritten query with the samples of five pools.}
\label{tab:fullfamilies}
\end{table}

Three kinds of rules beat greedy decoding. The first kind zooms in. Each of the six most agreed-upon answers is widened by two seconds per side and shown as a clip at 2~FPS, and the model answers again inside it. Answering again inside the greedy answer's clip adds 0.76 mIoU, and choosing by agreement among the candidates and their clip answers adds 1.01, although a similar rule scored 0.49 below greedy decoding on the screen. Keeping the candidate whose clip gets the most confident yes loses 4.22, so the gain comes from the new answers, not from the model's judgment of the clips.

The second kind is a learned scorer. The hidden-state probe reaches 56.34 mIoU ($+1.13$, [0.52, 1.74]). It learns from labels of other videos in the same test set, so it could also learn the benchmark's length and position habits. The same fit on simple answer features, namely position, length, agreement, frequency, and likelihood, gives 54.77 ($-0.44$, [$-0.93$, 0.03]), so the gain comes from the hidden states rather than from these habits. Query texts also recur across Charades videos, so a probe could be scored on a query text whose label it already saw on another video. We therefore refit the probe on the 2{,}490 questions whose query text appears on one video only, so that the questions used for fitting and for scoring share neither videos nor query texts. It still gains 0.90 ([0.17, 1.61]), reaching 55.60 against 54.71 for greedy decoding on these questions. With labels of other test videos, the hidden states of our grounding baseline thus tell better answers apart, even though its own votes, likelihoods, and yes/no answers do not. To test whether the gain holds without test labels, we also train the probe on 3{,}000 TimeLens-100K questions whose videos do not appear in the test sets, choosing its layer and regularization on those questions, and evaluate it on the full Charades test set. It changes mIoU by $-0.36$ ([$-1.04$, 0.32]), so the gain does not carry over to a probe trained on other data. ActivityNet shows the same pattern. Scoring each fifth of its test videos with a probe fit on the other four fifths gains 2.32 ([1.67, 2.96]) on all 4{,}500 questions, while the probe trained on the TimeLens-100K questions loses 2.45 ([$-3.19$, $-1.71$]). We therefore treat the probe as a diagnostic, not as a method ready for use.

The third kind adds answers read at 4~FPS. Agreement over the 2 and 4~FPS answers gains 1.59, and agreement over all answers from every run, view, and rewritten query gains 0.97, but both stay below greedy decoding at 4~FPS alone, 57.61, so they gain from denser frames rather than from a better choice.

The other families do not beat greedy decoding on Charades. Four-beam search changes mIoU by $-0.06$, and reasoning before answering by $-0.43$. Rewritten queries lose 0.17 to 22.44, most for a detailed rewrite that describes the whole scene rather than the event. Splitting the event into sub-events loses 6.49. Qwen3-VL-32B-Instruct as an external judge loses 0.73 to 2.19. Ensembles give no significant gain. Released TimeLens-8B alone reaches 55.39, three separately trained GRPO runs reach 55.34 with their greedy answers and 55.45 with their samples, and scoring our answers by agreement with TimeLens-8B samples, the rule that led the screen at 58.76 against 57.19, reaches 55.25. The screen thus misled in both directions, since its best ensemble rule gains only 0.04 on the full test set, while a zoom rule like the one it rejected gains 1.01.

We also run beam search and reasoning on the full ActivityNet and QVHighlights test sets. Beam search changes mIoU by $+0.29$ and $+0.34$ ([$-0.01$, 0.59] and [$-0.17$, 0.85]), both within noise. Reasoning changes it by $+0.21$ and $+0.69$ ([$-0.16$, 0.58] and [0.07, 1.32]), so only its QVHighlights gain is above zero. As with verification, reasoning gains on events over forty seconds, by 4.62 and 4.49, and loses on events under twenty seconds.

\paragraph{Hidden-state scorers for released models.} The probe's gain does not carry over to two released models. For TimeLens-8B, a separate scorer uses the same 2{,}490 Charades questions as the refit above, with the greedy answer and eight samples per question, and is fit with five folds over videos. It reads the model's hidden state at layer 20 on the tokens that write each answer's start and end times, together with the interval, the likelihood, agreement among the answers, and features of the video frames. This scorer reaches 54.62 mIoU against 54.84 for greedy decoding, and adding the hidden state to the other inputs changes mIoU by $-0.12$ ([$-0.50$, 0.26]). With labels shuffled within each question it falls to 51.12, so the fit does respond to labels. The best of the nine answers reaches 71.68, so the pool did hold better answers. For TimeLens2-8B on long videos, a ridge scorer on hidden states also fails to beat greedy decoding (\cref{sec:app-tl2long}). A learned corrector does better for TimeLens-8B. It reads only the model's own nine answers and either moves a boundary of the greedy answer by one second or keeps the answer. Fit with five folds over videos on all 3{,}363 Charades questions, it gains 0.53 ([0.29, 0.79]), and its gain still grows with more training data. Like our probe, it is fit with labels of other test videos. The probe, the scorers, and the corrector differ in model, candidate pool, features, and the change they make, so we cannot say which difference explains why some gain and others do not. We therefore read each gain as evidence only about the model it was fit on.

\finding{Most screened families do not survive the full test set.}{Answering again inside clips around the answers helps, learned scorers fit with labels of other test videos give mixed results, and rules that add denser frames stay below the denser frames alone.}

\subsection{Input and decoding variants}

We keep the model fixed and vary the input and the prompt. Video variants use 4~FPS, a doubled budget of 28{,}672 tokens, an offset frame grid, flipped or reversed video, or burned-in timestamps. Prompt variants ask for reasoning, paraphrase or enrich the query, or split the event into subevents. Answers with reasoning are scored on their final timestamp pair.

Reasoning prompts and the doubled token budget match greedy decoding. Memory failures limit both to 241 queries, where they reach 57.98 and 58.04 mIoU against 58.00 for greedy. The 4~FPS variant reaches 58.04 on 300 queries, and burned-in timestamps use 299 queries with greedy at 57.15. These input and candidate-scoring subsets differ from the full-test frame-rate evaluation in \cref{tab:input}.

Burned-in timestamps and RoPE \citep{Su_2024} phase smoothing passed the screen but do not beat greedy decoding on the full Charades test set (\cref{tab:fulltest}). Burned-in timestamps draw elapsed time and a progress bar on each frame and leave the decoder unchanged. RoPE phase smoothing shifts temporal rotary positions for the second half of the attention query heads. We screen shifts of 0.25 and 0.5 at visual or all positions, where zero shift equals greedy decoding. The all-position shift of 0.5 reaches 57.79 on the screen but 54.86 on all 3{,}363 queries. Burned-in timestamps on the grounding baseline give 55.21 mIoU, a paired change of 0.00 ($t=0.00$), although 1{,}073 answers change. An earlier run on the screening model, which excluded video-loading failures, gave 54.86. On ActivityNet and QVHighlights, burned-in timestamps change mIoU by $+0.47$ ([0.02, 0.92]) and $+0.22$ ([$-0.51$, 0.95]), a small gain on the first and a change within noise on the second. \Cref{tab:fullfamilies} likewise checks the top ensemble and fusion entries of \cref{tab:decode-families} on the full test set.

Expected-digit readout sets each boundary to the place-value sum of its digits' expected values, each under the model's conditional distribution at that position. The expectation is local to the decoded answer, not over whole candidate intervals. We also mix it with the greedy prediction. This 300-query result of 51.30 mIoU stays out of the full-test conclusions.

\subsection{Expected-overlap and joint-query decoding}

A gain on the 300-query subset need not hold on the full test set. We therefore run expected-overlap and joint-query decoding on full-test candidate pools and compare each with greedy decoding from the same model. The models include our 8B grounding baseline and Qwen3-VL-4B, 32B, and 30B-A3B. Some larger-model pools hold eight samples per query instead of sixteen. We reuse these pools throughout and generate no new answers.

Expected-overlap decoding is MBR with $A(c;\mathcal{S})$ over the first 4, 8, or up to 16 valid samples. Candidates are sampled intervals, valid pairings of sampled starts and ends, or all integer-second intervals, which we search only on Charades. Other variants add the greedy answer to the voting pool, or switch only if agreement improves by 0.05 or 0.10. Invalid samples are dropped, and greedy decoding is kept if none remains.

Agreement does not reliably pick better answers than greedy decoding. With the greedy answer in the voting pool and candidates from all valid pairings of sampled starts and ends, the 8B grounding baseline loses 0.38, 0.26, and 0.40 mIoU on Charades, ActivityNet, and QVHighlights. The three Qwen3-VL models change by $-2.37$ to $+0.34$, including a gain for Qwen3-VL-4B on QVHighlights. Switching away from the greedy answer only when agreement improves by a margin gives small gains in some other settings. Losses fall mostly on events under five seconds, while wider intervals can help events of 20--40 seconds. We attribute this pattern to interval width, since agreement favors wider intervals. Likelihood does not pick better answers on these pools either. Keeping the answer with the highest sequence likelihood changes the 8B grounding baseline by 0.00, $+0.10$, and $+0.09$ mIoU on Charades, ActivityNet, and QVHighlights, and dividing the log-likelihood by the number of answer tokens gives $+0.05$, $+0.26$, and $+0.26$, all with 95\% video-level intervals that include zero.

Whether expected-overlap selection helps depends on the model. On the 300-question samples of \cref{fig:samples}, selection over the greedy answer and eight samples, weighted by the model's own likelihood, gains 2.54, 2.48, and 4.13 mIoU for MiMo-VL-7B-RL on Charades, ActivityNet, and QVHighlights, with intervals above zero ([0.84, 4.32], [0.92, 4.14], and [2.00, 6.36]). Without the likelihood weights it still gains 3.14 on QVHighlights. For TimeLens-8B, the same rule gains 0.85 on a 300-question Charades sample but only 0.12 on all 3{,}363 questions ([$-0.22$, 0.46]), so small samples can mislead. For MiMo-VL-7B-RL, the greedy answer often lies away from where most of its samples agree, and much of its gap comes from answers at the wrong place, while for TimeLens-8B most of the gap is a one-second correction (\cref{fig:radial}).

Different questions about one video usually describe different events, yet the bias analysis found that their answers often overlap. Joint-query decoding therefore penalizes strongly overlapping answers to different queries about one video. Let $n_i(c)$ count interval $c$ in query $i$'s sampled pool, plus one for the greedy answer. We maximize
\[
 \sum_i\log n_i(c_i)
 -\lambda\sum_{i<j}\mathbf{1}\{\operatorname{tIoU}(c_i,c_j)\geq\tau\}.
\]
by coordinate ascent from greedy, for at most five passes. Candidates must occur at least twice or four times, except the greedy interval. We sweep $\lambda\in\{0.5,1,2,5\}$ and $\tau\in\{0.5,0.7\}$ on Charades and ActivityNet. Even the best setting, chosen with test labels, changes mIoU by only $-0.13$ to $+0.15$ across models, an optimistic diagnostic rather than held-out performance. Overlap cannot tell which answer should change, and distinct queries can describe overlapping events.

Before joint decoding, we group queries by source video. A video with one evaluated query keeps its greedy prediction, as there is no overlap to penalize. Otherwise, coordinate ascent updates one answer at a time with the others fixed, and stops early once a full pass changes nothing. The objective rewards frequent candidates and penalizes overlap with other queries' answers, but imposes no order on the events.

\subsection{Selection by dependence on frame order}

An answer that ignores frame order may reflect a prior over plausible spans rather than the evidence. We test whether dependence on frame order picks out higher-overlap intervals. Candidates are the greedy answer and nine contrastive variants (black video, shuffled frames, or an empty query at strength 0.5 or 1, combined contrasts, or numerical-token correction). Each distinct answer string is scored once. For candidate $o$, we teacher-force it under the original video $v$ and shuffled video $\tilde v$, keeping the query and temporal input format:
\[
 S_\lambda(o)=\log p_\theta(o\mid v,q)
 -\lambda\log p_\theta(o\mid\tilde v,q),
\]
Each log-probability sums over all answer tokens, including end-of-sequence. We replace the greedy answer $g$ only when $S_\lambda(o)-S_\lambda(g)>m$. Settings are chosen on 1{,}000 queries (345 Charades, 490 ActivityNet, 165 QVHighlights), then $(\lambda,m)=(1,2)$ is fixed for a second sample. Evaluation queries are disjoint from selection queries, though some Charades and ActivityNet source videos are shared.

Frame-order selection improves both evaluation subsets for base Qwen3-VL-4B. Charades rises from 46.49 to 48.39 mIoU on 367 queries, a gain of 1.90 (paired standard error 0.75). ActivityNet rises from 51.40 to 53.29 on 474 queries, a gain of 1.89 (standard error 0.66). This second sample has no QVHighlights evaluation. With only the greedy answer and the combined black-video and shuffled-video contrast, the gains are 1.86 and 1.59. The same two-answer rule and parameters lower TimeLens-8B from 55.39 to 54.95 on all 3{,}363 Charades queries. It helps the tested base model but not this grounding model, so we keep greedy decoding.

For the shuffled-video likelihood, one fixed random permutation reorders the already sampled frames, and the temporal metadata stays unchanged. The frames and prompt are kept, but visual content no longer matches its position in time.

\subsection{ActivityNet and attention-based re-grounding}

Results on one benchmark need not transfer, so we also test on ActivityNet (\cref{tab:decode-activitynet}). MBR over 16 samples for each of 600 queries reaches 52.79 mIoU against a matched greedy control of 53.28. A separate verification run takes up to eight candidates for 240 queries with reference events of at least ten seconds and reaches 56.73, against 56.82 for greedy. The table's 57.7 is the 84-query stratum with events of at least 40 seconds, where greedy reaches 51.44. Neither this stratum nor the 240-query score compares directly with the 600-query result, but the full-test run in \cref{sec:app-inference} also gains on events over forty seconds.

Attention from the query to the frames may show where the model looks even when its written answer is wrong, and re-grounding inside the most attended region could then correct it. We reimplement the attention-readout re-grounding method of MLLMs Know When Before Speaking \citep{du2026mllmsknowspeakingrevealing}, which reports gains of 0.3 mIoU on Charades and 0.4 on QVHighlights for TimeLens-8B on the same re-annotated test sets. No code was released. We run it with released TimeLens-8B on all 3{,}363 Charades and 1{,}541 QVHighlights queries, where our greedy scores match the paper's baseline, 55.39 against 55.2 and 65.46 against 65.4. It reads the prompt-processing heads $(15,8)$, $(18,22)$, $(15,0)$, $(15,2)$, and $(17,24)$, indexed as (layer, head). Query-token attention is averaged over each frame's visual tokens and then over query tokens, weighted by $\exp(-H/0.5)$ for frame-attention entropy $H$. We Gaussian-smooth frame curves with $\sigma=2$. For normalized real- and blank-video curves $a_h$ and $b_h$, the debiased curve averages $[a_h\log(a_h/b_h)]_+$ over heads.

Candidate regions are frames above 0.2 times the peak, widened by three seconds on Charades or five on QVHighlights. The connected region with the highest total grows by 10\% or 15\%, respectively. A second grounding pass hides visual tokens outside it but keeps token positions. We skip it when numerical answer tokens reach a geometric mean probability of 0.8, or the first answer covers the attention peak.

The paper leaves four steps unspecified, so we run every combination. All 24 settings stay below greedy decoding. They cross three query-token definitions, two blank-video constructions, pooling before or after frame normalization, and whether decimal points count toward confidence. The best reaches 54.67 and 63.83 on Charades and QVHighlights, below greedy's 55.39 and 65.46, and the initial one 51.90 and 61.29.

\begin{table}[t]
\centering
\footnotesize
\renewcommand{\arraystretch}{1.05}
\setlength{\tabcolsep}{4pt}
\begin{adjustbox}{max width=\linewidth}
\begin{tabular}{@{}lr@{}}
\toprule
\textbf{Method} & mIoU \\
\midrule
\multicolumn{2}{@{}l}{\emph{600 test-query pools; greedy reference 53.28}} \\
Minimum Bayes risk over samples & 52.79 \\
\midrule
\multicolumn{2}{@{}l}{\emph{240 long-event queries only}} \\
Whole-video self-verification & 57.7 \\
\bottomrule
\end{tabular}
\end{adjustbox}
\caption{\textbf{Selection and verification on ActivityNet subsets.} \tlrepro{} at 2 FPS without retraining. The upper block uses \anettl{} test pools of 16 samples per query, where minimum Bayes risk stays below the greedy reference. The lower block, from 240 long-event queries, scores the 84 with events of at least 40 seconds, where greedy reaches 51.44. It does not compare directly with the 53.28 reference on 600 queries.}
\label{tab:decode-activitynet}
\end{table}

\begin{table*}[t]
\centering
\footnotesize
\renewcommand{\arraystretch}{1.05}
\setlength{\tabcolsep}{4.5pt}
\begin{adjustbox}{max width=\textwidth}
\begin{tabular}{@{}llr@{}}
\toprule
\textbf{Family} & \textbf{Best rule in the family} & mIoU \\
\midrule
\multicolumn{3}{@{}l}{\emph{\chartl{}, 300 queries, greedy decoding at 57.19}} \\
Selection among samples & minimum Bayes risk with greedy in the pool & 57.29 \\
Likelihood-based decoding & tempered minimum Bayes risk, $T{=}2$ & 58.07 \\
Verification and refinement & self-refinement & 57.23 \\
Zoom-in re-grounding & minimum Bayes risk over pool and zoom answers & 56.70 \\
Priors and learned rerankers & hidden-state probe, ridge & 57.49 \\
Model ensembles & agreement with the released TimeLens-8B & 58.76 \\
External judges & Qwen3-VL-32B-Instruct as judge & 55.62 \\
Input views and augmentation & 4 FPS, or double pixel budget & 58.04 \\
Prompts & chain of thought & 57.98 \\
Signal fusion & minimum Bayes risk over all candidates & 58.60 \\
\bottomrule
\end{tabular}
\end{adjustbox}
\caption{\textbf{Best rule in each test-time family on the Charades subset.} \tlrepro{} on 300 \chartl{} queries, without retraining and at 2 FPS unless the rule changes the input rate. Greedy decoding scores 57.19 mIoU, or 58.00 on the 241 queries used by chain of thought and the doubled budget. The top listed score is 58.76. These exploratory maxima are not full-test results, and \cref{tab:fulltest} reports the rules that were run on the full test set.}
\label{tab:decode-families}
\end{table*}

\finding{Screening gains are small and unreliable.}{On a few hundred queries, the best rules sit within noise of greedy decoding, and candidate scores track overlap only moderately.}

\subsection{Greedy and sampled evaluation}
\label{sec:app-single-sample}

Training reward scores sampled answers and evaluation mIoU scores greedy ones, so the two are not interchangeable even for one policy. To isolate decoding, we draw one answer per query at temperature~1 while holding the grounding model, video preprocessing, and prompt fixed. Each query gives one prediction, and no answers are compared with each other. \Cref{tab:single-sample-detail} reports full-test results and an ActivityNet breakdown by reference duration.

One sampled answer scores lower than greedy decoding on both datasets. The drop is largest for ActivityNet events longer than 40 seconds, where sampling costs 4.9 mIoU. These results show that average sampled reward and greedy mIoU measure different behaviors of the same policy. They do not show that sampling during training causes the duration bias. These samples are drawn independently of the candidate pools, so their average need not equal the score of the first answer in those pools.

\begin{table}[t]
\centering
\footnotesize
\setlength{\tabcolsep}{3pt}
\begin{adjustbox}{max width=\linewidth}
\begin{tabular}{@{}lrrrr@{}}
\toprule
\textbf{Dataset / duration} & $N$ & Greedy & Sampled & $\Delta$ \\
\midrule
Charades & 3,363 & 55.21 & 52.46 & $-2.75$ \\
ActivityNet & 4,500 & 52.77 & 49.96 & $-2.81$ \\
\midrule
\multicolumn{5}{@{}l}{\emph{ActivityNet by reference-event duration}} \\
0--5\,s & 1,861 & 39.1 & 36.7 & $-2.4$ \\
5--10\,s & 861 & 58.6 & 55.5 & $-3.1$ \\
10--20\,s & 600 & 63.2 & 61.6 & $-1.7$ \\
20--40\,s & 463 & 66.0 & 64.0 & $-2.0$ \\
$\geq40$\,s & 715 & 63.9 & 59.0 & $-4.9$ \\
\bottomrule
\end{tabular}
\end{adjustbox}
\caption{\textbf{One sampled answer versus greedy decoding.} Scores are mIoU in percent, and $\Delta$ is sampled minus greedy. Paired per-query standard errors of the overall changes, 0.32 on Charades and 0.30 on ActivityNet, do not measure variation across repeated training runs. Duration groups include the lower bound and exclude the upper. Group scores and differences are rounded separately.}
\label{tab:single-sample-detail}
\end{table}

\subsection{Expected overlap across models}
\label{sec:app-mbr-models}

Selection can only help when the pool holds a better interval and the score can find it. \Cref{tab:mbr-model-detail} gives the full comparison for the endpoint-based expected-overlap rule above. The voting pool holds up to $K$ valid sampled intervals and one greedy copy, with repeated samples as separate votes. Candidates pair observed starts and ends into any valid interval. A candidate replaces the greedy answer only if its average overlap with the pool beats the greedy score by more than the margin. The margin is in unit tIoU, while the table reports mIoU in percent.

The zero-margin rule lowers mIoU on nine of twelve pools. It gains only for the 4B model on QVHighlights \citep{NEURIPS2021_62e09734}, VideoChat-Flash \citep{ICLR2026_b14d7175} on Charades, and GRPO \citep{shao2024deepseekmathpushinglimitsmathematical} from our SFT on ActivityNet. A 0.10 margin avoids some harmful switches, but its effect also varies by model and dataset. Agreement therefore cannot reliably substitute for temporal evidence, at least for the tested rules and finite pools.

\begin{table*}[t]
\centering
\footnotesize
\setlength{\tabcolsep}{5pt}
\begin{tabular}{@{}llrrrrr@{}}
\toprule
\textbf{Model} & \textbf{Dataset} & $K$ & Greedy & Expected overlap & $\Delta\;\pm\;\mathrm{SE}$ & Margin 0.10 \\
\midrule
8B grounding baseline & Charades & 16 & 55.21 & 54.83 & $-0.38\pm0.17$ & 55.03 \\
 & ActivityNet & 16 & 52.77 & 52.51 & $-0.26\pm0.17$ & 52.82 \\
 & QVHighlights & 16 & 65.32 & 64.92 & $-0.40\pm0.24$ & 65.30 \\
\midrule
Qwen3-VL-4B & Charades & 16 & 48.54 & 47.36 & $-1.18\pm0.21$ & 49.05 \\
 & ActivityNet & 16 & 48.85 & 48.11 & $-0.74\pm0.20$ & 49.00 \\
 & QVHighlights & 16 & 59.95 & 60.29 & $+0.34\pm0.32$ & 60.72 \\
\midrule
Qwen3-VL-32B & Charades & 16 & 49.79 & 48.77 & $-1.01\pm0.18$ & 49.93 \\
 & ActivityNet & 8 & 49.57 & 48.89 & $-0.68\pm0.21$ & 49.72 \\
Qwen3-VL-30B-A3B & Charades & 8 & 48.49 & 46.64 & $-1.85\pm0.18$ & 48.47 \\
 & ActivityNet & 8 & 52.08 & 49.71 & $-2.37\pm0.22$ & 51.53 \\
\midrule
VideoChat-Flash-7B & Charades & 16 & 40.52 & 40.70 & $+0.18\pm0.17$ & 40.56 \\
GRPO from our SFT & ActivityNet & 16 & 49.51 & 49.93 & $+0.42\pm0.16$ & 49.71 \\
\bottomrule
\end{tabular}
\caption{\textbf{Expected-overlap decoding for grounding and general video models.} Each row uses one full-test candidate pool of 3{,}363 Charades, 4{,}500 ActivityNet, or 1{,}541 QVHighlights queries. $K$ caps the valid sampled answers per query, and the greedy answer adds one vote. Expected overlap uses zero replacement margin, and the last column a margin of 0.10. $\Delta$ and its paired per-query standard error compare the zero-margin rule with greedy decoding. These standard errors ignore dependence among queries from one video.}
\label{tab:mbr-model-detail}
\end{table*}

\subsection{Evidence coverage in repeated grounding}
\label{sec:app-reground-detail}

A second pass can only succeed if its region still contains the event. \Cref{tab:reground-detail} shows how much attention-based re-grounding depends on implementation details. The first pass, model, and queries stay fixed across the 24 configurations. The best uses all prompt tokens after the video, a zero-valued normalized visual input, pooling before normalization, and decimal points in the confidence.

Even the best configuration stays below the matched greedy control on both datasets, with paired per-query differences of $-0.72\pm0.19$ on Charades and $-1.63\pm0.31$ on QVHighlights. Each maximum is chosen on the queries it is reported on, so it gives an optimistic comparison within the tested configurations, not an independent estimate. Running more second passes does not always help, since the region may cut off part of the event.

\begin{table}[t]
\centering
\footnotesize
\setlength{\tabcolsep}{4pt}
\begin{adjustbox}{max width=\linewidth}
\begin{tabular}{@{}lrrrr@{}}
\toprule
& \multicolumn{2}{c}{Charades} & \multicolumn{2}{c}{QVHighlights} \\
\cmidrule(lr){2-3}\cmidrule(l){4-5}
\textbf{Configuration} & mIoU & Pass 2 (\%) & mIoU & Pass 2 (\%) \\
\midrule
Greedy control & 55.39 & 0 & 65.46 & 0 \\
Initial & 51.90 & 35.4 & 61.29 & 19.9 \\
Best of 24 & 54.67 & 13.2 & 63.83 & 10.1 \\
Worst of 24 & 50.99 & 43.6 & 59.61 & 24.5 \\
\bottomrule
\end{tabular}
\end{adjustbox}
\caption{\textbf{Attention-based re-grounding on full test sets.} Released TimeLens-8B on 3{,}363 Charades and 1{,}541 QVHighlights queries. Pass~2 is the percentage given a second pass. Best and worst are extremes over 24 configurations on the same queries.}
\label{tab:reground-detail}
\end{table}

Re-grounding depends on coverage. In the initial configuration, the region covers the whole reference event for 661 of 1{,}192 second-pass queries on Charades and 69 of 307 on QVHighlights. On covered events overlap rises from 42.6 to 45.3 and from 41.5 to 50.5, but on missed events it falls from 38.1 to 3.0 and from 42.8 to 1.2. The annotations define these groups after prediction, so coverage is unknown at test time.

Below, we test four training-free changes to the prompt, the reinforcement-learning update, attention, and hidden representations, and none gives a consistent gain.

\subsection{Prompt conditioning without retraining}
\label{sec:app-prompt-conditioning}

Grounding may be limited by how the task is presented rather than by what the model learned. We therefore test whether a different prompt helps at evaluation, with all parameters frozen. All comparisons use a fixed development sample of 1{,}000 queries (345 Charades, 490 ActivityNet, 165 QVHighlights \citealp{NEURIPS2021_62e09734}). We evaluate released TimeLens-8B \citep{Zhang_2026_CVPR} and Qwen3-VL-8B-Instruct \citep{bai2025qwen3vltechnicalreport} on the same queries. With the standard prompt, the released model reaches 57.00, 53.71, and 66.32 mIoU. These subset controls are separate from the full-test results of our GRPO \citep{shao2024deepseekmathpushinglimitsmathematical} baseline.

We then compare five prompt configurations with all other settings fixed. Video--query (VQ) puts the grounding instruction after the video. Query--video--query (QVQ) repeats the full instruction on both sides. Video--query--video (VQV) shows the video twice, with the instruction between. Retrieved demonstrations add three training examples as text, each with an event description, video duration, and annotated interval. They are retrieved by cosine similarity of TF--IDF query vectors (unigrams and bigrams, sublinear term frequency, minimum document frequency two). Exact query matches are excluded, and no training-video frames are shown. The tight-interval variant adds ``Give the tightest interval that covers the whole event.''

\Cref{tab:prompt-development} shows that no variant improves all three benchmarks for either model. Repeating the video gives the largest average drop, and retrieved text examples also hurt the grounding model. The tight-interval instruction changes less. All configurations use greedy decoding with at most 64 new tokens. Each video presentation uses 2~FPS and a 14{,}336-token visual budget, so VQV's two copies add visual input. These are evaluation-only changes, so they do not contradict the trained query-positioning configurations in \cref{tab:input}, which adapt the model to its input in both SFT and GRPO. A concise prompt suffices here, longer or repeated inputs can hurt, and no tested prompt is a training-free route to better localization.

For these development comparisons, we report the paired change in mIoU, comparing each modified answer with its own model's greedy answer on the same query. If $d_i=100[\mathrm{tIoU}(\hat y_i^{\mathrm{new}},y_i)-\mathrm{tIoU}(\hat y_i^{\mathrm{base}},y_i)]$, the pooled change is $N^{-1}\sum_i d_i$, and its standard error is the sample standard deviation of $d_i$ divided by $\sqrt{N}$. Pooling weights each query equally, not each benchmark. These standard errors describe variation across queries and ignore shared source videos and selection among settings. The comparisons below are therefore exploratory, not independent estimates of a selected setting's performance.

\begin{table*}[t]
\centering
\footnotesize
\renewcommand{\arraystretch}{1.08}
\setlength{\tabcolsep}{5pt}
\begin{adjustbox}{max width=\linewidth}
\begin{tabular}{@{}lrrrr@{}}
\toprule
Prompt & Charades & ActivityNet & QVHighlights & Pooled $\Delta\pm\mathrm{SE}$ \\
\midrule
\multicolumn{5}{@{}l}{\emph{Released 8B grounding model}} \\
VQ (control) & 57.00 & 53.71 & 66.32 & -- \\
QVQ & 55.72 & 51.88 & 66.74 & $-1.27 \pm 0.72$ \\
VQV & 49.24 & 44.31 & 57.56 & $-8.73 \pm 0.95$ \\
Retrieved demonstrations & 54.02 & 48.20 & 62.18 & $-4.41 \pm 0.67$ \\
Tight-interval instruction & 56.27 & 53.44 & 67.22 & $-0.24 \pm 0.31$ \\
\midrule
\multicolumn{5}{@{}l}{\emph{Qwen3-VL-8B-Instruct}} \\
VQ (control) & 49.69 & 47.05 & 56.15 & -- \\
QVQ & 49.18 & 45.14 & 53.80 & $-1.50 \pm 0.84$ \\
VQV & 46.02 & 42.88 & 52.36 & $-3.93 \pm 0.83$ \\
Retrieved demonstrations & 50.05 & 45.38 & 57.80 & $-0.42 \pm 0.73$ \\
Tight-interval instruction & 49.38 & 46.03 & 56.99 & $-0.47 \pm 0.39$ \\
\bottomrule
\end{tabular}
\end{adjustbox}
\caption{\textbf{Prompt conditioning without retraining.} mIoU on 345 Charades, 490 ActivityNet, and 165 QVHighlights development queries. Changes are paired against VQ within each model and pooled over the 1{,}000 queries. QVQ repeats the instruction; VQV repeats the video. All parameters remain frozen, so each variant is a training-free change to the input alone.}
\label{tab:prompt-development}
\end{table*}

\subsection{Extrapolating the reinforcement-learning update}
\label{sec:app-weight-extrapolation}

Reinforcement learning moves the weights from the supervised model in a direction that improves grounding. If that direction is useful, moving further along it, without more training, might help more. For supervised and reinforcement-learning parameters $\theta_{\mathrm{SFT}}$ and $\theta_{\mathrm{RL}}$, we construct
\[
 \theta(\alpha)=\theta_{\mathrm{SFT}}+
 (1+\alpha)(\theta_{\mathrm{RL}}-\theta_{\mathrm{SFT}}).
\]
Thus $\alpha=0$ gives the reinforcement-learning model, $\alpha=-1$ the supervised one, and positive values extend the update. Values between $-1$ and $0$ interpolate between the two. It is applied tensor by tensor in single precision, then cast to the reinforcement-learning model's stored precision. Only the test-time weights change, with no extra model pass per query.

Neither model pair gains clearly from scaling the update. The pairs are the released supervised and final grounding models, and the same supervised start with our 100-step GRPO stage. \Cref{tab:weight-extrapolation} reports every tested strength against each pair's own $\alpha=0$ control on the development sample. For the released pair, $\alpha=0.25$ changes pooled mIoU by $+0.04$ (standard error $0.32$), and larger values lower it steadily. Moving partway back toward the supervised model does not help either. Our GRPO pair declines the same way under positive values, so the failure is not specific to one model pair.

The tested scaling rule gives no consistent gain across benchmarks, so the default recipe uses the reinforcement-learning model unchanged. The update points in a useful direction, but going further along it than training did does not help.

\begin{table*}[t]
\centering
\footnotesize
\renewcommand{\arraystretch}{1.08}
\setlength{\tabcolsep}{5pt}
\begin{adjustbox}{max width=\linewidth}
\begin{tabular}{@{}lrrrr@{}}
\toprule
$\alpha$ & Charades & ActivityNet & QVHighlights & Pooled $\Delta\pm\mathrm{SE}$ \\
\midrule
\multicolumn{5}{@{}l}{\emph{Released SFT and RL pair}} \\
$-0.5$ & 57.94 & 52.56 & 62.18 & $-0.92 \pm 0.58$ \\
$-0.25$ & 56.72 & 53.62 & 66.20 & $-0.16 \pm 0.28$ \\
$0$ (RL control) & 57.00 & 53.71 & 66.32 & -- \\
$0.25$ & 56.27 & 54.03 & 67.17 & $+0.04 \pm 0.32$ \\
$0.5$ & 54.25 & 52.71 & 64.76 & $-1.70 \pm 0.53$ \\
$1$ & 50.49 & 50.81 & 65.90 & $-3.73 \pm 0.74$ \\
$2$ & 42.19 & 40.41 & 58.95 & $-12.84 \pm 0.95$ \\
$3$ & 31.97 & 30.02 & 46.38 & $-23.53 \pm 1.11$ \\
\midrule
\multicolumn{5}{@{}l}{\emph{Released SFT and reproduced GRPO pair}} \\
$-0.5$ & 57.13 & 52.21 & 62.92 & $-0.28 \pm 0.59$ \\
$0$ (RL control) & 56.73 & 51.74 & 66.87 & -- \\
$1$ & 51.31 & 47.98 & 66.14 & $-3.83 \pm 0.69$ \\
$2$ & 43.95 & 41.23 & 62.29 & $-10.31 \pm 0.89$ \\
$4$ & 28.29 & 26.12 & 40.66 & $-26.69 \pm 1.12$ \\
$8$ & 19.25 & 18.78 & 23.22 & $-36.28 \pm 1.18$ \\
\bottomrule
\end{tabular}
\end{adjustbox}
\caption{\textbf{Scaling the reinforcement-learning parameter update.} mIoU on the same 345/490/165 development queries. Positive $\alpha$ extrapolates beyond the RL model; negative $\alpha$ moves toward the SFT model. Each block uses its own $\alpha=0$ control. Scaling the update does not improve grounding.}
\label{tab:weight-extrapolation}
\end{table*}

\subsection{Attention to visual tokens}
\label{sec:app-attention-steering}

If the model under-uses the video while writing timestamps, boosting attention to visual tokens during answer generation should improve localization. Let $s_{tj}^{(\ell)}$ be the attention score from generated position $t$ to input position $j$ in layer $\ell$, with visual-token positions $\mathcal V$. At selected layers, we replace the score with
\[
 \widetilde s_{tj}^{(\ell)}=s_{tj}^{(\ell)}+
 \mathbf 1[j\in\mathcal V]\log(1+\gamma).
\]
The softmax then raises visual attention by a factor of $1+\gamma$ relative to other tokens, before renormalization. It applies only during token-by-token decoding, leaving the initial pass over the video and query unchanged. We compare $\gamma\in\{0.5,1,2\}$ in all language layers and $\gamma\in\{1,2\}$ in zero-based layers 12--27.

A second variant sharpens attention within visual tokens but keeps its total mass. For visual attention weights $p_j$ and $M=\sum_{j\in\mathcal V}p_j$, it sets
\[
 \widetilde p_j=M\frac{p_j^{1/\tau}}
 {\sum_{k\in\mathcal V}p_k^{1/\tau}},
 \qquad j\in\mathcal V,
\]
with $\tau=0.7$, leaving nonvisual weights unchanged. This separates sharper visual attention from more visual attention. An implementation control runs this explicit computation with $\gamma=0$ and $\tau=1$, and its pooled change of $+0.07$ reflects small numerical differences from the original.

\Cref{tab:attention-steering} gives paired changes for the released grounding model. Boosting visual attention in all language layers gives pooled changes of $+0.02$ to $+0.26$ (standard errors $0.18$ to $0.30$). Middle layers alone do not raise the pooled score, and sharpening lowers mIoU in completed comparisons. Sharpening has only 61 paired QVHighlights queries, so its row totals 896 queries with its own matched control. Raising visual attention during decoding thus gives no reliable gain, so we leave attention unchanged.

\begin{table*}[t]
\centering
\footnotesize
\renewcommand{\arraystretch}{1.08}
\setlength{\tabcolsep}{5pt}
\begin{adjustbox}{max width=\linewidth}
\begin{tabular}{@{}lrrrrr@{}}
\toprule
Intervention & Charades $\Delta$ & ActivityNet $\Delta$ & QVH $\Delta$ & $N$ & Pooled $\Delta\pm\mathrm{SE}$ \\
\midrule
Explicit attention control & $+0.17$ & $-0.01$ & $+0.08$ & 1000 & $+0.07 \pm 0.11$ \\
All layers, $\gamma=0.5$ & $+0.36$ & $-0.07$ & $+0.20$ & 1000 & $+0.12 \pm 0.18$ \\
All layers, $\gamma=1$ & $+0.07$ & $-0.12$ & $+0.32$ & 1000 & $+0.02 \pm 0.23$ \\
All layers, $\gamma=2$ & $-0.04$ & $+0.33$ & $+0.66$ & 1000 & $+0.26 \pm 0.30$ \\
Layers 12--27, $\gamma=1$ & $-0.29$ & $-0.20$ & $+0.10$ & 1000 & $-0.18 \pm 0.22$ \\
Layers 12--27, $\gamma=2$ & $-0.29$ & $-0.15$ & $+0.69$ & 1000 & $-0.06 \pm 0.29$ \\
All layers, $\tau=0.7$ & $-0.18$ & $-0.56$ & $-0.30$ & 896 & $-0.40 \pm 0.27$ \\
\bottomrule
\end{tabular}
\end{adjustbox}
\caption{\textbf{Attention interventions during answer generation.} Paired mIoU changes relative to the original computation in the released grounding model. The first six rows use 345/490/165 queries, with control scores 57.00/53.71/66.32. Sharpening ($\tau=0.7$) uses 345/490/61 completed pairs and matched controls 57.00/53.71/63.24. $N$ is the total number of paired queries; uncompleted evaluations do not contribute to the scores. Steering attention does not improve localization.}
\label{tab:attention-steering}
\end{table*}

\subsection{Contrasting hidden representations}
\label{sec:app-hidden-contrast}

We hypothesize that the video-dependent part of the language model's hidden representations carries the localization signal, and test whether amplifying it helps. Two forward streams take the original video and a black video with the same temporal structure. At one language layer, we push the original-video representation $h$ away from its black-video counterpart $h_{\mathrm{black}}$:
\[
 \widetilde h=h+\alpha(h-h_{\mathrm{black}}).
\]
Later layers use the modified representation, and all parameters stay frozen. Both streams decode the same answer tokens, and the black stream only supplies the contrast. This aligns their text histories but costs a second stream per decoding step.

We screen 45 settings on the 345 Charades development queries, from five single layers, three strengths, and three token-position sets. The layers are 6, 12, 18, 24, and 30 (zero-based), with $\alpha\in\{0.5,1,2\}$. The contrast acts on answer generation alone, also on text after the last visual token, or also on every prompt position. The middle option covers the query and the rest of the prompt. \Cref{tab:hidden-sweep} gives the full sweep against one shared greedy control.

The best Charades setting does not transfer to ActivityNet. It uses layer 18, $\alpha=0.5$, and query-and-answer positions, reaching 57.78 mIoU, a paired change of $+0.77$ (standard error $0.68$). Chosen from 45 settings on the same queries, it is an exploratory maximum. \Cref{tab:hidden-transfer} shows that layer 18 at strengths 0.5 and 1 changes ActivityNet mIoU by $-0.15$ and $-1.71$ on 480 paired queries. The ActivityNet control is recomputed on these 480 queries rather than reused from the other 490-query comparisons. We therefore do not adopt the representation contrast.

\begin{table}[t]
\centering
\footnotesize
\renewcommand{\arraystretch}{1.08}
\setlength{\tabcolsep}{5pt}
\begin{adjustbox}{max width=\linewidth}
\begin{tabular}{@{}rrrrr@{}}
\toprule
Layer & $\alpha$ & Answer & Query + answer & All positions \\
\midrule
6 & 0.5 & 57.17 & 57.14 & 56.84 \\
6 & 1 & 56.63 & 57.22 & 52.74 \\
6 & 2 & 56.73 & 56.70 & 40.74 \\
\midrule
12 & 0.5 & 56.63 & 57.09 & 55.43 \\
12 & 1 & 56.64 & 56.21 & 52.44 \\
12 & 2 & 56.43 & 54.73 & 38.92 \\
\midrule
18 & 0.5 & 56.76 & 57.78 & 57.12 \\
18 & 1 & 57.09 & 57.69 & 55.47 \\
18 & 2 & 54.82 & 53.70 & 50.32 \\
\midrule
24 & 0.5 & 56.57 & 56.55 & 55.87 \\
24 & 1 & 55.53 & 55.51 & 56.65 \\
24 & 2 & 52.42 & 52.82 & 52.03 \\
\midrule
30 & 0.5 & 56.94 & 57.00 & 56.21 \\
30 & 1 & 55.91 & 55.87 & 55.28 \\
30 & 2 & 55.08 & 55.26 & 54.41 \\
\bottomrule
\end{tabular}
\end{adjustbox}
\caption{\textbf{Hidden-representation contrast: complete Charades sweep.} mIoU on 345 development queries; the unmodified control is 57.00. All 45 settings use a single intervened layer. Answer denotes generation positions only; query + answer also modifies prompt text after the final visual token; all positions additionally includes the visual input and preceding prompt tokens.}
\label{tab:hidden-sweep}
\end{table}

\begin{table}[t]
\centering
\footnotesize
\renewcommand{\arraystretch}{1.08}
\setlength{\tabcolsep}{5pt}
\begin{adjustbox}{max width=\linewidth}
\begin{tabular}{@{}lrr@{}}
\toprule
Setting & mIoU & $\Delta\pm\mathrm{SE}$ \\
\midrule
\multicolumn{3}{@{}l}{\emph{Charades ($N=345$)}} \\
Control & 57.00 & -- \\
$\alpha=0.5$ & 57.78 & $+0.77 \pm 0.68$ \\
$\alpha=1$ & 57.69 & $+0.68 \pm 0.89$ \\
\midrule
\multicolumn{3}{@{}l}{\emph{ActivityNet ($N=480$)}} \\
Control & 54.30 & -- \\
$\alpha=0.5$ & 54.15 & $-0.15 \pm 0.65$ \\
$\alpha=1$ & 52.59 & $-1.71 \pm 0.89$ \\
\bottomrule
\end{tabular}
\end{adjustbox}
\caption{\textbf{Layer-18 contrast across benchmarks.} The query-and-answer configuration is selected on the Charades development sample and evaluated on 480 completed ActivityNet pairs. Each benchmark uses its own matched control. The ActivityNet sample is smaller than the 490-query sample in the other development comparisons. The selected setting does not transfer across benchmarks.}
\label{tab:hidden-transfer}
\end{table}

\section{Can Reasoning Help the Model Pick Its Best Answer?}
\label{sec:app-reason-select}

Among the sampled answers to a question, one is often much better than the greedy answer, yet the scores in \cref{sec:app-inference} cannot find it. Those scores see only the time span. When the model writes its reasoning before the answer, each sample also carries a reason for its span, which a judge could check against the video. We test whether this reasoning helps the model pick its best answer.

\paragraph{Setup.}
Our grounding models ignore a request to reason and answer directly, so we use two released models that do write reasoning, Qwen3-VL-8B-Instruct and TimeLens2-8B. We add a request to reason step by step before the final answer. For each question, the model writes a greedy answer and 12 sampled answers at temperature~1, once with reasoning and once without. The same model then judges its 13 answers in two ways. A yes/no judge asks whether each span is correct and keeps the answer with the most confident yes. A list judge shows all answers as a lettered list and keeps the letter the model finds most likely, averaged over the list and its reverse to reduce position bias. Each judge sees either the spans only or the spans together with their reasoning. We also keep the answer that overlaps most with the others and the answer with the highest mean token log-probability. We use all 3{,}363 \chartl{} test questions and the 300 hour-long ExtremeWhenBench questions of \cref{sec:app-oracle}, at 2~FPS with 14{,}336 visual tokens. Greedy answers differ slightly from that section, 12.50 against 12.03 mIoU for TimeLens2-8B, because here the video is encoded once and reused across prompts.

\begin{table*}[t]
\centering
\footnotesize
\renewcommand{\arraystretch}{1.1}
\setlength{\tabcolsep}{5pt}
\begin{tabular}{@{}lrrrr@{}}
\toprule
& \multicolumn{2}{c}{\chartl{}, 3{,}363 questions} & \multicolumn{2}{c}{Hour-long, 300 questions} \\
\cmidrule(lr){2-3}\cmidrule(lr){4-5}
\textbf{Rule} & Qwen3-VL-8B & TimeLens2-8B & Qwen3-VL-8B & TimeLens2-8B \\
\midrule
Default answer, no reasoning & 48.20 & 56.33 & 2.69 & 12.50 \\
\addlinespace[3pt]
\multicolumn{5}{@{}l}{\emph{Answers with reasoning}} \\
\quad Greedy answer & 46.68\,{\scriptsize \textbf{($-$1.53)}} & 52.98\,{\scriptsize \textbf{($-$3.35)}} & 3.03\,{\scriptsize (+0.34)} & 12.36\,{\scriptsize ($-$0.15)} \\
\quad Mean of 12 samples & 43.40\,{\scriptsize \textbf{($-$4.80)}} & 49.03\,{\scriptsize \textbf{($-$7.29)}} & 1.44\,{\scriptsize \textbf{($-$1.25)}} & 8.18\,{\scriptsize \textbf{($-$4.33)}} \\
\quad Best of 13, uses the reference & 75.82\,{\scriptsize (+27.62)} & 77.29\,{\scriptsize (+20.97)} & 8.86\,{\scriptsize (+6.17)} & 23.23\,{\scriptsize (+10.72)} \\
\quad Most agreed-upon answer & 51.95\,{\scriptsize \textbf{(+3.74)}} & 55.62\,{\scriptsize \textbf{($-$0.70)}} & 2.66\,{\scriptsize ($-$0.03)} & 12.23\,{\scriptsize ($-$0.27)} \\
\quad Highest likelihood & 48.67\,{\scriptsize (+0.46)} & 53.74\,{\scriptsize \textbf{($-$2.59)}} & 2.97\,{\scriptsize (+0.28)} & 11.90\,{\scriptsize ($-$0.60)} \\
\quad Yes/no judge, spans only & 49.61\,{\scriptsize \textbf{(+1.40)}} & 55.38\,{\scriptsize \textbf{($-$0.94)}} & 3.97\,{\scriptsize (+1.28)} & 12.05\,{\scriptsize ($-$0.45)} \\
\quad Yes/no judge, with reasoning & 46.79\,{\scriptsize \textbf{($-$1.42)}} & 53.44\,{\scriptsize \textbf{($-$2.89)}} & 0.54\,{\scriptsize \textbf{($-$2.15)}} & 9.54\,{\scriptsize \textbf{($-$2.96)}} \\
\quad List judge, spans only & 46.88\,{\scriptsize \textbf{($-$1.32)}} & 52.73\,{\scriptsize \textbf{($-$3.60)}} & 3.63\,{\scriptsize (+0.94)} & 11.44\,{\scriptsize ($-$1.06)} \\
\quad List judge, with reasoning & 48.13\,{\scriptsize ($-$0.07)} & 52.38\,{\scriptsize \textbf{($-$3.95)}} & 2.17\,{\scriptsize ($-$0.52)} & 10.97\,{\scriptsize ($-$1.53)} \\
\multicolumn{5}{@{}l}{\emph{Answers without reasoning}} \\
\quad Mean of 12 samples & 42.99\,{\scriptsize \textbf{($-$5.22)}} & 52.40\,{\scriptsize \textbf{($-$3.93)}} & 1.55\,{\scriptsize \textbf{($-$1.14)}} & 8.68\,{\scriptsize \textbf{($-$3.83)}} \\
\quad Best of 13, uses the reference & 63.43\,{\scriptsize (+15.23)} & 74.66\,{\scriptsize (+18.33)} & 8.28\,{\scriptsize (+5.59)} & 22.13\,{\scriptsize (+9.63)} \\
\quad Most agreed-upon answer & 46.56\,{\scriptsize \textbf{($-$1.64)}} & 56.08\,{\scriptsize ($-$0.25)} & 1.76\,{\scriptsize \textbf{($-$0.93)}} & 11.56\,{\scriptsize ($-$0.94)} \\
\quad Highest likelihood & 47.51\,{\scriptsize \textbf{($-$0.70)}} & 56.58\,{\scriptsize (+0.25)} & 2.53\,{\scriptsize ($-$0.17)} & 12.13\,{\scriptsize ($-$0.37)} \\
\quad Yes/no judge & 47.01\,{\scriptsize \textbf{($-$1.19)}} & 55.78\,{\scriptsize ($-$0.55)} & 4.10\,{\scriptsize (+1.41)} & 10.34\,{\scriptsize \textbf{($-$2.16)}} \\
\quad List judge & 47.11\,{\scriptsize \textbf{($-$1.09)}} & 54.14\,{\scriptsize \textbf{($-$2.19)}} & 2.92\,{\scriptsize (+0.23)} & 10.51\,{\scriptsize \textbf{($-$1.99)}} \\
\addlinespace[3pt]
\multicolumn{5}{@{}l}{\emph{Effect of reading the reasoning, same answers}} \\
\quad Yes/no judge & \textbf{$-$2.82} & \textbf{$-$1.95} & \textbf{$-$3.43} & \textbf{$-$2.51} \\
\quad List judge & \textbf{+1.25} & $-$0.35 & \textbf{$-$1.46} & $-$0.47 \\
\bottomrule
\end{tabular}
\caption{\textbf{Picking among answers with and without reasoning.} mIoU of each rule, with the change against the model's default answer, greedy without reasoning, in parentheses. Every judge is the answering model itself. Bold changes have 95\% video-level intervals that exclude zero. The best of 13 uses the reference and is not a method. The last block compares the same reasoning answers judged with and without their reasoning. \chartl{} uses all test questions, and the hour-long set is the ExtremeWhenBench sample of \cref{sec:app-oracle}.}
\label{tab:reason-select}
\end{table*}

\paragraph{Results.}
Reading the reasoning does not help the judge (\cref{tab:reason-select}). On the same reasoning answers, the yes/no judge loses 2.82, 1.95, 3.43, and 2.51 mIoU when it also reads the reasoning, and all four drops exclude zero. The list judge gains 1.25 for Qwen3-VL-8B on Charades but loses 0.35, 1.46, and 0.47 in the other settings. The only clear gains over the default answer come from Qwen3-VL-8B on Charades, 3.74 for the most agreed-upon answer and 1.40 for the yes/no judge on spans only, and neither reads the reasoning. For TimeLens2-8B, no rule beats its default answer. Reasoning also weakens the answers themselves. On Charades, the greedy answer with reasoning falls below the default answer by 1.53 and 3.35 mIoU, and the mean sampled reasoning answer falls below it in all four settings. This matches the drop that the OraRL \citep{li2026annotationsrolloutsefficientscalable} authors report when their model reasons before grounding. The best of 13 rises with reasoning, from 63.43 to 75.82 for Qwen3-VL-8B on Charades, but no judge comes close to it.

\paragraph{Can the model say why it missed the better answer?}
If the reasoning held the cause of a wrong choice, the model should be able to name that cause once it sees the better answer. We take every question where the best reasoning answer beats the greedy one by at least 0.3 tIoU, on an earlier sample of 200 Charades questions and on the hour-long set, 235 questions in all. The same model sees the video, both answers with their reasoning, the reference span, and both overlaps, and explains why its first answer was wrong and why it did not give the other one. A language model, Claude Opus 5.5, labels each reply against a fixed rubric, and we check the labels by hand on a sample. Only 32 replies, 14\%, give a concrete reason tied to the video for not choosing the better answer (\cref{tab:reason-why}). The rest are vague, make no sense, or skip the question, and 37 replies state something that contradicts the reference or themselves. When a reply blames the start or the end, it names the boundary with the larger error in 127 of 136 cases, but it had just been given the reference, so this needs no insight into its own choice. Of the 78 first answers that do not overlap the event at all, only 23 replies say that the model looked at the wrong scene. These replies read as explanations written after seeing the answer, and they carry little that the model could have used to choose. This agrees with the judge results, where the reasoning did not help the model rank its own answers.

\begin{table}[t]
\centering
\footnotesize
\setlength{\tabcolsep}{3.5pt}
\begin{adjustbox}{max width=\columnwidth}
\begin{tabular}{@{}lrrrrr@{}}
\toprule
& \multicolumn{2}{c}{\chartl{}} & \multicolumn{2}{c}{Hour-long} & \\
\cmidrule(lr){2-3}\cmidrule(lr){4-5}
\textbf{Reply} & Qwen & TL2 & Qwen & TL2 & All \\
\midrule
\multicolumn{6}{@{}l}{\emph{Why not the better answer}} \\
\quad Concrete reason & 18 & 11 & 3 & 0 & 32 \\
\quad Vague & 44 & 37 & 14 & 12 & 107 \\
\quad Makes no sense & 23 & 20 & 4 & 16 & 63 \\
\quad Not addressed & 4 & 15 & 3 & 11 & 33 \\
\addlinespace[2pt]
\multicolumn{6}{@{}l}{\emph{Why the first answer was wrong}} \\
\quad Wrong start or end & 62 & 42 & 2 & 8 & 114 \\
\quad Wrong scene & 6 & 4 & 12 & 3 & 25 \\
\quad Repeats the spans & 8 & 30 & 8 & 27 & 73 \\
\quad Other & 13 & 7 & 2 & 1 & 23 \\
\addlinespace[2pt]
Contradicts itself or the reference & 15 & 10 & 8 & 4 & 37 \\
\midrule
Questions & 89 & 83 & 24 & 39 & 235 \\
\bottomrule
\end{tabular}
\end{adjustbox}
\caption{\textbf{Why the model passed over a better answer.} Counts of replies by type, labeled by a language model (Claude Opus 5.5) against a fixed rubric. Qwen is Qwen3-VL-8B-Instruct and TL2 is TimeLens2-8B. Each question has a sampled reasoning answer that beats the greedy one by at least 0.3 tIoU, and the model sees both answers, the reference, and both overlaps before it replies. The \chartl{} columns come from a 200-question sample.}
\label{tab:reason-why}
\end{table}

\finding{Reasoning does not help the model pick its best answer.}{A yes/no judge that reads the reasoning does worse, a list judge gains little, and the model cannot say why it passed over a better answer.}

\section{Do the Test-Time Findings Hold for a Long-Video Model?}
\label{sec:app-tl2long}

Our grounding models are trained on videos of a few minutes and answer as if every video were short, so their hour-long results say little about test-time methods for long videos. We therefore repeat the sampling and selection checks, and the zoom-in idea of \cref{sec:inference}, with TimeLens2-8B, a released model trained for short, long, and egocentric grounding, using the evaluation code and input settings of its authors. These settings read the video at 1~FPS with at most 2{,}048 frames, at most $480\times480$ pixels per frame, and a budget of 128k visual tokens, and they score all predicted spans against all reference spans. We use the vision-only queries of VUE-TR and of its second version, VUE-TR-V2, since the model receives no audio.

\paragraph{Replication.}
On the 489 VUE-TR vision queries whose videos we could obtain, out of 525, greedy decoding reaches 52.9 mIoU against the published 53.5. On 300 VUE-TR-V2 vision queries drawn at random from the 700 we could obtain, it reaches 48.1 mIoU (95\% video-level interval [43.8, 52.4]) and 49.3 R@0.5, against the published 47.7 and 49.1 on 715 queries (\cref{tab:tl2-long}). On all 682 VUE-TR-V2 vision queries whose videos are still available, it reaches 45.7 mIoU and 47.4 R@0.5, below the published scores, a gap that partly reflects the missing queries.

\paragraph{Sampled answers need the frames.}
With eight samples per query at temperature~1 and nucleus 0.95, best-of-8 reaches 62.2 on VUE-TR, against 52.8 for greedy decoding in the same run. With every frame black, greedy decoding falls to 22.2 and best-of-8 to 31.8. Blind answers stay strong on videos under a minute, 48.7 at best-of-8, because a guess often covers much of a short clip, but fall to about 20 on videos of 30 minutes or more, where the video itself gives 63 to 66. As with Qwen3-VL-8B in \cref{tab:vuetr}, the sampled gain on long videos comes mostly from seeing.

\begin{table}[t]
\centering
\footnotesize
\setlength{\tabcolsep}{4pt}
\begin{adjustbox}{max width=\columnwidth}
\begin{tabular}{@{}lrr@{}}
\toprule
\textbf{Answer} & VUE-TR & VUE-TR-V2 \\
\midrule
Published greedy (525 and 715 queries) & 53.5 & 47.7 \\
Greedy & 52.8 & 48.1 \\
One sample & 49.2 & 44.0 \\
Best of 2 samples & 54.3 & 50.4 \\
Best of 4 samples & 58.4 & 54.4 \\
Best of 8 samples & 62.2 & 57.2 \\
\addlinespace[2pt]
Greedy, black frames & 22.2 & \na \\
Best of 8, black frames & 31.8 & \na \\
\midrule
Queries & 489 & 300 \\
\bottomrule
\end{tabular}
\end{adjustbox}
\caption{\textbf{TimeLens2-8B on VUE-TR and VUE-TR-V2.} mIoU with the authors' evaluation code and settings, vision-only queries. Best-of-$k$ keeps the sample with the highest overlap and uses the reference. Black frames keep frame count and timestamps.}
\label{tab:tl2-long}
\end{table}

\paragraph{Selection does not find the best answer.}
We apply the selection rules of \cref{sec:app-inference} to the greedy answer and eight samples. A yes/no verifier that reads the whole video says yes to 99\% of the answers, with mean probability 0.98 for good spans and 0.91 for wrong ones, and its picks score 52.6 against 52.8 for greedy decoding. On the 246 queries with videos of ten minutes or more, the best of six selectors, this verifier, recovers 8\% of the gap between greedy decoding and the best of nine answers, and every selector loses on videos over an hour (\cref{tab:tl2-select}). Asking whether a clip cut to each answer's own span shows the query, the best rule on Charades, falls to 43.1 against 51.8, because it favors long spans that contain the event.

\begin{table}[t]
\centering
\footnotesize
\setlength{\tabcolsep}{3.5pt}
\begin{adjustbox}{max width=\columnwidth}
\begin{tabular}{@{}lrrr@{}}
\toprule
\textbf{Selector} & $\geq$10 min & 30--60 min & $>$60 min \\
\midrule
Greedy & 51.8 & 55.1 & 55.9 \\
Most agreed-upon answer & 51.0 & 53.5 & 53.8 \\
Yes/no verifier, whole video & 52.7 & 57.4 & 54.4 \\
Answer likelihood & 51.7 & 54.3 & 55.9 \\
Likelihood with minus without frames & 52.1 & 56.9 & 53.3 \\
Yes/no on a clip of each answer & 43.1 & 47.4 & 39.1 \\
Clip and whole-video yes/no, rank sum & 50.9 & 55.6 & 52.8 \\
All four scores, rank sum & 51.9 & 56.5 & 54.6 \\
\addlinespace[2pt]
Best of 9, uses the reference & 62.6 & 66.8 & 63.8 \\
\midrule
Queries & 246 & 95 & 39 \\
\bottomrule
\end{tabular}
\end{adjustbox}
\caption{\textbf{Selecting among TimeLens2-8B answers on long VUE-TR videos.} mIoU of the answer each rule keeps among the greedy answer and eight samples. All scores come from TimeLens2-8B itself.}
\label{tab:tl2-select}
\end{table}

\paragraph{Hidden states do not find it either.} We also test whether the hidden states of TimeLens2-8B mark its best answer. Each distinct answer in the pool above is appended to the video and query, and we take the model's hidden state at layer 20 on the end-of-turn token that closes it. A ridge regression scores each answer from this state and picks one per query. It is fit with five folds over videos, so each answer is scored by a fit on other videos only, and its layer and token were fixed before the test. Against greedy decoding, its picks change mIoU by $-1.5$ on VUE-TR ([$-3.1$, 0.2]) and by $+0.5$ on 608 queries of MomentSeeker \citep{NEURIPS2025_281e0b91}, a second long-video benchmark ([$-0.9$, 2.0]). Greedy decoding scores 52.8 and 22.9 on the two benchmarks and the best of nine 62.5 and 36.0. A scorer trained on one benchmark and tested on the other scores 2.7 and 1.9 below greedy decoding on VUE-TR and MomentSeeker. Among settings not fixed beforehand, reading the states on a clip around the greedy answer together with the full video gives $-0.2$ on VUE-TR and $+1.3$ on MomentSeeker, the latter with an interval of [0.2, 2.4]. The best of 72 combinations of layer, token, and input gains 1.8 on each benchmark, an optimistic figure because it is chosen on the test queries. Hidden states thus do not single out the best answer on long videos either.

\paragraph{A closer look at candidate places.}
Selection among spans may fail because one frame every few seconds cannot confirm a short event. We therefore group the nine answers on VUE-TR-V2 into distinct places, at most six per query and 2.2 on average, cut a clip of at least 60 seconds around each, and read it at 4~FPS, several times denser than the first pass on long videos. The model answers yes or no for each clip and then answers again inside the chosen clip, with times counted from the clip start and shifted back. On clips, the yes/no answer does separate places, with an AUC of 0.81 for whether a clip contains the event, and in 91\% of queries at least one clip does. Yet the full procedure reaches 49.0 mIoU against 48.1 ($+0.8$, [$-2.2$, 3.8]). Answering again inside the greedy answer's own clip gives 49.2, and a random clip of the same length gives 17.4 (\cref{tab:tl2-zoom}).

\begin{table}[t]
\centering
\footnotesize
\setlength{\tabcolsep}{3.5pt}
\begin{adjustbox}{max width=\columnwidth}
\begin{tabular}{@{}lrrr@{}}
\toprule
\textbf{Rule} & All & 30--60 min & $>$60 min \\
\midrule
Greedy & 48.1 & 40.7 & 37.0 \\
Yes/no picks a clip, answer again & 49.0 & 43.4 & 34.2 \\
Yes/no picks a clip, keep its answer & 47.0 & 38.8 & 36.1 \\
Answer again in the greedy clip & 49.2 & 41.2 & 34.0 \\
Most-voted place, answer again & 48.8 & 39.9 & 33.3 \\
Random clip, answer again & 17.4 & 3.8 & 2.5 \\
\addlinespace[2pt]
Best clip answer, uses the reference & 52.7 & 48.3 & 43.3 \\
Best of 9, uses the reference & 58.0 & 50.3 & 50.7 \\
\midrule
Queries & 300 & 77 & 41 \\
\bottomrule
\end{tabular}
\end{adjustbox}
\caption{\textbf{A closer look at candidate places.} TimeLens2-8B on 300 VUE-TR-V2 vision queries. Each place among the greedy answer and eight samples gets a clip of at least 60\,s read at 4~FPS. Only the random clip differs from greedy decoding with a 95\% video-level interval that excludes zero.}
\label{tab:tl2-zoom}
\end{table}

\paragraph{A tight clip around the answer.}
The clips above last at least a minute and give no clear gain. A tighter clip, sized to the answer itself, does help on long videos. On the 246 VUE-TR queries with videos of ten minutes or more, we cut a clip around each answer that extends past both ends by half the answer's length, at least three seconds. The model reads it at 2~FPS with at most 256 frames and 16k visual tokens, keeps the original timestamps, and answers again inside the clip. For the greedy answer, this raises mIoU from 51.8 to 54.8 ($+3.0$, [0.6, 5.1]), and on videos of 30 to 60 minutes from 55.1 to 60.2 ($+5.1$, [0.5, 9.6]). It thus closes 28\% of the gap to the best of nine answers, where no selector in \cref{tab:tl2-select} closes more than 8\%. Doing the same for all nine answers and keeping the new answer that agrees most with the others adds little more, 55.0. Letting the model judge these answers still fails. Asked whether the event starts and ends at the proposed times, the model says yes with probability above 0.5 for 97\% of answers, and picking by this probability gives 51.7. Over 60 minutes, the gain is only 0.9 on these 39 questions. One reading is that the first answer there more often lies at the wrong place, but the larger test below gives a different result. The tight clip also differs from the one-minute clips above in size, frame rate, and benchmark version, so this comparison alone cannot show whether the clip or the benchmark version explains their different results.

\paragraph{The full VUE-TR-V2 benchmark.} To test the tight clip at scale and on the same benchmark version as the one-minute clips, we apply it to the greedy answer on all 682 VUE-TR-V2 vision questions. This first look over the whole video uses the authors' settings, and the clip is read at 2~FPS. The clip raises mIoU from 45.7 to 50.1 ($+4.4$, [2.6, 6.1]) and R@0.5 from 47.4 to 53.5. The gain appears at every video length. Below one hour it ranges from 2.1 to 5.8, and the intervals of the groups under one minute and of 10 to 30 minutes include zero. Over an hour it reaches 11.3 ([4.7, 17.9], 90 questions). This is one of five length groups, and the 39 VUE-TR questions over an hour gain only 0.9 ([$-3.6$, 6.0]), so the large gain on the longest videos is not confirmed on VUE-TR. The one-minute clips gave no clear gain on this same benchmark, so the difference between the two clips' results comes from the clips themselves and not from the benchmark version.

\paragraph{Two more long-video benchmarks.} The tight clip does not help everywhere. We apply it to TimeLens2-8B on MomentSeeker and Ego4D-NLQ \citep{Grauman_2022_CVPR}, whose official settings read the video at 2~FPS in the first look, so most of their videos already have a frame every half second. On all 1{,}000 MomentSeeker questions, the clip changes mIoU by $-0.3$ ([$-1.4$, 0.8]) at 8~FPS. On all 4{,}552 Ego4D-NLQ questions, the clip changes mIoU by $-0.8$ ([$-1.2$, $-0.3$]) at 2~FPS and by $-1.2$ ([$-1.6$, $-0.7$]) at 8~FPS. Events of 2 to 5 seconds on MomentSeeker still gain 3.2 ([0.7, 5.7]), while longer events lose. On Ego4D-NLQ, the first answer misses the event entirely for 58\% of questions, which a clip around it cannot fix. TimeLens2-8B was also trained on Ego4D-NLQ videos, so this test set is close to its training data. A closer look thus helps where the first look is sparse, as on VUE-TR-V2 at 1~FPS, and not where it is already dense.

\paragraph{A sparser first look lets the closer look help.} If the clip helps by adding detail that the first look lacks, a sparser first look should make it help where it did not. On Ego4D-NLQ, we keep every official setting but read the first look at 0.5~FPS instead of 2~FPS, then apply the same 2~FPS clip. The clip now gains 1.6 mIoU ([1.2, 2.1]), from 14.1 to 15.7, where it lost 0.8 after the dense first look. On answers that already overlap the event, it now also gains 1.9, against $-2.5$ after the dense first look. The sparse first look with the clip still stays below the dense first look alone, 15.7 against 18.8, because about 60\% of first answers miss the event and a clip around them cannot move them. On all 489 VUE-TR questions, whose first look is also sparse, the clip gains 2.1 ([0.8, 3.5]), from 52.8 to 55.0, which makes VUE-TR the second long-video benchmark with a clear gain. A second clip around the first clip's answer on VUE-TR-V2 adds only 0.6 ([$-0.2$, 1.5]), so a second clip adds little.

\paragraph{Does the gain come from denser frames or from the smaller part of the video?} The tight clip changes two things at once, since it shows a smaller part of the video and reads it at a higher frame rate. To separate them, we repeat the clip on the 682 VUE-TR-V2 questions with the same first answers and change one setting at a time. Read at the frame rate of the first look, which is 1~FPS or lower on videos over 34 minutes, the same clip gains 1.8 mIoU ([0.4, 3.2]) where the 2~FPS clip gains 4.4, a difference of 2.5 ([1.3, 3.8]). On events under ten seconds, the gain falls from 8.0 to 2.9. Of the 4.4 points, about 2.5 come from the denser frames and about 1.8 from the smaller part of the video, which also gives each frame more pixels, since fewer frames share the token budget. A wider clip, which extends past both ends by the full length of the answer, gains 4.2 ([2.4, 6.0]), within 0.2 of the tight clip, and events of a minute or more change by $-0.5$ with either clip, so a narrow clip is not why long events do not gain. Their clips are long, a median of 254 seconds, so the limit of 256 frames leaves them at a median of about 1~FPS, the rate of the first look, and the wider clip lowers this to 0.74~FPS. The gain thus comes from both the denser frames and the smaller part of the video, and the clips of long events receive no denser frames.

\begin{figure*}[t]
\centering
\includegraphics[width=\textwidth]{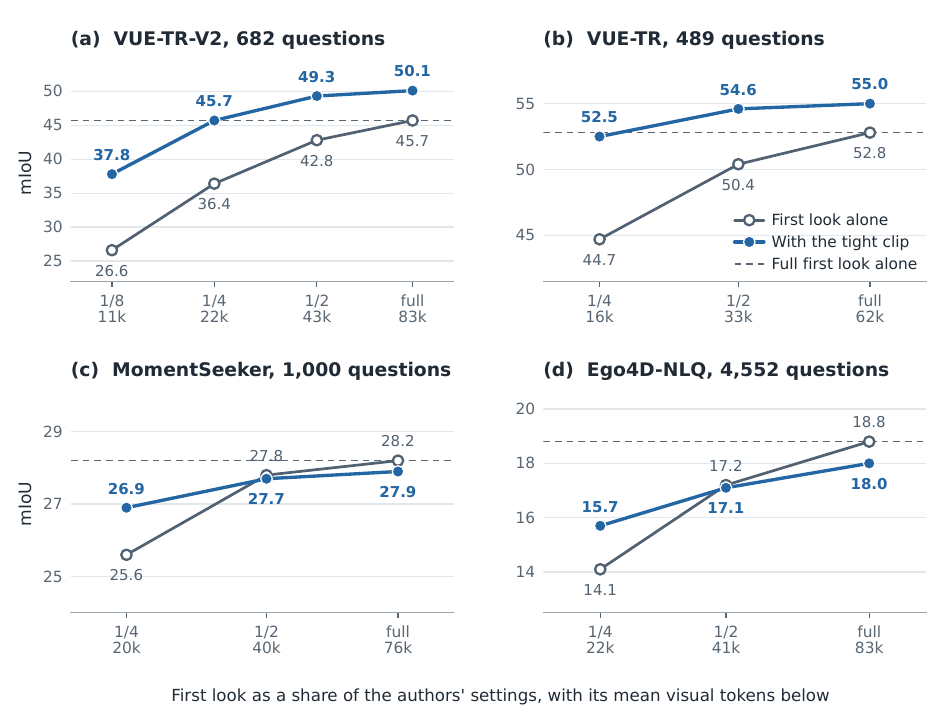}
\caption{\textbf{A cheaper first look with a tight clip.} mIoU of TimeLens2-8B as the frame rate and token budget of its first look are halved from the authors' settings, three times on (a) 682 VUE-TR-V2 questions and twice on (b) 489 VUE-TR questions, (c) 1{,}000 MomentSeeker questions, and (d) 4{,}552 Ego4D-NLQ questions. Open circles show the first look alone and filled circles the answer given again inside the tight clip, which reads at most 16k visual tokens that the horizontal axis does not count. In (c), the clip after the full first look reads 8~FPS and the other clips 2~FPS, and in (d) the last point lowers only the frame rate, to a quarter. The dashed line marks the first look alone at the authors' settings. The horizontal axis gives each first look as a share of the authors' frame rate and token budget, with the mean number of visual tokens it reads below, on a logarithmic scale. Intervals are given in the text.}
\label{fig:zoomcost}
\end{figure*}

\paragraph{Can the first look be cheaper?} Since the clip adds the detail that a sparse first look lacks, we test whether the first look itself can read fewer frames. We halve its frame rate and its token budget up to three times and keep the clip unchanged (\cref{fig:zoomcost}). Below, the full first look is the one at the authors' settings. On VUE-TR-V2, a first look at 0.5~FPS with a budget of 64k tokens scores 42.8, which is 3.0 below the full first look ([1.4, 4.6]), and the clip raises it to 49.3. This is 3.5 above the full first look alone ([1.6, 5.4]) and not clearly below the full first look with the clip ($-0.9$, [$-2.7$, 1.0]). At 0.25~FPS and 32k tokens, the first look falls to 36.4 and the clip brings it back to 45.7, the same score as the full first look alone (difference 0.0, [$-2.3$, 2.2]), though 4.4 below the full first look with the clip ([2.3, 6.6]). At 0.125~FPS and 16k tokens, the clip still adds 11.2, yet the result stays 7.9 below the full first look alone ([5.3, 10.7]). Both results repeat on VUE-TR, which shares 76 videos with VUE-TR-V2. With the first look halved once, the clip reaches 54.6 against 55.0 for the full first look with the clip ($-0.3$, [$-1.5$, 0.8]), and with it halved twice the clip reaches 52.5 against 52.8 for the full first look alone ($-0.4$, [$-2.2$, 1.5]). The gain from the clip grows as the first look gets sparser, from 4.4 to 6.5, 9.3, and 11.2 on VUE-TR-V2, but the clip cannot move answers that the first look places elsewhere, and events of a minute or more change by only $-1.2$ to $+0.9$ at any first-look setting. A first look at half the frame rate and token budget, followed by a tight clip, thus stays within one point of the full first look with the clip on both VUE-TR benchmarks, with intervals that include zero.

The reduction in frame rate and token budget also translates into faster inference. On 106 VUE-TR-V2 questions from 70 videos, one of seven parts of the benchmark, timed on two GPUs, the full first look takes 59 seconds per video, the first look halved once 24 seconds, and the clip 4 seconds per question. The first look halved once, with the clip, needs 0.51 times the time of the full first look alone, and the first look halved twice 0.27 times. On 75 VUE-TR questions from 34 videos, the full first look takes 47 seconds per video and the clip 6 seconds per question, so the first look halved once, with the clip, needs 0.71 times the time of the full first look alone, and the first look halved twice 0.50 times. These videos are shorter and have more questions each, so less time is saved. On MomentSeeker, where the authors' settings read 2~FPS, a first look at 1~FPS and 64k tokens scores 27.8 against 28.2 ($-0.3$, [$-1.5$, 0.8]), and the 2~FPS clip adds nothing after it ($-0.1$, [$-1.2$, 0.9]), as the 8~FPS clip added nothing after the full first look. At 0.5~FPS and 32k tokens, the first look falls to 25.6 ($-2.5$, [$-4.2$, $-1.0$]) and the clip adds 1.3 ([0.0, 2.6]), which leaves it 1.3 below the full first look ([$-2.8$, 0.2]). The saving has a limit on Ego4D-NLQ, where three quarters of the events last under ten seconds. There, the first look with the clip stays below the full first look alone both at half the frame rate and token budget, 17.1 against 18.8, and at a quarter of the frame rate, 15.7, because most first answers miss the event (\cref{fig:zoomcost}c,d). Halving the first look thus cuts the running time by about half on VUE-TR-V2 and by less on VUE-TR, and shows no clear loss on MomentSeeker, but the clip cannot make up for a first look that misses the event.

\paragraph{Which events a closer look helps.}
To understand when a closer look helps in general, we cut the same tight clip around the greedy answer on short videos, read it at 8~FPS, and add two more models (\cref{tab:zoom-models}). TimeLens2-8B uses its authors' settings on the full Charades and QVHighlights test sets, where its greedy decoding scores 58.7 and 70.1 mIoU, against the published 58.6 and 70.2. Qwen3-VL-8B and TimeLens-8B use the TimeLens-Bench settings on the 1{,}746 Charades, QVHighlights, and VUE-TR questions of the controlled bias tests (\cref{sec:app-bias}). In all three models, the effect depends on event length. On short events, the closer look adds 3.3 to 18.5 mIoU, while on long events it costs 0.2 to 5.4. The overall change therefore follows each benchmark's mix of event lengths. Charades, with mostly short events, gains 0.8 to 3.3, while QVHighlights, with mostly long events, changes by $-2.1$ to $-0.7$. On long videos, the gain also needs a first answer at the right place. TimeLens-8B, trained on short videos, often places its first answer elsewhere and gains only 0.4. Inside the clip, frames lie closer together than in the first look over the whole video. A closer look thus helps events that are short compared with the frame spacing of the first look, which on hour-long videos includes events of up to a minute. It does not repair long events, and one possible reason, which we have not tested, is that the duration bias shortens them again inside the clip. Boundary refinement on our grounding baseline shows the same split (\cref{sec:app-inference}).

\begin{table}[t]
\centering
\footnotesize
\setlength{\tabcolsep}{3pt}
\begin{adjustbox}{max width=\columnwidth}
\begin{tabular}{@{}lrrr@{}}
\toprule
\textbf{Model} & \chartl{} & \qvhtl{} & VUE-TR $\geq$10\,min \\
\midrule
\multicolumn{4}{@{}l}{\emph{All questions, first look $\rightarrow$ closer look}} \\
Qwen3-VL-8B & 47.6 $\rightarrow$ 50.9 & 61.6 $\rightarrow$ 59.6 & 19.8 $\rightarrow$ 22.1 \\
TimeLens-8B & 55.0 $\rightarrow$ 57.7 & 68.1 $\rightarrow$ 66.7 & 26.5 $\rightarrow$ 26.9 \\
TimeLens2-8B & 58.7 $\rightarrow$ 59.5 & 70.1 $\rightarrow$ 69.5 & 51.8 $\rightarrow$ 54.8 \\
\addlinespace[2pt]
\multicolumn{4}{@{}l}{\emph{Change on short events ($<$2\,s, or $<$10\,s on VUE-TR)}} \\
Qwen3-VL-8B & $+$6.9 & $+$5.0 & $+$8.0 \\
TimeLens-8B & $+$16.1 & $+$18.5 & $+$5.1 \\
TimeLens2-8B & $+$9.4 & $+$3.3 & $+$5.7 \\
\addlinespace[2pt]
\multicolumn{4}{@{}l}{\emph{Change on long events ($>$10\,s, or $>$60\,s on VUE-TR)}} \\
Qwen3-VL-8B & $-$5.4 & $-$4.2 & $-$2.1 \\
TimeLens-8B & $-$4.9 & $-$4.8 & $-$4.5 \\
TimeLens2-8B & $-$1.9 & $-$1.5 & $-$0.2 \\
\bottomrule
\end{tabular}
\end{adjustbox}
\caption{\textbf{A closer look by model and event length.} mIoU of the first look, the greedy answer on the whole video, and of the closer look, the answer given again inside a clip that extends past both ends of the first answer by half its length, at least three seconds. Change rows subtract the first look from the closer look. The clip is read at 8~FPS on \chartl{} and \qvhtl{} and at 2~FPS on VUE-TR. TimeLens2-8B uses its authors' settings and the full \chartl{} and \qvhtl{} test sets. The other two models use the TimeLens-Bench settings on 1{,}000 \chartl{}, 500 \qvhtl{}, and 246 VUE-TR questions. The changes on all questions for TimeLens2-8B have 95\% video-level intervals of [0.1, 1.6], [$-1.5$, 0.2], and [0.6, 5.1].}
\label{tab:zoom-models}
\end{table}

\paragraph{Does the closer look work with any model?} To test whether the closer look depends on the model, we run Qwen3-VL-8B on VUE-TR-V2 with the prompt and the authors' first-look settings of TimeLens2-8B. It scores 12.2, and the clip changes this by 0.1 ([$-1.2$, 1.3]). Its first answer starts in the first 5\% of the video in 86\% of cases, against 25\% for TimeLens2-8B, and its clip overlaps the event in only 37\% of cases, against 84\%. A better first answer does not fix this. Applied to the first answers of TimeLens2-8B, the closer look of Qwen3-VL-8B lowers mIoU from 45.7 to 27.0 ($-18.7$, [$-22.0$, $-15.5$]), where TimeLens2-8B's own closer look reaches 50.1. Part of this loss is a time-format error, since about a fifth of its answers count seconds from the start of the clip, and reading those answers as times counted from the clip start recovers 1.2. We have not tested whether the clip's timestamps, which continue from the full video, also hurt its other answers. With this setup, a first answer at the right place is thus not enough for the closer look of Qwen3-VL-8B to help, although its closer look gains on Charades and on VUE-TR with the TimeLens-Bench settings (\cref{tab:zoom-models}).

\paragraph{Can a simple rule decide when to look closer?} Since the closer look helps short events and costs long ones, a rule that decides when to use it could keep the gains and drop the losses. The length of the event is not known at test time, so we test rules that use only what is known then. Some judge it by the first answer and take the closer look only when that answer is shorter than a set number of seconds, a set fraction of the video, or a set number of first-look frames. Others keep the first answer when the new answer touches an edge of the clip. We use the ten pairs of model and benchmark above, three benchmarks for each of the three models and the full VUE-TR-V2 benchmark for TimeLens2-8B. Each threshold is chosen on nine pairs and scored on the tenth, with each pair held out in turn. Averaged over the ten pairs, the best rule, which uses the fraction of the video, gains 1.4 mIoU over the first answer, against 1.3 for always taking the closer look. On the full VUE-TR-V2 benchmark it gains 4.5 against 4.4, and on QVHighlights with TimeLens2-8B it changes mIoU by $-0.4$ against $-0.6$. A threshold strict enough to remove the QVHighlights loss gives up about half of the VUE-TR-V2 gain, which falls from 4.4 to 2.0. Keeping the better of the two answers for each question, picked with the reference, would gain 3.4 to 9.9 across models and benchmarks, but doing so without the reference is the selection problem that the rules above fail to solve. No simple rule thus clearly beats always taking the closer look.

\finding{A closer look helps short events and hurts long ones.}{Across three models and three benchmarks, answering again inside a clip around the first answer sharpens answers for events that are short compared with the first look's frame spacing, while long events lose accuracy.}

\paragraph{Where the headroom lies.}
The samples beat the default answer mostly on queries it already finds. On VUE-TR-V2, greedy decoding overlaps the event in 244 of 300 queries, and these queries give 87\% of the best-of-9 gain, through better start and end times among the samples. Only 16 queries have the greedy answer at the wrong place and some sample at the right one, so a perfect choice of place would add about 1.2 mIoU. This pattern holds across all VUE-TR video lengths. Among questions where some sample beats greedy decoding by at least 0.1 tIoU, 86 to 93\% improve through boundaries at the same place, depending on video and event length. Where the default answer loses accuracy, in contrast, depends on video length. On videos of 30 minutes or more, 30.5\% of greedy answers lie at the wrong place, and they cause 50.4\% of the lost mIoU (\cref{sec:app-errors}). In 28 of the 118 queries on these videos, none of the nine answers reaches the event. Sampling thus mostly offers better boundaries, while on the longest videos about half of the error comes from searching the wrong place, which sampling rarely fixes. Long events add a further difficulty, since 34 to 45\% of them on VUE-TR have references made of several separate spans. Answering again inside the one-minute clips does not give better boundaries than sampling, since the best clip answer, picked with the reference, reaches 52.7 against 58.0 for the best original answer.

\begin{figure*}[t]
\centering
\includegraphics[width=\textwidth]{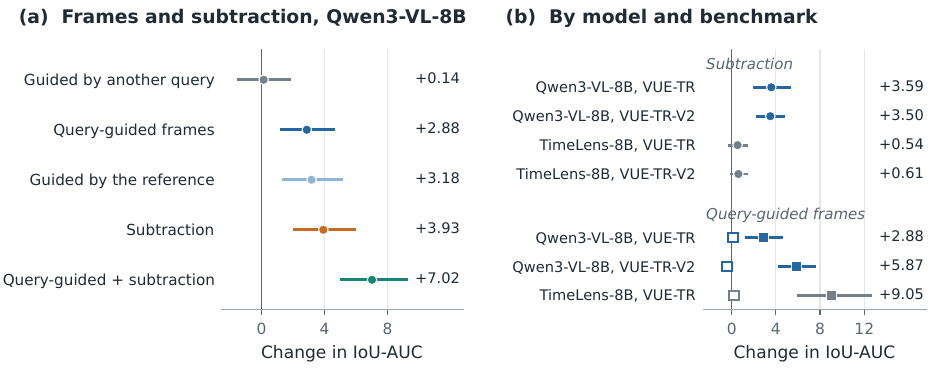}
\caption{\textbf{Two test-time methods on hour-long videos.} VUE-TR and VUE-TR-V2 queries with videos of 30 minutes or more, TimeLens-Bench input with 448 frames, one greedy answer per query. Points show the paired change in the official VUE-TR score, an area under the IoU curve, with 95\% video-level intervals. (a) Qwen3-VL-8B on 533 VUE-TR queries, against evenly spaced frames from the same 1~FPS pool. Frames are placed by an image--text model's match to the query, to another query of the same video, or around the reference interval, and the last two rows subtract, at each decoding step, the token scores the model gives for an all-black video, which removes the answer it would give without the video. (b) Both methods for the base model Qwen3-VL-8B and the grounding model TimeLens-8B. Circles subtract the all-black scores, compared with plain greedy decoding. Squares use query-guided frames, compared with evenly spaced frames as in (a), and are hollow when frames are placed by another query of the same video.}
\label{fig:hourlong}
\end{figure*}

\paragraph{Removing the answer given without the video.} On the longest videos, many answers fall at the wrong place, so we test two methods aimed at the place rather than the boundaries. They use the 533 VUE-TR and 642 VUE-TR-V2 queries whose videos last 30 minutes or more, the TimeLens-Bench input with at most 448 frames, and one generation per query. Scores use the official VUE-TR score, an area under the IoU curve. The first method subtracts, at each decoding step, the token scores the model gives for an all-black video from those for the real video, which removes the answer it would give from the query alone. This is a form of contrastive decoding \citep{li-etal-2023-contrastive}, which earlier work applies to reduce hallucination in image models \citep{Leng_2024_CVPR}. The weight of the subtraction and its other settings were fixed before the test. For Qwen3-VL-8B, the score rises from 9.50 to 13.09 on VUE-TR and from 6.45 to 9.95 on VUE-TR-V2, gains of 3.59 and 3.50 ([1.89, 5.41] and [2.22, 4.85], \cref{fig:hourlong}b). The share of answers that overlap the event grows from 28.0\% to 37.7\% and from 19.6\% to 27.9\%, so the gain comes from finding the place. About one answer in ten gives a time in minutes but labels it seconds, and reading those answers as minutes still leaves gains of 3.92 and 3.28. A subtraction three times as strong adds nothing further, 0.43 and 0.05 ([$-0.72$, 1.63] and [$-0.81$, 0.93]). TimeLens-8B gains only 0.54 and 0.61, with intervals that include zero, so the gain appears on the base model but not on the grounding model.

\paragraph{Placing frames where the query points.} The second method chooses which frames to show, following earlier work that selects frames by their match to the query \citep{Zhang_2025_ICCV}. A separate image--text model scores each frame of a 1~FPS pool against the query, and half of the 448 frames follow these scores while the other half stay evenly spaced, with true timestamps. On VUE-TR, this raises the score of Qwen3-VL-8B by 2.88 ([1.18, 4.66]), close to the 3.18 of frames placed around the reference interval. Frames placed by another query of the same video gain only 0.14, so the gain depends on matching this query (\cref{fig:hourlong}a). With subtraction added, the gain reaches 7.02 ([4.97, 9.29]), or 5.88 when answers given in minutes are read as minutes, so the two methods add up. On the 380 queries with videos of 30 to 60 minutes, reading every frame at 1~FPS gains 4.24 and, with subtraction, 7.27, but it uses 6.7 times as many visual tokens. The gain from query-guided frames replicates on VUE-TR-V2, where they raise the score of Qwen3-VL-8B from 6.35 to 12.19, a gain of 5.87 ([4.17, 7.66]), against $-0.44$ for frames placed by another query. With subtraction added, the gain reaches 8.06 ([6.19, 10.00]). Unlike subtraction, query-guided frames also raise the score of the grounding model, although most of that rise comes from how it writes long times, as shown below. On VUE-TR, they raise the score of TimeLens-8B from 5.58 to 14.62, a gain of 9.05 ([5.87, 12.70]), against $+0.20$ for frames placed by another query (\cref{fig:hourlong}b). On VUE-TR-V2, the score of TimeLens-8B rises from 3.97 to 19.41, a gain of 15.47 ([12.50, 18.54]), against $-0.70$ for frames placed by another query. This gain depends on the image--text model finding the event. We measure how well its frame scores rank frames inside the reference interval above the other frames, where 0.5 is chance and 1 is perfect. On the 154 VUE-TR-V2 queries where this value is at most 0.7, TimeLens-8B gains only 0.29 ([$-0.94$, 1.73]). On videos longer than an hour, query-guided frames alone gain 4.26 for Qwen3-VL-8B on VUE-TR-V2 and 4.66 for TimeLens-8B on VUE-TR. On VUE-TR and VUE-TR-V2 videos of 30 minutes or more, changing where the model looks thus helps the base model and raises the score of the grounding model, and removing the answer given without the video helps the base model, unlike the selection rules above.

\paragraph{How many frames to place.} For TimeLens-8B, placing all 448 frames by the query scores higher than placing half. The score reaches 18.53 on VUE-TR, 3.90 above half ([2.76, 5.10]), a setting chosen on VUE-TR, and 22.93 on VUE-TR-V2, where it adds 3.54 on the 641 queries that also have a control ([1.76, 5.31]). Against evenly spaced frames, the gains are then 12.96 and 19.00 ([9.41, 17.14] and [15.95, 22.30]), while frames placed by another query of the same video gain 2.33 and 1.04 ([0.69, 4.10] and [$-0.35$, 2.51]). For Qwen3-VL-8B, placing more than half of the frames is not better on VUE-TR, with 11.36 at half, 10.35 at three quarters, and 10.09 at all frames, so we keep half for that model. Twice as many evenly spaced frames, with twice the tokens, also help both models on VUE-TR, by 3.07 for Qwen3-VL-8B and 6.12 for TimeLens-8B ([0.98, 5.38] and [3.78, 8.72]). For Qwen3-VL-8B, 448 query-guided frames are not clearly different from these 896 frames ($-1.21$, [$-3.09$, 0.75]). The two benchmarks share videos, and the gains hold on the 452 VUE-TR-V2 queries whose videos are not in VUE-TR, 7.75 for Qwen3-VL-8B and 20.06 for TimeLens-8B ([5.80, 9.93] and [16.53, 23.76]). On VUE-TR videos of 10 to 30 minutes, query-guided frames gain 2.38 for Qwen3-VL-8B and 2.13 for TimeLens-8B ([0.45, 4.33] and [0.12, 4.25]).

\paragraph{The grounding model drops a digit.} The large gains of TimeLens-8B have a simple cause. With evenly spaced frames, it often points at the right moment but writes the time one digit short. For a VUE-TR-V2 event at 2{,}314 to 2{,}397 seconds, it answers 231.0 to 238.0 seconds. Multiplying every time it writes by ten, with nothing else changed, raises its score with evenly spaced frames from 5.58 to 25.43 on VUE-TR and from 3.97 to 18.62 on VUE-TR-V2 (\cref{tab:digit}). Factors of nine and eleven give at most 11.92 and 6.22, so the missing factor is ten. Only 3.6\% and 0.3\% of these answers end past 600 seconds, although every video lasts at least 1{,}800 seconds. With query-guided frames this share rises to 25.7\% and 27.1\%, and with 896 evenly spaced frames to 13.1\% on VUE-TR, so each of these inputs leads the model to write full numbers more often. To separate this from what the model sees, we score each answer as written and with its times multiplied by ten and keep the better of the two, for both kinds of frames. This choice uses the reference, so it is an upper bound for both alike. The gain from query-guided frames then falls from 12.96 to 1.85 on VUE-TR ([$-0.21$, 4.06]) and from 19.00 to 7.79 on VUE-TR-V2 ([5.41, 10.21]). Qwen3-VL-8B does not drop digits, since the same factor of ten lowers its scores from 8.51 to 4.22 and from 6.35 to 2.16. For the base model, query-guided frames thus change what the model sees, while for TimeLens-8B most of the gain lies in how it writes the time. Its training videos last a few minutes, which may explain why it rarely writes times with four digits. We have not repeated this check on the 10 to 30 minute videos or on MomentSeeker.

\begin{table}[t]
\centering
\footnotesize
\setlength{\tabcolsep}{4pt}
\begin{adjustbox}{max width=\linewidth}
\begin{tabular}{@{}lrr@{}}
\toprule
\textbf{TimeLens-8B, 448 frames} & \textbf{VUE-TR} & \textbf{VUE-TR-V2} \\
\midrule
\multicolumn{3}{@{}l}{\emph{Evenly spaced frames}} \\
\quad As written & 5.58 & 3.97 \\
\quad Every time multiplied by ten & 25.43 & 18.62 \\
\quad Better of the two per query & 29.00 & 22.08 \\
\multicolumn{3}{@{}l}{\emph{Frames placed by the query}} \\
\quad As written & 18.53 & 22.93 \\
\quad Every time multiplied by ten & 15.12 & 7.77 \\
\quad Better of the two per query & 30.86 & 29.86 \\
\midrule
Gain from placing, as written & $+12.96$ & $+19.00$ \\
Gain from placing, better of the two & $+1.85$ & $+7.79$ \\
\bottomrule
\end{tabular}
\end{adjustbox}
\caption{\textbf{The missing digit of TimeLens-8B on hour-long videos.} Official VUE-TR score on 533 VUE-TR and 642 VUE-TR-V2 queries with videos of 30 minutes or more, with all 448 frames either evenly spaced or placed by the query. The better of the two is chosen per query with the reference, so it is an upper bound for both kinds of frames. Intervals are given in the text.}
\label{tab:digit}
\end{table}

\paragraph{A third benchmark.} On MomentSeeker, the gains are smaller. With the same input and score, on its 279 queries with videos of ten minutes or more, from 31 videos, query-guided frames gain 1.85 ([0.16, 4.08]) for Qwen3-VL-8B and 3.90 ([1.68, 5.84]) for TimeLens-8B, and only the second gain stays above frames placed by another query, by 2.40 ([0.15, 4.25]). On the 117 queries from six videos of 30 to 60 minutes, TimeLens-8B rises from 4.35 to 10.99 against 4.87 with another query, so the part that depends on the query appears there, on few videos. On videos of 10 to 30 minutes another query gains as much, and over an hour no frame placement helps. These events last a median of seven seconds, and even frames placed around the reference interval score about 3.5. On MomentSeeker, query-guided frames thus give a gain that depends on the query only for the grounding model, and only on videos of 30 to 60 minutes.

\finding{On long videos, helping the model find the place works better than choosing among its answers.}{Selecting among sampled answers does not beat the default answer, while a tight clip helps where the first look is sparse, query-guided frames help a base model and, less clearly, a grounding model that often writes long times one digit short, and removing the answer given without the video helps a base model.}

\section{How Do Training Objectives Affect Grounding?}
\label{sec:app-training}

While a reward points to the better answers, it does not tell the model which part of an answer to change. We therefore first vary how the objective turns rewards into updates, with the questions fixed, and then vary the questions. Unless stated otherwise, runs start from \tlsft{} with 2{,}500 questions, 100 GRPO steps, eight answers per question, 2 FPS input, a temporal-overlap reward and learning rate \(10^{-6}\), with no reference-policy KL penalty. Evaluation uses one greedy answer per query.

For video--query pair \(x=(v,q)\) with reference \(y\), answer \(o_i\) gives interval \(\hat y_i\) and reward \(r_i=\mathrm{tIoU}(\hat y_i,y)\). Advantages are mean-centred,
\[
\mu=\frac{1}{G}\sum_{i=1}^{G}r_i,\qquad A_i=r_i-\mu.
\]
Unlike GRPO-style \((r_i-\mu)/(\sigma+\varepsilon)\), we do not divide by the group standard deviation. Without this division, low within-group reward variance keeps advantages near zero, and identical rewards give no gradient.

Each answer's reward applies to its generated tokens, not prompt or padding. For token \(o_{it}\), let
\[
\rho_{it}=\frac{\pi_\theta(o_{it}\mid x,o_{i,<t})}
{\pi_{\theta_{\mathrm{old}}}(o_{it}\mid x,o_{i,<t})}.
\]
With completion mask \(M_{it}\) and \(Z=\sum_{i,t}M_{it}\), the clipped batch loss is
\[
\begin{gathered}
\bar\rho_{it}=\operatorname{clip}(\rho_{it},1-\epsilon_-,1+\epsilon_+),\\
\ell_{it}=\min(\rho_{it}A_i,\bar\rho_{it}A_i),\\
\mathcal L_{\mathrm{RL}}=-\frac{1}{Z}\sum_{i,t}M_{it}\ell_{it}.
\end{gathered}
\]
With one update per generation, old-policy probabilities are detached copies of current ones. Ratios equal one but keep a gradient through the numerator, so the clipping threshold has no effect on the control in \cref{tab:reward-rank}.

Dividing by the total completion-token count weights every generated token equally before its answer-level advantage applies. A longer answer thus adds more tokens to the update than a shorter one with equal advantage, unlike averaging a token-normalized loss per answer. We then change the advantages, add supervised losses, or replace the loss on selected answers.

\paragraph{The greedy answer inside the group.}
GRPO compares samples within a group, so the greedy answer scored at test time never gets its own gradient. We ask whether training on it improves its test-time temporal overlap. Let \(o^{\mathrm g}\) be the greedy answer for the same video and query, and \(r^{\mathrm g}\) its temporal-overlap reward. The greedy-relative rule keeps eight answers per group, seven sampled and one greedy, with
\[
A_i=r_i-r^{\mathrm g}\quad(i<G),\qquad A_G=0.
\]
The greedy answer sets the baseline but gets no policy gradient, so samples that beat it are reinforced and worse ones discouraged. This reaches 54.82 on Charades and 52.32 on ActivityNet, against controls of 55.21 and 52.77. Training for 310 steps reaches 53.65 and 53.08, but also grows the difficulty-selected pool from 2{,}500 to 12{,}000 questions, so it tests the combined recipe, not the longer training alone.

A second variant puts the greedy answer in the group mean and update, replacing one sample so the group keeps eight answers:
\[
\begin{gathered}
\tilde\mu=\frac{r^{\mathrm g}+\sum_{i=1}^{G-1}r_i}{G},\\
A_i=r_i-\tilde\mu\quad(i<G),\qquad A_G=r^{\mathrm g}-\tilde\mu.
\end{gathered}
\]
The greedy answer is reinforced or discouraged relative to the samples, at no extra sampling cost. It reaches 55.05 on Charades and 51.85 on ActivityNet.

Greedy answers fall short mainly on long events, so a third variant puts more of the greedy update on them. Duration-dependent weighting scales only the greedy answer's advantage:
\[
A_G^{\mathrm{len}}=\omega(e-s)A_G,\qquad
A_i^{\mathrm{len}}=A_i\quad(i<G).
\]
Weights are \(0,0.37,0.63,1.0\) for reference durations under 5, 5--10, 10--20 and at least 20 seconds, applied after the group mean. This suppresses direct updates to short-event greedy answers, not sample updates or question frequencies. It reaches 55.47 on Charades and 52.89 on ActivityNet, the largest gains among rules keeping the original questions (\cref{tab:credit-full}), though neither is reliable.

Another variant adds supervision on the reference answer, weighted by how much the best sample beats greedy. Its group holds six samples, the greedy answer and a teacher-forced reference, with mean-centred advantages for samples only:
\[
A_i=r_i-\bar r\quad(i\leq G-2),\qquad A_{G-1}=A_G=0,
\]
with \(\bar r\) the samples' mean reward. The reference gets the cross-entropy loss
\[
\mathcal L_{\mathrm{gap}}=\lambda\,
\operatorname{sg}\!\left[\left(\max_{i\leq G-2}r_i-r^{\mathrm g}\right)_+\right]
\operatorname{CE}(o^\star).
\]
Here \(\operatorname{sg}\) is stop-gradient, \((\cdot)_+\) keeps the positive part, and \(\operatorname{CE}\) averages negative log-probability over reference-answer tokens. The margin weight applies even when no sample found the annotated answer, and is zero when none beats greedy. This reaches 53.30 on Charades and 48.77 on ActivityNet, with paired \(t=-9.56\). Only training sees the reference.

\begin{figure*}[t]
\centering
\includegraphics[width=\textwidth]{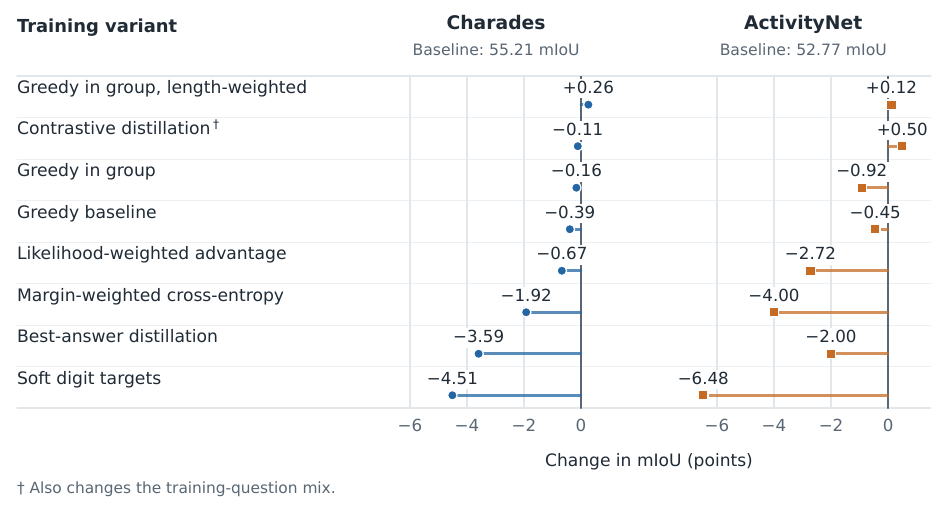}
\caption{\textbf{Ablation on alternative training objectives.} Full-test mIoU change from the grounding baseline on Charades and ActivityNet. Length-weighting the greedy answer helps both slightly, while most selected variants lower mIoU. $^\dagger$ Contrastive distillation also changes the training-question mix. Full configurations and more variants are in \cref{tab:credit-full}.}
\label{fig:credit}
\end{figure*}

\paragraph{Other training rules.}
Mean-centring treats every successful sample alike, regardless of its probability under the current policy. We therefore upweight the positive advantages of rarer successful answers. Rarity is mean token surprisal, so longer answers are not favored by default. Each group keeps its total positive advantage, and negative advantages are unchanged. This reaches 54.54 on Charades and 50.04 on ActivityNet.

We also build soft targets from the timestamp digits in a sampled group. Where the eight answers disagree, each digit gets target mass in proportion to the total reward of answers containing it. An auxiliary cross-entropy loss learns this distribution alongside mean-centred GRPO that includes the greedy answer. This variant scores lowest in \cref{tab:credit-full}, 50.70 on Charades and 46.29 on ActivityNet. We attribute this to the target construction. Unlike the reference-derived soft SFT targets in \cref{sec:app-sft}, each digit gets its whole answer's reward, so it is reinforced in accurate and inaccurate boundaries alike.

Self-distillation uses the best answer as teacher context when its reward is over one standard deviation above the group mean. The best answer keeps its update, as do groups below the threshold. For each other answer, we put the best answer in the prompt and compute a detached next-token distribution under the student's prefix. A tokenwise KL loss then replaces that answer's GRPO loss. This transfers the teacher's distribution rather than training every answer to copy the best string. It reaches 51.62 on Charades and 50.78 on ActivityNet.

Contrastive self-distillation also conditions on a low-reward answer in the same template. With unconditioned, best-answer-conditioned and low-reward-answer-conditioned next-token distributions \(p_0\), \(p_+\) and \(p_-\), the detached target is
\[
p_{\mathrm{teach}}(z)\ \propto\ p_0(z)\frac{p_+(z)}{p_-(z)}.
\]
We minimize \(D_{\mathrm{KL}}(p_\theta\Vert p_{\mathrm{teach}})\) on selected answer tokens. Shared prompt effects cancel only where they shift log-probabilities alike, so the teacher may be biased. The negative is the worst other answer, or the next-worst when the student is worst. This run also uses length-balanced questions, reaching 55.10 on Charades and 53.26 on ActivityNet. Ordinary GRPO on this balanced mix reaches 54.86 on ActivityNet, so the contrastive loss alone cannot explain the gain.

PKPO \citep{NEURIPS2025_df8a1a63} rewards a group for its best answers rather than its average, transforming group rewards to optimize the expected maximum of \(k\) samples before computing advantages. We anneal \(k\) from eight to one and decode greedily. The model reaches 55.13 on Charades, 0.29 above its own matched control of 54.84 but 0.08 below the shared 55.21 control. Among rules that keep the question pool fixed, the largest gains over the shared controls are 0.26 on Charades and 0.12 on ActivityNet (\cref{fig:credit}). Changing how reward is shared among answers thus gives no reliable gain, so we keep the mean-centred advantage.

\begin{table*}[t]
\centering
\footnotesize
\renewcommand{\arraystretch}{1.05}
\setlength{\tabcolsep}{4.5pt}
\begin{adjustbox}{max width=\textwidth}
\begin{tabular}{@{}lrrrr@{}}
\toprule
\textbf{Reward-training variant} & Charades$^{\mathrm{TL}}$ & ActivityNet$^{\mathrm{TL}}$ & QVHighlights$^{\mathrm{TL}}$ & Paired $t$ \\
\midrule
\tlrepro{} & 55.21 & 52.77 & 65.32 & \na \\
Greedy answer added to the group & 55.05\dneg{0.16} & 51.85\dneg{0.92} & \na & \na \\
Greedy answer added, advantage length-weighted & 55.47\dpos{0.26} & 52.89\dpos{0.12} & \na & \na \\
Samples scored against the greedy answer & 54.82\dneg{0.39} & 52.32\dneg{0.45} & \na & \na \\
Samples scored against the greedy answer, 310 steps & 53.65\dneg{1.56} & 53.08\dpos{0.31} & \na & \na \\
Soft targets over alternative timestamp digits & 50.70\dneg{4.51} & 46.29\dneg{6.48} & \na & \na \\
Advantages weighted by how unlikely the answer was & 54.54\dneg{0.67} & 50.04\dneg{2.72} & \na & \na \\
Self-distillation from the best answer in the group & 51.62\dneg{3.59} & 50.78\dneg{2.00} & \na & \na \\
Contrastive self-distillation, on the balanced question mix$^\dagger$ & 55.10\dneg{0.11} & 53.26\dpos{0.50} & \na & 2.00 \\
PKPO best-of-$k$ reward transform & 55.13\dneg{0.08}$^\ddagger$ & \na & \na & \na \\
Cross-entropy on the true answer, weighted by the best-sample margin & 53.30\dneg{1.92} & 48.77\dneg{4.00} & \na & $-$9.56 \\
\bottomrule
\end{tabular}
\end{adjustbox}
\caption{\textbf{Training objectives after supervised fine-tuning.} Runs start from \tlsft{} and change its GRPO stage. By default, training uses eight answers per group, 2{,}500 questions, 100 steps, one seed, 2 FPS and temporal-overlap reward. Cells give mIoU on full TimeLens test splits, with the change from the 55.21/52.77/65.32 control in parentheses. Paired $t$-statistics appear where available. The 310-step run changes training duration and $^\dagger$ the question distribution. $^\ddagger$ gains $+0.29$ over its own Charades control of 54.84 and $-0.08$ against 55.21. No objective-only rule gives a reliable test-set gain.}
\label{tab:credit-full}
\end{table*}

\paragraph{Training-question distribution.}
Holding everything else fixed, we now vary the training questions, asking whether they matter more than the training rule (\cref{tab:questions-full}). The default recipe picks difficult examples by overlap scores on the training annotations. Each question \(q\) has a score \(s_q\), the tIoU of the starting model's answer with its annotation, so a lower score marks a harder question. From a set of questions \(\mathcal Q\), questions are drawn without replacement with probability
\[
P_{\mathrm{diff}}(q\mid\mathcal Q)\propto\frac{1}{n_{\mathcal Q}(s_q)}\exp\!\Big(-\frac{(s_q-0.05)^2}{2\cdot 0.2^2}\Big),
\]
where \(n_{\mathcal Q}(s_q)\) counts the questions of \(\mathcal Q\) in the same twentieth of the score range. Hard questions are thus preferred, and common scores are not drawn more often. Length balancing splits this pool into four reference-duration groups \(\mathcal Q_b\), \([0,5)\), \([5,10)\), \([10,20)\) and \([20,\infty)\) seconds, and draws 625 questions from each by the same difficulty rule, so that
\[
P_{\mathrm{bal}}(q)=\frac{1}{4}P_{\mathrm{diff}}(q\mid\mathcal Q_{b(q)}).
\]
Group shares are thus equal, but questions within a group are not drawn uniformly. Reference annotations only build the training set, and testing keeps the control's unconditioned greedy decoding.

Length balancing raises ActivityNet from 52.77 to 54.86 mIoU and QVHighlights from 65.32 to 68.16, with paired \(t\)-statistics of 7.72 and 6.44. Charades stays at 55.20. The same models serve all three benchmarks, with no QVHighlights questions in training. A same-seed repeat, a second and separate training run of the same configuration with the same random seed, reaches 54.98 on Charades and 54.50 on ActivityNet, 0.22 and 0.36 away from the first balanced run.

We also select questions by best-of-eight gain over greedy, or give equal shares to reference-derived correction types (expansion, contraction, earlier or later shift). Both move Charades and ActivityNet mIoU by under half a point. A large sampled gain on a training question does not show that training on it helps the greedy answer.

Grouping by greedy-predicted duration lowers Charades to 53.65 and ActivityNet to 51.63. It also picks questions within each group by sampled gain. Overlong predictions can put short reference events in a long-duration group, and underlong ones can make long events look short. Since the within-group rule also changes, this run cannot separate predicted from reference duration. The successful controlled comparison groups by reference duration and keeps difficulty-based selection within groups. Apart from contrastive distillation, no objective change was trained on the balanced mix, so whether objective and mix effects add up remains open.

\begin{table*}[t]
\centering
\footnotesize
\renewcommand{\arraystretch}{1.05}
\setlength{\tabcolsep}{4.5pt}
\begin{adjustbox}{max width=\textwidth}
\begin{tabular}{@{}lrrrr@{}}
\toprule
\textbf{Training-question distribution} & Charades$^{\mathrm{TL}}$ & ActivityNet$^{\mathrm{TL}}$ & QVHighlights$^{\mathrm{TL}}$ & Paired $t$ \\
\midrule
\tlrepro{} & 55.21 & 52.77 & 65.32 & \na \\
\rowcolor[HTML]{E8F0FB}
Equal share per event-length group & 55.20\dzero{0.00} & 54.86\dpos{2.09} & 68.16\dpos{2.84} & 7.72, 6.44 \\
\quad Length-balanced run, same-seed repeat & 54.98\dneg{0.23} & 54.50\dpos{1.73} & \na & \na \\
Best-of-eight improvement over greedy & 55.55\dpos{0.34} & 52.83\dpos{0.06} & \na & \na \\
Equal share per correction type & 55.13\dneg{0.08} & 53.17\dpos{0.40} & \na & \na \\
Equal share per predicted length group & 53.65\dneg{1.56} & 51.63\dneg{1.14} & \na & \na \\
\bottomrule
\end{tabular}
\end{adjustbox}
\caption{\textbf{Question sampling after supervised fine-tuning.} Runs start from \tlsft{} and share the 100-step GRPO stage, reward, training rule, seed and 2 FPS input. Only the rule selecting the 2{,}500 training questions changes. Columns give full-test mIoU on the TimeLens splits. Ground-truth length balancing raises ActivityNet from 52.77 to 54.86 (paired $t=7.72$) and QVHighlights from 65.32 to 68.16 ($6.44$). The same-seed rerun differs by 0.22 and 0.36 mIoU on Charades and ActivityNet, a measure of observed nondeterminism, not seed variance or a general significance threshold.}
\label{tab:questions-full}
\end{table*}

\paragraph{A published recipe on our data.}
OraRL (Annotations as Rollouts) adds the annotated interval to each GRPO group as an extra answer. To keep this answer from pushing correct samples down, it takes the baseline from the sampled answers only, scales the above-mean advantages by a bounded factor, gives the annotation its own capped advantage, and keeps only the strongest positive and negative answers. Its authors report 61.8, 63.6, and 72.5 mIoU on the three re-annotated test sets for their 9B model, trained on 284{,}779 supervised and 100{,}032 reinforcement-learning prompts from seven task families, and a 2.4-point gain over GRPO on temporal grounding in a matched multi-task comparison. We implement the advantage rule and the pruning step and check both against the authors' released code, with a largest absolute difference of 0.000 over random and degenerate groups. We then train from \tlsft{} on our 2{,}500 grounding questions for 100 steps with the reported settings, a constant learning rate of \(2\times10^{-6}\) without warmup, no weight decay, gradient clipping at 1.0, no KL penalty, clipping range 0.2, sampling at temperature 1.0 with top-\(p\) 0.85, and answers of up to 2{,}048 tokens. Our trainer forces three changes. Each group has seven sampled answers and the annotation rather than eight and the annotation, pruning therefore keeps three answers rather than four, and each step uses 8 questions rather than 64. The run scores 53.34 mIoU on the full Charades test set, 1.87 below plain GRPO (95\% video-level interval [$-2.55$, $-1.19$]), and 50.59 on ActivityNet, 2.18 below ([$-2.87$, $-1.48$]). Since the advantage rule matches the released code, the gap between the reported scores and ours most likely reflects differences in training settings, namely the size and mix of the training prompts, and possibly the batch size or the number of steps.

To test the number of steps, we train plain GRPO and the OraRL recipe again for 300 steps, three times our budget, with every other setting unchanged. Training three times longer lowers plain GRPO, which gives no sign that 100 steps were too few. At 300 steps it scores 53.36, 50.60, and 63.28 mIoU on Charades, ActivityNet, and QVHighlights, which is 1.85, 2.17, and 2.04 below its 100-step run ([$-2.43$, $-1.27$], [$-2.75$, $-1.58$], and [$-3.06$, $-1.05$]). The loss comes from short events. Events under five seconds fall from 45.6, 39.1, and 49.7 to 42.5, 34.7, and 42.4 mIoU as their answers grow from 4.5, 6.5, and 6.6 to 4.9, 7.8, and 7.2 seconds, while events over forty seconds gain 3.6 and 3.5 on ActivityNet and QVHighlights. The OraRL recipe instead scores higher at 300 steps than at 100, 54.30 against 53.34 on Charades and 53.09 against 50.59 on ActivityNet, and reaches 63.92 on QVHighlights, where its 100-step run was not scored. Compared with plain GRPO at 100 steps, it writes shorter answers for events under five seconds, 5.0 against 6.5 seconds on ActivityNet, and gains there on all three benchmarks, but it loses on events of five to forty seconds. At 300 steps it is above plain GRPO by 0.94, 2.50, and 0.64 ([0.08, 1.70], [1.80, 3.24], and [$-0.50$, 1.79]), with only the QVHighlights interval including zero. Against plain GRPO at 100 steps, however, it changes mIoU by $-0.92$, $+0.33$, and $-1.40$ ([$-1.65$, $-0.20$], [$-0.35$, 1.03], and [$-2.43$, $-0.35$]). The order of the two objectives thus differs between 100 and 300 steps on Charades and ActivityNet, but neither 300-step run reliably beats plain GRPO at 100 steps.

\paragraph{Separate credit for each boundary.} A separate run tests an objective that credits the start and the end of an answer on their own. Within each group, the start of every answer is paired with the end of every other, and the mean overlap of these combinations with the annotation gives one advantage for the start tokens and one for the end tokens. The run starts from released TimeLens-8B and trains for 100 GRPO steps on the length-balanced mix of TimeLens-100K questions, with a learning rate of $2\times10^{-6}$. On all 3{,}363 Charades questions, mIoU changes by $+0.19$ ([$-0.23$, 0.59]). The mean error of the end, the boundary that the objective most affects, falls from 2.46 to 2.39 seconds ([$-0.12$, $-0.01$] for the change), and answers become shorter, 6.15 against 6.47 seconds, while annotated events last 5.52 seconds on average. Events over fifteen seconds, however, lose 1.36 mIoU. The objective thus changes the answers as intended without improving mIoU.

\finding{No objective-only change gives a reliable gain.}{Most of them lower accuracy at the default budget.}

\subsection{Recall under alternative training rules}
\label{sec:app-credit-recall}

Mean overlap rewards partial coverage, whereas recall needs precision at a set threshold. Below, we examine whether the alternative objectives improve localization at specific thresholds. For the single interval from greedy decoding, recall at threshold \(\tau\) is
\[
\mathrm{R}@\tau=\frac{100}{N}\sum_{n=1}^{N}
\mathbf{1}\!\left[\mathrm{tIoU}(\hat y_n,y_n)\geq\tau\right].
\]
\Cref{tab:credit-recall} adds recall on the same complete test splits to \cref{tab:credit-full}. These metrics score one prediction per query, not the best of several samples.

The threshold results match the small mIoU gains. Weighting the greedy answer by event length lifts Charades recall at all three thresholds, by at most 0.36 points. On ActivityNet it raises recall at 0.3 and 0.7 and slightly lowers it at 0.5. Scoring samples against the greedy answer raises Charades recall at 0.3 but lowers it at stricter thresholds. A modest gain in coarse overlap thus need not mean sharper boundaries.

Soft timestamp-digit targets cause the largest losses. Against the control, recall at 0.7 drops 6.54 points on Charades and 8.69 on ActivityNet. Best-answer distillation also lowers recall at every threshold on both benchmarks. We find no evidence that distilling sampled alternatives improves greedy overlap or recall under these objectives.

\begin{table*}[t]
\centering
\footnotesize
\renewcommand{\arraystretch}{1.05}
\setlength{\tabcolsep}{4pt}
\begin{adjustbox}{max width=\textwidth}
\begin{tabular}{@{}lrrrrrr@{}}
\toprule
& \multicolumn{3}{c}{Charades$^{\mathrm{TL}}$} & \multicolumn{3}{c}{ActivityNet$^{\mathrm{TL}}$} \\
\cmidrule(lr){2-4}\cmidrule(l){5-7}
\textbf{Training variant} & R@0.3 & R@0.5 & R@0.7 & R@0.3 & R@0.5 & R@0.7 \\
\midrule
\tlrepro{} & 76.45 & 62.38 & 35.59 & 67.76 & 57.64 & 40.58 \\
Greedy answer added to the group & 76.57 & 62.06 & 35.59 & 67.07 & 56.69 & 39.53 \\
Greedy answer added, advantage length-weighted & 76.75 & 62.74 & 35.71 & 68.00 & 57.56 & 40.91 \\
Samples scored against the greedy answer & 76.75 & 61.46 & 34.97 & 67.47 & 57.09 & 40.09 \\
Soft targets over alternative timestamp digits & 74.04 & 55.13 & 29.05 & 63.00 & 48.80 & 31.89 \\
Advantages weighted by answer rarity & 76.51 & 61.52 & 34.76 & 65.04 & 54.64 & 37.71 \\
Self-distillation from the best answer & 73.83 & 59.56 & 30.72 & 64.78 & 55.64 & 37.96 \\
Margin-weighted cross-entropy on the reference answer & 75.80 & 61.85 & 31.37 & 63.02 & 53.71 & 36.16 \\
\midrule
\multicolumn{7}{@{}l}{\emph{Additional changes to training duration or questions}} \\
Greedy-relative updates, 310 steps and 12{,}000 questions & 75.23 & 60.15 & 34.14 & 68.67 & 58.29 & 40.69 \\
Contrastive distillation with duration-balanced questions & 76.27 & 62.30 & 35.36 & 68.73 & 58.58 & 41.09 \\
\bottomrule
\end{tabular}
\end{adjustbox}
\caption{\textbf{Recall under alternative training rules.} Full-test recall in percent on 3{,}363 Charades and 4{,}500 ActivityNet queries, from one greedy prediction at 2 FPS. The first block keeps the supervised initialization, 2{,}500 questions and 100-step schedule. The last two rows also change steps or questions. Objectives and mIoU are in \cref{tab:credit-full}.}
\label{tab:credit-recall}
\end{table*}

\subsection{Frame-order rewards}
\label{sec:app-order-reward}

A model that grounds its answer in the video should find that answer less likely when the frames are shuffled. We ask whether a model that prefers the original frame order also places boundaries more accurately, and whether rewarding this preference helps grounding. For each generated answer \(o\), we compare its likelihood under the original video \(v\) and a perturbed video \(\tilde v\). The perturbation shuffles the encoded two-frame temporal groups with a fixed seed. Query and timestamp positions stay, but the visual content at them changes. We teacher-force the same answer on both videos and sum log-probabilities over generated tokens:
\[
\begin{split}
d_\theta(o;v,q)
&=\log\pi_\theta(o\mid v,q)\\
&\quad-\log\pi_\theta(o\mid\tilde v,q),\\
r^{\mathrm{ord}}(o,y)
&=\mathrm{tIoU}(\hat y,y)
+0.1\,\operatorname{sg}[d_\theta(o;v,q)].
\end{split}
\]
The current policy computes this difference, detached before group advantages are formed. It needs no extra annotation and is not length-normalized, although the combined reward still uses the reference interval through tIoU. Training otherwise keeps the supervised initialization, original 2{,}500 questions, eight answers per group and 100-step schedule. Evaluation uses greedy decoding at 2 FPS.

\Cref{tab:order-reward} shows that the auxiliary reward lowers Charades mIoU by 5.43 and recall at every threshold. On QVHighlights \citep{NEURIPS2021_62e09734}, mIoU moves by only 0.24, with recall up at 0.7 and down at 0.3 and 0.5. The reward thus gives no consistent gain across benchmarks or thresholds.

Averaged over the first and last ten updates, the mean likelihood difference grows from 4.78 to 21.17 nats. Over the same updates, the mean within-group standard deviation of tIoU falls from 0.194 to 0.039. These training measurements do not show that the auxiliary term caused the drop in reward variation. They show that a stronger preference for the original frame order can coexist with worse test-set localization. At this weight, order sensitivity cannot replace boundary accuracy, so we leave it out of the reward.

\begin{table*}[t]
\centering
\footnotesize
\renewcommand{\arraystretch}{1.05}
\setlength{\tabcolsep}{5pt}
\begin{tabular}{@{}llrrrrr@{}}
\toprule
\textbf{Benchmark} & \textbf{Reward} & R@0.3 & R@0.5 & R@0.7 & mIoU & $\Delta$ mIoU \\
\midrule
Charades$^{\mathrm{TL}}$ & Temporal overlap & 76.45 & 62.38 & 35.59 & 55.21 & \na \\
& + frame-order term & 67.62 & 52.75 & 30.95 & 49.78 & $-5.43$ \\
\midrule
QVHighlights$^{\mathrm{TL}}$ & Temporal overlap & 79.75 & 70.47 & 55.29 & 65.32 & \na \\
& + frame-order term & 79.43 & 70.02 & 56.07 & 65.56 & $+0.24$ \\
\bottomrule
\end{tabular}
\caption{\textbf{Temporal-order sensitivity as an auxiliary reward.} Full-test results in percent on 3{,}363 Charades and 1{,}541 QVHighlights queries. The auxiliary reward adds 0.1 times the answer's original-minus-shuffled log-likelihood to temporal overlap. Both runs share the supervised initialization and GRPO recipe, differing only in the reward. Each delta is against that benchmark's temporal-overlap control.}
\label{tab:order-reward}
\end{table*}

\section{Where Does Training on More Long Events Help?}
\label{sec:app-strata}

Length balancing should help where the default mix is thinnest, since it keeps very short events from dominating the training pool. We therefore split each test set by reference duration (\cref{tab:strata}). With the initialization and GRPO recipe fixed, we compare greedy mIoU after default and length-balanced training. Training uses four duration groups, the last starting at 20 seconds. Evaluation splits it into 20--40 second events and longer ones, with no resampling or reweighting of test queries.

\begin{figure*}[!t]
\centering
\includegraphics[width=\textwidth]{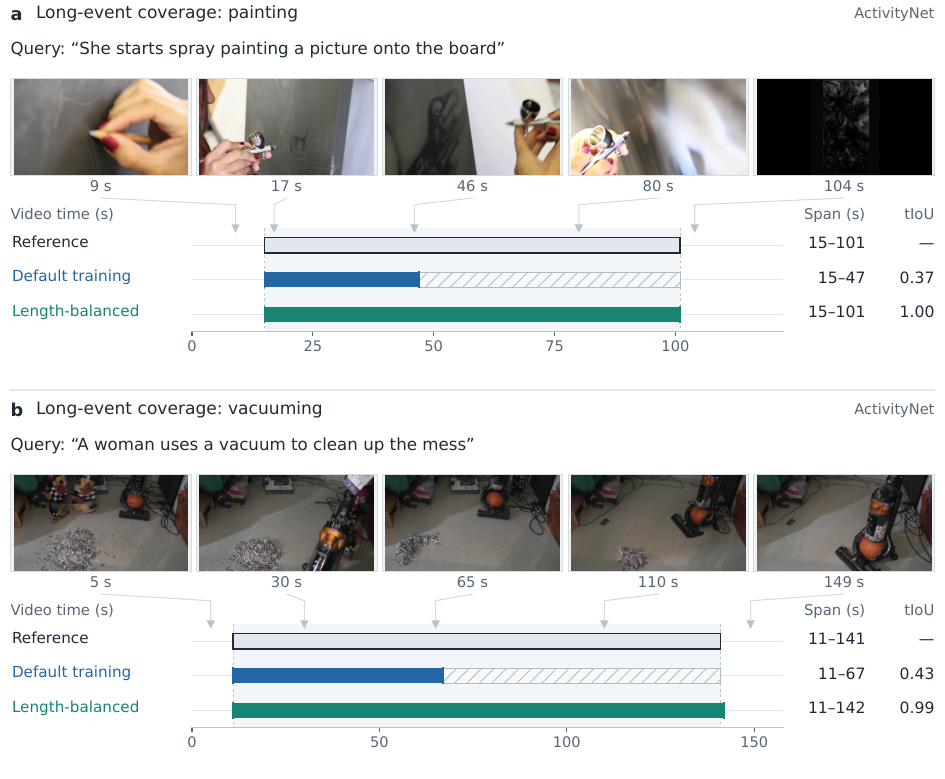}
\caption{\textbf{Length-balanced training recovers more of long events.} Selected \anettl{} test queries from the default versus length-balanced comparison, with the same initialization, GRPO recipe and greedy decoding at 2 FPS. Default predictions stop before the painting and vacuuming events finish, and length-balanced training extends them to within one second of the annotated end. Illustrative cases, not a random sample. Full-test mIoU is 52.77 versus 54.86, and not every query improves. Settings match \cref{tab:strata}. Hatching marks reference coverage outside the prediction.}
\label{fig:qual-balanced}
\end{figure*}

Length balancing helps unevenly, with gains concentrated on long events. Above 40 seconds, ActivityNet rises from 63.9 to 75.3 and QVHighlights from 62.4 to 72.6. Events of 20--40 seconds gain 3.2 and 3.7. Below 10 seconds, changes stay within 1.3 points either way. Charades rises from 76.2 to 84.3 in its longest reported group, 20--40 seconds, which holds only 142 queries. Losses on the more common short events leave Charades at 55.2 overall. The overall score averages over test queries, so equal training shares do not mean equal evaluation weight per duration group. \Cref{fig:qual-balanced} shows two long events that length-balanced training covers better.

A same-seed repeat also improves the longest groups, to 84.6 on Charades and 74.4 on ActivityNet.

\paragraph{How the new mix changes predictions.}
If the mix only taught the model that long events exist, answers for short events would stay the same. Instead, balancing lengthens answers at every event length. On ActivityNet, mean predictions for events under 5 seconds grow from 6.5 to 7.5 seconds against a reference of 2.3, and those for events over 40 seconds from 66.6 to 85.1 seconds against 98.1. The change is largest for long events, and short events barely change in accuracy. The gains are not fully explained by matching the test distribution either. On Charades, where only 4\% of events last twenty seconds or more, the new mix moves the training questions further from the test durations, yet mIoU stays flat, 55.20 against 55.21.

\paragraph{Is the gain a general shift toward longer answers?}
Because balancing lengthens answers at every event length, the model might have learned only to give longer answers, not which events are long. Such a general shift toward longer answers does not explain the gain. As a control, we stretch the grounding baseline's answers until they have the length distribution of the length-balanced model's answers, without new training and without labels. Each answer keeps its rank in length among the baseline's answers and takes the length at the same rank among the length-balanced model's answers. The longest answer of the grounding baseline thus takes the length of the longest answer of the length-balanced model, and so on down the ranks. The change in length is applied at the answer's end, at its start, or around its centre, and we report the best of the three, which is the end. If a general shift explained the gain, these stretched answers should score close to the length-balanced model. Instead, they score 50.47 mIoU on ActivityNet, 2.30 below the unchanged answers ([$-2.56$, $-2.04$]), and 62.01 on QVHighlights, 3.31 below ([$-3.78$, $-2.84$]). On ActivityNet events over forty seconds, the stretched answers last 82.9 seconds on average, close to the 85.1 of the length-balanced model, yet they score 63.2, against 63.9 before stretching and 75.3 for the length-balanced model. On QVHighlights the three scores are 59.8, 62.4, and 72.6. The length-balanced model thus beats the stretched answers by 4.39 mIoU on ActivityNet and 6.16 on QVHighlights ([3.87, 4.93] and [5.28, 7.06]), and by 12.09 and 12.76 on events over forty seconds ([10.11, 14.26] and [10.27, 15.40]). A simpler stretch, which multiplies every length by one factor chosen to match the mean length, scores lower still, 48.25 and 60.65.

The gain comes instead from which answers the model lengthens. For events over forty seconds, the grounding baseline gives an answer shorter than half the event for 33.1\% of ActivityNet and 36.2\% of QVHighlights questions, and the length-balanced model for 18.9\% and 23.5\%. The mean error of the predicted start stays about the same, moving from 7.2 to 7.4 seconds on ActivityNet and from 7.9 to 7.6 on QVHighlights, while the mean error of the predicted end falls from 35.5 to 20.3 and from 35.0 to 22.8 seconds. Giving each baseline answer the length that the length-balanced model predicts for the same question, by moving only its end, reaches 75.0 and 72.0 on these events, close to the 75.3 and 72.6 of the length-balanced model. This version and the stretch above use the same lengths and differ only in which question receives each one. Training on more long events thus teaches the model which answers should end later, which a general shift cannot do.

\paragraph{A mix matched to QVHighlights.} To test whether matching a test set's durations explains the gain, we train one more run that changes only the question mix. It draws training questions in proportion to QVHighlights' event lengths, so that 42\% of them have events of twenty seconds or more, a larger share than in the length-balanced mix. If the gain came from matching the test distribution, this mix should clearly beat the length-balanced mix on QVHighlights and clearly trail it on ActivityNet, whose durations it does not match. It does neither. On QVHighlights it reaches 68.86 mIoU, only 0.70 above the length-balanced mix ([$-0.03$, 1.41]) and 3.54 above the grounding baseline ([2.50, 4.58]). On ActivityNet it still reaches 54.59, a gain of 1.82 over the grounding baseline ([1.21, 2.42]) and within noise of the length-balanced mix ($-0.27$, [$-0.70$, 0.16]). For ActivityNet events over forty seconds, this mix lengthens answers further, to 90.5 seconds, and raises their mIoU to 79.0, against 75.3 with the length-balanced mix. Charades, however, falls by 0.77 against both the grounding baseline ([$-1.29$, $-0.25$]) and the length-balanced mix. The gain thus follows the share of long training events rather than a match to one test set.

Events that run to the end of the video explain part of the long-event gain. On ActivityNet, 242 of the 715 events over forty seconds end within one second of the video end. They gain 12.60 mIoU against 10.73 for the other long events, and account for 38\% of the long-event gain. On QVHighlights, 162 of 345 long events end at the video end, gaining 13.41 against 7.29, which is 62\% of the long-event gain. Most of the ActivityNet gain thus comes from events inside the video, while on QVHighlights most comes from events cut off by the video end.

\begin{figure*}[!t]
\centering
\includegraphics[width=\textwidth]{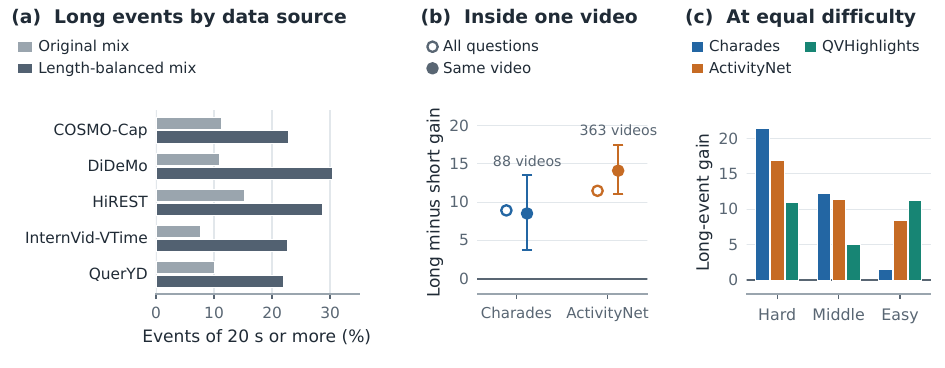}
\caption{\textbf{The length-balanced gain follows event length.} (a) Share of training events of twenty seconds or more in each TimeLens-100K source, for the original and the length-balanced mix of 2{,}500 questions. Each source's share of the questions differs by at most two points between the mixes. (b) Test-set mIoU gain of the length-balanced model over the grounding baseline on long events minus its gain on events under ten seconds, over all questions and within videos that contain both a long and a short event, with 95\% video-level intervals. (c) Gain of the length-balanced model on long events in three equal groups of test questions, split by how well base Qwen3-VL-8B answers them. Long means over forty seconds on ActivityNet and QVHighlights and twenty seconds or more on Charades.}
\label{fig:lengthcheck}
\end{figure*}

\paragraph{Does length stand in for something else?} Event length could stand in for other properties of a question, such as its data source, the kind of video, the annotation style, or its difficulty. If the length-balanced mix also changed one of these, the gain could come from that property instead. The two training mixes differ little in most of these. Both draw from the same five sources of TimeLens-100K in nearly the same shares, and in both the videos last a median of 134 seconds and the queries a median of 13 words. Within every source, the share of events of twenty seconds or more grows from between 8 and 15\% in the original mix to between 22 and 30\% in the length-balanced mix (\cref{fig:lengthcheck}a). One property does change. The default recipe picks difficult questions by an overlap score, where a lower score marks a harder question, and the length-balanced mix applies the same rule inside each of its four length groups (\(P_{\mathrm{diff}}\) in \cref{sec:app-training}). Following TimeLens, the score comes from the model to be trained, and both mixes use the same scores, so they differ in which event lengths they draw, not in how difficulty is measured. In the original mix, which favors hard questions, about 270 of the 2{,}493 questions, or 11\%, have events of twenty seconds or more. Hard long events are rare in the pool, so the length-balanced questions are slightly easier by this score, 0.22 on average against 0.19 for the original mix.

On the test sets, the long-event gain holds when these properties are fixed. Each ActivityNet video shows one activity labeled by one annotator, so comparing events of the same video fixes the activity, the scene, and the annotation style. In the 363 ActivityNet videos with both an event over forty seconds and one under ten seconds, the length-balanced model gains 14.11 mIoU more on the long event than on the short one ([11.05, 17.46]), against 11.48 over all questions (\cref{fig:lengthcheck}b), so the difference does not shrink when the video is fixed. In the 88 Charades videos with both an event of twenty seconds or more and one under ten seconds, this difference is 8.52 ([3.78, 13.51]). QVHighlights has about one question per video, so this check does not apply there. To fix difficulty, we split the questions into three equal groups by the overlap of base Qwen3-VL-8B's answers with the reference. This model is neither of the two compared models, so the groups do not depend on either one. Long events gain in every group on ActivityNet, by 16.94, 11.33, and 8.42 mIoU from hard to easy, and on QVHighlights, by 11.02, 5.01, and 11.31, while on Charades they gain in the hard and middle groups but only 1.55 in the easy one (\cref{fig:lengthcheck}c). The gain also holds for short, middle, and long queries, counted in words. On the test sets, these results suggest that event length, not the video, its annotation, the query, or question difficulty, is the primary factor associated with the gain.

\paragraph{Do easier training questions explain the gain?} The length-balanced questions are slightly easier for the starting model, so we train once more on the original length mix, drawn so that its questions are as easy by the overlap score, 0.217 against 0.220, with everything else unchanged. Overall, this run gains almost as much as the length-balanced mix, 1.89 mIoU on ActivityNet ([1.32, 2.44]) and 2.03 on QVHighlights ([1.23, 2.85]), against 2.09 and 2.84, and the two runs do not differ significantly ($+0.21$ [$-0.36$, 0.76] and $+0.81$ [$-0.09$, 1.68]). Charades changes by $-0.09$. It gains in a different place, however. Easier questions mainly help short events, raising ActivityNet events under five seconds from 39.1 to 42.8 mIoU and QVHighlights ones from 49.7 to 54.6, while long events barely move, from 63.9 to 66.4 and from 62.4 to 65.5, against 75.3 and 72.6 for the length-balanced mix. For ActivityNet events over forty seconds, its answers last 71.6 seconds, against 85.1 for the length-balanced model and 98.1 in the reference. Easier questions can thus account for the overall gain of the length-balanced mix, while its long-event gain comes from showing more long events.

\paragraph{A second model family.} We repeat the comparison on TimeLens-7B, the released Qwen2.5-VL-7B grounding model that its authors trained with reinforcement learning on TimeLens-100K. Two runs from it differ only in duration mix, each a 100-step GRPO stage on 2{,}500 questions. Against the original mix, length balancing adds 2.91 mIoU on ActivityNet and 7.94 on QVHighlights, with 95\% video-level intervals of [2.17, 3.66] and [6.74, 9.12]. Events over forty seconds gain 21.16 and 21.77, and those of 10 to 40 seconds 5.96 and 9.39. Short events lose more than on Qwen3-VL, 2.08 to 3.08 below ten seconds on all three benchmarks. This leaves Charades 0.88 lower ([$-1.56$, $-0.20$]) despite a gain of 10.28 on its events of 10 to 40 seconds. Continued training on the original mix lowers the released model on every benchmark, from 49.06, 46.33, and 55.94 mIoU to 47.67, 44.44, and 53.55. We therefore also compare with the released model. The balanced run reaches 46.80, 47.34, and 61.50, the only run above the released model on ActivityNet and QVHighlights, where it adds 1.01 and 5.56, while it loses 2.26 on Charades. Evaluated at 4 FPS, the balanced run adds 2.56 on ActivityNet and 7.50 on QVHighlights and loses 1.24 on Charades against the original-mix run. These results suggest that the duration pattern transfers to a second model family.

\begin{table*}[t]
\centering
\footnotesize
\renewcommand{\arraystretch}{1.05}
\setlength{\tabcolsep}{4.5pt}
\begin{adjustbox}{max width=\textwidth}
\begin{tabular}{@{}llrrrrrr@{}}
\toprule
& & \multicolumn{5}{c}{\textbf{GT length (s)}} & \\
\cmidrule(lr){3-7}
\textbf{Benchmark} & \textbf{Training-question distribution} & 0--5 & 5--10 & 10--20 & 20--40 & 40$+$ & All \\
\midrule
\multirow{3}{*}{\chartl{}} & SFT + GRPO, difficulty sampling & 45.6 & 66.7 & 75.6 & 76.2 & \na & 55.2 \\
 & + Ground-truth length balancing & 45.0 & 65.9 & 77.1 & 84.3 & \na & 55.2 \\
 & \quad Length-balanced run, same-seed repeat & 44.4 & 66.3 & 77.4 & 84.6 & \na & 55.0 \\
\midrule
\multirow{3}{*}{\anettl{}} & SFT + GRPO, difficulty sampling & 39.1 & 58.6 & 63.2 & 66.0 & 63.9 & 52.8 \\
 & + Ground-truth length balancing & 39.4 & 57.6 & 63.4 & 69.2 & 75.3 & 54.9 \\
 & \quad Length-balanced run, same-seed repeat & \na & \na & \na & \na & 74.4 & 54.5 \\
\midrule
\multirow{2}{*}{\qvhtl{}} & SFT + GRPO, difficulty sampling & 49.7 & 66.2 & 74.3 & 77.0 & 62.4 & 65.3 \\
 & + Ground-truth length balancing & 49.0 & 64.9 & 75.0 & 80.7 & 72.6 & 68.2 \\
\bottomrule
\end{tabular}
\end{adjustbox}
\caption{\textbf{Test-set effects of length-balanced training by duration.} Greedy mIoU on full test splits at 2 FPS by ground-truth duration in seconds. All runs start from \tlsft{} with a 100-step GRPO stage, 2{,}500 training questions and one seed, and differ only in question sampling. The original mix selects by difficulty, while length balancing gives each duration group an equal share. The same-seed repeat measures observed nondeterminism and keeps an ActivityNet gain of 1.73 over the grounding baseline (95\% interval [1.20, 2.28]). Gains concentrate in long events. Charades has 142 queries in its longest reported group, 20--40\,s. Missing entries were not reported, and other training changes are not shown.}
\label{tab:strata}
\end{table*}

\finding{More long training events mainly help long events.}{Short events change within noise for the grounding baseline but lose more in the two other model families.}

\section{Do the Training Findings Hold for InternVL?}
\label{sec:app-internvl}

The controlled training runs above use Qwen models, and TimeLens-7B is built on Qwen2.5-VL, so both trained families come from one developer. We therefore repeat the two main training comparisons, changing the objective and training on the length-balanced mix, on InternVL3.5-4B. This model comes from another developer and has its own vision encoder and training recipe, although its language model starts from Qwen3-4B. Because no grounding model of this family has been released, we train both stages ourselves. Each supervised run fine-tunes the released model on 10{,}000 TimeLens-100K questions for one epoch, with the vision encoder frozen and the video read at 2~FPS with at most 64 frames. One run draws its questions at random from the training pool, and the other gives each of the four duration groups of \cref{sec:lenbal} an equal share. GRPO then starts from the supervised model trained on randomly drawn questions and runs for 100 steps with eight questions per step and eight answers per question. Three runs keep the original mix and use plain GRPO, the greedy-baseline objective, or the greedy-in-group objective with the length weight (\cref{sec:credit}). A fourth keeps plain GRPO and uses the length-balanced mix. All models answer greedily on the full test sets.

\begin{figure*}[t]
\centering
\includegraphics[width=\textwidth]{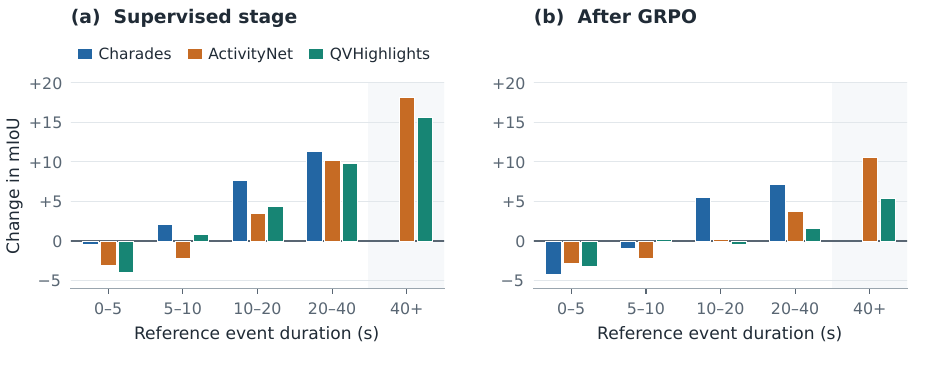}
\caption{\textbf{Training on more long events also helps long events in InternVL3.5-4B.} Change in mIoU from the length-balanced mix by reference event duration, on the full test sets. (a) Supervised fine-tuning on 10{,}000 TimeLens-100K questions, length-balanced against randomly drawn questions. (b) GRPO from the supervised model trained on randomly drawn questions, length-balanced against the original mix. Shading marks events over forty seconds, and Charades has too few of them to show.}
\label{fig:internvl}
\end{figure*}

At the supervised stage, the length-balanced mix helps on every benchmark (\cref{fig:internvl}a). It raises mIoU from 48.06 to 49.69 on Charades, from 39.23 to 41.99 on ActivityNet, and from 48.23 to 53.80 on QVHighlights, gains of 1.62, 2.76, and 5.57 with 95\% video-level intervals of [0.64, 2.62], [1.86, 3.67], and [4.16, 6.97]. On events over forty seconds, ActivityNet rises by 18.20 ([15.59, 20.78]) and QVHighlights by 15.63 ([12.10, 19.25]), and the mean predicted length of these ActivityNet events grows from 34.1 to 58.2 seconds against a true 98.1. Events under five seconds lose 0.4 to 3.9 points.

After GRPO, the pattern is the same for long events, but short events lose more (\cref{fig:internvl}b). Plain GRPO reaches 52.60, 46.54, and 59.42 mIoU on Charades, ActivityNet, and QVHighlights. The length-balanced mix adds 10.58 on ActivityNet events over forty seconds ([8.64, 12.63]) and 5.35 on those of QVHighlights ([3.33, 7.47]), but loses 2.9 to 4.2 points on events under five seconds. Overall, it changes mIoU by $+0.50$ on ActivityNet and $+0.70$ on QVHighlights, with intervals that include zero ([$-0.11$, 1.12] and [$-0.18$, 1.59]), and by $-1.85$ on Charades ([$-2.51$, $-1.21$]), where short events dominate.

Changing the objective does not help. Against plain GRPO, the greedy-baseline objective changes mIoU by $-1.44$, $-0.07$, and $-0.04$ on the three benchmarks, and the greedy-in-group objective with the length weight by $-0.28$, $-1.49$, and $-2.88$. Both training findings thus hold for a model from another developer. The objectives we tested do not help, and more long training events help long events, although after GRPO they also cost short events.

\section{Does Changing the Supervised Stage Help?}
\label{sec:app-sft}

Beyond reinforcement learning, we also explore the supervised stage, from supervised targets and architecture to output order and training data. Except for the reward comparison, which changes the GRPO stage of \tlrepro{}, these runs fine-tune Qwen3-VL-8B-Instruct directly and change one thing at a time against a matched control. Their initialization thus differs from the \tlsft{} model used in the reinforcement-stage ablations.

\paragraph{Effect of supervised timestamp targets.}
A boundary one second off can be almost as good as the annotated one, yet cross-entropy treats it as fully wrong. We therefore test targets that also weight nearby boundaries by temporal overlap. Cross-entropy puts all mass on the annotated token, while soft targets spread it over integer-second candidates by overlap with the reference. For \(y=[s,e]\), the start and end distributions are proportional to
\[
\begin{aligned}
p_{\mathrm s}(t)&\propto \exp\!\bigl(\kappa\,\mathrm{tIoU}([t,e],y)\bigr)-1,\\
p_{\mathrm e}(t)&\propto \exp\!\bigl(\kappa\,\mathrm{tIoU}([s,t],y)\bigr)-1,
\end{aligned}
\]
over valid candidate intervals, with \(\kappa=4\). We vary one boundary at a time, the other fixed at its reference, and factorize each distribution onto timestamp digits through conditional marginals under the teacher-forced prefix. A KL loss replaces one-hot cross-entropy at these positions, and other tokens keep the ordinary loss. Architecture and decoding stay unchanged.

Soft targets let a boundary vary by temporal overlap, not a fixed tolerance in seconds. A shifted boundary can keep much target mass if its interval still overlaps the reference well. Since each distribution fixes the other boundary to its annotation, these targets define a supervised loss, not a quality estimate for freely generated start--end pairs.

Soft targets give a modest gain in supervised training on Charades. Charades mIoU rises from 49.24 to 50.19 and Recall@1 at 0.5 from 56.02 to 58.01, with paired \(p\approx0.011\) (\cref{tab:singleturn}). After GRPO, the soft-target model reaches 52.85, only 0.32 above ordinary SFT plus GRPO, a gap that is not statistically significant. The gain thus does not clearly survive reinforcement learning. The supervised gain also turns into a loss on ActivityNet. Before reinforcement learning, the soft-target model scores 44.04 on all 4{,}500 ActivityNet questions against 45.45 for the cross-entropy model, a loss of 1.41 ([$-2.15$, $-0.70$]).

\begin{table}[t]
\centering
\footnotesize
\renewcommand{\arraystretch}{1.05}
\setlength{\tabcolsep}{4pt}
\begin{adjustbox}{max width=\linewidth}
\begin{tabular}{@{}lrrrr@{}}
\toprule
\textbf{Training configuration} & mIoU & R1@0.3 & R1@0.5 & R1@0.7 \\
\midrule
\multicolumn{5}{@{}l}{\emph{Our SFT stage, initialized from Qwen3-VL-8B-Instruct.}} \\
Qwen3-VL-8B (SFT), cross-entropy & 49.24 & 71.13 & 56.02 & 28.40 \\
Overlap-shaped soft targets on the digits, $\kappa=4$ & 50.19 & 72.73 & 58.01 & 28.87 \\
\midrule
\multicolumn{5}{@{}l}{\emph{The soft-target SFT run after a GRPO stage}} \\
Overlap-shaped soft targets, then GRPO & 52.85 & 74.22 & 58.55 & 33.13 \\

\bottomrule
\end{tabular}
\end{adjustbox}
\caption{\textbf{Ablation on timestamp targets in our own SFT stage.} Charades$^{\mathrm{TL}}$ test results on 3{,}363 queries at 2 FPS. Runs fine-tune Qwen3-VL-8B-Instruct directly, not from \tlsft{}. The first two rows change only the supervised target. The last row continues the soft-target model with GRPO, a later stage. Soft targets modestly improve SFT mIoU. The last row alone cannot establish a GRPO-stage advantage, because its matched ordinary-SFT-plus-GRPO control is not shown.}
\label{tab:singleturn}
\end{table}

\paragraph{Effect of architecture and output order.}
We next ask which parts of the model to train and which boundary to write first. With supervised data and optimization fixed, we study the effect of jointly training the vision tower and language model (\cref{tab:sft-architecture}). A separate SFT control with frozen vision and causal attention reaches 51.74 mIoU. Unfreezing the vision tower at a learning rate of \(10^{-6}\) lowers it to 47.29. Joint training gives no benefit under this recipe, but gains under other regimes are not ruled out.

Letting video and query tokens attend both ways, so that video tokens also see the query, with answer tokens still causal, gives 45.74 mIoU. Emitting the end time first and deriving the start gives 50.98. Neither beats the control under the tested supervised recipe. In a separate test-time experiment, reflecting the rotary positions of video tokens when reading the answer leaves mIoU unchanged at 53.73 on 322 queries at 4 FPS. This subset and frame rate differ from the full-test comparisons.

\begin{table}[t]
\centering
\footnotesize
\renewcommand{\arraystretch}{1.05}
\setlength{\tabcolsep}{4pt}
\begin{adjustbox}{max width=\linewidth}
\begin{tabular}{@{}lr@{}}
\toprule
\textbf{Our Qwen3-VL-8B SFT architecture} & mIoU \\
\midrule
Frozen vision tower, causal attention (control) & 51.74 \\
Vision tower trained at learning rate $10^{-6}$ & 47.29 \\
Bidirectional attention over video and query & 45.74 \\
End time emitted first, start derived & 50.98 \\
\bottomrule
\end{tabular}
\end{adjustbox}
\caption{\textbf{Ablation on architecture changes during our own SFT stage.} Charades$^{\mathrm{TL}}$ test set, 3{,}363 queries at 2 FPS. All rows fine-tune Qwen3-VL-8B-Instruct, and the frozen-vision, causal-attention run is the 51.74 control. Each change lowers mIoU. Recall was not reported. This control differs from the supervised-target control in \cref{tab:singleturn}.}
\label{tab:sft-architecture}
\end{table}

\paragraph{Effect of reward shape and format.}
Under temporal IoU, every answer that misses the event scores zero, so a group of misses gives no learning signal. We test a reward that also separates complete misses. With the rest of the recipe fixed, we replace the temporal-overlap reward in \tlrepro{} with generalized IoU \citep{Rezatofighi_2019_CVPR} (\cref{tab:reward-rank}). For predicted and reference intervals with union \(U\) and smallest enclosing interval \(C\), temporal generalized IoU is
\[
\mathrm{GIoU}=\mathrm{tIoU}-\frac{|C\setminus U|}{|C|}.
\]
It equals temporal IoU on overlaps and turns negative with the gap on misses, which then no longer all score zero. The share of groups with identical rewards falls from 1.8\% to 0.3\%, but Charades mIoU is unchanged. Breaking ties thus does not raise Charades mIoU, so we keep the temporal-overlap reward.

We also reward keeping the required answer tags. Without this term, 62\% of training answers omit them, while a weight of 1.0 yields tags in nearly all. Valid tags do not measure localization, so the default keeps the overlap reward alone.

\begin{table}[t]
\centering
\footnotesize
\renewcommand{\arraystretch}{1.05}
\setlength{\tabcolsep}{4pt}
\begin{adjustbox}{max width=\linewidth}
\begin{tabular}{@{}lr@{}}
\toprule
\textbf{Change after supervised fine-tuning} & $\Delta$ mIoU \\
\midrule
Generalised IoU reward & 0.00 \\
Raised upper clipping bound & 0.00 \\
\bottomrule
\end{tabular}
\end{adjustbox}
\caption{\textbf{Ablation on reward design and clipping.} mIoU changes, not absolute scores, for \tlrepro{} against the overlap reward and original clipping bound. Generalized IoU leaves Charades$^{\mathrm{TL}}$ unchanged, and clipping has no effect with one update per generation.}
\label{tab:reward-rank}
\end{table}

\paragraph{Effect of learning to rank answers.}
A ranking objective should update the tokens that tell candidate intervals apart, or it may reshape wording they share. We train the model to rank sampled answers by reference overlap with a listwise objective, applied either to all answer tokens, including wording that similar answers share, or to timestamp tokens only. On all tokens it is unstable, as its loss rises from 6.10 to 9.00 and the output degenerates. On timestamp tokens only, it cuts sampled training overlap from 0.40 to 0.06 within 10 steps. Neither gives a model fit for test evaluation.

\paragraph{Effect of training data and model adaptation.}
Early exploratory runs tested changes to the training data and the model, starting from an SFT model we trained ourselves rather than the released one. The data change kept only the 2{,}500 hardest questions, which should help only if easier questions carry little useful supervision. The model changes trained rank-32 LoRA \citep{hu2022lora} adapters instead of the full model, or added a dense per-frame saliency head. Each run scored below its own control. However, we cannot recover their evaluation sets or confirm that each run changed only one setting, so we report no numbers for these runs and draw no conclusion from them.

\finding{Soft targets help on Charades only before reinforcement learning and lower accuracy on ActivityNet.}{The tested architecture and output-order changes lower accuracy.}

\section{Which Other Approaches Did Not Help?}
\label{sec:app-multiturn}
\label{sec:app-closed}

We also tried several approaches that did not improve grounding. We report them briefly, since their failures may come from our implementations rather than from the ideas themselves, and no main-text claim rests on them.

\paragraph{Multi-turn tool use.} Multi-turn grounding lets the model request video crops, check an interval's boundaries, or compare proposals over several turns before it answers. Each scheme trains from a single-turn Qwen3-VL-8B model and is compared with that model on Charades. Multi-turn self-verification, which asks the model whether each boundary should move, lowers mIoU from 53.2 to 49.1 on 3{,}362 queries. Propose-then-select lowers mIoU from 52.9 to 48.8 on about 1{,}000 queries, and the loss already appears in the first proposal, which scores 48.4. A tool-calling agent scores 36.43 on Charades and 39.66 on ActivityNet, but about 13\% of its answers cannot be parsed, which points to problems in our implementation. The model exploited a reward for improvement between turns. Over training this reward rose from 0.030 to 0.164, while first-turn overlap fell from 0.409 to 0.291 and final overlap stayed between 0.444 and 0.466, so the model learned to give worse first answers rather than better final ones. The prompts are in \cref{sec:app-prompt-templates}.

\paragraph{Span heads instead of text output.}
\label{sec:spanfirst}
\label{sec:app-spanhead}
To test whether writing timestamps as text limits precision, we trained heads that score every candidate interval directly from frozen Qwen3-VL-Embedding-8B \citep{li2026qwen3vlembeddingqwen3vlrerankerunifiedframework} features. The heads fit their training examples closely, reaching 99.84 mIoU when they memorize 32 examples, yet the best of eight models scores only 18.14 on Charades, against 48.30 for Qwen3-VL-8B-Instruct writing timestamps. Their frame scores barely change when the query is swapped for an unrelated one, with cosine similarity of at least 0.983, so they learn salient moments of the video rather than the query. A pointer head trained together with the backbone also fails. Starting from \tlsft{}, it trains on the same 5{,}000 questions and steps as a run with text output and reaches 20.11, 13.47, and 12.69 mIoU on Charades, ActivityNet, and QVHighlights, against 48.26, 45.90, and 54.94 for the text run. These results apply to the tested heads, not to direct span prediction in general.

\paragraph{Training the second look.} Zoom-in re-grounding fixes some wrong answers but breaks some right ones, so we also trained the second look with a two-turn method from work on self-correction (SCoRe) \citep{kumar2025training}. The first turn answers from the whole video, and the second turn sees a denser clip around that answer, with the first answer quoted. On 600 random Charades questions, no run improves the second look, which changes mIoU by $-0.5$ to $-0.1$ against the first answer for Qwen3-VL-8B and TimeLens2-8B, with or without training. Shown its own first answer, the model repeats it word for word in 86 to 99\% of cases, so the training signal is almost always zero. Without the quoted answer, the untrained second look does revise, so quoting the first answer causes the copying.

We therefore train the second look again as a new conversation that holds only the question and the video, sampled densely around the first answer and sparsely elsewhere, with a prompt that names the densely sampled part. Only the second answer is trained, for 300 steps, and its reward is either its overlap with the annotation or its improvement over the first answer. One model writes both answers, so this training can change the first answer as well. On the same 600 questions, the second answer now gives the same interval as the first in only 10 to 13\% of cases for Qwen3-VL-8B and 32 to 39\% for TimeLens2-8B. Still, 60 to 78\% of second answers stay within one second of the first at both ends. The prompt names the part around the first answer, so the second look mostly adjusts boundaries. The trained second look beats the untrained one in all four runs, each model with each reward, by 1.57 to 3.23 mIoU, with every interval above zero. For TimeLens2-8B, the untrained second look lowers mIoU from 57.26 to 55.56. After training with the improvement reward, the first answer scores 57.08 and the second look changes it to 58.54 ($+1.46$, [$-0.34$, 3.25]). With the overlap reward, the two answers score 57.16 and 58.23 ($+1.08$, [$-0.82$, 3.02]). For Qwen3-VL-8B with the overlap reward, the second answer reaches 50.82 against 47.92 for the untrained model's first answer ($+2.90$, [0.99, 4.75]). Of this gain, 2.13 comes from a better first answer and only the rest from the second look. The improvement reward does worse than the overlap reward for Qwen3-VL-8B, 49.15 against 50.82 ($-1.66$, [$-2.57$, $-0.79$]), and no better for TimeLens2-8B, 58.54 against 58.23 ($+0.31$, [$-0.80$, 1.41]). Without the quoted answer, the trained second look thus scores above the untrained one, but on these 600 questions only one gain over the untrained model's first answer is significant.

To see what the second look itself adds, we train a control with ordinary GRPO that learns only the first answer, with the same data, steps, and settings. For Qwen3-VL-8B, the control's first answer scores 50.37, which is 2.45 above the untrained model ([1.34, 3.54]), and its second look, which was never trained, scores 50.49. The second look trained with the overlap reward is no better than the control's first answer ($+0.44$, [$-1.44$, 2.33]), and the control's second look beats the untrained model's second look by 2.91 ([1.52, 4.27]), close to the 3.23 of the trained one. For this model, the gain thus comes from ordinary grounding training and not from training the second look. For TimeLens2-8B, which is already trained for grounding, the control changes little, with a first answer of 56.83 and a second look of 56.06. The second looks trained with the improvement and the overlap reward beat the control's second look by 2.48 and 2.17 ([1.23, 3.78] and [0.58, 3.78]), so this training does improve the second look of TimeLens2-8B. Against the control's first answer, however, their gains of 1.71 and 1.40 have intervals that include zero ([$-0.20$, 3.62] and [$-0.60$, 3.43]). These numbers come from one run per setting.

On longer videos, we test the second look of TimeLens2-8B, trained on TimeLens-100K with the improvement reward, starting from the first answers of the untrained model under its authors' settings. This second look is not the tight clip of \cref{sec:app-tl2long}. It shows the whole video, sampled densely around the first answer and sparsely elsewhere, reads about 6k visual tokens against a limit of 16k for the clip, and its prompt asks for one interval, while 23 to 28\% of these questions have several. On the 682 VUE-TR-V2 questions, the untrained second look lowers mIoU from 45.7 to 40.0 and the trained one raises it to 47.4 ($+1.7$, [0.1, 3.4]), which is 7.4 above the untrained second look ([6.1, 8.8]). On the 489 VUE-TR questions, the trained second look scores 51.3 against 52.8 for the first answer ($-1.6$, [$-3.1$, $-0.1$]) and 5.0 above the untrained one ([3.6, 6.6]). It stays below that tight clip, read by the untrained model, by 2.7 on VUE-TR-V2 ([1.2, 4.1]) and by 3.7 on VUE-TR ([2.2, 5.3]), so training is not the only difference between the two. When the models trained with the improvement and the overlap reward read the tight clip instead, they add 0.3 and 0.2 to the untrained model's clip on VUE-TR-V2 ([$-0.3$, 0.9] and [$-0.4$, 0.8]). Training the second look thus removes the loss of an untrained second look on VUE-TR-V2 and most of it on VUE-TR, but the trained models add no clear gain inside the tight clip.

\paragraph{Retrieval, internal signals, and window selection.} Training-free embedding retrieval reaches 35 mIoU on Charades-STA with its original labels. On 200 of its queries, localization from hidden-state similarity, attention, and per-window likelihood scores 13\%, 6.5\%, and 36\%. A tool that shows several candidate windows at once was compared with free cropping only on training rollouts. None of these was tested on the re-annotated test sets.

\section{Which Datasets Do the Experiments Use?}
\label{sec:app-data}

All main results use the TimeLens-Bench \citep{Zhang_2026_CVPR} re-annotations of three grounding benchmarks, which fix wrong or ambiguous annotations in the original test splits (\cref{tab:data}). They differ mainly in video and event length. Charades-STA \citep{Gao_2017_ICCV} has short indoor videos with short events, while ActivityNet Captions \citep{Krishna_2017_ICCV} and QVHighlights \citep{NEURIPS2021_62e09734} have videos of two to three minutes, and a quarter to two fifths of their events last twenty seconds or more. Training uses TimeLens-100K. The SFT stage uses the weights that TimeLens released for this data, and the GRPO \citep{shao2024deepseekmathpushinglimitsmathematical} stage draws 2{,}500 questions from it, selected by difficulty (\cref{sec:app-settings}). Only 6.4\% of the events in this training pool last twenty seconds or more. Two further samples serve specific checks. A development sample of 1{,}000 TimeLens-100K questions, whose videos do not appear in the test sets, chooses the crop size of re-grounding without using test questions and confirms the frame rate and token budget, which were first chosen on test results. For hour-long videos, we sample 300 ExtremeWhenBench \citep{seo2026naturallanguagetemporalgroundinghourlong} questions in proportion to its three video sources, VideoMME \citep{Fu_2025_CVPR}, LVBench \citep{Wang_2025_ICCV}, and MLVU \citep{Zhou_2025_CVPR}, and we also use the long and ultra-long categories of VUE-TR \citep{viditeam2025vidilargemultimodalmodels} (\cref{sec:app-oracle}). A long-video model is tested on the vision-only queries of VUE-TR and 300 of VUE-TR-V2 \citep{viditeam2026vidi25largemultimodalmodels} (\cref{sec:app-tl2long}), and the controlled bias tests use 1{,}746 questions drawn from Charades, QVHighlights, and VUE-TR (\cref{sec:app-bias}).

\begin{table}[t]
\centering
\footnotesize
\setlength{\tabcolsep}{3pt}
\begin{adjustbox}{max width=\columnwidth}
\begin{tabular}{@{}lrrrrr@{}}
\toprule
& & & \multicolumn{2}{c}{Median length} & Events \\
\cmidrule(lr){4-5}
\textbf{Test set} & Queries & Videos & Video & Event & $\geq$20\,s \\
\midrule
\chartl{} & 3{,}363 & 1{,}313 & 31\,s & 3\,s & 4\% \\
\anettl{} & 4{,}500 & 1{,}455 & 134\,s & 6\,s & 26\% \\
\qvhtl{} & 1{,}541 & 1{,}511 & 150\,s & 15\,s & 42\% \\
ExtremeWhenBench sample & 300 & 149 & 59\,min & 10\,s & \na \\
\bottomrule
\end{tabular}
\end{adjustbox}
\caption{\textbf{Test sets.} The three TimeLens-Bench test sets carry all main results. The ExtremeWhenBench sample is used only for the hour-long checks.}
\label{tab:data}
\end{table}

\begin{figure*}[!t]
\centering
\includegraphics[width=\textwidth]{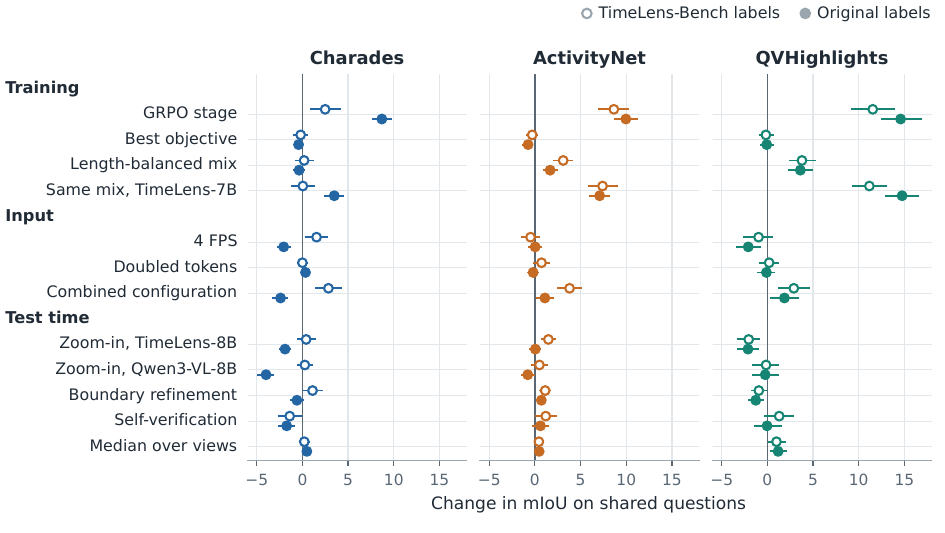}
\caption{\textbf{Training results hold on the original labels, while most gains from closer reading do not.} Change in mIoU against each comparison's own control on the shared questions, those whose wording is the same in both label sets, 872 on Charades, 1{,}314 on ActivityNet, and 484 on QVHighlights. Open circles use the TimeLens-Bench labels and filled circles the original labels. Bars are 95\% video-level intervals. The GRPO stage is compared with the released SFT model, the TimeLens-7B mix with a TimeLens-7B run on the original mix, and the other training and input rows with the grounding baseline at 2~FPS. Best objective is the greedy-in-group objective with the length weight. Zoom-in uses the crop size chosen outside the test sets, and self-verification, the median over views, and boundary refinement use the grounding baseline. The wider crop, the QVQ model, and TimeLens-7B at 4~FPS are reported in the text only.}
\label{fig:origlabels}
\end{figure*}

\paragraph{How do we check the results on the original labels?} Every main result uses the TimeLens-Bench labels. To check whether they depend on this re-annotation, we score saved answers against the original Charades-STA, ActivityNet Captions, and QVHighlights labels on the questions whose wording is the same in both, 872, 1{,}314, and 484 questions, keeping only QVHighlights questions with one labeled window. The two label sets agree at a mean tIoU of 40.90, 49.96, and 71.69. We compare each method with the same control as in the main text under both label sets and generate no new answers (\cref{fig:origlabels}). These shared questions are 26 to 31\% of each test set, so gains on them with the TimeLens-Bench labels can differ from the full-test gains in the main text. They also hold more long events. On ActivityNet 30\% of them last over forty seconds, against 16\% of the full test set, and on QVHighlights 29\% against 22\%.

\paragraph{Which results hold on both label sets?} The training results, the duration bias, the gap to the best sample, and the median over views hold under both label sets. With the original labels, the GRPO stage adds 8.70, 9.96, and 14.59 mIoU over the released SFT model on Charades, ActivityNet, and QVHighlights ([7.57, 9.85], [8.63, 11.25], and [12.46, 16.91]), compared with 2.49, 8.65, and 11.54 with the TimeLens-Bench labels. The label set does change how trained and untrained models compare. On the shared Charades questions, base Qwen3-VL-8B \citep{bai2025qwen3vltechnicalreport} scores 57.25 with the original labels, above the grounding baseline at 46.68, while with the TimeLens-Bench labels it scores 50.39 against 58.41. The greedy-in-group objective with the length weight, the best objective in \cref{tab:training}, still gives no gain, changing mIoU by $-0.42$, $-0.74$, and $-0.07$ ([$-0.97$, 0.11], [$-1.36$, $-0.17$], and [$-0.85$, 0.68]). The length-balanced gain holds on the original labels but is smaller on ActivityNet. With the original labels, it adds 1.67 and 3.61 mIoU on ActivityNet and QVHighlights ([0.83, 2.56] and [2.28, 5.01]), compared with 3.10 and 3.79 with the TimeLens-Bench labels on the same questions. On events over forty seconds under each label set, it adds 5.94 and 7.49 with the original labels ([4.03, 7.90] and [4.11, 11.27]), compared with 11.58 and 9.57 with the TimeLens-Bench labels. For TimeLens-7B, the same mix adds 7.09 mIoU overall on ActivityNet and 14.75 on QVHighlights with the original labels ([5.92, 8.27] and [12.92, 16.65]), against 7.41 and 11.17 with the TimeLens-Bench labels. On Charades the same mix changes TimeLens-7B by $+0.05$ with the TimeLens-Bench labels and $+3.49$ with the original ones ([2.34, 4.59]), against $-0.88$ on the full test set, so its short-event cost does not show on the shared questions. The duration bias itself also appears under the original labels. ActivityNet events that last over forty seconds in the original labels average 82.7 seconds, and the grounding baseline predicts 53.8 seconds for them, base Qwen3-VL-8B 58.8, and the length-balanced model 68.0. The best of sixteen sampled answers of Qwen3-VL-4B, picked with the annotation, again scores far above its greedy answer, by 21.21 mIoU on Charades and 19.84 on ActivityNet with the original labels, against 16.60 and 18.42 with the TimeLens-Bench labels. As in \cref{sec:app-oracle}, this is a diagnostic of sampling spread, not a test-time method. Among the test-time methods, the median over views keeps a small gain, 0.49, 0.47, and 1.18 on the three benchmarks ([0.08, 0.92], [0.02, 0.94], and [0.26, 2.12]). Self-verification keeps its gain on events over forty seconds, 3.71 on ActivityNet and 6.16 on QVHighlights ([1.79, 5.72] and [2.62, 9.90]), although its overall changes of 0.61 and $-0.03$ are within noise ([$-0.31$, 1.52] and [$-1.50$, 1.57]).

\paragraph{Which results depend on the re-annotation?} Most gains from denser frames and from closer looks depend on the re-annotation. On the 872 shared Charades questions, 4~FPS gains 1.55 mIoU with the TimeLens-Bench labels ([0.32, 2.83]) but loses 2.05 with the original ones ([$-2.79$, $-1.32$]). On ActivityNet and QVHighlights, it changes mIoU by $+0.03$ and $-2.09$ with the original labels ([$-0.77$, 0.82] and [$-3.47$, $-0.73$]), and released TimeLens-7B loses 1.71 on Charades at 4~FPS with the same labels ([$-2.93$, $-0.33$]). A doubled token budget at 2~FPS changes mIoU by $+0.34$, $-0.19$, and $-0.10$ with the original labels, and all three intervals include zero, so its ActivityNet gain, 1.53 on the full test set and 0.73 on the shared questions, does not appear either. The combined configuration of \cref{sec:compare} shows the same frame-rate effect. Against the grounding baseline at the default input, it loses 2.39 on Charades with the original labels ([$-3.29$, $-1.55$]) and gains 1.10 on ActivityNet and 1.87 on QVHighlights ([0.14, 2.12] and [0.29, 3.50]), compared with gains of 2.85, 3.80, and 2.90 with the TimeLens-Bench labels. At the input of that configuration, the length-balanced mix alone still adds 1.98 and 4.04 on ActivityNet and QVHighlights with the original labels ([1.06, 2.91] and [2.67, 5.46]). With the original labels the input change alone costs the grounding baseline 2.06, 0.89, and 2.17 mIoU ([$-2.83$, $-1.31$], [$-1.81$, 0.03], and [$-3.52$, $-0.87$]), which is why the configuration gains less than the mix alone. At the same input, the QVQ model scores 2.44, 4.04, and 3.02 below the grounding baseline.

The closer looks follow the same pattern. Zoom-in re-grounding with the crop size chosen outside the test sets loses 1.90 on Charades for TimeLens-8B and 3.98 for Qwen3-VL-8B with the original labels ([$-2.55$, $-1.24$] and [$-4.94$, $-3.06$]). On ActivityNet it changes mIoU by $+0.05$ and $-0.78$ ([$-0.62$, 0.72] and [$-1.56$, $-0.01$]), where the TimeLens-Bench labels give $+1.48$ and $+0.50$ on the same questions. The wider crop keeps a gain for base Qwen3-VL-8B, 1.39 on ActivityNet and 1.58 on QVHighlights ([0.70, 2.10] and [0.33, 2.91]), but not for TimeLens-8B, with 0.40 on ActivityNet ([$-0.17$, 0.96]). Boundary refinement changes Charades mIoU by $-0.60$ ([$-1.33$, 0.16]), against $+1.11$ with the TimeLens-Bench labels, and keeps 0.71 of its 1.13 on ActivityNet ([0.21, 1.26]). On the shared QVHighlights questions it loses under both label sets, 1.27 with the original labels and 0.93 with the TimeLens-Bench labels. With the original labels, one denser pass no longer matches the second look on ActivityNet, where a doubled budget changes mIoU by $-0.19$ and 4~FPS by $+0.03$ while boundary refinement keeps 0.71. The original Charades-STA intervals of the shared questions are longer, 7.73 against 5.34 seconds on average. This suggests that on Charades denser frames and closer looks move answers toward the tight TimeLens-Bench boundaries, which the longer original intervals do not reward. Training on re-annotated labels is not the whole reason, since base Qwen3-VL-8B is not trained on them and loses most with zoom-in. On ActivityNet the two label sets have nearly the same mean length, 37.78 and 37.41 seconds, so length does not explain the lost zoom-in gain there, and we leave its cause open. The gains from denser frames and closer looks are thus tied to the re-annotation, while the training comparisons and the duration bias keep their direction under both label sets.

\paragraph{Licenses and terms of use.} We use every dataset and model for academic research, within its terms. The Charades videos carry a license for non-commercial use, which permits still images in academic publications. The QVHighlights annotations are released under CC BY-NC-SA 4.0 and the ActivityNet release under the MIT license. The TimeLens models, TimeLens-100K, and TimeLens-Bench are released for academic use under the license of the TimeLens project, and Qwen3-VL-8B under Apache 2.0. The other released models and benchmarks are used under their own terms.

\section{Which Settings Do the Experiments Use?}
\label{sec:app-settings}

\Cref{tab:settings} lists the default settings behind every main-text number, and a result that departs from them states the change where it is reported. Each GRPO step uses 8 questions with eight samples each, so a 100-step run uses 800 of its 2{,}500 questions, about a third. Training changes are evaluated on the full test sets. Separate evaluation passes of one model can give slightly different scores, such as 55.31 and 55.39 Charades mIoU for TimeLens-8B, so each comparison uses answers from a single pass. Test-time methods are first screened on a fixed subset of Charades test queries and then carried to the full test sets, and \cref{sec:app-inference} describes this protocol. Queries about the same video are not independent, so confidence intervals resample whole videos. For the main comparisons, accounting for this clustering changes paired $t$-statistics by at most 0.2.

\paragraph{Compute.} The main training and evaluation ran on one server with eight NVIDIA H200 GPUs, and the long-video experiments of \cref{sec:app-tl2long} and the second-look training on two other servers. A 100-step GRPO run takes about 5.5 hours on four of these GPUs, about 22 GPU hours. Evaluating one model on the three benchmarks takes about 4.5 GPU hours. In total, the study used more than 1,000 GPU hours.

\paragraph{Software.} The main training and evaluation use Python 3.10, PyTorch 2.6.0 with CUDA 12.4, Transformers 4.57.1, TRL 0.19.1, DeepSpeed 0.16.7, PEFT 0.15.2, FlashAttention 2.7.4, qwen-vl-utils 0.0.14, decord 0.6.0 for video decoding, NumPy 1.26.4, and SciPy 1.15.3.

\begin{table}[t]
\centering
\small
\renewcommand{\arraystretch}{1.1}
\begin{tabular}{@{}>{\raggedright\arraybackslash}p{0.39\columnwidth}>{\raggedright\arraybackslash}p{0.55\columnwidth}@{}}
\toprule
\textbf{Setting} & \textbf{Value} \\
\midrule
\multicolumn{2}{@{}l}{\emph{Input and decoding}} \\
Frame rate & 2 FPS \\
Visual-token budget & 14{,}336 tokens \\
Minimum tokens per frame & 64 \\
Maximum frames & 448 \\
Prompt order & query after the video \\
Decoding & greedy, one answer per query \\
\addlinespace[3pt]
\multicolumn{2}{@{}l}{\emph{Training}} \\
Starting model & \tlsft{}, released by TimeLens \\
Algorithm & GRPO \\
Steps & 100 \\
Training questions & 2{,}500, selected by difficulty \\
Questions per step & 8 \\
Answers per question & 8 \\
Learning rate & $10^{-6}$, constant \\
Reward & tIoU with the reference \\
Advantage & reward minus group mean, no division by the standard deviation \\
KL penalty & none \\
\addlinespace[3pt]
\multicolumn{2}{@{}l}{\emph{Test-time screening subset}} \\
Queries & 300 \chartl{} test queries, drawn by shuffling the annotations with seed~0 \\
Model & an earlier \tlrepro{} run, 57.19 mIoU with greedy decoding on the subset \\
Candidate pools & greedy answer and 16 samples at temperature~1 \\
Paired standard error & about 0.8 mIoU for a difference \\
\addlinespace[3pt]
\multicolumn{2}{@{}l}{\emph{Statistics}} \\
Confidence intervals & 95\%, bootstrap over videos, 10{,}000 resamples \\
\bottomrule
\end{tabular}
\caption{\textbf{Default settings.} Settings behind the grounding baseline and its evaluation. Each experiment changes only the part it names.}
\label{tab:settings}
\end{table}

\section{Which Models Does the Study Use?}
\label{sec:app-checkpoints}

Some analyses were run before the grounding baseline was fixed, so different parts of the study use different models. \Cref{tab:checkpoints} lists each one, where it is used, and its greedy mIoU on the full test splits at 2 FPS with 14{,}336 tokens. Every comparison in the paper pairs a method with greedy decoding from the same model. The screening model shows why this matters, as it scores 57.19 on the 300 screening queries but 54.84 on the full Charades test set.

\begin{table}[!t]
\centering
\footnotesize
\setlength{\tabcolsep}{2.5pt}
\begin{adjustbox}{max width=\linewidth}
\begin{tabular}{@{}llrrr@{}}
\toprule
\textbf{Model} & \textbf{Used for} & \textbf{Cha.} & \textbf{ANet} & \textbf{QVH} \\
\midrule
Qwen3-VL-8B-Instruct & bias, re-grounding, event types & 48.32 & 46.97 & 59.56 \\
\tlsft{} & start of every training run & 53.69 & 49.15 & 57.13 \\
TimeLens-8B & bias scan, re-grounding & 55.39 & 52.91 & 65.46 \\
\tlrepro{} & main comparisons & 55.21 & 52.77 & 65.32 \\
Length-balanced mix & duration-mix results & 55.20 & 54.86 & 68.16 \\
Earlier GRPO model & boundary corrections & 53.35 & \na & \na \\
Screening model & 300-query screen & 54.84 & \na & \na \\
\bottomrule
\end{tabular}
\end{adjustbox}
\caption{\textbf{Models used in the study.} Greedy mIoU on the full \chartl{}, \anettl{}, and \qvhtl{} test splits at 2 FPS with 14{,}336 tokens. \tlsft{} is the released SFT model, and \tlrepro{} the grounding baseline trained from it. Dashes mark splits we did not evaluate.}
\label{tab:checkpoints}
\end{table}

\section{How Large Are Published Gains?}
\label{sec:app-published}

To judge the size of a gain, we collect three reference measures from published grounding papers. First, fourteen published models report both their own score and their backbone's score on the three re-annotated benchmarks (\cref{tab:published}). Their full recipes add a median of 7.1 mIoU over the backbone, ranging from $-1.4$ to 28.6. Much of this reflects how far the backbone was from the best published models. Second, in eleven papers \citep{Zhang_2026_CVPR,zhu2026timelens2generalistvideotemporal,kwaikeyeteam2026kwaikeyevl20technicalreport,du2026mllmsknowspeakingrevealing,pmlr-v306-zheng26l,jia2026cavecompetenceawarevisualboundary,pmlr-v306-xu26cc,li2026annotationsrolloutsefficientscalable,li2026videochat3fullyopenvideo,hu2026tliveomniomnimodalunderstandingmodel,chen2026capek05executioncentricvisionlanguage} and one code release \citep{NEURIPS2025_39da069a} whose tables also list other open-source models, the best new model beats the best earlier open-source model by a median of 1.8 mIoU over 34 paper-benchmark pairs. Third, the ablation tables of seven grounding papers \citep{Zhang_2026_CVPR,zhu2026timelens2generalistvideotemporal,Yang_2026_CVPR,yang2026paravttamingtoolprior,pmlr-v306-zeng26y,liu2026videomind,Liu_2026_CVPR} change one part at a time. On the three benchmarks, their 121 single changes move mIoU by a median of 1.1 in absolute value, and the 30 changes to the reward or objective by a median of 0.55. These measures come from different settings, so they indicate scale and are not matched baselines. A full recipe also bundles many changes, so the contrast between recipes and single changes shows how much one reported number can hide, not that any single method's gain is confounded.

\begin{table}[!t]
\centering
\footnotesize
\setlength{\tabcolsep}{3pt}
\begin{adjustbox}{max width=\linewidth}
\begin{tabular}{@{}llrrr@{}}
\toprule
\textbf{Model} & \textbf{Backbone} & \textbf{Cha.} & \textbf{ANet} & \textbf{QVH} \\
\midrule
TimeLens-7B~\citep{Zhang_2026_CVPR} & Qwen2.5-VL-7B & +9.5 & +14.8 & +24.4 \\
TimeLens-8B~\citep{Zhang_2026_CVPR} & Qwen3-VL-8B & +6.9 & +6.4 & +6.1 \\
TimeLens2-2B~\citep{zhu2026timelens2generalistvideotemporal} & Qwen3-VL-2B & +10.0 & +15.5 & +14.8 \\
TimeLens2-4B~\citep{zhu2026timelens2generalistvideotemporal} & Qwen3-VL-4B & +8.3 & +8.3 & +7.0 \\
TimeLens2-8B~\citep{zhu2026timelens2generalistvideotemporal} & Qwen3-VL-8B & +11.4 & +10.6 & +10.8 \\
F2G-8B~\citep{pmlr-v306-zheng26l} & Qwen3-VL-8B & +6.6 & +7.3 & +4.7 \\
CAVE-7B~\citep{jia2026cavecompetenceawarevisualboundary} & Qwen2.5-VL-7B & +10.7 & +15.6 & +28.6 \\
CAVE-8B~\citep{jia2026cavecompetenceawarevisualboundary} & Qwen3-VL-8B & +7.1 & +7.0 & +7.1 \\
OMTG-4B (RL)~\citep{pmlr-v306-xu26cc} & Qwen3-VL-4B & +4.9 & $-0.4$ & +0.5 \\
OMTG-4B (SFT)~\citep{pmlr-v306-xu26cc} & Qwen3-VL-4B & +4.4 & $-1.4$ & $-0.2$ \\
Video-ORA-4B~\citep{li2026annotationsrolloutsefficientscalable} & Qwen3.5-4B & +7.4 & +5.4 & +3.0 \\
Video-ORA-9B~\citep{li2026annotationsrolloutsefficientscalable} & Qwen3.5-9B & +11.2 & +11.4 & +6.7 \\
VideoChat3-4B~\citep{li2026videochat3fullyopenvideo} & Qwen3-VL-4B & +9.7 & +6.4 & +8.3 \\
TempSamp-R1-4B~\citep{NEURIPS2025_39da069a} & Qwen3.5-4B & +6.1 & +4.9 & +4.9 \\
\bottomrule
\end{tabular}
\end{adjustbox}
\caption{\textbf{Published gains over each model's own backbone.} mIoU change on the TimeLens-Bench re-annotations of Charades, ActivityNet, and QVHighlights, as reported in each paper's own table. The TempSamp-R1-4B values come from its code release, read from an image. The median over all 42 values is 7.1.}
\label{tab:published}
\end{table}

\begin{table*}[p]
\centering
\footnotesize
\renewcommand{\arraystretch}{1.05}
\setlength{\tabcolsep}{2.5pt}
\begin{adjustbox}{max width=\textwidth}
\begin{tabular}{@{}llrrrrrrrrrrrrr@{}}
\toprule
& & & \multicolumn{4}{c}{\textbf{\chartl}} & \multicolumn{4}{c}{\textbf{\anettl}} & \multicolumn{4}{c}{\textbf{\qvhtl}} \\
\cmidrule(lr){4-7}\cmidrule(lr){8-11}\cmidrule(lr){12-15}
\textbf{Model} & Size & FPS & mIoU & @0.3 & @0.5 & @0.7 & mIoU & @0.3 & @0.5 & @0.7 & mIoU & @0.3 & @0.5 & @0.7  \\
\midrule
GPT-4o~\citep{openai2024gpt4ocard} &  & 1 & 41.8 & 60.6 & 44.5 & 23.5 & 40.4 & 55.2 & 41.4 & 25.8 & 52.1 & 69.0 & 54.8 & 38.5 \\
Gemini-2.0-Flash~\citep{comanici2025gemini25pushingfrontier} &  & 1 & 46.7 & 66.4 & 53.5 & 27.1 & 49.3 & 62.9 & 54.0 & 37.7 & 60.8 & 76.2 & 66.4 & 48.3 \\
Gemini-2.5-Flash~\citep{comanici2025gemini25pushingfrontier} &  & 1 & 48.6 & 68.7 & 56.1 & 30.6 & 52.5 & 66.8 & 57.5 & 41.3 & 64.3 & 78.2 & 69.4 & 55.0 \\
Gemini-2.5-Pro~\citep{comanici2025gemini25pushingfrontier} &  & 1 & 52.8 & 74.1 & 61.1 & 34.0 & 58.1 & 72.3 & 64.2 & 47.1 & \underline{70.4} & 84.1 & 75.9 & 61.1 \\
GPT-5~\citep{singh2026openaigpt5card} &  & 1 & 40.5 & 59.3 & 42.0 & 22.0 & 42.9 & 57.4 & 44.9 & 30.4 & 56.8 & 72.4 & 60.4 & 46.4 \\
\midrule
Grounded-VideoLLM~\citep{wang-etal-2025-grounded} & 4B & 2 & 30.0 & 43.3 & 28.7 & 13.5 & 30.0 & 39.2 & 29.6 & 19.5 & 33.4 & 43.7 & 33.8 & 22.5 \\
TRACE~\citep{ICLR2025_df027cf1} & 7B & 2 & 27.1 & 37.2 & 21.8 & 9.6 & 32.7 & 43.4 & 33.9 & 22.0 & 39.0 & 49.7 & 39.1 & 28.1 \\
TRACE-uni~\citep{ICLR2025_df027cf1} & 7B & 2 & 28.1 & 38.2 & 22.9 & 10.4 & 33.6 & 44.3 & 35.1 & 22.6 & 39.8 & 49.9 & 40.0 & 29.2 \\
TimeSuite~\citep{ICLR2025_5e8309c9} & 7B & 2 & 38.1 & 56.3 & 35.5 & 18.0 & 19.8 & 27.1 & 17.5 & 8.6 & 21.7 & 27.1 & 16.9 & 9.9 \\
Qwen2.5-VL-3B~\citep{bai2025qwen25vltechnicalreport} & 3B & 2 & 33.9 & 51.3 & 30.5 & 14.2 & 18.4 & 25.3 & 18.2 & 9.4 & 20.9 & 27.4 & 19.3 & 10.6 \\
Qwen2.5-VL-7B~\citep{bai2025qwen25vltechnicalreport} & 7B & 2 & 39.3 & 59.7 & 37.8 & 16.6 & 31.4 & 44.1 & 31.0 & 16.1 & 31.6 & 41.5 & 27.8 & 15.2 \\
VideoChat-Flash-7B~\citep{ICLR2026_b14d7175} & 7B & 2 & 39.7 & 60.2 & 37.9 & 17.8 & 24.8 & 35.5 & 21.8 & 10.5 & 32.7 & 45.2 & 30.6 & 16.7 \\
Time-R1-7B~\citep{NEURIPS2025_7801b29c} & 7B & 2 & 36.6 & 57.9 & 32.0 & 16.9 & 33.1 & 44.8 & 31.0 & 19.0 & 49.2 & 65.8 & 51.5 & 36.1 \\
VideoChat-R1-7B~\citep{li2025videochatr1enhancingspatiotemporalperception} & 7B & 2 & 33.7 & 51.9 & 30.8 & 11.7 & 25.0 & 35.0 & 23.9 & 11.3 & 21.5 & 29.3 & 19.1 & 9.4 \\
MiMo-VL-7B~\citep{coreteam2025mimovltechnicalreport} & 7B & 2 & 39.6 & 57.9 & 42.6 & 20.5 & 35.5 & 49.3 & 38.7 & 22.4 & 41.5 & 57.1 & 42.6 & 28.4 \\
InternVL3.5-4B~\citep{wang2025internvl35advancingopensourcemultimodal} & 4B & 4 & 16.0 & 24.6 & 14.1 & 6.2 & 14.9 & 20.0 & 12.7 & 8.2 & 17.7 & 25.5 & 15.8 & 6.2 \\
Qwen3-VL-2B~\citep{bai2025qwen3vltechnicalreport} & 2B & 4 & 43.4 & 62.7 & 44.4 & 23.4 & 39.9 & 53.7 & 41.0 & 26.5 & 52.2 & 67.8 & 53.4 & 39.3 \\
Qwen3-VL-4B~\citep{bai2025qwen3vltechnicalreport} & 4B & 4 & 49.4 & 71.8 & 53.8 & 28.7 & 50.7 & 67.4 & 54.8 & 37.6 & 62.3 & 78.4 & 66.4 & 51.1 \\
TempSamp-R1-7B~\citep{NEURIPS2025_39da069a} & 7B & \na & 39.8 & 59.1 & 37.3 & 16.2 & 34.4 & 48.3 & 33.2 & 18.6 & 55.1 & 75.6 & 60.6 & 41.1 \\
Qwen3-VL-8B~\citep{bai2025qwen3vltechnicalreport} & 8B & 4 & 47.2 & 68.5 & 49.3 & 26.2 & 48.0 & 63.8 & 51.1 & 35.0 & 59.4 & 74.4 & 62.9 & 49.3 \\
Qwen3-VL-8B~\citep{bai2025qwen3vltechnicalreport} & 8B & 2 & 48.3 & 69.2 & 53.4 & 27.5 & 46.8 & 62.1 & 51.2 & 34.4 & 59.4 & 74.2 & 64.6 & 49.3 \\
Qwen3-VL-30B-A3B~\citep{bai2025qwen3vltechnicalreport} & 30B & 4 & 48.1 & 70.3 & 46.5 & 25.1 & 49.4 & 65.7 & 51.1 & 36.5 & 63.2 & 79.3 & 67.6 & 52.6 \\
Qwen3-VL-235B-A22B~\citep{bai2025qwen3vltechnicalreport} & 235B & 2 & 47.8 & 71.7 & 50.8 & 24.5 & 52.2 & 69.0 & 57.5 & 39.3 & 64.6 & 79.6 & 70.2 & 54.5 \\
Vidi-1.5-9B~\citep{viditeam2025vidilargemultimodalmodels} & 9B & 4 & 22.0 & 28.7 & 18.3 & 10.1 & 39.3 & 51.8 & 40.2 & 28.2 & 55.9 & 68.7 & 58.4 & 46.2 \\
Molmo2-4B~\citep{Clark_2026_CVPR} & 4B & 4 & 34.7 & 44.4 & 31.1 & 18.5 & 40.9 & 50.8 & 40.3 & 29.9 & 60.8 & 73.7 & 62.6 & 51.8 \\
TimeLens-8B~\citep{Zhang_2026_CVPR} & 8B & 2 & 55.2 & 76.6 & 63.0 & 35.2 & 53.2 & 68.9 & 58.4 & 40.6 & 65.5 & 80.2 & 71.6 & 55.5 \\
Video-o3-7B~\citep{pmlr-v306-zeng26y} & 7B & 4 & 38.6 & 58.7 & 34.2 & 16.2 & 38.9 & 53.2 & 41.0 & 24.4 & 47.4 & 62.7 & 49.5 & 34.4 \\
Qwen3.5-2B~\citep{qwen3.5} & 2B & 4 & 46.0 & 67.3 & 46.8 & 24.5 & 48.9 & 64.5 & 52.8 & 35.9 & 60.6 & 74.8 & 65.7 & 50.5 \\
Qwen3.5-4B~\citep{qwen3.5} & 4B & \na & 49.4 & 73.0 & 53.5 & 26.7 & 51.9 & 68.9 & 57.9 & 38.8 & 64.5 & 80.7 & 71.7 & 55.3 \\
Qwen3.5-9B~\citep{qwen3.5} & 9B & \na & 50.6 & 73.0 & 57.3 & 30.2 & 52.2 & 69.8 & 59.6 & 38.7 & 65.8 & 80.1 & 72.7 & 56.7 \\
Qwen3.5-35B-A3B~\citep{qwen3.5} & 35B & 4 & 48.2 & 69.5 & 50.4 & 27.3 & 52.6 & 69.4 & 58.6 & 40.1 & 66.0 & 81.6 & 72.6 & 56.5 \\
Qwen3.5-397B-A17B~\citep{qwen3.5} & 397B & 4 & 47.5 & 69.3 & 47.8 & 24.9 & 53.8 & 70.6 & 59.1 & 41.7 & 65.8 & 82.1 & 71.6 & 56.1 \\
F2G-8B~\citep{pmlr-v306-zheng26l} & 8B & \na & 54.9 & 74.2 & 63.1 & 36.3 & 54.1 & 69.8 & 59.4 & 42.3 & 64.1 & 79.6 & 70.4 & 54.5 \\
LLaVA-OneVision-2-8B~\citep{an2026llavaonevision2nextgenerationperceptualintelligence} & 8B & 4 & 52.6 & 73.1 & 59.6 & 34.0 & 52.4 & 65.6 & 57.9 & 40.9 & 65.7 & 78.2 & 70.0 & 57.0 \\
OMTG-4B (RL)~\citep{pmlr-v306-xu26cc} & 4B & \na & 50.5 & 72.0 & 58.3 & 32.0 & 46.8 & 64.7 & 54.6 & 37.0 & 62.2 & 80.9 & 70.4 & 53.5 \\
OMTG-4B (SFT)~\citep{pmlr-v306-xu26cc} & 4B & \na & 50.0 & 70.4 & 56.9 & 31.2 & 45.8 & 59.5 & 50.2 & 34.4 & 61.5 & 76.5 & 65.4 & 50.8 \\
InternVideo3-8B~\citep{yan2026internvideo3agentifyfoundationmodels} & 8B & 4 & 53.2 & 75.8 & 61.7 & 32.8 & 46.3 & 60.0 & 51.4 & 33.4 & 59.2 & 72.2 & 62.6 & 48.9 \\
VideoChat3-4B~\citep{li2026videochat3fullyopenvideo} & 4B & 4 & 56.1 & 78.4 & 64.9 & 35.9 & 54.6 & 70.1 & 60.5 & 42.2 & 67.0 & 81.0 & 72.5 & 56.8 \\
TimeLens2-2B~\citep{zhu2026timelens2generalistvideotemporal} & 2B & 4 & 53.4 & 74.2 & 60.6 & 33.6 & 55.4 & 71.1 & 62.0 & 43.2 & 67.0 & 81.1 & 72.8 & 57.8 \\
TimeLens2-4B~\citep{zhu2026timelens2generalistvideotemporal} & 4B & 4 & 57.7 & 80.3 & 66.6 & 37.5 & \underline{59.0} & \underline{74.6} & 65.5 & \underline{47.2} & 69.3 & 83.3 & 75.2 & 60.0 \\
TimeLens2-8B~\citep{zhu2026timelens2generalistvideotemporal} & 8B & 4 & \underline{58.6} & 80.9 & 68.0 & \underline{38.9} & 58.6 & 74.0 & \underline{65.6} & 46.6 & 70.2 & \underline{84.4} & \underline{76.1} & \underline{61.2} \\
Video-ORA-4B~\citep{li2026annotationsrolloutsefficientscalable} & 4B & \na & 56.8 & 77.1 & 64.9 & 37.9 & 57.3 & 69.3 & 60.1 & 43.8 & 67.5 & 81.4 & 72.6 & 58.6 \\
Video-ORA-9B~\citep{li2026annotationsrolloutsefficientscalable} & 9B & \na & \textbf{61.8} & \textbf{84.5} & \textbf{71.6} & \textbf{42.4} & \textbf{63.6} & \textbf{77.4} & \textbf{69.5} & \textbf{53.3} & \textbf{72.5} & \textbf{84.9} & \textbf{77.6} & \textbf{64.0} \\
CAVE-7B~\citep{jia2026cavecompetenceawarevisualboundary} & 7B & \na & 50.0 & 70.4 & 56.0 & 30.2 & 47.0 & 63.3 & 51.4 & 34.0 & 60.2 & 77.1 & 66.8 & 48.4 \\
CAVE-8B~\citep{jia2026cavecompetenceawarevisualboundary} & 8B & \na & 55.4 & 77.0 & 63.8 & 35.6 & 53.8 & 68.8 & 59.1 & 42.1 & 66.5 & 80.3 & 71.6 & 56.8 \\
\midrule
\multicolumn{15}{@{}l}{\emph{Base training}} \\
\quad Qwen3-VL-8B\stage{SFT} & 8B & 2 & 53.7 & 75.6 & 62.3 & 33.4 & 49.2 & 63.2 & 54.2 & 36.5 & 57.1 & 69.2 & 59.1 & 45.3 \\
\quad Qwen3-VL-8B\stage{SFT + GRPO},\variant{grounding baseline} & 8B & 2 & 55.2 & 76.5 & 62.4 & 35.6 & 52.8 & 67.8 & 57.6 & 40.6 & 65.3 & 79.8 & 70.5 & 55.3 \\
\addlinespace[2pt]
\multicolumn{15}{@{}l}{\emph{Changes inside the GRPO stage}} \\
\quad Qwen3-VL-8B\stage{SFT + GRPO},\variant{greedy in group} & 8B & 2 & 55.5 & 76.8 & 62.7 & 35.7 & 52.9 & 68.0 & 57.6 & 40.9 & 65.2 & 79.5 & 70.0 & 55.2 \\
\quad Qwen3-VL-8B\stage{SFT + GRPO},\variant{length-balanced sampling} & 8B & 2 & 55.2 & 75.6 & 61.9 & 36.1 & 54.9 & 69.7 & 59.6 & 43.3 & 68.2 & 82.1 & 73.9 & 58.5 \\
\addlinespace[2pt]
\multicolumn{15}{@{}l}{\emph{Both stages retrained, query on both sides of the video}} \\
\quad\oursft{},\variant{query-video-query} & 8B & 2 & 55.6 & 78.7 & 64.4 & 34.7 & 52.0 & 67.7 & 56.9 & 39.3 & 63.9 & 79.6 & 70.2 & 52.8 \\
\quad\oursft{},\variant{query-video-query}$^{\ddagger}$ & 8B & 4 & \underline{58.6} & \underline{81.4} & \underline{68.8} & 38.0 & 53.4 & 69.6 & 59.4 & 39.6 & 63.0 & 78.5 & 68.9 & 51.5 \\
\addlinespace[2pt]
\multicolumn{15}{@{}l}{\emph{Combined configuration, length-balanced sampling at 4 FPS with a doubled token budget}} \\
\quad Qwen3-VL-8B\stage{SFT + GRPO},\variant{length-balanced sampling}$^{\ddagger}$ & 8B & 4 & 58.2 & 78.9 & 66.5 & 38.8 & 56.9 & 71.8 & 62.4 & 44.9 & 69.0 & 83.0 & 73.5 & 60.0 \\
\bottomrule
\end{tabular}
\end{adjustbox}
\caption{\textbf{Published results on TimeLens-Bench, with our models.} Columns, blocks of our models, and marks are as in \cref{tab:reference}. Published rows use each source's own frame rate and evaluation settings, and the proprietary models in the first block were run by the TimeLens authors at 1~FPS. Bold and underlined values are the best and second-best of this table.}
\label{tab:reference-full}
\end{table*}

\definecolor{promptFigureInk}{HTML}{3E4143}
\definecolor{promptFigurePaper}{HTML}{F5F4EE}
\newtcolorbox{promptfigurebox}[1]{
    enhanced, arc=2pt, outer arc=2pt,
    colback=promptFigurePaper, colframe=promptFigureInk,
    colbacktitle=promptFigureInk, coltitle=white,
    boxrule=0.55pt, title={#1}, fonttitle=\normalsize\rmfamily,
    left=10pt, right=9pt, top=7pt, bottom=7pt,
    toptitle=4pt, bottomtitle=4pt, boxsep=0pt,
    before skip=0pt, after skip=9pt
}

\section{Prompt Templates}
\label{sec:app-prompt-templates}
We list the prompts for each protocol described in \cref{sec:app-multiturn}; line breaks are typographic only. Fields in braces are filled with the query, video duration, requested window, or candidate list, and visual inputs accompany the text where the protocol specifies. The prompts are shown exactly as used. The field \texttt{\{notation\}} is filled with MM:SS for videos under one hour and with H:MM:SS for longer ones, and every TimeLens-Bench video is under one hour, so on these benchmarks it is always MM:SS.

\begin{figure*}[!htp]
\centering
\begin{promptfigurebox}{(a) Direct temporal grounding}
\begin{Verbatim}[fontsize=\small,baselinestretch=1.0,breaklines=true,breakanywhere=false,breakafter={,},breakaftersymbolpre={},breakaftersymbolpost={},breaksymbolleft={},breaksymbolright={},breakautoindent=false,breakindent=0pt,numbers=left,numbersep=6pt,numberblanklines=false,frame=single,framerule=0.25pt,framesep=5pt]
Please find the visual event described by the sentence '{query}', determining its starting and ending times. The format should be: 'The event happens in <start time> - <end time> seconds'.
\end{Verbatim}
\end{promptfigurebox}
\begin{promptfigurebox}{(b) Crop-and-refine: initial instruction}
\begin{Verbatim}[fontsize=\small,baselinestretch=1.0,breaklines=true,breakanywhere=false,breakafter={,},breakaftersymbolpre={},breakaftersymbolpost={},breaksymbolleft={},breaksymbolright={},breakautoindent=false,breakindent=0pt,numbers=left,numbersep=6pt,numberblanklines=false,frame=single,framerule=0.25pt,framesep=5pt]
Please find the visual event described by the sentence '{query}', determining its starting and ending times. The video duration is {duration_mmss} (in MM:SS notation). Your answer must be within [0:00, {duration_mmss}]. Use {notation} notation for all times. The full video is low frame-rate, so zooming into a window returns a higher-detail clip for reading the exact boundary.
First think briefly, in at most two short sentences, about what happens in the video and where the described event most likely occurs.
Then end your turn with exactly one of the following two tag blocks. (a) a tool call of the form <tool_call>{"name":"get_video_clip_frame","arguments":[{"start_time":"<start>","end_time":"<end>"}]}</tool_call> with both times in MM:SS notation, to zoom into that window and get back a higher-detail clip of it plus sparse frames of the rest of the video for context, or (b) a final answer of the form <answer>The event happens from <start> to <end>.</answer> with both times in MM:SS notation.
After emitting </tool_call> stop immediately. The requested clip will be returned in the next user message and you can refine your prediction there.
After emitting </answer> stop immediately and do not write anything else.
\end{Verbatim}
\end{promptfigurebox}
\begin{promptfigurebox}{(c) Crop-and-refine: returned visual evidence}
\begin{Verbatim}[fontsize=\small,baselinestretch=1.0,breaklines=true,breakanywhere=false,breakafter={,},breakaftersymbolpre={},breakaftersymbolpost={},breaksymbolleft={},breaksymbolright={},breakautoindent=false,breakindent=0pt,numbers=left,numbersep=6pt,numberblanklines=false,frame=single,framerule=0.25pt,framesep=5pt]
Tool execution successful. The provided clip covers the full video from 0:00 to {duration_mmss}, sampled at higher detail around the region you looked at and more sparsely elsewhere.
Read the boundaries off this clip directly. Do not assume your earlier estimate was right.
Looking only at the clip above, state in at most two short sentences where the event starts and where it ends. Then give your estimate as <answer>The event happens from <start> to <end>.</answer> using MM:SS notation in the original video's timeline, or emit another <tool_call>{"name":"get_video_clip_frame","arguments":[{"start_time":"<start>","end_time":"<end>"}]}</tool_call> if you need to look somewhere else.
\end{Verbatim}
\end{promptfigurebox}
\caption{\textbf{Direct grounding and crop refinement.} The direct prompt requests an interval in seconds. The crop-and-refine prompt allows the model to invoke the clip tool or commit a final answer; the returned clip uses timestamps from the original video.}
\label{fig:prompt-crop}
\end{figure*}

\begin{figure*}[!htp]
\centering
\begin{promptfigurebox}{(a) Self-verification: initial instruction}
\begin{Verbatim}[fontsize=\small,baselinestretch=1.0,breaklines=true,breakanywhere=false,breakafter={,},breakaftersymbolpre={},breakaftersymbolpost={},breaksymbolleft={},breaksymbolright={},breakautoindent=false,breakindent=0pt,numbers=left,numbersep=6pt,numberblanklines=false,frame=single,framerule=0.25pt,framesep=5pt]
Please find the visual event described by the sentence '{query}', determining its starting and ending times. The video duration is {duration_mmss} (in MM:SS notation). Your answer must be within [0:00, {duration_mmss}]. Use MM:SS notation for all times (or H:MM:SS for videos longer than one hour). The full video is low frame-rate, so zooming into a window returns a higher-detail clip for reading the exact boundary.
First, briefly reason about where in the video the event occurs.
Then, end your turn with exactly one of the following two tag blocks: (a) a tool call of the form <tool_call>{"name":"get_video_clip_frame","arguments":[{"start_time":"<MM:SS>","end_time":"<MM:SS>"}]}</tool_call>  where the times are quoted strings in MM:SS notation (e.g. "2:11"), to inspect a sub-window of the video and receive the clip as a new video, or (b) a final answer of the form <answer>The event happens from <start> to <end>.</answer> with both times in MM:SS notation.
After emitting </tool_call> stop immediately — the requested clip will be returned in the next user message and you can refine your prediction there.
After emitting </answer> stop immediately — do not write anything else.
\end{Verbatim}
\end{promptfigurebox}
\begin{promptfigurebox}{(b) Self-verification: boundary judgment}
\begin{Verbatim}[fontsize=\small,baselinestretch=1.0,breaklines=true,breakanywhere=false,breakafter={,},breakaftersymbolpre={},breakaftersymbolpost={},breaksymbolleft={},breaksymbolright={},breakautoindent=false,breakindent=0pt,numbers=left,numbersep=6pt,numberblanklines=false,frame=single,framerule=0.25pt,framesep=5pt]
Tool execution successful. The provided clip covers {start_mmss} - {end_mmss} of the original video. First, reason briefly about the start and end edges of this clip against the event — for each edge, whether it should move earlier, move later, or is ok, and roughly how many seconds it is off.
Then emit your judgment as exactly this single line inside <verify> tags, with nothing else inside the tags: <verify>verdict: start=<earlier|later|ok> by <seconds>s, end=<earlier|later|ok> by <seconds>s</verify> — write the by part only for an edge that must move, with your estimate of how many seconds (or <verify>verdict: absent</verify> if the event is not in this clip).
Then choose one next action. A closer zoom on an off edge pins it more precisely than committing now. (a) Commit with <answer>The event happens from <start> to <end>.</answer> using MM:SS notation. (b) Emit a new <tool_call> to refine an edge or inspect a different region — its window must not be contained in any previously inspected window. Emit <not_found/> only if you are certain the event is absent from this clip.
\end{Verbatim}
\end{promptfigurebox}
\begin{promptfigurebox}{(c) Self-verification: applying the verdict}
\begin{Verbatim}[fontsize=\small,baselinestretch=1.0,breaklines=true,breakanywhere=false,breakafter={,},breakaftersymbolpre={},breakaftersymbolpost={},breaksymbolleft={},breaksymbolright={},breakautoindent=false,breakindent=0pt,numbers=left,numbersep=6pt,numberblanklines=false,frame=single,framerule=0.25pt,framesep=5pt]
You have given your verdict.
Now act on it in this turn: if both edges are ok, commit <answer>The event happens from <start> to <end>.</answer> in MM:SS notation; if an edge is earlier or later, move that edge by the number of seconds you stated and commit the adjusted <answer>, or emit a <tool_call> to zoom that edge; if absent, emit a <tool_call> for a different window.
\end{Verbatim}
\end{promptfigurebox}
\caption{\textbf{Self-verification across turns.} The initial prompt allows a crop request or an answer. After a crop, the model judges the two boundaries separately and continues until it commits to an interval or reaches the max turn limit. A further instruction is used when a verdict is given without an action.}
\label{fig:prompt-verification}
\end{figure*}

\begin{figure*}[!htp]
\centering
\begin{promptfigurebox}{(a) Propose-then-select: final-stage instruction}
\begin{Verbatim}[fontsize=\small,baselinestretch=1.0,breaklines=true,breakanywhere=false,breakafter={,},breakaftersymbolpre={},breakaftersymbolpost={},breaksymbolleft={},breaksymbolright={},breakautoindent=false,breakindent=0pt,numbers=left,numbersep=6pt,numberblanklines=false,frame=single,framerule=0.25pt,framesep=5pt]
Please find the visual event described by the sentence '{query}', determining its starting and ending times. The video duration is {duration_mmss} (in MM:SS notation). Your answer must be within [0:00, {duration_mmss}]. Use {notation} notation for all times.
Several previous attempts proposed the candidate answers listed below.
{candidates_text} Watch the video and judge which candidate window truly matches the sentence (you may refine a candidate's boundaries if the video supports it), then commit your final answer in the form <answer>The event happens from <start> to <end>.</answer> with both times in MM:SS notation.
After emitting </answer> stop immediately and do not write anything else.
\end{Verbatim}
\end{promptfigurebox}
\begin{promptfigurebox}{(b) Recovery: missing response tags}
\begin{Verbatim}[fontsize=\small,baselinestretch=1.0,breaklines=true,breakanywhere=false,breakafter={,},breakaftersymbolpre={},breakaftersymbolpost={},breaksymbolleft={},breaksymbolright={},breakautoindent=false,breakindent=0pt,numbers=left,numbersep=6pt,numberblanklines=false,frame=single,framerule=0.25pt,framesep=5pt]
[Error] Your previous output was missing the required tags.
Wrap your final answer exactly as `<answer>The event happens from <start> to <end>.</answer>` using MM:SS notation, with the literal angle-bracketed `<answer>` and `</answer>` tokens. 
\end{Verbatim}
\end{promptfigurebox}
\begin{promptfigurebox}{(c) Recovery: unavailable clip}
\begin{Verbatim}[fontsize=\small,baselinestretch=1.0,breaklines=true,breakanywhere=false,breakafter={,},breakaftersymbolpre={},breakaftersymbolpost={},breaksymbolleft={},breaksymbolright={},breakautoindent=false,breakindent=0pt,numbers=left,numbersep=6pt,numberblanklines=false,frame=single,framerule=0.25pt,framesep=5pt]
Tool execution failed.
Continue based on the existing context and emit your final answer in the form <answer>The event happens from <start> to <end>.</answer> using MM:SS notation.
\end{Verbatim}
\end{promptfigurebox}
\caption{\textbf{Proposal comparison and recovery instructions.} The final-stage prompt contains the candidate list, followed by an instruction permitting both choice and refinement. The two recovery messages address missing response tags and unsuccessful clip construction, and supply no reference interval.}
\label{fig:prompt-selection}
\end{figure*}

\end{document}